\documentclass[10pt,twocolumn]{article}
\newif\ifpaperfinal
\ifdefined\PAPERFINAL\paperfinaltrue\else\paperfinalfalse\fi

\usepackage[letterpaper,left=0.75in,right=0.75in,top=0.6in,bottom=0.8in,footskip=0.35in,columnsep=0.25in]{geometry}
\usepackage[utf8]{inputenc}
\usepackage[T1]{fontenc}
\usepackage{amsmath,amssymb}
\usepackage{mathptmx}
\usepackage[authoryear,round]{natbib}
\setcitestyle{authoryear,round,citesep={;},aysep={,},yysep={;}}
\usepackage{booktabs}
\usepackage{graphicx}
\usepackage{xcolor}
\usepackage{tabularx}
\usepackage{longtable}
\usepackage{caption}
\usepackage{placeins}
\IfFileExists{algorithm.sty}{\usepackage{algorithm}}{}
\IfFileExists{algpseudocode.sty}{\usepackage{algpseudocode}}{}
\IfFileExists{xurl.sty}{\usepackage{xurl}}{}
\definecolor{linkblue}{rgb}{0.0,0.25,0.6}
\usepackage[colorlinks=true,linkcolor=linkblue,citecolor=linkblue,urlcolor=linkblue]{hyperref}
\IfFileExists{cleveref.sty}{\usepackage[capitalise,noabbrev]{cleveref}}{%
  \newcommand{\cref}{\autoref}\newcommand{\Cref}{\autoref}}

\makeatletter
\renewcommand\section{\@startsection{section}{1}{\z@}{-2.0ex plus -0.5ex minus -.2ex}{1.2ex plus .2ex}{\large\bfseries\raggedright}}
\renewcommand\subsection{\@startsection{subsection}{2}{\z@}{-1.8ex plus -0.5ex minus -.2ex}{0.8ex plus .2ex}{\normalsize\bfseries\raggedright}}
\renewcommand\subsubsection{\@startsection{subsubsection}{3}{\z@}{-1.5ex plus -0.5ex minus -.2ex}{0.5ex plus .2ex}{\normalsize\bfseries\raggedright}}
\renewcommand\paragraph{\@startsection{paragraph}{4}{\z@}{1.0ex plus 0.5ex minus .2ex}{-0.5em}{\normalsize\bfseries}}
\makeatother
\DeclareRobustCommand{\FILLIN}[1]{\ifpaperfinal\PackageError{main}{Unfilled placeholder: #1}{Replace every FILLIN.}\else\textcolor{red}{\textbf{[FILL IN: #1]}}\fi}

\newcommand{\repourl}{https://github.com/BjBodner/label-free-router-corrections}
\newcommand{\repolink}{\url{\repourl}}

\expandafter\def\csname nv@secs_kmax_raw_open5\endcsname{0.08}
\expandafter\def\csname nv@secs_kmax_centring_open5\endcsname{0.38}
\expandafter\def\csname nv@secs_kmax_centring_inverted_softmax_open5\endcsname{0.40}
\expandafter\def\csname nv@secs_kmax_sinkhorn_open5\endcsname{5.92}
\expandafter\def\csname nv@n_encoders_data\endcsname{8}
\expandafter\def\csname nv@n_open_data\endcsname{5}
\expandafter\def\csname nv@n_api_data\endcsname{3}
\expandafter\def\csname nv@n_corrections_data\endcsname{7}
\expandafter\def\csname nv@kmax_clinc150_data\endcsname{150}
\expandafter\def\csname nv@kmax_banking77_data\endcsname{77}
\expandafter\def\csname nv@kmax_hwu64_data\endcsname{64}
\expandafter\def\csname nv@kmax_massive_en_data\endcsname{60}
\expandafter\def\csname nv@gap_centring_clinc150_k8_open5\endcsname{0.70}
\expandafter\def\csname nv@gap_centring_clinc150_full_open5\endcsname{1.83}
\expandafter\def\csname nv@gap_whitening_clinc150_k8_open5\endcsname{0.61}
\expandafter\def\csname nv@gap_whitening_clinc150_full_open5\endcsname{0.89}
\expandafter\def\csname nv@gap_option_prior_clinc150_k8_open5\endcsname{0.64}
\expandafter\def\csname nv@gap_option_prior_clinc150_full_open5\endcsname{1.08}
\expandafter\def\csname nv@gap_csls_clinc150_k8_open5\endcsname{0.31}
\expandafter\def\csname nv@gap_csls_clinc150_full_open5\endcsname{0.57}
\expandafter\def\csname nv@gap_inverted_softmax_clinc150_k8_open5\endcsname{0.86}
\expandafter\def\csname nv@gap_inverted_softmax_clinc150_full_open5\endcsname{1.94}
\expandafter\def\csname nv@gap_centring_inverted_softmax_clinc150_k8_open5\endcsname{1.03}
\expandafter\def\csname nv@gap_centring_inverted_softmax_clinc150_full_open5\endcsname{3.20}
\expandafter\def\csname nv@gap_sinkhorn_clinc150_k8_open5\endcsname{0.69}
\expandafter\def\csname nv@gap_sinkhorn_clinc150_full_open5\endcsname{3.90}
\expandafter\def\csname nv@raw_acc_clinc150_full_open5\endcsname{80.91}
\expandafter\def\csname nv@gap_centring_banking77_k8_open5\endcsname{0.29}
\expandafter\def\csname nv@gap_centring_banking77_full_open5\endcsname{1.16}
\expandafter\def\csname nv@gap_whitening_banking77_k8_open5\endcsname{0.15}
\expandafter\def\csname nv@gap_whitening_banking77_full_open5\endcsname{0.97}
\expandafter\def\csname nv@gap_option_prior_banking77_k8_open5\endcsname{0.06}
\expandafter\def\csname nv@gap_option_prior_banking77_full_open5\endcsname{0.21}
\expandafter\def\csname nv@gap_csls_banking77_k8_open5\endcsname{0.40}
\expandafter\def\csname nv@gap_csls_banking77_full_open5\endcsname{1.19}
\expandafter\def\csname nv@gap_inverted_softmax_banking77_k8_open5\endcsname{0.46}
\expandafter\def\csname nv@gap_inverted_softmax_banking77_full_open5\endcsname{1.60}
\expandafter\def\csname nv@gap_centring_inverted_softmax_banking77_k8_open5\endcsname{0.60}
\expandafter\def\csname nv@gap_centring_inverted_softmax_banking77_full_open5\endcsname{2.44}
\expandafter\def\csname nv@gap_sinkhorn_banking77_k8_open5\endcsname{0.38}
\expandafter\def\csname nv@gap_sinkhorn_banking77_full_open5\endcsname{3.36}
\expandafter\def\csname nv@raw_acc_banking77_full_open5\endcsname{73.91}
\expandafter\def\csname nv@gap_centring_hwu64_k8_open5\endcsname{1.23}
\expandafter\def\csname nv@gap_centring_hwu64_full_open5\endcsname{4.00}
\expandafter\def\csname nv@gap_whitening_hwu64_k8_open5\endcsname{0.55}
\expandafter\def\csname nv@gap_whitening_hwu64_full_open5\endcsname{2.55}
\expandafter\def\csname nv@gap_option_prior_hwu64_k8_open5\endcsname{0.96}
\expandafter\def\csname nv@gap_option_prior_hwu64_full_open5\endcsname{2.90}
\expandafter\def\csname nv@gap_csls_hwu64_k8_open5\endcsname{1.70}
\expandafter\def\csname nv@gap_csls_hwu64_full_open5\endcsname{1.12}
\expandafter\def\csname nv@gap_inverted_softmax_hwu64_k8_open5\endcsname{2.02}
\expandafter\def\csname nv@gap_inverted_softmax_hwu64_full_open5\endcsname{4.05}
\expandafter\def\csname nv@gap_centring_inverted_softmax_hwu64_k8_open5\endcsname{2.05}
\expandafter\def\csname nv@gap_centring_inverted_softmax_hwu64_full_open5\endcsname{4.68}
\expandafter\def\csname nv@gap_sinkhorn_hwu64_k8_open5\endcsname{1.25}
\expandafter\def\csname nv@gap_sinkhorn_hwu64_full_open5\endcsname{4.74}
\expandafter\def\csname nv@raw_acc_hwu64_full_open5\endcsname{69.50}
\expandafter\def\csname nv@gap_centring_massive_en_k8_open5\endcsname{0.93}
\expandafter\def\csname nv@gap_centring_massive_en_full_open5\endcsname{2.03}
\expandafter\def\csname nv@gap_whitening_massive_en_k8_open5\endcsname{$-$0.07}
\expandafter\def\csname nv@gap_whitening_massive_en_full_open5\endcsname{$-$0.30}
\expandafter\def\csname nv@gap_option_prior_massive_en_k8_open5\endcsname{0.76}
\expandafter\def\csname nv@gap_option_prior_massive_en_full_open5\endcsname{0.32}
\expandafter\def\csname nv@gap_csls_massive_en_k8_open5\endcsname{1.65}
\expandafter\def\csname nv@gap_csls_massive_en_full_open5\endcsname{$-$4.47}
\expandafter\def\csname nv@gap_inverted_softmax_massive_en_k8_open5\endcsname{0.91}
\expandafter\def\csname nv@gap_inverted_softmax_massive_en_full_open5\endcsname{$-$2.17}
\expandafter\def\csname nv@gap_centring_inverted_softmax_massive_en_k8_open5\endcsname{0.88}
\expandafter\def\csname nv@gap_centring_inverted_softmax_massive_en_full_open5\endcsname{$-$1.02}
\expandafter\def\csname nv@gap_sinkhorn_massive_en_k8_open5\endcsname{$-$0.27}
\expandafter\def\csname nv@gap_sinkhorn_massive_en_full_open5\endcsname{$-$2.31}
\expandafter\def\csname nv@raw_acc_massive_en_full_open5\endcsname{63.32}
\expandafter\def\csname nv@gap_centring_clinc150_k8_all8\endcsname{0.50}
\expandafter\def\csname nv@gap_centring_clinc150_full_all8\endcsname{1.50}
\expandafter\def\csname nv@gap_whitening_clinc150_k8_all8\endcsname{0.42}
\expandafter\def\csname nv@gap_whitening_clinc150_full_all8\endcsname{0.74}
\expandafter\def\csname nv@gap_option_prior_clinc150_k8_all8\endcsname{0.45}
\expandafter\def\csname nv@gap_option_prior_clinc150_full_all8\endcsname{0.89}
\expandafter\def\csname nv@gap_csls_clinc150_k8_all8\endcsname{0.27}
\expandafter\def\csname nv@gap_csls_clinc150_full_all8\endcsname{0.64}
\expandafter\def\csname nv@gap_inverted_softmax_clinc150_k8_all8\endcsname{0.66}
\expandafter\def\csname nv@gap_inverted_softmax_clinc150_full_all8\endcsname{1.92}
\expandafter\def\csname nv@gap_centring_inverted_softmax_clinc150_k8_all8\endcsname{0.79}
\expandafter\def\csname nv@gap_centring_inverted_softmax_clinc150_full_all8\endcsname{2.90}
\expandafter\def\csname nv@gap_sinkhorn_clinc150_k8_all8\endcsname{0.49}
\expandafter\def\csname nv@gap_sinkhorn_clinc150_full_all8\endcsname{3.69}
\expandafter\def\csname nv@raw_acc_clinc150_full_all8\endcsname{83.69}
\expandafter\def\csname nv@gap_centring_banking77_k8_all8\endcsname{0.23}
\expandafter\def\csname nv@gap_centring_banking77_full_all8\endcsname{0.86}
\expandafter\def\csname nv@gap_whitening_banking77_k8_all8\endcsname{0.05}
\expandafter\def\csname nv@gap_whitening_banking77_full_all8\endcsname{0.67}
\expandafter\def\csname nv@gap_option_prior_banking77_k8_all8\endcsname{0.03}
\expandafter\def\csname nv@gap_option_prior_banking77_full_all8\endcsname{0.08}
\expandafter\def\csname nv@gap_csls_banking77_k8_all8\endcsname{0.36}
\expandafter\def\csname nv@gap_csls_banking77_full_all8\endcsname{1.10}
\expandafter\def\csname nv@gap_inverted_softmax_banking77_k8_all8\endcsname{0.37}
\expandafter\def\csname nv@gap_inverted_softmax_banking77_full_all8\endcsname{1.49}
\expandafter\def\csname nv@gap_centring_inverted_softmax_banking77_k8_all8\endcsname{0.50}
\expandafter\def\csname nv@gap_centring_inverted_softmax_banking77_full_all8\endcsname{2.14}
\expandafter\def\csname nv@gap_sinkhorn_banking77_k8_all8\endcsname{0.31}
\expandafter\def\csname nv@gap_sinkhorn_banking77_full_all8\endcsname{2.91}
\expandafter\def\csname nv@raw_acc_banking77_full_all8\endcsname{76.48}
\expandafter\def\csname nv@gap_centring_hwu64_k8_all8\endcsname{0.77}
\expandafter\def\csname nv@gap_centring_hwu64_full_all8\endcsname{2.92}
\expandafter\def\csname nv@gap_whitening_hwu64_k8_all8\endcsname{0.12}
\expandafter\def\csname nv@gap_whitening_hwu64_full_all8\endcsname{1.41}
\expandafter\def\csname nv@gap_option_prior_hwu64_k8_all8\endcsname{0.62}
\expandafter\def\csname nv@gap_option_prior_hwu64_full_all8\endcsname{1.99}
\expandafter\def\csname nv@gap_csls_hwu64_k8_all8\endcsname{1.27}
\expandafter\def\csname nv@gap_csls_hwu64_full_all8\endcsname{$-$0.13}
\expandafter\def\csname nv@gap_inverted_softmax_hwu64_k8_all8\endcsname{1.55}
\expandafter\def\csname nv@gap_inverted_softmax_hwu64_full_all8\endcsname{2.49}
\expandafter\def\csname nv@gap_centring_inverted_softmax_hwu64_k8_all8\endcsname{1.61}
\expandafter\def\csname nv@gap_centring_inverted_softmax_hwu64_full_all8\endcsname{3.31}
\expandafter\def\csname nv@gap_sinkhorn_hwu64_k8_all8\endcsname{0.84}
\expandafter\def\csname nv@gap_sinkhorn_hwu64_full_all8\endcsname{3.43}
\expandafter\def\csname nv@raw_acc_hwu64_full_all8\endcsname{73.63}
\expandafter\def\csname nv@gap_centring_massive_en_k8_all8\endcsname{0.41}
\expandafter\def\csname nv@gap_centring_massive_en_full_all8\endcsname{1.64}
\expandafter\def\csname nv@gap_whitening_massive_en_k8_all8\endcsname{$-$0.94}
\expandafter\def\csname nv@gap_whitening_massive_en_full_all8\endcsname{$-$1.45}
\expandafter\def\csname nv@gap_option_prior_massive_en_k8_all8\endcsname{0.27}
\expandafter\def\csname nv@gap_option_prior_massive_en_full_all8\endcsname{$-$0.12}
\expandafter\def\csname nv@gap_csls_massive_en_k8_all8\endcsname{1.41}
\expandafter\def\csname nv@gap_csls_massive_en_full_all8\endcsname{$-$3.89}
\expandafter\def\csname nv@gap_inverted_softmax_massive_en_k8_all8\endcsname{0.47}
\expandafter\def\csname nv@gap_inverted_softmax_massive_en_full_all8\endcsname{$-$2.47}
\expandafter\def\csname nv@gap_centring_inverted_softmax_massive_en_k8_all8\endcsname{0.54}
\expandafter\def\csname nv@gap_centring_inverted_softmax_massive_en_full_all8\endcsname{$-$1.30}
\expandafter\def\csname nv@gap_sinkhorn_massive_en_k8_all8\endcsname{$-$0.78}
\expandafter\def\csname nv@gap_sinkhorn_massive_en_full_all8\endcsname{$-$3.19}
\expandafter\def\csname nv@raw_acc_massive_en_full_all8\endcsname{66.57}
\expandafter\def\csname nv@gap_centring_clinc150_k8_api3\endcsname{0.17}
\expandafter\def\csname nv@gap_centring_clinc150_full_api3\endcsname{0.95}
\expandafter\def\csname nv@gap_whitening_clinc150_k8_api3\endcsname{0.11}
\expandafter\def\csname nv@gap_whitening_clinc150_full_api3\endcsname{0.50}
\expandafter\def\csname nv@gap_option_prior_clinc150_k8_api3\endcsname{0.13}
\expandafter\def\csname nv@gap_option_prior_clinc150_full_api3\endcsname{0.56}
\expandafter\def\csname nv@gap_csls_clinc150_k8_api3\endcsname{0.21}
\expandafter\def\csname nv@gap_csls_clinc150_full_api3\endcsname{0.76}
\expandafter\def\csname nv@gap_inverted_softmax_clinc150_k8_api3\endcsname{0.33}
\expandafter\def\csname nv@gap_inverted_softmax_clinc150_full_api3\endcsname{1.89}
\expandafter\def\csname nv@gap_centring_inverted_softmax_clinc150_k8_api3\endcsname{0.39}
\expandafter\def\csname nv@gap_centring_inverted_softmax_clinc150_full_api3\endcsname{2.40}
\expandafter\def\csname nv@gap_sinkhorn_clinc150_k8_api3\endcsname{0.17}
\expandafter\def\csname nv@gap_sinkhorn_clinc150_full_api3\endcsname{3.34}
\expandafter\def\csname nv@raw_acc_clinc150_full_api3\endcsname{88.32}
\expandafter\def\csname nv@gap_centring_banking77_k8_api3\endcsname{0.13}
\expandafter\def\csname nv@gap_centring_banking77_full_api3\endcsname{0.38}
\expandafter\def\csname nv@gap_whitening_banking77_k8_api3\endcsname{$-$0.11}
\expandafter\def\csname nv@gap_whitening_banking77_full_api3\endcsname{0.18}
\expandafter\def\csname nv@gap_option_prior_banking77_k8_api3\endcsname{$-$0.02}
\expandafter\def\csname nv@gap_option_prior_banking77_full_api3\endcsname{$-$0.13}
\expandafter\def\csname nv@gap_csls_banking77_k8_api3\endcsname{0.30}
\expandafter\def\csname nv@gap_csls_banking77_full_api3\endcsname{0.94}
\expandafter\def\csname nv@gap_inverted_softmax_banking77_k8_api3\endcsname{0.22}
\expandafter\def\csname nv@gap_inverted_softmax_banking77_full_api3\endcsname{1.30}
\expandafter\def\csname nv@gap_centring_inverted_softmax_banking77_k8_api3\endcsname{0.34}
\expandafter\def\csname nv@gap_centring_inverted_softmax_banking77_full_api3\endcsname{1.63}
\expandafter\def\csname nv@gap_sinkhorn_banking77_k8_api3\endcsname{0.18}
\expandafter\def\csname nv@gap_sinkhorn_banking77_full_api3\endcsname{2.18}
\expandafter\def\csname nv@raw_acc_banking77_full_api3\endcsname{80.76}
\expandafter\def\csname nv@gap_centring_hwu64_k8_api3\endcsname{0.01}
\expandafter\def\csname nv@gap_centring_hwu64_full_api3\endcsname{1.12}
\expandafter\def\csname nv@gap_whitening_hwu64_k8_api3\endcsname{$-$0.59}
\expandafter\def\csname nv@gap_whitening_hwu64_full_api3\endcsname{$-$0.50}
\expandafter\def\csname nv@gap_option_prior_hwu64_k8_api3\endcsname{0.07}
\expandafter\def\csname nv@gap_option_prior_hwu64_full_api3\endcsname{0.46}
\expandafter\def\csname nv@gap_csls_hwu64_k8_api3\endcsname{0.56}
\expandafter\def\csname nv@gap_csls_hwu64_full_api3\endcsname{$-$2.20}
\expandafter\def\csname nv@gap_inverted_softmax_hwu64_k8_api3\endcsname{0.78}
\expandafter\def\csname nv@gap_inverted_softmax_hwu64_full_api3\endcsname{$-$0.12}
\expandafter\def\csname nv@gap_centring_inverted_softmax_hwu64_k8_api3\endcsname{0.87}
\expandafter\def\csname nv@gap_centring_inverted_softmax_hwu64_full_api3\endcsname{1.02}
\expandafter\def\csname nv@gap_sinkhorn_hwu64_k8_api3\endcsname{0.16}
\expandafter\def\csname nv@gap_sinkhorn_hwu64_full_api3\endcsname{1.24}
\expandafter\def\csname nv@raw_acc_hwu64_full_api3\endcsname{80.51}
\expandafter\def\csname nv@gap_centring_massive_en_k8_api3\endcsname{$-$0.44}
\expandafter\def\csname nv@gap_centring_massive_en_full_api3\endcsname{0.99}
\expandafter\def\csname nv@gap_whitening_massive_en_k8_api3\endcsname{$-$2.39}
\expandafter\def\csname nv@gap_whitening_massive_en_full_api3\endcsname{$-$3.37}
\expandafter\def\csname nv@gap_option_prior_massive_en_k8_api3\endcsname{$-$0.55}
\expandafter\def\csname nv@gap_option_prior_massive_en_full_api3\endcsname{$-$0.86}
\expandafter\def\csname nv@gap_csls_massive_en_k8_api3\endcsname{1.03}
\expandafter\def\csname nv@gap_csls_massive_en_full_api3\endcsname{$-$2.94}
\expandafter\def\csname nv@gap_inverted_softmax_massive_en_k8_api3\endcsname{$-$0.25}
\expandafter\def\csname nv@gap_inverted_softmax_massive_en_full_api3\endcsname{$-$2.97}
\expandafter\def\csname nv@gap_centring_inverted_softmax_massive_en_k8_api3\endcsname{$-$0.02}
\expandafter\def\csname nv@gap_centring_inverted_softmax_massive_en_full_api3\endcsname{$-$1.77}
\expandafter\def\csname nv@gap_sinkhorn_massive_en_k8_api3\endcsname{$-$1.62}
\expandafter\def\csname nv@gap_sinkhorn_massive_en_full_api3\endcsname{$-$4.67}
\expandafter\def\csname nv@raw_acc_massive_en_full_api3\endcsname{71.99}
\expandafter\def\csname nv@centring_full_min_open5\endcsname{1.16}
\expandafter\def\csname nv@centring_full_max_open5\endcsname{4.00}
\expandafter\def\csname nv@centring_full_min_all8\endcsname{0.86}
\expandafter\def\csname nv@centring_full_max_all8\endcsname{2.92}
\expandafter\def\csname nv@best_gap_k8_min_open5\endcsname{0.38}
\expandafter\def\csname nv@best_gap_k8_max_open5\endcsname{1.51}
\expandafter\def\csname nv@best_gap_full_min_open5\endcsname{2.03}
\expandafter\def\csname nv@best_gap_full_max_open5\endcsname{4.85}
\expandafter\def\csname nv@best_gap_clinc150_k8_open5\endcsname{0.69}
\expandafter\def\csname nv@best_gap_clinc150_full_open5\endcsname{3.90}
\expandafter\def\csname nv@best_gap_banking77_k8_open5\endcsname{0.38}
\expandafter\def\csname nv@best_gap_banking77_full_open5\endcsname{3.36}
\expandafter\def\csname nv@best_gap_hwu64_k8_open5\endcsname{1.51}
\expandafter\def\csname nv@best_gap_hwu64_full_open5\endcsname{4.85}
\expandafter\def\csname nv@best_gap_massive_en_k8_open5\endcsname{0.93}
\expandafter\def\csname nv@best_gap_massive_en_full_open5\endcsname{2.03}
\expandafter\def\csname nv@best_gap_k8_min_all8\endcsname{0.32}
\expandafter\def\csname nv@best_gap_k8_max_all8\endcsname{0.98}
\expandafter\def\csname nv@best_gap_full_min_all8\endcsname{1.64}
\expandafter\def\csname nv@best_gap_full_max_all8\endcsname{3.69}
\expandafter\def\csname nv@best_gap_clinc150_k8_all8\endcsname{0.49}
\expandafter\def\csname nv@best_gap_clinc150_full_all8\endcsname{3.69}
\expandafter\def\csname nv@best_gap_banking77_k8_all8\endcsname{0.32}
\expandafter\def\csname nv@best_gap_banking77_full_all8\endcsname{2.93}
\expandafter\def\csname nv@best_gap_hwu64_k8_all8\endcsname{0.98}
\expandafter\def\csname nv@best_gap_hwu64_full_all8\endcsname{3.52}
\expandafter\def\csname nv@best_gap_massive_en_k8_all8\endcsname{0.41}
\expandafter\def\csname nv@best_gap_massive_en_full_all8\endcsname{1.64}
\expandafter\def\csname nv@best_gap_k8_min_api3\endcsname{$-$0.44}
\expandafter\def\csname nv@best_gap_k8_max_api3\endcsname{0.22}
\expandafter\def\csname nv@best_gap_full_min_api3\endcsname{0.99}
\expandafter\def\csname nv@best_gap_full_max_api3\endcsname{3.34}
\expandafter\def\csname nv@best_gap_clinc150_k8_api3\endcsname{0.17}
\expandafter\def\csname nv@best_gap_clinc150_full_api3\endcsname{3.34}
\expandafter\def\csname nv@best_gap_banking77_k8_api3\endcsname{0.22}
\expandafter\def\csname nv@best_gap_banking77_full_api3\endcsname{2.21}
\expandafter\def\csname nv@best_gap_hwu64_k8_api3\endcsname{0.11}
\expandafter\def\csname nv@best_gap_hwu64_full_api3\endcsname{1.30}
\expandafter\def\csname nv@best_gap_massive_en_k8_api3\endcsname{$-$0.44}
\expandafter\def\csname nv@best_gap_massive_en_full_api3\endcsname{0.99}
\expandafter\def\csname nv@h1_best_k8_mean_open5\endcsname{0.9}
\expandafter\def\csname nv@h1_best_full_mean_open5\endcsname{3.5}
\expandafter\def\csname nv@h1_best_k8_mean_api3\endcsname{0.0}
\expandafter\def\csname nv@h1_best_full_mean_api3\endcsname{2.0}
\expandafter\def\csname nv@best6_full_min_open5\endcsname{2.03}
\expandafter\def\csname nv@best6_full_max_open5\endcsname{4.70}
\expandafter\def\csname nv@best6_k8_min_open5\endcsname{0.60}
\expandafter\def\csname nv@best6_k8_max_open5\endcsname{1.99}
\expandafter\def\csname nv@n_best_sinkhorn_clinc150_open5\endcsname{5}
\expandafter\def\csname nv@n_best_centring_clinc150_open5\endcsname{0}
\expandafter\def\csname nv@n_best_sinkhorn_banking77_open5\endcsname{5}
\expandafter\def\csname nv@n_best_centring_banking77_open5\endcsname{0}
\expandafter\def\csname nv@n_best_sinkhorn_hwu64_open5\endcsname{3}
\expandafter\def\csname nv@n_best_centring_hwu64_open5\endcsname{0}
\expandafter\def\csname nv@n_best_sinkhorn_massive_en_open5\endcsname{0}
\expandafter\def\csname nv@n_best_centring_massive_en_open5\endcsname{5}
\expandafter\def\csname nv@n_best_sinkhorn_open5\endcsname{13}
\expandafter\def\csname nv@h1_open_pass_tol0p3_open5\endcsname{5}
\expandafter\def\csname nv@h8_api_pass_tol0p3_api3\endcsname{3}
\expandafter\def\csname nv@h1_open_pass_tol0p1_open5\endcsname{4}
\expandafter\def\csname nv@h8_api_pass_tol0p1_api3\endcsname{2}
\expandafter\def\csname nv@h1_open_pass_tol0p0_open5\endcsname{3}
\expandafter\def\csname nv@h8_api_pass_tol0p0_api3\endcsname{1}
\expandafter\def\csname nv@fixed_rule_centring_open5\endcsname{4}
\expandafter\def\csname nv@fixed_rule_centring_all8\endcsname{7}
\expandafter\def\csname nv@fixed_rule_whitening_open5\endcsname{2}
\expandafter\def\csname nv@fixed_rule_whitening_all8\endcsname{2}
\expandafter\def\csname nv@fixed_rule_option_prior_open5\endcsname{1}
\expandafter\def\csname nv@fixed_rule_option_prior_all8\endcsname{2}
\expandafter\def\csname nv@fixed_rule_csls_open5\endcsname{1}
\expandafter\def\csname nv@fixed_rule_csls_all8\endcsname{1}
\expandafter\def\csname nv@fixed_rule_inverted_softmax_open5\endcsname{3}
\expandafter\def\csname nv@fixed_rule_inverted_softmax_all8\endcsname{4}
\expandafter\def\csname nv@fixed_rule_centring_inverted_softmax_open5\endcsname{4}
\expandafter\def\csname nv@fixed_rule_centring_inverted_softmax_all8\endcsname{5}
\expandafter\def\csname nv@fixed_rule_sinkhorn_open5\endcsname{5}
\expandafter\def\csname nv@fixed_rule_sinkhorn_all8\endcsname{7}
\expandafter\def\csname nv@crv_hk_cells_data\endcsname{12}
\expandafter\def\csname nv@crv_hk_neg_cells_data\endcsname{12}
\expandafter\def\csname nv@crv_hk_clinc_slope_min_data\endcsname{$-$0.5}
\expandafter\def\csname nv@crv_hk_clinc_slope_max_data\endcsname{$-$0.2}
\expandafter\def\csname nv@crv_hk_perpt_min_data\endcsname{0.09}
\expandafter\def\csname nv@crv_hk_perpt_max_data\endcsname{0.31}
\expandafter\def\csname nv@crv_def_rule_pass_open5\endcsname{19}
\expandafter\def\csname nv@crv_def_clinc_k8_open5\endcsname{3.2}
\expandafter\def\csname nv@crv_def_clinc_full_open5\endcsname{12.4}
\expandafter\def\csname nv@crv_bank_off_k8_clinc150_data\endcsname{95}
\expandafter\def\csname nv@crv_bank_off_k8_banking77_data\endcsname{90}
\expandafter\def\csname nv@crv_bank_off_k8_hwu64_data\endcsname{87}
\expandafter\def\csname nv@crv_bank_off_k8_massive_en_data\endcsname{86}
\expandafter\def\csname nv@crv_bank_off_k8_min_data\endcsname{86}
\expandafter\def\csname nv@crv_bank_off_k8_max_data\endcsname{95}
\expandafter\def\csname nv@crv_bank_oos_clinc_data\endcsname{1.5}
\expandafter\def\csname nv@crv_h5_err_share_min_open5\endcsname{31}
\expandafter\def\csname nv@crv_h5_err_share_max_open5\endcsname{36}
\expandafter\def\csname nv@crv_h5_ratio_min_open5\endcsname{1.4}
\expandafter\def\csname nv@crv_h5_ratio_max_open5\endcsname{2.3}
\expandafter\def\csname nv@h1_supported_data\endcsname{1}
\expandafter\def\csname nv@h1_open_pass_open5\endcsname{5}
\expandafter\def\csname nv@h8_supported_data\endcsname{1}
\expandafter\def\csname nv@gate_open_pass_open5\endcsname{5}
\expandafter\def\csname nv@gate_all_pass_all8\endcsname{7}
\expandafter\def\csname nv@h2_pass_open5\endcsname{2}
\expandafter\def\csname nv@h3_datasets_data\endcsname{1}
\expandafter\def\csname nv@h1_datasets_bgesmall_data\endcsname{4}
\expandafter\def\csname nv@h1_datasets_bgelarge_data\endcsname{4}
\expandafter\def\csname nv@h1_datasets_e5large_data\endcsname{4}
\expandafter\def\csname nv@h1_datasets_gtelarge_data\endcsname{4}
\expandafter\def\csname nv@h1_datasets_modernbert_data\endcsname{3}
\expandafter\def\csname nv@h1_datasets_openailarge_data\endcsname{4}
\expandafter\def\csname nv@h1_datasets_openaismall_data\endcsname{3}
\expandafter\def\csname nv@h1_datasets_gemini_data\endcsname{3}
\expandafter\def\csname nv@raw_drop_clinc150_open5\endcsname{16.20}
\expandafter\def\csname nv@raw_acc_clinc150_k8_open5\endcsname{97.11}
\expandafter\def\csname nv@raw_drop_banking77_open5\endcsname{19.40}
\expandafter\def\csname nv@raw_acc_banking77_k8_open5\endcsname{93.31}
\expandafter\def\csname nv@raw_drop_hwu64_open5\endcsname{21.94}
\expandafter\def\csname nv@raw_acc_hwu64_k8_open5\endcsname{91.43}
\expandafter\def\csname nv@raw_drop_massive_en_open5\endcsname{19.42}
\expandafter\def\csname nv@raw_acc_massive_en_k8_open5\endcsname{82.73}
\expandafter\def\csname nv@raw_drop_open5\endcsname{19.24}
\expandafter\def\csname nv@raw_drop_clinc150_all8\endcsname{14.06}
\expandafter\def\csname nv@raw_acc_clinc150_k8_all8\endcsname{97.75}
\expandafter\def\csname nv@raw_drop_banking77_all8\endcsname{17.64}
\expandafter\def\csname nv@raw_acc_banking77_k8_all8\endcsname{94.12}
\expandafter\def\csname nv@raw_drop_hwu64_all8\endcsname{19.21}
\expandafter\def\csname nv@raw_acc_hwu64_k8_all8\endcsname{92.84}
\expandafter\def\csname nv@raw_drop_massive_en_all8\endcsname{18.42}
\expandafter\def\csname nv@raw_acc_massive_en_k8_all8\endcsname{84.99}
\expandafter\def\csname nv@raw_drop_all8\endcsname{17.33}
\expandafter\def\csname nv@share_centring_clinc150_k8_open5\endcsname{23.0}
\expandafter\def\csname nv@share_centring_clinc150_full_open5\endcsname{9.3}
\expandafter\def\csname nv@share_centring_banking77_k8_open5\endcsname{3.9}
\expandafter\def\csname nv@share_centring_banking77_full_open5\endcsname{4.0}
\expandafter\def\csname nv@share_centring_hwu64_k8_open5\endcsname{14.0}
\expandafter\def\csname nv@share_centring_hwu64_full_open5\endcsname{12.6}
\expandafter\def\csname nv@share_centring_massive_en_k8_open5\endcsname{5.3}
\expandafter\def\csname nv@share_centring_massive_en_full_open5\endcsname{5.5}
\expandafter\def\csname nv@share_centring_inverted_softmax_clinc150_k8_open5\endcsname{34.8}
\expandafter\def\csname nv@share_centring_inverted_softmax_clinc150_full_open5\endcsname{16.5}
\expandafter\def\csname nv@share_centring_inverted_softmax_banking77_k8_open5\endcsname{8.6}
\expandafter\def\csname nv@share_centring_inverted_softmax_banking77_full_open5\endcsname{9.0}
\expandafter\def\csname nv@share_centring_inverted_softmax_hwu64_k8_open5\endcsname{23.9}
\expandafter\def\csname nv@share_centring_inverted_softmax_hwu64_full_open5\endcsname{15.0}
\expandafter\def\csname nv@share_centring_inverted_softmax_massive_en_k8_open5\endcsname{5.3}
\expandafter\def\csname nv@share_centring_inverted_softmax_massive_en_full_open5\endcsname{$-$2.8}
\expandafter\def\csname nv@share_sinkhorn_clinc150_k8_open5\endcsname{22.1}
\expandafter\def\csname nv@share_sinkhorn_clinc150_full_open5\endcsname{20.3}
\expandafter\def\csname nv@share_sinkhorn_banking77_k8_open5\endcsname{5.4}
\expandafter\def\csname nv@share_sinkhorn_banking77_full_open5\endcsname{12.6}
\expandafter\def\csname nv@share_sinkhorn_hwu64_k8_open5\endcsname{14.0}
\expandafter\def\csname nv@share_sinkhorn_hwu64_full_open5\endcsname{15.3}
\expandafter\def\csname nv@share_sinkhorn_massive_en_k8_open5\endcsname{$-$1.6}
\expandafter\def\csname nv@share_sinkhorn_massive_en_full_open5\endcsname{$-$6.6}
\expandafter\def\csname nv@mean_gain_centring_open5\endcsname{2.25}
\expandafter\def\csname nv@n_better_centring_open5\endcsname{14}
\expandafter\def\csname nv@n_worse_centring_open5\endcsname{0}
\expandafter\def\csname nv@worst_centring_open5\endcsname{0.00}
\expandafter\def\csname nv@mean_gain_centring_clinc150_open5\endcsname{1.83}
\expandafter\def\csname nv@n_worse_centring_clinc150_open5\endcsname{0}
\expandafter\def\csname nv@mean_gain_centring_banking77_open5\endcsname{1.16}
\expandafter\def\csname nv@n_worse_centring_banking77_open5\endcsname{0}
\expandafter\def\csname nv@mean_gain_centring_hwu64_open5\endcsname{4.00}
\expandafter\def\csname nv@n_worse_centring_hwu64_open5\endcsname{0}
\expandafter\def\csname nv@mean_gain_centring_massive_en_open5\endcsname{2.03}
\expandafter\def\csname nv@n_worse_centring_massive_en_open5\endcsname{0}
\expandafter\def\csname nv@mean_gain_whitening_open5\endcsname{1.03}
\expandafter\def\csname nv@n_better_whitening_open5\endcsname{7}
\expandafter\def\csname nv@n_worse_whitening_open5\endcsname{0}
\expandafter\def\csname nv@worst_whitening_open5\endcsname{$-$0.71}
\expandafter\def\csname nv@mean_gain_whitening_clinc150_open5\endcsname{0.89}
\expandafter\def\csname nv@n_worse_whitening_clinc150_open5\endcsname{0}
\expandafter\def\csname nv@mean_gain_whitening_banking77_open5\endcsname{0.97}
\expandafter\def\csname nv@n_worse_whitening_banking77_open5\endcsname{0}
\expandafter\def\csname nv@mean_gain_whitening_hwu64_open5\endcsname{2.55}
\expandafter\def\csname nv@n_worse_whitening_hwu64_open5\endcsname{0}
\expandafter\def\csname nv@mean_gain_whitening_massive_en_open5\endcsname{$-$0.30}
\expandafter\def\csname nv@n_worse_whitening_massive_en_open5\endcsname{0}
\expandafter\def\csname nv@mean_gain_option_prior_open5\endcsname{1.13}
\expandafter\def\csname nv@n_better_option_prior_open5\endcsname{7}
\expandafter\def\csname nv@n_worse_option_prior_open5\endcsname{0}
\expandafter\def\csname nv@worst_option_prior_open5\endcsname{$-$0.65}
\expandafter\def\csname nv@mean_gain_option_prior_clinc150_open5\endcsname{1.08}
\expandafter\def\csname nv@n_worse_option_prior_clinc150_open5\endcsname{0}
\expandafter\def\csname nv@mean_gain_option_prior_banking77_open5\endcsname{0.21}
\expandafter\def\csname nv@n_worse_option_prior_banking77_open5\endcsname{0}
\expandafter\def\csname nv@mean_gain_option_prior_hwu64_open5\endcsname{2.90}
\expandafter\def\csname nv@n_worse_option_prior_hwu64_open5\endcsname{0}
\expandafter\def\csname nv@mean_gain_option_prior_massive_en_open5\endcsname{0.32}
\expandafter\def\csname nv@n_worse_option_prior_massive_en_open5\endcsname{0}
\expandafter\def\csname nv@mean_gain_csls_open5\endcsname{$-$0.40}
\expandafter\def\csname nv@n_better_csls_open5\endcsname{4}
\expandafter\def\csname nv@n_worse_csls_open5\endcsname{5}
\expandafter\def\csname nv@worst_csls_open5\endcsname{$-$5.99}
\expandafter\def\csname nv@mean_gain_csls_clinc150_open5\endcsname{0.57}
\expandafter\def\csname nv@n_worse_csls_clinc150_open5\endcsname{0}
\expandafter\def\csname nv@mean_gain_csls_banking77_open5\endcsname{1.19}
\expandafter\def\csname nv@n_worse_csls_banking77_open5\endcsname{0}
\expandafter\def\csname nv@mean_gain_csls_hwu64_open5\endcsname{1.12}
\expandafter\def\csname nv@n_worse_csls_hwu64_open5\endcsname{0}
\expandafter\def\csname nv@mean_gain_csls_massive_en_open5\endcsname{$-$4.47}
\expandafter\def\csname nv@n_worse_csls_massive_en_open5\endcsname{5}
\expandafter\def\csname nv@mean_gain_inverted_softmax_open5\endcsname{1.35}
\expandafter\def\csname nv@n_better_inverted_softmax_open5\endcsname{10}
\expandafter\def\csname nv@n_worse_inverted_softmax_open5\endcsname{3}
\expandafter\def\csname nv@worst_inverted_softmax_open5\endcsname{$-$3.13}
\expandafter\def\csname nv@mean_gain_inverted_softmax_clinc150_open5\endcsname{1.94}
\expandafter\def\csname nv@n_worse_inverted_softmax_clinc150_open5\endcsname{0}
\expandafter\def\csname nv@mean_gain_inverted_softmax_banking77_open5\endcsname{1.60}
\expandafter\def\csname nv@n_worse_inverted_softmax_banking77_open5\endcsname{0}
\expandafter\def\csname nv@mean_gain_inverted_softmax_hwu64_open5\endcsname{4.05}
\expandafter\def\csname nv@n_worse_inverted_softmax_hwu64_open5\endcsname{0}
\expandafter\def\csname nv@mean_gain_inverted_softmax_massive_en_open5\endcsname{$-$2.17}
\expandafter\def\csname nv@n_worse_inverted_softmax_massive_en_open5\endcsname{3}
\expandafter\def\csname nv@mean_gain_centring_inverted_softmax_open5\endcsname{2.33}
\expandafter\def\csname nv@n_better_centring_inverted_softmax_open5\endcsname{13}
\expandafter\def\csname nv@n_worse_centring_inverted_softmax_open5\endcsname{1}
\expandafter\def\csname nv@worst_centring_inverted_softmax_open5\endcsname{$-$1.61}
\expandafter\def\csname nv@mean_gain_centring_inverted_softmax_clinc150_open5\endcsname{3.20}
\expandafter\def\csname nv@n_worse_centring_inverted_softmax_clinc150_open5\endcsname{0}
\expandafter\def\csname nv@mean_gain_centring_inverted_softmax_banking77_open5\endcsname{2.44}
\expandafter\def\csname nv@n_worse_centring_inverted_softmax_banking77_open5\endcsname{0}
\expandafter\def\csname nv@mean_gain_centring_inverted_softmax_hwu64_open5\endcsname{4.68}
\expandafter\def\csname nv@n_worse_centring_inverted_softmax_hwu64_open5\endcsname{0}
\expandafter\def\csname nv@mean_gain_centring_inverted_softmax_massive_en_open5\endcsname{$-$1.02}
\expandafter\def\csname nv@n_worse_centring_inverted_softmax_massive_en_open5\endcsname{1}
\expandafter\def\csname nv@mean_gain_sinkhorn_open5\endcsname{2.42}
\expandafter\def\csname nv@n_better_sinkhorn_open5\endcsname{14}
\expandafter\def\csname nv@n_worse_sinkhorn_open5\endcsname{3}
\expandafter\def\csname nv@worst_sinkhorn_open5\endcsname{$-$4.17}
\expandafter\def\csname nv@mean_gain_sinkhorn_clinc150_open5\endcsname{3.90}
\expandafter\def\csname nv@n_worse_sinkhorn_clinc150_open5\endcsname{0}
\expandafter\def\csname nv@mean_gain_sinkhorn_banking77_open5\endcsname{3.36}
\expandafter\def\csname nv@n_worse_sinkhorn_banking77_open5\endcsname{0}
\expandafter\def\csname nv@mean_gain_sinkhorn_hwu64_open5\endcsname{4.74}
\expandafter\def\csname nv@n_worse_sinkhorn_hwu64_open5\endcsname{0}
\expandafter\def\csname nv@mean_gain_sinkhorn_massive_en_open5\endcsname{$-$2.31}
\expandafter\def\csname nv@n_worse_sinkhorn_massive_en_open5\endcsname{3}
\expandafter\def\csname nv@n_worse_total_open5\endcsname{12}
\expandafter\def\csname nv@n_worse_massive_open5\endcsname{12}
\expandafter\def\csname nv@mean_gain_centring_all8\endcsname{1.73}
\expandafter\def\csname nv@n_better_centring_all8\endcsname{18}
\expandafter\def\csname nv@n_worse_centring_all8\endcsname{1}
\expandafter\def\csname nv@worst_centring_all8\endcsname{$-$2.25}
\expandafter\def\csname nv@mean_gain_centring_clinc150_all8\endcsname{1.50}
\expandafter\def\csname nv@n_worse_centring_clinc150_all8\endcsname{0}
\expandafter\def\csname nv@mean_gain_centring_banking77_all8\endcsname{0.86}
\expandafter\def\csname nv@n_worse_centring_banking77_all8\endcsname{0}
\expandafter\def\csname nv@mean_gain_centring_hwu64_all8\endcsname{2.92}
\expandafter\def\csname nv@n_worse_centring_hwu64_all8\endcsname{0}
\expandafter\def\csname nv@mean_gain_centring_massive_en_all8\endcsname{1.64}
\expandafter\def\csname nv@n_worse_centring_massive_en_all8\endcsname{1}
\expandafter\def\csname nv@mean_gain_whitening_all8\endcsname{0.34}
\expandafter\def\csname nv@n_better_whitening_all8\endcsname{9}
\expandafter\def\csname nv@n_worse_whitening_all8\endcsname{3}
\expandafter\def\csname nv@worst_whitening_all8\endcsname{$-$5.68}
\expandafter\def\csname nv@mean_gain_whitening_clinc150_all8\endcsname{0.74}
\expandafter\def\csname nv@n_worse_whitening_clinc150_all8\endcsname{0}
\expandafter\def\csname nv@mean_gain_whitening_banking77_all8\endcsname{0.67}
\expandafter\def\csname nv@n_worse_whitening_banking77_all8\endcsname{0}
\expandafter\def\csname nv@mean_gain_whitening_hwu64_all8\endcsname{1.41}
\expandafter\def\csname nv@n_worse_whitening_hwu64_all8\endcsname{0}
\expandafter\def\csname nv@mean_gain_whitening_massive_en_all8\endcsname{$-$1.45}
\expandafter\def\csname nv@n_worse_whitening_massive_en_all8\endcsname{3}
\expandafter\def\csname nv@mean_gain_option_prior_all8\endcsname{0.71}
\expandafter\def\csname nv@n_better_option_prior_all8\endcsname{9}
\expandafter\def\csname nv@n_worse_option_prior_all8\endcsname{1}
\expandafter\def\csname nv@worst_option_prior_all8\endcsname{$-$3.46}
\expandafter\def\csname nv@mean_gain_option_prior_clinc150_all8\endcsname{0.89}
\expandafter\def\csname nv@n_worse_option_prior_clinc150_all8\endcsname{0}
\expandafter\def\csname nv@mean_gain_option_prior_banking77_all8\endcsname{0.08}
\expandafter\def\csname nv@n_worse_option_prior_banking77_all8\endcsname{0}
\expandafter\def\csname nv@mean_gain_option_prior_hwu64_all8\endcsname{1.99}
\expandafter\def\csname nv@n_worse_option_prior_hwu64_all8\endcsname{0}
\expandafter\def\csname nv@mean_gain_option_prior_massive_en_all8\endcsname{$-$0.12}
\expandafter\def\csname nv@n_worse_option_prior_massive_en_all8\endcsname{1}
\expandafter\def\csname nv@mean_gain_csls_all8\endcsname{$-$0.57}
\expandafter\def\csname nv@n_better_csls_all8\endcsname{6}
\expandafter\def\csname nv@n_worse_csls_all8\endcsname{9}
\expandafter\def\csname nv@worst_csls_all8\endcsname{$-$5.99}
\expandafter\def\csname nv@mean_gain_csls_clinc150_all8\endcsname{0.64}
\expandafter\def\csname nv@n_worse_csls_clinc150_all8\endcsname{0}
\expandafter\def\csname nv@mean_gain_csls_banking77_all8\endcsname{1.10}
\expandafter\def\csname nv@n_worse_csls_banking77_all8\endcsname{0}
\expandafter\def\csname nv@mean_gain_csls_hwu64_all8\endcsname{$-$0.13}
\expandafter\def\csname nv@n_worse_csls_hwu64_all8\endcsname{1}
\expandafter\def\csname nv@mean_gain_csls_massive_en_all8\endcsname{$-$3.89}
\expandafter\def\csname nv@n_worse_csls_massive_en_all8\endcsname{8}
\expandafter\def\csname nv@mean_gain_inverted_softmax_all8\endcsname{0.85}
\expandafter\def\csname nv@n_better_inverted_softmax_all8\endcsname{15}
\expandafter\def\csname nv@n_worse_inverted_softmax_all8\endcsname{5}
\expandafter\def\csname nv@worst_inverted_softmax_all8\endcsname{$-$5.35}
\expandafter\def\csname nv@mean_gain_inverted_softmax_clinc150_all8\endcsname{1.92}
\expandafter\def\csname nv@n_worse_inverted_softmax_clinc150_all8\endcsname{0}
\expandafter\def\csname nv@mean_gain_inverted_softmax_banking77_all8\endcsname{1.49}
\expandafter\def\csname nv@n_worse_inverted_softmax_banking77_all8\endcsname{0}
\expandafter\def\csname nv@mean_gain_inverted_softmax_hwu64_all8\endcsname{2.49}
\expandafter\def\csname nv@n_worse_inverted_softmax_hwu64_all8\endcsname{0}
\expandafter\def\csname nv@mean_gain_inverted_softmax_massive_en_all8\endcsname{$-$2.47}
\expandafter\def\csname nv@n_worse_inverted_softmax_massive_en_all8\endcsname{5}
\expandafter\def\csname nv@mean_gain_centring_inverted_softmax_all8\endcsname{1.76}
\expandafter\def\csname nv@n_better_centring_inverted_softmax_all8\endcsname{19}
\expandafter\def\csname nv@n_worse_centring_inverted_softmax_all8\endcsname{2}
\expandafter\def\csname nv@worst_centring_inverted_softmax_all8\endcsname{$-$4.44}
\expandafter\def\csname nv@mean_gain_centring_inverted_softmax_clinc150_all8\endcsname{2.90}
\expandafter\def\csname nv@n_worse_centring_inverted_softmax_clinc150_all8\endcsname{0}
\expandafter\def\csname nv@mean_gain_centring_inverted_softmax_banking77_all8\endcsname{2.14}
\expandafter\def\csname nv@n_worse_centring_inverted_softmax_banking77_all8\endcsname{0}
\expandafter\def\csname nv@mean_gain_centring_inverted_softmax_hwu64_all8\endcsname{3.31}
\expandafter\def\csname nv@n_worse_centring_inverted_softmax_hwu64_all8\endcsname{0}
\expandafter\def\csname nv@mean_gain_centring_inverted_softmax_massive_en_all8\endcsname{$-$1.30}
\expandafter\def\csname nv@n_worse_centring_inverted_softmax_massive_en_all8\endcsname{2}
\expandafter\def\csname nv@mean_gain_sinkhorn_all8\endcsname{1.71}
\expandafter\def\csname nv@n_better_sinkhorn_all8\endcsname{19}
\expandafter\def\csname nv@n_worse_sinkhorn_all8\endcsname{6}
\expandafter\def\csname nv@worst_sinkhorn_all8\endcsname{$-$8.07}
\expandafter\def\csname nv@mean_gain_sinkhorn_clinc150_all8\endcsname{3.69}
\expandafter\def\csname nv@n_worse_sinkhorn_clinc150_all8\endcsname{0}
\expandafter\def\csname nv@mean_gain_sinkhorn_banking77_all8\endcsname{2.91}
\expandafter\def\csname nv@n_worse_sinkhorn_banking77_all8\endcsname{0}
\expandafter\def\csname nv@mean_gain_sinkhorn_hwu64_all8\endcsname{3.43}
\expandafter\def\csname nv@n_worse_sinkhorn_hwu64_all8\endcsname{0}
\expandafter\def\csname nv@mean_gain_sinkhorn_massive_en_all8\endcsname{$-$3.19}
\expandafter\def\csname nv@n_worse_sinkhorn_massive_en_all8\endcsname{6}
\expandafter\def\csname nv@n_worse_total_all8\endcsname{27}
\expandafter\def\csname nv@n_worse_massive_all8\endcsname{26}
\expandafter\def\csname nv@mean_gain_centring_api3\endcsname{0.86}
\expandafter\def\csname nv@n_better_centring_api3\endcsname{4}
\expandafter\def\csname nv@n_worse_centring_api3\endcsname{1}
\expandafter\def\csname nv@worst_centring_api3\endcsname{$-$2.25}
\expandafter\def\csname nv@mean_gain_centring_clinc150_api3\endcsname{0.95}
\expandafter\def\csname nv@n_worse_centring_clinc150_api3\endcsname{0}
\expandafter\def\csname nv@mean_gain_centring_banking77_api3\endcsname{0.38}
\expandafter\def\csname nv@n_worse_centring_banking77_api3\endcsname{0}
\expandafter\def\csname nv@mean_gain_centring_hwu64_api3\endcsname{1.12}
\expandafter\def\csname nv@n_worse_centring_hwu64_api3\endcsname{0}
\expandafter\def\csname nv@mean_gain_centring_massive_en_api3\endcsname{0.99}
\expandafter\def\csname nv@n_worse_centring_massive_en_api3\endcsname{1}
\expandafter\def\csname nv@mean_gain_whitening_api3\endcsname{$-$0.80}
\expandafter\def\csname nv@n_better_whitening_api3\endcsname{2}
\expandafter\def\csname nv@n_worse_whitening_api3\endcsname{3}
\expandafter\def\csname nv@worst_whitening_api3\endcsname{$-$5.68}
\expandafter\def\csname nv@mean_gain_whitening_clinc150_api3\endcsname{0.50}
\expandafter\def\csname nv@n_worse_whitening_clinc150_api3\endcsname{0}
\expandafter\def\csname nv@mean_gain_whitening_banking77_api3\endcsname{0.18}
\expandafter\def\csname nv@n_worse_whitening_banking77_api3\endcsname{0}
\expandafter\def\csname nv@mean_gain_whitening_hwu64_api3\endcsname{$-$0.50}
\expandafter\def\csname nv@n_worse_whitening_hwu64_api3\endcsname{0}
\expandafter\def\csname nv@mean_gain_whitening_massive_en_api3\endcsname{$-$3.37}
\expandafter\def\csname nv@n_worse_whitening_massive_en_api3\endcsname{3}
\expandafter\def\csname nv@mean_gain_option_prior_api3\endcsname{0.01}
\expandafter\def\csname nv@n_better_option_prior_api3\endcsname{2}
\expandafter\def\csname nv@n_worse_option_prior_api3\endcsname{1}
\expandafter\def\csname nv@worst_option_prior_api3\endcsname{$-$3.46}
\expandafter\def\csname nv@mean_gain_option_prior_clinc150_api3\endcsname{0.56}
\expandafter\def\csname nv@n_worse_option_prior_clinc150_api3\endcsname{0}
\expandafter\def\csname nv@mean_gain_option_prior_banking77_api3\endcsname{$-$0.13}
\expandafter\def\csname nv@n_worse_option_prior_banking77_api3\endcsname{0}
\expandafter\def\csname nv@mean_gain_option_prior_hwu64_api3\endcsname{0.46}
\expandafter\def\csname nv@n_worse_option_prior_hwu64_api3\endcsname{0}
\expandafter\def\csname nv@mean_gain_option_prior_massive_en_api3\endcsname{$-$0.86}
\expandafter\def\csname nv@n_worse_option_prior_massive_en_api3\endcsname{1}
\expandafter\def\csname nv@mean_gain_csls_api3\endcsname{$-$0.86}
\expandafter\def\csname nv@n_better_csls_api3\endcsname{2}
\expandafter\def\csname nv@n_worse_csls_api3\endcsname{4}
\expandafter\def\csname nv@worst_csls_api3\endcsname{$-$3.70}
\expandafter\def\csname nv@mean_gain_csls_clinc150_api3\endcsname{0.76}
\expandafter\def\csname nv@n_worse_csls_clinc150_api3\endcsname{0}
\expandafter\def\csname nv@mean_gain_csls_banking77_api3\endcsname{0.94}
\expandafter\def\csname nv@n_worse_csls_banking77_api3\endcsname{0}
\expandafter\def\csname nv@mean_gain_csls_hwu64_api3\endcsname{$-$2.20}
\expandafter\def\csname nv@n_worse_csls_hwu64_api3\endcsname{1}
\expandafter\def\csname nv@mean_gain_csls_massive_en_api3\endcsname{$-$2.94}
\expandafter\def\csname nv@n_worse_csls_massive_en_api3\endcsname{3}
\expandafter\def\csname nv@mean_gain_inverted_softmax_api3\endcsname{0.02}
\expandafter\def\csname nv@n_better_inverted_softmax_api3\endcsname{5}
\expandafter\def\csname nv@n_worse_inverted_softmax_api3\endcsname{2}
\expandafter\def\csname nv@worst_inverted_softmax_api3\endcsname{$-$5.35}
\expandafter\def\csname nv@mean_gain_inverted_softmax_clinc150_api3\endcsname{1.89}
\expandafter\def\csname nv@n_worse_inverted_softmax_clinc150_api3\endcsname{0}
\expandafter\def\csname nv@mean_gain_inverted_softmax_banking77_api3\endcsname{1.30}
\expandafter\def\csname nv@n_worse_inverted_softmax_banking77_api3\endcsname{0}
\expandafter\def\csname nv@mean_gain_inverted_softmax_hwu64_api3\endcsname{$-$0.12}
\expandafter\def\csname nv@n_worse_inverted_softmax_hwu64_api3\endcsname{0}
\expandafter\def\csname nv@mean_gain_inverted_softmax_massive_en_api3\endcsname{$-$2.97}
\expandafter\def\csname nv@n_worse_inverted_softmax_massive_en_api3\endcsname{2}
\expandafter\def\csname nv@mean_gain_centring_inverted_softmax_api3\endcsname{0.82}
\expandafter\def\csname nv@n_better_centring_inverted_softmax_api3\endcsname{6}
\expandafter\def\csname nv@n_worse_centring_inverted_softmax_api3\endcsname{1}
\expandafter\def\csname nv@worst_centring_inverted_softmax_api3\endcsname{$-$4.44}
\expandafter\def\csname nv@mean_gain_centring_inverted_softmax_clinc150_api3\endcsname{2.40}
\expandafter\def\csname nv@n_worse_centring_inverted_softmax_clinc150_api3\endcsname{0}
\expandafter\def\csname nv@mean_gain_centring_inverted_softmax_banking77_api3\endcsname{1.63}
\expandafter\def\csname nv@n_worse_centring_inverted_softmax_banking77_api3\endcsname{0}
\expandafter\def\csname nv@mean_gain_centring_inverted_softmax_hwu64_api3\endcsname{1.02}
\expandafter\def\csname nv@n_worse_centring_inverted_softmax_hwu64_api3\endcsname{0}
\expandafter\def\csname nv@mean_gain_centring_inverted_softmax_massive_en_api3\endcsname{$-$1.77}
\expandafter\def\csname nv@n_worse_centring_inverted_softmax_massive_en_api3\endcsname{1}
\expandafter\def\csname nv@mean_gain_sinkhorn_api3\endcsname{0.52}
\expandafter\def\csname nv@n_better_sinkhorn_api3\endcsname{5}
\expandafter\def\csname nv@n_worse_sinkhorn_api3\endcsname{3}
\expandafter\def\csname nv@worst_sinkhorn_api3\endcsname{$-$8.07}
\expandafter\def\csname nv@mean_gain_sinkhorn_clinc150_api3\endcsname{3.34}
\expandafter\def\csname nv@n_worse_sinkhorn_clinc150_api3\endcsname{0}
\expandafter\def\csname nv@mean_gain_sinkhorn_banking77_api3\endcsname{2.18}
\expandafter\def\csname nv@n_worse_sinkhorn_banking77_api3\endcsname{0}
\expandafter\def\csname nv@mean_gain_sinkhorn_hwu64_api3\endcsname{1.24}
\expandafter\def\csname nv@n_worse_sinkhorn_hwu64_api3\endcsname{0}
\expandafter\def\csname nv@mean_gain_sinkhorn_massive_en_api3\endcsname{$-$4.67}
\expandafter\def\csname nv@n_worse_sinkhorn_massive_en_api3\endcsname{3}
\expandafter\def\csname nv@n_worse_total_api3\endcsname{15}
\expandafter\def\csname nv@n_worse_massive_api3\endcsname{14}
\expandafter\def\csname nv@n_pairs_open5\endcsname{20}
\expandafter\def\csname nv@n_pairs_all8\endcsname{32}
\expandafter\def\csname nv@n_centring_positive_open5\endcsname{19}
\expandafter\def\csname nv@n_centring_positive_all8\endcsname{30}
\expandafter\def\csname nv@diff_sinkhorn_vs_centring_open5\endcsname{0.17}
\expandafter\def\csname nv@diff_sinkhorn_vs_centring_lo_open5\endcsname{$-$2.86}
\expandafter\def\csname nv@diff_sinkhorn_vs_centring_hi_open5\endcsname{2.16}
\expandafter\def\csname nv@diff_centring_inverted_softmax_vs_centring_open5\endcsname{0.07}
\expandafter\def\csname nv@diff_centring_inverted_softmax_vs_centring_lo_open5\endcsname{$-$2.11}
\expandafter\def\csname nv@diff_centring_inverted_softmax_vs_centring_hi_open5\endcsname{1.38}
\expandafter\def\csname nv@diff_sinkhorn_vs_centring_inverted_softmax_open5\endcsname{0.10}
\expandafter\def\csname nv@diff_sinkhorn_vs_centring_inverted_softmax_lo_open5\endcsname{$-$0.95}
\expandafter\def\csname nv@diff_sinkhorn_vs_centring_inverted_softmax_hi_open5\endcsname{0.84}
\expandafter\def\csname nv@spread_clinc150_k8_open5\endcsname{0.72}
\expandafter\def\csname nv@spread_clinc150_full_open5\endcsname{3.33}
\expandafter\def\csname nv@sink_minus_centring_clinc150_k8_open5\endcsname{$-$0.01}
\expandafter\def\csname nv@sink_minus_centring_clinc150_full_open5\endcsname{2.07}
\expandafter\def\csname nv@spread_banking77_k8_open5\endcsname{0.54}
\expandafter\def\csname nv@spread_banking77_full_open5\endcsname{3.15}
\expandafter\def\csname nv@sink_minus_centring_banking77_k8_open5\endcsname{0.09}
\expandafter\def\csname nv@sink_minus_centring_banking77_full_open5\endcsname{2.20}
\expandafter\def\csname nv@spread_hwu64_k8_open5\endcsname{1.50}
\expandafter\def\csname nv@spread_hwu64_full_open5\endcsname{3.62}
\expandafter\def\csname nv@sink_minus_centring_hwu64_k8_open5\endcsname{0.02}
\expandafter\def\csname nv@sink_minus_centring_hwu64_full_open5\endcsname{0.74}
\expandafter\def\csname nv@spread_massive_en_k8_open5\endcsname{1.92}
\expandafter\def\csname nv@spread_massive_en_full_open5\endcsname{6.50}
\expandafter\def\csname nv@sink_minus_centring_massive_en_k8_open5\endcsname{$-$1.20}
\expandafter\def\csname nv@sink_minus_centring_massive_en_full_open5\endcsname{$-$4.34}
\expandafter\def\csname nv@busiest_balanced_open5\endcsname{2.6}
\expandafter\def\csname nv@conc_raw_clinc150_open5\endcsname{2.65}
\expandafter\def\csname nv@conc_raw_banking77_open5\endcsname{2.62}
\expandafter\def\csname nv@conc_raw_hwu64_open5\endcsname{3.30}
\expandafter\def\csname nv@conc_raw_massive_en_open5\endcsname{5.12}
\expandafter\def\csname nv@busiest_balanced_all8\endcsname{2.4}
\expandafter\def\csname nv@conc_raw_clinc150_all8\endcsname{2.47}
\expandafter\def\csname nv@conc_raw_banking77_all8\endcsname{2.31}
\expandafter\def\csname nv@conc_raw_hwu64_all8\endcsname{2.82}
\expandafter\def\csname nv@conc_raw_massive_en_all8\endcsname{4.44}
\expandafter\def\csname nv@clinc_busiest_picks_min_all8\endcsname{59}
\expandafter\def\csname nv@clinc_busiest_picks_max_all8\endcsname{94}
\expandafter\def\csname nv@clinc_true_count_data\endcsname{30}
\expandafter\def\csname nv@pilot_busiest_picks_data\endcsname{89}
\expandafter\def\csname nv@median_encoder_name_data\endcsname{gte-large}
\expandafter\def\csname nv@median_encoder_busiest_data\endcsname{78}
\expandafter\def\csname nv@null_busiest_clinc150_full_data\endcsname{1.29}
\expandafter\def\csname nv@excess_clinc150_k8_open5\endcsname{1.06}
\expandafter\def\csname nv@excess_clinc150_full_open5\endcsname{2.04}
\expandafter\def\csname nv@obs_busiest_clinc150_k8_open5\endcsname{1.12}
\expandafter\def\csname nv@null_busiest_banking77_full_data\endcsname{1.27}
\expandafter\def\csname nv@excess_banking77_k8_open5\endcsname{1.12}
\expandafter\def\csname nv@excess_banking77_full_open5\endcsname{2.06}
\expandafter\def\csname nv@obs_busiest_banking77_k8_open5\endcsname{1.22}
\expandafter\def\csname nv@null_busiest_balanced_data\endcsname{1.3}
\expandafter\def\csname nv@an2_rises_beyond_chance_data\endcsname{1}
\expandafter\def\csname nv@deftext_gain_min_open5\endcsname{8.7}
\expandafter\def\csname nv@deftext_gain_max_open5\endcsname{12.4}
\expandafter\def\csname nv@deftext_gain_min_all8\endcsname{8.6}
\expandafter\def\csname nv@deftext_gain_max_all8\endcsname{13.7}
\expandafter\def\csname nv@conc_bgesmall_clinc150_data\endcsname{3.13}
\expandafter\def\csname nv@conc_bgelarge_clinc150_data\endcsname{2.07}
\expandafter\def\csname nv@conc_bgesmall_banking77_data\endcsname{2.00}
\expandafter\def\csname nv@conc_bgelarge_banking77_data\endcsname{1.77}
\expandafter\def\csname nv@conc_bgesmall_hwu64_data\endcsname{1.88}
\expandafter\def\csname nv@conc_bgelarge_hwu64_data\endcsname{2.62}
\expandafter\def\csname nv@conc_bgesmall_massive_en_data\endcsname{4.92}
\expandafter\def\csname nv@conc_bgelarge_massive_en_data\endcsname{3.73}
\expandafter\def\csname nv@rho_rawacc_gain_all8\endcsname{$-$0.98}
\expandafter\def\csname nv@best_gain_mean_open5\endcsname{3.54}
\expandafter\def\csname nv@best_gain_mean_api3\endcsname{1.96}
\expandafter\def\csname nv@massive_br_raw_open5\endcsname{3.78}
\expandafter\def\csname nv@massive_mvt_raw_open5\endcsname{5.12}
\expandafter\def\csname nv@massive_br_centring_open5\endcsname{3.37}
\expandafter\def\csname nv@massive_mvt_centring_open5\endcsname{4.06}
\expandafter\def\csname nv@massive_br_sinkhorn_open5\endcsname{2.56}
\expandafter\def\csname nv@massive_mvt_sinkhorn_open5\endcsname{5.65}
\expandafter\def\csname nv@massive_br_centring_inverted_softmax_open5\endcsname{2.80}
\expandafter\def\csname nv@massive_mvt_centring_inverted_softmax_open5\endcsname{4.49}
\expandafter\def\csname nv@massive_br_inverted_softmax_open5\endcsname{2.95}
\expandafter\def\csname nv@massive_mvt_inverted_softmax_open5\endcsname{5.55}
\expandafter\def\csname nv@splithalf_agree_open5\endcsname{16}
\expandafter\def\csname nv@splithalf_heldout_loss_open5\endcsname{0.20}
\expandafter\def\csname nv@h4_pass_open5\endcsname{0}
\expandafter\def\csname nv@h4_cells_open5\endcsname{20}
\expandafter\def\csname nv@h4_ratio_min_open5\endcsname{0.37}
\expandafter\def\csname nv@h4_ratio_max_open5\endcsname{0.73}
\expandafter\def\csname nv@h4_auroc_min_open5\endcsname{0.76}
\expandafter\def\csname nv@h4_auroc_max_open5\endcsname{0.89}
\expandafter\def\csname nv@h4_auroc_lo_min_open5\endcsname{0.727}
\expandafter\def\csname nv@h5_pass_open5\endcsname{5}
\expandafter\def\csname nv@oos_absorbed_min_open5\endcsname{9.4}
\expandafter\def\csname nv@oos_absorbed_max_open5\endcsname{15.3}
\expandafter\def\csname nv@oos_absorbed_min_api3\endcsname{6.4}
\expandafter\def\csname nv@oos_absorbed_max_api3\endcsname{9.0}
\expandafter\def\csname nv@oos_even_share_data\endcsname{6.7}
\expandafter\def\csname nv@n_api_fail_absorb_api3\endcsname{2}
\expandafter\def\csname nv@n_cis_holm_auroc_open5\endcsname{5}
\expandafter\def\csname nv@clinc_auroc_raw_open5\endcsname{0.919}
\expandafter\def\csname nv@clinc_acc_raw_open5\endcsname{80.9}
\expandafter\def\csname nv@clinc_auroc_centring_inverted_softmax_open5\endcsname{0.942}
\expandafter\def\csname nv@clinc_acc_centring_inverted_softmax_open5\endcsname{84.1}
\expandafter\def\csname nv@clinc_auroc_sinkhorn_open5\endcsname{0.931}
\expandafter\def\csname nv@clinc_acc_sinkhorn_open5\endcsname{84.8}
\expandafter\def\csname nv@clinc_auroc_centring_open5\endcsname{0.936}
\expandafter\def\csname nv@clinc_acc_centring_open5\endcsname{82.7}
\expandafter\def\csname nv@h6_pass_open5\endcsname{1}
\expandafter\def\csname nv@h6_sink_best_acc_open5\endcsname{5}
\expandafter\def\csname nv@h6_cis_best_auroc_open5\endcsname{5}
\expandafter\def\csname nv@ece_raw_data\endcsname{3.2}
\expandafter\def\csname nv@ece_min_data\endcsname{2.6}
\expandafter\def\csname nv@ece_max_data\endcsname{3.2}
\expandafter\def\csname nv@h7b_pass_open5\endcsname{5}
\expandafter\def\csname nv@h7b_pass_api3\endcsname{3}
\expandafter\def\csname nv@h7b_pass_sens_open5\endcsname{4}
\expandafter\def\csname nv@h7b_centring_alone_open5\endcsname{4}
\expandafter\def\csname nv@h7b_centring_inverted_softmax_datasets_max_all8\endcsname{0}
\expandafter\def\csname nv@h7b_inverted_softmax_datasets_max_all8\endcsname{0}
\expandafter\def\csname nv@ema_minus_static_centring_open5\endcsname{$-$0.17}
\expandafter\def\csname nv@ema_minus_static_option_prior_open5\endcsname{$-$0.17}
\expandafter\def\csname nv@ema_minus_static_centring_inverted_softmax_open5\endcsname{$-$1.63}
\expandafter\def\csname nv@ema_minus_static_inverted_softmax_open5\endcsname{$-$1.30}
\expandafter\def\csname nv@online_raw_drift_open5\endcsname{71.9}
\expandafter\def\csname nv@cold_ratio_centring_open5\endcsname{1.10}
\expandafter\def\csname nv@cold_prec_centring_open5\endcsname{72.1}
\expandafter\def\csname nv@warm_prec_centring_open5\endcsname{73.2}
\expandafter\def\csname nv@cold_ratio_option_prior_open5\endcsname{1.10}
\expandafter\def\csname nv@cold_prec_option_prior_open5\endcsname{71.1}
\expandafter\def\csname nv@warm_prec_option_prior_open5\endcsname{72.3}
\expandafter\def\csname nv@cold_ratio_whitening_open5\endcsname{1.12}
\expandafter\def\csname nv@cold_prec_whitening_open5\endcsname{70.3}
\expandafter\def\csname nv@warm_prec_whitening_open5\endcsname{72.1}
\expandafter\def\csname nv@cold_ratio_csls_open5\endcsname{1.53}
\expandafter\def\csname nv@cold_prec_csls_open5\endcsname{56.0}
\expandafter\def\csname nv@warm_prec_csls_open5\endcsname{72.2}
\expandafter\def\csname nv@cold_ratio_inverted_softmax_open5\endcsname{1.26}
\expandafter\def\csname nv@cold_prec_inverted_softmax_open5\endcsname{65.5}
\expandafter\def\csname nv@warm_prec_inverted_softmax_open5\endcsname{72.6}
\expandafter\def\csname nv@cold_ratio_centring_inverted_softmax_open5\endcsname{1.27}
\expandafter\def\csname nv@cold_prec_centring_inverted_softmax_open5\endcsname{65.8}
\expandafter\def\csname nv@warm_prec_centring_inverted_softmax_open5\endcsname{73.7}
\expandafter\def\csname nv@cold_ratio_sinkhorn_open5\endcsname{1.24}
\expandafter\def\csname nv@cold_prec_sinkhorn_open5\endcsname{67.2}
\expandafter\def\csname nv@warm_prec_sinkhorn_open5\endcsname{73.7}
\expandafter\def\csname nv@warm_ratio_open5\endcsname{1.07}
\expandafter\def\csname nv@cold_ratio_centring_all8\endcsname{1.09}
\expandafter\def\csname nv@cold_prec_centring_all8\endcsname{74.7}
\expandafter\def\csname nv@warm_prec_centring_all8\endcsname{75.8}
\expandafter\def\csname nv@cold_ratio_option_prior_all8\endcsname{1.09}
\expandafter\def\csname nv@cold_prec_option_prior_all8\endcsname{73.8}
\expandafter\def\csname nv@warm_prec_option_prior_all8\endcsname{74.9}
\expandafter\def\csname nv@cold_ratio_whitening_all8\endcsname{1.12}
\expandafter\def\csname nv@cold_prec_whitening_all8\endcsname{72.4}
\expandafter\def\csname nv@warm_prec_whitening_all8\endcsname{74.5}
\expandafter\def\csname nv@cold_ratio_csls_all8\endcsname{1.49}
\expandafter\def\csname nv@cold_prec_csls_all8\endcsname{58.9}
\expandafter\def\csname nv@warm_prec_csls_all8\endcsname{75.5}
\expandafter\def\csname nv@cold_ratio_inverted_softmax_all8\endcsname{1.26}
\expandafter\def\csname nv@cold_prec_inverted_softmax_all8\endcsname{67.4}
\expandafter\def\csname nv@warm_prec_inverted_softmax_all8\endcsname{75.5}
\expandafter\def\csname nv@cold_ratio_centring_inverted_softmax_all8\endcsname{1.27}
\expandafter\def\csname nv@cold_prec_centring_inverted_softmax_all8\endcsname{68.3}
\expandafter\def\csname nv@warm_prec_centring_inverted_softmax_all8\endcsname{76.3}
\expandafter\def\csname nv@cold_ratio_sinkhorn_all8\endcsname{1.24}
\expandafter\def\csname nv@cold_prec_sinkhorn_all8\endcsname{69.0}
\expandafter\def\csname nv@warm_prec_sinkhorn_all8\endcsname{76.1}
\expandafter\def\csname nv@warm_ratio_all8\endcsname{1.07}
\expandafter\def\csname nv@h7a_pass_open5\endcsname{5}
\expandafter\def\csname nv@h7a_pass_api3\endcsname{3}
\expandafter\def\csname nv@h7a_supported_data\endcsname{1}
\expandafter\def\csname nv@h7a_sens_supported_data\endcsname{1}
\expandafter\def\csname nv@h7a_centring_all4_open5\endcsname{5}
\expandafter\def\csname nv@pool_centring_clinc150_100_open5\endcsname{1.71}
\expandafter\def\csname nv@pool_centring_clinc150_1000_open5\endcsname{1.83}
\expandafter\def\csname nv@pool_centring_clinc150_max_open5\endcsname{1.86}
\expandafter\def\csname nv@pool_centring_inverted_softmax_clinc150_100_open5\endcsname{0.84}
\expandafter\def\csname nv@pool_centring_inverted_softmax_clinc150_1000_open5\endcsname{2.86}
\expandafter\def\csname nv@pool_centring_inverted_softmax_clinc150_max_open5\endcsname{3.21}
\expandafter\def\csname nv@pool_sinkhorn_clinc150_100_open5\endcsname{4.38}
\expandafter\def\csname nv@pool_sinkhorn_clinc150_1000_open5\endcsname{4.24}
\expandafter\def\csname nv@pool_sinkhorn_clinc150_max_open5\endcsname{4.11}
\expandafter\def\csname nv@pool_centring_banking77_100_open5\endcsname{1.08}
\expandafter\def\csname nv@pool_centring_banking77_1000_open5\endcsname{1.18}
\expandafter\def\csname nv@pool_centring_banking77_max_open5\endcsname{1.17}
\expandafter\def\csname nv@pool_centring_inverted_softmax_banking77_100_open5\endcsname{1.61}
\expandafter\def\csname nv@pool_centring_inverted_softmax_banking77_1000_open5\endcsname{2.41}
\expandafter\def\csname nv@pool_centring_inverted_softmax_banking77_max_open5\endcsname{2.46}
\expandafter\def\csname nv@pool_sinkhorn_banking77_100_open5\endcsname{3.50}
\expandafter\def\csname nv@pool_sinkhorn_banking77_1000_open5\endcsname{3.48}
\expandafter\def\csname nv@pool_sinkhorn_banking77_max_open5\endcsname{3.26}
\expandafter\def\csname nv@pool_centring_hwu64_100_open5\endcsname{3.92}
\expandafter\def\csname nv@pool_centring_hwu64_1000_open5\endcsname{3.97}
\expandafter\def\csname nv@pool_centring_hwu64_max_open5\endcsname{4.00}
\expandafter\def\csname nv@pool_centring_inverted_softmax_hwu64_100_open5\endcsname{2.97}
\expandafter\def\csname nv@pool_centring_inverted_softmax_hwu64_1000_open5\endcsname{4.56}
\expandafter\def\csname nv@pool_centring_inverted_softmax_hwu64_max_open5\endcsname{4.83}
\expandafter\def\csname nv@pool_sinkhorn_hwu64_100_open5\endcsname{4.78}
\expandafter\def\csname nv@pool_sinkhorn_hwu64_1000_open5\endcsname{4.64}
\expandafter\def\csname nv@pool_sinkhorn_hwu64_max_open5\endcsname{4.83}
\expandafter\def\csname nv@pool_centring_massive_en_100_open5\endcsname{1.77}
\expandafter\def\csname nv@pool_centring_massive_en_1000_open5\endcsname{1.96}
\expandafter\def\csname nv@pool_centring_massive_en_max_open5\endcsname{1.96}
\expandafter\def\csname nv@pool_centring_inverted_softmax_massive_en_100_open5\endcsname{$-$2.25}
\expandafter\def\csname nv@pool_centring_inverted_softmax_massive_en_1000_open5\endcsname{$-$1.00}
\expandafter\def\csname nv@pool_centring_inverted_softmax_massive_en_max_open5\endcsname{$-$1.01}
\expandafter\def\csname nv@pool_sinkhorn_massive_en_100_open5\endcsname{$-$2.44}
\expandafter\def\csname nv@pool_sinkhorn_massive_en_1000_open5\endcsname{$-$2.38}
\expandafter\def\csname nv@pool_sinkhorn_massive_en_max_open5\endcsname{$-$2.32}
\expandafter\def\csname nv@armb_n_models_data\endcsname{4}
\expandafter\def\csname nv@armb_gemini_clinc150_raw_acc_data\endcsname{96.8}
\expandafter\def\csname nv@armb_gemini_clinc150_gain_option_prior_data\endcsname{0.2}
\expandafter\def\csname nv@armb_gemini_clinc150_gain_csls_data\endcsname{0.4}
\expandafter\def\csname nv@armb_gemini_clinc150_gain_inverted_softmax_data\endcsname{0.3}
\expandafter\def\csname nv@armb_gemini_clinc150_gain_sinkhorn_data\endcsname{0.6}
\expandafter\def\csname nv@armb_gemini_clinc150_gain_em_prior_data\endcsname{$-$0.4}
\expandafter\def\csname nv@armb_gemini_massive_en_raw_acc_data\endcsname{86.4}
\expandafter\def\csname nv@armb_gemini_massive_en_gain_option_prior_data\endcsname{$-$1.1}
\expandafter\def\csname nv@armb_gemini_massive_en_gain_csls_data\endcsname{$-$0.7}
\expandafter\def\csname nv@armb_gemini_massive_en_gain_inverted_softmax_data\endcsname{$-$4.3}
\expandafter\def\csname nv@armb_gemini_massive_en_gain_sinkhorn_data\endcsname{$-$8.4}
\expandafter\def\csname nv@armb_gemini_massive_en_gain_em_prior_data\endcsname{$-$3.5}
\expandafter\def\csname nv@armb_gemini_busiest_raw_data\endcsname{2.10}
\expandafter\def\csname nv@armb_gemini_busiest_null_data\endcsname{2.07}
\expandafter\def\csname nv@armb_gemini_busiest_null_hi_data\endcsname{2.25}
\expandafter\def\csname nv@armb_gemini_h9_pass_data\endcsname{0}
\expandafter\def\csname nv@armb_gemini_drift_agree_data\endcsname{100.0}
\expandafter\def\csname nv@armb_gemini_refuse_in_k150_data\endcsname{0.0}
\expandafter\def\csname nv@armb_gemini_refuse_oos_k150_data\endcsname{0.0}
\expandafter\def\csname nv@armb_gemini_refuse_bank_k150_data\endcsname{0.0}
\expandafter\def\csname nv@armb_jev_clinc150_raw_acc_data\endcsname{97.3}
\expandafter\def\csname nv@armb_jev_clinc150_gain_option_prior_data\endcsname{0.1}
\expandafter\def\csname nv@armb_jev_clinc150_gain_csls_data\endcsname{$-$0.4}
\expandafter\def\csname nv@armb_jev_clinc150_gain_inverted_softmax_data\endcsname{0.1}
\expandafter\def\csname nv@armb_jev_clinc150_gain_sinkhorn_data\endcsname{$-$1.0}
\expandafter\def\csname nv@armb_jev_clinc150_gain_em_prior_data\endcsname{0.1}
\expandafter\def\csname nv@armb_jev_massive_en_raw_acc_data\endcsname{84.9}
\expandafter\def\csname nv@armb_jev_massive_en_gain_option_prior_data\endcsname{$-$0.6}
\expandafter\def\csname nv@armb_jev_massive_en_gain_csls_data\endcsname{$-$0.3}
\expandafter\def\csname nv@armb_jev_massive_en_gain_inverted_softmax_data\endcsname{$-$4.7}
\expandafter\def\csname nv@armb_jev_massive_en_gain_sinkhorn_data\endcsname{$-$9.9}
\expandafter\def\csname nv@armb_jev_massive_en_gain_em_prior_data\endcsname{$-$3.0}
\expandafter\def\csname nv@armb_jev_busiest_raw_data\endcsname{2.10}
\expandafter\def\csname nv@armb_jev_busiest_null_data\endcsname{2.07}
\expandafter\def\csname nv@armb_jev_busiest_null_hi_data\endcsname{2.25}
\expandafter\def\csname nv@armb_jev_h9_pass_data\endcsname{0}
\expandafter\def\csname nv@armb_jev_drift_agree_data\endcsname{100.0}
\expandafter\def\csname nv@armb_jev_refuse_in_k150_data\endcsname{0.0}
\expandafter\def\csname nv@armb_jev_refuse_oos_k150_data\endcsname{0.0}
\expandafter\def\csname nv@armb_jev_refuse_bank_k150_data\endcsname{0.0}
\expandafter\def\csname nv@armb_msd_clinc150_raw_acc_data\endcsname{97.8}
\expandafter\def\csname nv@armb_msd_clinc150_gain_option_prior_data\endcsname{0.0}
\expandafter\def\csname nv@armb_msd_clinc150_gain_csls_data\endcsname{$-$0.3}
\expandafter\def\csname nv@armb_msd_clinc150_gain_inverted_softmax_data\endcsname{$-$0.2}
\expandafter\def\csname nv@armb_msd_clinc150_gain_sinkhorn_data\endcsname{$-$0.6}
\expandafter\def\csname nv@armb_msd_clinc150_gain_em_prior_data\endcsname{0.0}
\expandafter\def\csname nv@armb_msd_massive_en_raw_acc_data\endcsname{89.9}
\expandafter\def\csname nv@armb_msd_massive_en_gain_option_prior_data\endcsname{$-$0.7}
\expandafter\def\csname nv@armb_msd_massive_en_gain_csls_data\endcsname{$-$0.6}
\expandafter\def\csname nv@armb_msd_massive_en_gain_inverted_softmax_data\endcsname{$-$3.5}
\expandafter\def\csname nv@armb_msd_massive_en_gain_sinkhorn_data\endcsname{$-$9.1}
\expandafter\def\csname nv@armb_msd_massive_en_gain_em_prior_data\endcsname{$-$0.8}
\expandafter\def\csname nv@armb_msd_busiest_raw_data\endcsname{2.10}
\expandafter\def\csname nv@armb_msd_busiest_null_data\endcsname{2.08}
\expandafter\def\csname nv@armb_msd_busiest_null_hi_data\endcsname{2.25}
\expandafter\def\csname nv@armb_msd_h9_pass_data\endcsname{0}
\expandafter\def\csname nv@armb_msd_drift_agree_data\endcsname{100.0}
\expandafter\def\csname nv@armb_msd_refuse_in_k150_data\endcsname{0.0}
\expandafter\def\csname nv@armb_msd_refuse_oos_k150_data\endcsname{0.0}
\expandafter\def\csname nv@armb_msd_refuse_bank_k150_data\endcsname{0.0}
\expandafter\def\csname nv@armb_openai_clinc150_raw_acc_data\endcsname{95.2}
\expandafter\def\csname nv@armb_openai_clinc150_gain_option_prior_data\endcsname{$-$0.2}
\expandafter\def\csname nv@armb_openai_clinc150_gain_csls_data\endcsname{$-$0.4}
\expandafter\def\csname nv@armb_openai_clinc150_gain_inverted_softmax_data\endcsname{$-$0.3}
\expandafter\def\csname nv@armb_openai_clinc150_gain_sinkhorn_data\endcsname{$-$0.1}
\expandafter\def\csname nv@armb_openai_clinc150_gain_em_prior_data\endcsname{$-$1.5}
\expandafter\def\csname nv@armb_openai_massive_en_raw_acc_data\endcsname{78.2}
\expandafter\def\csname nv@armb_openai_massive_en_gain_option_prior_data\endcsname{0.1}
\expandafter\def\csname nv@armb_openai_massive_en_gain_csls_data\endcsname{$-$0.3}
\expandafter\def\csname nv@armb_openai_massive_en_gain_inverted_softmax_data\endcsname{$-$1.4}
\expandafter\def\csname nv@armb_openai_massive_en_gain_sinkhorn_data\endcsname{$-$10.3}
\expandafter\def\csname nv@armb_openai_massive_en_gain_em_prior_data\endcsname{$-$5.9}
\expandafter\def\csname nv@armb_openai_busiest_raw_data\endcsname{1.95}
\expandafter\def\csname nv@armb_openai_busiest_null_data\endcsname{2.06}
\expandafter\def\csname nv@armb_openai_busiest_null_hi_data\endcsname{2.25}
\expandafter\def\csname nv@armb_openai_h9_pass_data\endcsname{0}
\expandafter\def\csname nv@armb_openai_drift_agree_data\endcsname{100.0}
\expandafter\def\csname nv@armb_openai_refuse_in_k150_data\endcsname{0.2}
\expandafter\def\csname nv@armb_openai_refuse_oos_k150_data\endcsname{37.7}
\expandafter\def\csname nv@armb_openai_refuse_bank_k150_data\endcsname{0.2}
\expandafter\def\csname nv@armb_spend_total_data\endcsname{6.00}
\expandafter\def\csname nv@armb_clinc_raw_acc_min_data\endcsname{95.2}
\expandafter\def\csname nv@armb_clinc_raw_acc_max_data\endcsname{97.8}
\expandafter\def\csname nv@armb_massive_raw_acc_min_data\endcsname{78.2}
\expandafter\def\csname nv@armb_massive_raw_acc_max_data\endcsname{89.9}
\expandafter\def\csname nv@armb_busiest_raw_min_data\endcsname{1.95}
\expandafter\def\csname nv@armb_busiest_raw_max_data\endcsname{2.10}
\expandafter\def\csname nv@armb_busiest_null_min_data\endcsname{2.06}
\expandafter\def\csname nv@armb_busiest_null_max_data\endcsname{2.08}
\expandafter\def\csname nv@armb_massive_gain_option_prior_min_data\endcsname{$-$1.1}
\expandafter\def\csname nv@armb_massive_gain_option_prior_max_data\endcsname{0.1}
\expandafter\def\csname nv@armb_clinc_gain_option_prior_min_data\endcsname{$-$0.2}
\expandafter\def\csname nv@armb_clinc_gain_option_prior_max_data\endcsname{0.2}
\expandafter\def\csname nv@armb_massive_gain_csls_min_data\endcsname{$-$0.7}
\expandafter\def\csname nv@armb_massive_gain_csls_max_data\endcsname{$-$0.3}
\expandafter\def\csname nv@armb_clinc_gain_csls_min_data\endcsname{$-$0.4}
\expandafter\def\csname nv@armb_clinc_gain_csls_max_data\endcsname{0.4}
\expandafter\def\csname nv@armb_massive_gain_inverted_softmax_min_data\endcsname{$-$4.7}
\expandafter\def\csname nv@armb_massive_gain_inverted_softmax_max_data\endcsname{$-$1.4}
\expandafter\def\csname nv@armb_clinc_gain_inverted_softmax_min_data\endcsname{$-$0.3}
\expandafter\def\csname nv@armb_clinc_gain_inverted_softmax_max_data\endcsname{0.3}
\expandafter\def\csname nv@armb_massive_gain_sinkhorn_min_data\endcsname{$-$10.3}
\expandafter\def\csname nv@armb_massive_gain_sinkhorn_max_data\endcsname{$-$8.4}
\expandafter\def\csname nv@armb_clinc_gain_sinkhorn_min_data\endcsname{$-$1.0}
\expandafter\def\csname nv@armb_clinc_gain_sinkhorn_max_data\endcsname{0.6}
\expandafter\def\csname nv@armb_massive_gain_em_prior_min_data\endcsname{$-$5.9}
\expandafter\def\csname nv@armb_massive_gain_em_prior_max_data\endcsname{$-$0.8}
\expandafter\def\csname nv@armb_clinc_gain_em_prior_min_data\endcsname{$-$1.5}
\expandafter\def\csname nv@armb_clinc_gain_em_prior_max_data\endcsname{0.1}
\expandafter\def\csname nv@armb_h9_pass_count_data\endcsname{0}
\expandafter\def\csname nv@armb_B1_inverted_softmax_k_data\endcsname{2}
\expandafter\def\csname nv@armb_B1_sinkhorn_k_data\endcsname{1}
\expandafter\def\csname nv@armb_B2_inverted_softmax_k_data\endcsname{4}
\expandafter\def\csname nv@armb_B2_sinkhorn_k_data\endcsname{4}
\expandafter\def\csname nv@armb_B3_k_data\endcsname{1}
\expandafter\def\csname nv@armb_B4_k_data\endcsname{2}
\expandafter\def\csname nv@armb_B1_verdict_data\endcsname{not supported}
\expandafter\def\csname nv@armb_B2_verdict_data\endcsname{supported}
\expandafter\def\csname nv@armb_B3_verdict_data\endcsname{partly supported}
\expandafter\def\csname nv@armb_B4_verdict_data\endcsname{partly supported}
\expandafter\def\csname nv@armb_B3_rule_verdict_data\endcsname{not supported}
\expandafter\def\csname nv@armb_B4_rule_verdict_data\endcsname{not supported}
\expandafter\def\csname nv@d5_raw_m0_clinc_open5\endcsname{0.919}
\expandafter\def\csname nv@d5_acc_raw_clinc_open5\endcsname{80.9}
\expandafter\def\csname nv@d5_op_raw_m0_clinc_open5\endcsname{58.5}
\expandafter\def\csname nv@d5_cis_m0_clinc_open5\endcsname{0.942}
\expandafter\def\csname nv@d5_acc_cis_clinc_open5\endcsname{84.1}
\expandafter\def\csname nv@d5_op_cis_m0_clinc_open5\endcsname{70.8}
\expandafter\def\csname nv@d5_sink_m0_clinc_open5\endcsname{0.931}
\expandafter\def\csname nv@d5_acc_sink_clinc_open5\endcsname{84.8}
\expandafter\def\csname nv@d5_op_sink_m0_clinc_open5\endcsname{68.6}
\expandafter\def\csname nv@d5_knn_m0_clinc_open5\endcsname{0.871}
\expandafter\def\csname nv@d5_acc_knn_clinc_open5\endcsname{85.6}
\expandafter\def\csname nv@d5_op_knn_m0_clinc_open5\endcsname{45.8}
\expandafter\def\csname nv@d5_proto_m0_clinc_open5\endcsname{0.961}
\expandafter\def\csname nv@d5_acc_proto_clinc_open5\endcsname{86.7}
\expandafter\def\csname nv@d5_op_proto_m0_clinc_open5\endcsname{80.8}
\expandafter\def\csname nv@d5_centring_m0_clinc_open5\endcsname{0.936}
\expandafter\def\csname nv@d5_acc_centring_clinc_open5\endcsname{82.7}
\expandafter\def\csname nv@d5_op_centring_m0_clinc_open5\endcsname{67.8}
\expandafter\def\csname nv@d5_m3p_clinc_open5\endcsname{0.331}
\expandafter\def\csname nv@d5_op_m3p_clinc_open5\endcsname{2.4}
\expandafter\def\csname nv@d5_m3_clinc_open5\endcsname{0.967}
\expandafter\def\csname nv@d5_op_m3_clinc_open5\endcsname{82.3}
\expandafter\def\csname nv@d5_m4_clinc_open5\endcsname{0.942}
\expandafter\def\csname nv@d5_op_m4_clinc_open5\endcsname{70.8}
\expandafter\def\csname nv@d5_m5_clinc_open5\endcsname{0.970}
\expandafter\def\csname nv@d5_op_m5_clinc_open5\endcsname{84.9}
\expandafter\def\csname nv@d5_m6_clinc_open5\endcsname{0.962}
\expandafter\def\csname nv@d5_op_m6_clinc_open5\endcsname{80.1}
\expandafter\def\csname nv@d5_m3p_real_clinc_open5\endcsname{0.395}
\expandafter\def\csname nv@d5_m5_real_clinc_open5\endcsname{0.972}
\expandafter\def\csname nv@d5_m5_pool50_clinc_open5\endcsname{0.969}
\expandafter\def\csname nv@d5_m5_pool200_clinc_open5\endcsname{0.972}
\expandafter\def\csname nv@d5_m5_minus_m6_clinc_open5\endcsname{0.008}
\expandafter\def\csname nv@d5_m3_held_clinc150_open5\endcsname{0.488}
\expandafter\def\csname nv@d5_m4_held_clinc150_open5\endcsname{0.838}
\expandafter\def\csname nv@d5_m6_held_clinc150_open5\endcsname{0.698}
\expandafter\def\csname nv@d5_knn_m0_held_clinc150_open5\endcsname{0.873}
\expandafter\def\csname nv@d5_sink_m0_held_clinc150_open5\endcsname{0.852}
\expandafter\def\csname nv@d5_m3_held_banking77_open5\endcsname{0.581}
\expandafter\def\csname nv@d5_m4_held_banking77_open5\endcsname{0.865}
\expandafter\def\csname nv@d5_m6_held_banking77_open5\endcsname{0.744}
\expandafter\def\csname nv@d5_knn_m0_held_banking77_open5\endcsname{0.894}
\expandafter\def\csname nv@d5_sink_m0_held_banking77_open5\endcsname{0.866}
\expandafter\def\csname nv@d5_m3_held_hwu64_open5\endcsname{0.455}
\expandafter\def\csname nv@d5_m4_held_hwu64_open5\endcsname{0.698}
\expandafter\def\csname nv@d5_m6_held_hwu64_open5\endcsname{0.605}
\expandafter\def\csname nv@d5_knn_m0_held_hwu64_open5\endcsname{0.738}
\expandafter\def\csname nv@d5_sink_m0_held_hwu64_open5\endcsname{0.723}
\expandafter\def\csname nv@d5_m3_held_massive_en_open5\endcsname{0.436}
\expandafter\def\csname nv@d5_m4_held_massive_en_open5\endcsname{0.661}
\expandafter\def\csname nv@d5_m6_held_massive_en_open5\endcsname{0.532}
\expandafter\def\csname nv@d5_knn_m0_held_massive_en_open5\endcsname{0.694}
\expandafter\def\csname nv@d5_sink_m0_held_massive_en_open5\endcsname{0.670}
\expandafter\def\csname nv@d5_m3_held_min_open5\endcsname{0.436}
\expandafter\def\csname nv@d5_m3_held_max_open5\endcsname{0.581}
\expandafter\def\csname nv@d5_m4_held_min_open5\endcsname{0.661}
\expandafter\def\csname nv@d5_m4_held_max_open5\endcsname{0.865}
\expandafter\def\csname nv@d5_m6_held_min_open5\endcsname{0.532}
\expandafter\def\csname nv@d5_m6_held_max_open5\endcsname{0.744}
\expandafter\def\csname nv@d5_density_drop_held_min_open5\endcsname{0.09}
\expandafter\def\csname nv@d5_density_drop_held_max_open5\endcsname{0.14}
\expandafter\def\csname nv@d5_m1_disc_recall_max_open5\endcsname{4.2}
\expandafter\def\csname nv@d5_m1_below_m0_clinc_real_data\endcsname{6}
\expandafter\def\csname nv@d5_m1_below_m0_clinc150_holdout_data\endcsname{6}
\expandafter\def\csname nv@d5_m1_below_m0_banking77_holdout_data\endcsname{6}
\expandafter\def\csname nv@d5_m1_below_m0_hwu64_holdout_data\endcsname{5}
\expandafter\def\csname nv@d5_m1_below_m0_massive_en_holdout_data\endcsname{4}
\expandafter\def\csname nv@d5_m1_below_m0_total_data\endcsname{27}
\expandafter\def\csname nv@d5_t1_enc_sink_data\endcsname{5}
\expandafter\def\csname nv@d5_t1_enc_knn_data\endcsname{5}
\expandafter\def\csname nv@d5_T1_data\endcsname{supported}
\expandafter\def\csname nv@d5_T2_data\endcsname{supported}
\expandafter\def\csname nv@d5_T3_data\endcsname{supported}
\expandafter\def\csname nv@d5_T4_data\endcsname{supported}
\expandafter\def\csname nv@d5_T5_data\endcsname{supported}
\expandafter\def\csname nv@b7_knn_vs_cis_open5\endcsname{3.56}
\expandafter\def\csname nv@b7_knn_ge_cis_open5\endcsname{20}
\expandafter\def\csname nv@b7_knn_vs_raw_open5\endcsname{5.89}
\expandafter\def\csname nv@b7_knn_below_raw_open5\endcsname{0}
\expandafter\def\csname nv@b7_knn_massive_above_open5\endcsname{5}
\expandafter\def\csname nv@b7_knn_sigbetter_cis_open5\endcsname{18}
\expandafter\def\csname nv@b7_knn_sigworse_cis_open5\endcsname{0}
\expandafter\def\csname nv@b7_knn_sigbetter_raw_open5\endcsname{20}
\expandafter\def\csname nv@b7_knn_sigworse_raw_open5\endcsname{0}
\expandafter\def\csname nv@b7_knn_raw_banking77_open5\endcsname{5.29}
\expandafter\def\csname nv@b7_knn_raw_clinc150_open5\endcsname{4.73}
\expandafter\def\csname nv@b7_knn_raw_hwu64_open5\endcsname{8.77}
\expandafter\def\csname nv@b7_knn_raw_massive_en_open5\endcsname{4.75}
\expandafter\def\csname nv@b7_knn_api_vs_raw_api3\endcsname{3.54}
\expandafter\def\csname nv@b7_knn_auroc_open5\endcsname{0.871}
\expandafter\def\csname nv@b7_knn_dedup_vs_raw_open5\endcsname{5.31}
\expandafter\def\csname nv@b7_knn_dedup_vs_cis_open5\endcsname{3.24}
\expandafter\def\csname nv@b7_knn_dedup_ge_cis_open5\endcsname{20}
\expandafter\def\csname nv@b7_knn_dedup_banking77_open5\endcsname{3.74}
\expandafter\def\csname nv@b7_knn_random_drop_vs_raw_open5\endcsname{5.69}
\expandafter\def\csname nv@b7_knn_random_drop_vs_cis_open5\endcsname{3.40}
\expandafter\def\csname nv@b7_knn_random_drop_ge_cis_open5\endcsname{20}
\expandafter\def\csname nv@b7_knn_random_drop_banking77_open5\endcsname{4.73}
\expandafter\def\csname nv@b7_knn_dedup_share_open5\endcsname{90}
\expandafter\def\csname nv@b7_proto_vs_cis_open5\endcsname{2.29}
\expandafter\def\csname nv@b7_proto_ge_cis_open5\endcsname{16}
\expandafter\def\csname nv@b7_proto_vs_raw_open5\endcsname{4.62}
\expandafter\def\csname nv@b7_proto_below_raw_open5\endcsname{2}
\expandafter\def\csname nv@b7_proto_massive_above_open5\endcsname{3}
\expandafter\def\csname nv@b7_proto_sigbetter_cis_open5\endcsname{12}
\expandafter\def\csname nv@b7_proto_sigworse_cis_open5\endcsname{0}
\expandafter\def\csname nv@b7_proto_sigbetter_raw_open5\endcsname{16}
\expandafter\def\csname nv@b7_proto_sigworse_raw_open5\endcsname{1}
\expandafter\def\csname nv@b7_proto_raw_banking77_open5\endcsname{2.59}
\expandafter\def\csname nv@b7_proto_raw_clinc150_open5\endcsname{5.75}
\expandafter\def\csname nv@b7_proto_raw_hwu64_open5\endcsname{9.50}
\expandafter\def\csname nv@b7_proto_raw_massive_en_open5\endcsname{0.63}
\expandafter\def\csname nv@b7_proto_api_vs_raw_api3\endcsname{2.45}
\expandafter\def\csname nv@b7_proto_auroc_open5\endcsname{0.961}
\expandafter\def\csname nv@b7_proto_dedup_vs_raw_open5\endcsname{4.26}
\expandafter\def\csname nv@b7_proto_dedup_vs_cis_open5\endcsname{2.19}
\expandafter\def\csname nv@b7_proto_dedup_ge_cis_open5\endcsname{16}
\expandafter\def\csname nv@b7_proto_dedup_banking77_open5\endcsname{1.65}
\expandafter\def\csname nv@b7_proto_random_drop_vs_raw_open5\endcsname{4.62}
\expandafter\def\csname nv@b7_proto_random_drop_vs_cis_open5\endcsname{2.33}
\expandafter\def\csname nv@b7_proto_random_drop_ge_cis_open5\endcsname{15}
\expandafter\def\csname nv@b7_proto_random_drop_banking77_open5\endcsname{2.45}
\expandafter\def\csname nv@b7_proto_dedup_share_open5\endcsname{92}
\expandafter\def\csname nv@b7_cis_auroc_open5\endcsname{0.942}
\expandafter\def\csname nv@b7_exact_rows_banking77_data\endcsname{3}
\expandafter\def\csname nv@b7_exact_rows_clinc150_data\endcsname{0}
\expandafter\def\csname nv@b7_exact_rows_hwu64_data\endcsname{0}
\expandafter\def\csname nv@b7_exact_rows_massive_en_data\endcsname{12}
\expandafter\def\csname nv@b7_dropped_rows_banking77_data\endcsname{1896}
\expandafter\def\csname nv@b7_dropped_rows_clinc150_data\endcsname{827}
\expandafter\def\csname nv@b7_dropped_rows_hwu64_data\endcsname{404}
\expandafter\def\csname nv@b7_dropped_rows_massive_en_data\endcsname{463}
\expandafter\def\csname nv@b7_knn_r4_banking77_open5\endcsname{4}
\expandafter\def\csname nv@b7_knn_k8_banking77_open5\endcsname{1.65}
\expandafter\def\csname nv@b7_knn_kmax_banking77_open5\endcsname{5.29}
\expandafter\def\csname nv@b7_knn_r4_clinc150_open5\endcsname{5}
\expandafter\def\csname nv@b7_knn_k8_clinc150_open5\endcsname{1.35}
\expandafter\def\csname nv@b7_knn_kmax_clinc150_open5\endcsname{4.73}
\expandafter\def\csname nv@b7_knn_r4_hwu64_open5\endcsname{5}
\expandafter\def\csname nv@b7_knn_k8_hwu64_open5\endcsname{3.78}
\expandafter\def\csname nv@b7_knn_kmax_hwu64_open5\endcsname{8.77}
\expandafter\def\csname nv@b7_knn_r4_massive_en_open5\endcsname{3}
\expandafter\def\csname nv@b7_knn_k8_massive_en_open5\endcsname{4.43}
\expandafter\def\csname nv@b7_knn_kmax_massive_en_open5\endcsname{4.75}
\expandafter\def\csname nv@b7_proto_r4_banking77_open5\endcsname{5}
\expandafter\def\csname nv@b7_proto_k8_banking77_open5\endcsname{$-$0.30}
\expandafter\def\csname nv@b7_proto_kmax_banking77_open5\endcsname{2.59}
\expandafter\def\csname nv@b7_proto_r4_clinc150_open5\endcsname{5}
\expandafter\def\csname nv@b7_proto_k8_clinc150_open5\endcsname{0.89}
\expandafter\def\csname nv@b7_proto_kmax_clinc150_open5\endcsname{5.75}
\expandafter\def\csname nv@b7_proto_r4_hwu64_open5\endcsname{5}
\expandafter\def\csname nv@b7_proto_k8_hwu64_open5\endcsname{3.00}
\expandafter\def\csname nv@b7_proto_kmax_hwu64_open5\endcsname{9.50}
\expandafter\def\csname nv@b7_proto_r4_massive_en_open5\endcsname{0}
\expandafter\def\csname nv@b7_proto_k8_massive_en_open5\endcsname{3.08}
\expandafter\def\csname nv@b7_proto_kmax_massive_en_open5\endcsname{0.63}
\expandafter\def\csname nv@x5_lame_vs_raw_open5\endcsname{5.79}
\expandafter\def\csname nv@x5_lame_vs_knn_open5\endcsname{$-$0.10}
\expandafter\def\csname nv@x5_lame_knnge_open5\endcsname{11}
\expandafter\def\csname nv@x5_lame_below_raw_open5\endcsname{0}
\expandafter\def\csname nv@x5_lame_sigbetter_knn_open5\endcsname{0}
\expandafter\def\csname nv@x5_lame_sigworse_knn_open5\endcsname{0}
\expandafter\def\csname nv@x5_lame_massive_open5\endcsname{4.34}
\expandafter\def\csname nv@x5_lame_massive_above_open5\endcsname{5}
\expandafter\def\csname nv@x5_lame_raw_banking77_open5\endcsname{5.60}
\expandafter\def\csname nv@x5_lame_raw_clinc150_open5\endcsname{4.74}
\expandafter\def\csname nv@x5_lame_raw_hwu64_open5\endcsname{8.46}
\expandafter\def\csname nv@x5_lame_raw_massive_en_open5\endcsname{4.34}
\expandafter\def\csname nv@x5_lame_auroc_open5\endcsname{0.894}
\expandafter\def\csname nv@x5_ls_vs_raw_open5\endcsname{6.12}
\expandafter\def\csname nv@x5_ls_vs_knn_open5\endcsname{0.24}
\expandafter\def\csname nv@x5_ls_knnge_open5\endcsname{7}
\expandafter\def\csname nv@x5_ls_below_raw_open5\endcsname{0}
\expandafter\def\csname nv@x5_ls_sigbetter_knn_open5\endcsname{1}
\expandafter\def\csname nv@x5_ls_sigworse_knn_open5\endcsname{0}
\expandafter\def\csname nv@x5_ls_massive_open5\endcsname{5.21}
\expandafter\def\csname nv@x5_ls_massive_above_open5\endcsname{5}
\expandafter\def\csname nv@x5_ls_raw_banking77_open5\endcsname{5.69}
\expandafter\def\csname nv@x5_ls_raw_clinc150_open5\endcsname{4.66}
\expandafter\def\csname nv@x5_ls_raw_hwu64_open5\endcsname{8.94}
\expandafter\def\csname nv@x5_ls_raw_massive_en_open5\endcsname{5.21}
\expandafter\def\csname nv@x5_ls_auroc_open5\endcsname{0.877}
\expandafter\def\csname nv@x5_t3a_vs_raw_open5\endcsname{7.88}
\expandafter\def\csname nv@x5_t3a_vs_knn_open5\endcsname{1.99}
\expandafter\def\csname nv@x5_t3a_knnge_open5\endcsname{3}
\expandafter\def\csname nv@x5_t3a_below_raw_open5\endcsname{0}
\expandafter\def\csname nv@x5_t3a_sigbetter_knn_open5\endcsname{12}
\expandafter\def\csname nv@x5_t3a_sigworse_knn_open5\endcsname{0}
\expandafter\def\csname nv@x5_t3a_massive_open5\endcsname{5.69}
\expandafter\def\csname nv@x5_t3a_massive_above_open5\endcsname{5}
\expandafter\def\csname nv@x5_t3a_raw_banking77_open5\endcsname{6.00}
\expandafter\def\csname nv@x5_t3a_raw_clinc150_open5\endcsname{7.81}
\expandafter\def\csname nv@x5_t3a_raw_hwu64_open5\endcsname{12.01}
\expandafter\def\csname nv@x5_t3a_raw_massive_en_open5\endcsname{5.69}
\expandafter\def\csname nv@x5_t3a_auroc_open5\endcsname{0.972}
\expandafter\def\csname nv@x5_lameraw_vs_raw_open5\endcsname{2.96}
\expandafter\def\csname nv@x5_lameraw_vs_knn_open5\endcsname{$-$2.93}
\expandafter\def\csname nv@x5_lameraw_knnge_open5\endcsname{18}
\expandafter\def\csname nv@x5_lameraw_below_raw_open5\endcsname{0}
\expandafter\def\csname nv@x5_lameraw_sigbetter_knn_open5\endcsname{1}
\expandafter\def\csname nv@x5_lameraw_sigworse_knn_open5\endcsname{12}
\expandafter\def\csname nv@x5_lameraw_massive_open5\endcsname{4.48}
\expandafter\def\csname nv@x5_lameraw_massive_above_open5\endcsname{5}
\expandafter\def\csname nv@x5_lameraw_raw_banking77_open5\endcsname{2.81}
\expandafter\def\csname nv@x5_lameraw_raw_clinc150_open5\endcsname{0.93}
\expandafter\def\csname nv@x5_lameraw_raw_hwu64_open5\endcsname{3.61}
\expandafter\def\csname nv@x5_lameraw_raw_massive_en_open5\endcsname{4.48}
\expandafter\def\csname nv@x5_lameraw_auroc_open5\endcsname{0.879}
\expandafter\def\csname nv@x5_lsraw_vs_raw_open5\endcsname{2.79}
\expandafter\def\csname nv@x5_lsraw_vs_knn_open5\endcsname{$-$3.10}
\expandafter\def\csname nv@x5_lsraw_knnge_open5\endcsname{19}
\expandafter\def\csname nv@x5_lsraw_below_raw_open5\endcsname{0}
\expandafter\def\csname nv@x5_lsraw_sigbetter_knn_open5\endcsname{0}
\expandafter\def\csname nv@x5_lsraw_sigworse_knn_open5\endcsname{14}
\expandafter\def\csname nv@x5_lsraw_massive_open5\endcsname{3.54}
\expandafter\def\csname nv@x5_lsraw_massive_above_open5\endcsname{5}
\expandafter\def\csname nv@x5_lsraw_raw_banking77_open5\endcsname{2.84}
\expandafter\def\csname nv@x5_lsraw_raw_clinc150_open5\endcsname{1.40}
\expandafter\def\csname nv@x5_lsraw_raw_hwu64_open5\endcsname{3.38}
\expandafter\def\csname nv@x5_lsraw_raw_massive_en_open5\endcsname{3.54}
\expandafter\def\csname nv@x5_lsraw_auroc_open5\endcsname{0.840}
\expandafter\def\csname nv@x5_t3araw_vs_raw_open5\endcsname{5.46}
\expandafter\def\csname nv@x5_t3araw_vs_knn_open5\endcsname{$-$0.43}
\expandafter\def\csname nv@x5_t3araw_knnge_open5\endcsname{12}
\expandafter\def\csname nv@x5_t3araw_below_raw_open5\endcsname{0}
\expandafter\def\csname nv@x5_t3araw_sigbetter_knn_open5\endcsname{5}
\expandafter\def\csname nv@x5_t3araw_sigworse_knn_open5\endcsname{5}
\expandafter\def\csname nv@x5_t3araw_massive_open5\endcsname{2.31}
\expandafter\def\csname nv@x5_t3araw_massive_above_open5\endcsname{5}
\expandafter\def\csname nv@x5_t3araw_raw_banking77_open5\endcsname{3.82}
\expandafter\def\csname nv@x5_t3araw_raw_clinc150_open5\endcsname{6.58}
\expandafter\def\csname nv@x5_t3araw_raw_hwu64_open5\endcsname{9.13}
\expandafter\def\csname nv@x5_t3araw_raw_massive_en_open5\endcsname{2.31}
\expandafter\def\csname nv@x5_t3araw_auroc_open5\endcsname{0.964}
\expandafter\def\csname nv@x5_lame_dedup_vs_raw_open5\endcsname{4.48}
\expandafter\def\csname nv@x5_lame_dedup_share_open5\endcsname{77}
\expandafter\def\csname nv@x5_ls_dedup_vs_raw_open5\endcsname{5.49}
\expandafter\def\csname nv@x5_ls_dedup_share_open5\endcsname{90}
\expandafter\def\csname nv@x5_t3a_dedup_vs_raw_open5\endcsname{7.03}
\expandafter\def\csname nv@x5_t3a_dedup_share_open5\endcsname{89}
\expandafter\def\csname nv@x5_knn_dedup_vs_raw_open5\endcsname{5.31}
\expandafter\def\csname nv@x5_knn_dedup_share_open5\endcsname{90}
\expandafter\def\csname nv@x5_lame_k_sel_data\endcsname{3}
\expandafter\def\csname nv@x5_ls_alpha_sel_data\endcsname{0.50}
\expandafter\def\csname nv@x5_t3a_m_sel_data\endcsname{all}
\expandafter\def\csname nv@abs_t3a_round_open5\endcsname{8}
\expandafter\def\csname nv@x5_knn_auroc_open5\endcsname{0.871}
\expandafter\def\csname nv@x5_cis_auroc_open5\endcsname{0.942}
\expandafter\def\csname nv@x5_npred_held_data\endcsname{3}
\expandafter\def\csname nv@x5_npred_data\endcsname{5}
\expandafter\def\csname nv@screen_ncorr_data\endcsname{10}
\expandafter\def\csname nv@screen_nsettings_data\endcsname{42}
\expandafter\def\csname nv@xe_knn_vs_raw_api3\endcsname{3.54}
\expandafter\def\csname nv@xe_knn_below_raw_api3\endcsname{1}
\expandafter\def\csname nv@xe_knn_gemini_api3\endcsname{1.42}
\expandafter\def\csname nv@xe_knn_openailarge_api3\endcsname{4.30}
\expandafter\def\csname nv@xe_knn_openaismall_api3\endcsname{4.90}
\expandafter\def\csname nv@xe_t3a_vs_raw_api3\endcsname{4.70}
\expandafter\def\csname nv@xe_t3a_below_raw_api3\endcsname{1}
\expandafter\def\csname nv@xe_t3a_gemini_api3\endcsname{1.57}
\expandafter\def\csname nv@xe_t3a_openailarge_api3\endcsname{5.67}
\expandafter\def\csname nv@xe_t3a_openaismall_api3\endcsname{6.85}
\expandafter\def\csname nv@xe_t3a_vs_knn_api3\endcsname{1.16}
\expandafter\def\csname nv@xe_t3a_sigbetter_knn_api3\endcsname{7}
\expandafter\def\csname nv@xe_t3a_sigworse_knn_api3\endcsname{0}
\expandafter\def\csname nv@xe_t3araw_vs_raw_api3\endcsname{3.17}
\expandafter\def\csname nv@xe_t3araw_below_raw_api3\endcsname{1}
\expandafter\def\csname nv@xe_t3araw_gemini_api3\endcsname{0.94}
\expandafter\def\csname nv@xe_t3araw_openailarge_api3\endcsname{4.16}
\expandafter\def\csname nv@xe_t3araw_openaismall_api3\endcsname{4.42}
\expandafter\def\csname nv@xe_t3araw_vs_knn_api3\endcsname{$-$0.36}
\expandafter\def\csname nv@xe_t3araw_sigbetter_knn_api3\endcsname{2}
\expandafter\def\csname nv@xe_t3araw_sigworse_knn_api3\endcsname{1}
\expandafter\def\csname nv@xe_knn_banking77_s0_open5\endcsname{4.6}
\expandafter\def\csname nv@xe_t3a_banking77_s0_open5\endcsname{6.0}
\expandafter\def\csname nv@xe_t3araw_banking77_s0_open5\endcsname{4.9}
\expandafter\def\csname nv@xe_knn_banking77_s05_open5\endcsname{4.3}
\expandafter\def\csname nv@xe_t3a_banking77_s05_open5\endcsname{4.1}
\expandafter\def\csname nv@xe_t3araw_banking77_s05_open5\endcsname{3.4}
\expandafter\def\csname nv@xe_knn_banking77_s1_open5\endcsname{$-$6.2}
\expandafter\def\csname nv@xe_t3a_banking77_s1_open5\endcsname{$-$10.7}
\expandafter\def\csname nv@xe_t3araw_banking77_s1_open5\endcsname{$-$2.9}
\expandafter\def\csname nv@xe_knn_banking77_s15_open5\endcsname{$-$23.2}
\expandafter\def\csname nv@xe_t3a_banking77_s15_open5\endcsname{$-$28.5}
\expandafter\def\csname nv@xe_t3araw_banking77_s15_open5\endcsname{$-$16.6}
\expandafter\def\csname nv@xe_knn_clinc150_s0_open5\endcsname{2.5}
\expandafter\def\csname nv@xe_t3a_clinc150_s0_open5\endcsname{6.2}
\expandafter\def\csname nv@xe_t3araw_clinc150_s0_open5\endcsname{4.8}
\expandafter\def\csname nv@xe_knn_clinc150_s05_open5\endcsname{3.0}
\expandafter\def\csname nv@xe_t3a_clinc150_s05_open5\endcsname{5.1}
\expandafter\def\csname nv@xe_t3araw_clinc150_s05_open5\endcsname{4.1}
\expandafter\def\csname nv@xe_knn_clinc150_s1_open5\endcsname{$-$5.8}
\expandafter\def\csname nv@xe_t3a_clinc150_s1_open5\endcsname{$-$11.6}
\expandafter\def\csname nv@xe_t3araw_clinc150_s1_open5\endcsname{$-$3.9}
\expandafter\def\csname nv@xe_knn_clinc150_s15_open5\endcsname{$-$35.7}
\expandafter\def\csname nv@xe_t3a_clinc150_s15_open5\endcsname{$-$45.5}
\expandafter\def\csname nv@xe_t3araw_clinc150_s15_open5\endcsname{$-$12.1}
\expandafter\def\csname nv@xe_t3a_s0_min_open5\endcsname{6.0}
\expandafter\def\csname nv@xe_t3a_s0_max_open5\endcsname{6.2}
\expandafter\def\csname nv@xe_t3a_s05_min_open5\endcsname{4.1}
\expandafter\def\csname nv@xe_t3a_s05_max_open5\endcsname{5.1}
\expandafter\def\csname nv@xe_t3a_s1_min_open5\endcsname{$-$11.6}
\expandafter\def\csname nv@xe_t3a_s1_max_open5\endcsname{$-$10.7}
\expandafter\def\csname nv@xe_t3a_s15_min_open5\endcsname{$-$45.5}
\expandafter\def\csname nv@xe_t3a_s15_max_open5\endcsname{$-$28.5}
\expandafter\def\csname nv@xe_t3araw_s0_min_open5\endcsname{4.8}
\expandafter\def\csname nv@xe_t3araw_s0_max_open5\endcsname{4.9}
\expandafter\def\csname nv@xe_t3araw_s05_min_open5\endcsname{3.4}
\expandafter\def\csname nv@xe_t3araw_s05_max_open5\endcsname{4.1}
\expandafter\def\csname nv@xe_t3araw_s1_min_open5\endcsname{$-$3.9}
\expandafter\def\csname nv@xe_t3araw_s1_max_open5\endcsname{$-$2.9}
\expandafter\def\csname nv@xe_t3araw_s15_min_open5\endcsname{$-$16.6}
\expandafter\def\csname nv@xe_t3araw_s15_max_open5\endcsname{$-$12.1}
\expandafter\def\csname nv@xe_knn_s0_min_open5\endcsname{2.5}
\expandafter\def\csname nv@xe_knn_s0_max_open5\endcsname{4.6}
\expandafter\def\csname nv@xe_knn_s05_min_open5\endcsname{3.0}
\expandafter\def\csname nv@xe_knn_s05_max_open5\endcsname{4.3}
\expandafter\def\csname nv@xe_knn_s1_min_open5\endcsname{$-$6.2}
\expandafter\def\csname nv@xe_knn_s1_max_open5\endcsname{$-$5.8}
\expandafter\def\csname nv@xe_knn_s15_min_open5\endcsname{$-$35.7}
\expandafter\def\csname nv@xe_knn_s15_max_open5\endcsname{$-$23.2}
\expandafter\def\csname nv@xe_npred_held_data\endcsname{5}
\expandafter\def\csname nv@xe_npred_data\endcsname{5}
\expandafter\def\csname nv@dt_open_npairs_data\endcsname{24}
\expandafter\def\csname nv@dt_open_nmodels_data\endcsname{4}
\expandafter\def\csname nv@dt_open_knn_vs_raw_data\endcsname{3.90}
\expandafter\def\csname nv@dt_open_knn_below_raw_data\endcsname{4}
\expandafter\def\csname nv@dt_open_knnraw_vs_raw_data\endcsname{$-$0.34}
\expandafter\def\csname nv@dt_open_knnraw_below_raw_data\endcsname{10}
\expandafter\def\csname nv@dt_open_knnprior_vs_raw_data\endcsname{5.20}
\expandafter\def\csname nv@dt_open_knnprior_below_raw_data\endcsname{1}
\expandafter\def\csname nv@dt_open_t3a_vs_raw_data\endcsname{2.74}
\expandafter\def\csname nv@dt_open_t3a_below_raw_data\endcsname{4}
\expandafter\def\csname nv@dt_open_t3araw_vs_raw_data\endcsname{0.27}
\expandafter\def\csname nv@dt_open_t3araw_below_raw_data\endcsname{8}
\expandafter\def\csname nv@dt_open_t3aprior_vs_raw_data\endcsname{3.79}
\expandafter\def\csname nv@dt_open_t3aprior_below_raw_data\endcsname{0}
\expandafter\def\csname nv@dt_open_t3a_vs_knn_data\endcsname{$-$1.16}
\expandafter\def\csname nv@dt_open_t3a_sigbetter_data\endcsname{0}
\expandafter\def\csname nv@dt_open_t3a_sigworse_data\endcsname{9}
\expandafter\def\csname nv@dt_open_t3araw_vs_knn_data\endcsname{0.61}
\expandafter\def\csname nv@dt_open_t3araw_sigbetter_data\endcsname{7}
\expandafter\def\csname nv@dt_open_t3araw_sigworse_data\endcsname{0}
\expandafter\def\csname nv@dt_open_t3aprior_vs_knn_data\endcsname{$-$1.42}
\expandafter\def\csname nv@dt_open_t3aprior_sigbetter_data\endcsname{0}
\expandafter\def\csname nv@dt_open_t3aprior_sigworse_data\endcsname{13}
\expandafter\def\csname nv@dt_hosted_npairs_data\endcsname{40}
\expandafter\def\csname nv@dt_hosted_nmodels_data\endcsname{10}
\expandafter\def\csname nv@dt_hosted_knn_vs_raw_data\endcsname{$-$0.33}
\expandafter\def\csname nv@dt_hosted_knn_below_raw_data\endcsname{22}
\expandafter\def\csname nv@dt_hosted_knnraw_vs_raw_data\endcsname{$-$0.61}
\expandafter\def\csname nv@dt_hosted_knnraw_below_raw_data\endcsname{28}
\expandafter\def\csname nv@dt_hosted_knnprior_vs_raw_data\endcsname{0.23}
\expandafter\def\csname nv@dt_hosted_knnprior_below_raw_data\endcsname{15}
\expandafter\def\csname nv@dt_hosted_t3a_vs_raw_data\endcsname{0.08}
\expandafter\def\csname nv@dt_hosted_t3a_below_raw_data\endcsname{15}
\expandafter\def\csname nv@dt_hosted_t3araw_vs_raw_data\endcsname{$-$0.21}
\expandafter\def\csname nv@dt_hosted_t3araw_below_raw_data\endcsname{11}
\expandafter\def\csname nv@dt_hosted_t3aprior_vs_raw_data\endcsname{0.42}
\expandafter\def\csname nv@dt_hosted_t3aprior_below_raw_data\endcsname{8}
\expandafter\def\csname nv@dt_hosted_t3a_vs_knn_data\endcsname{0.41}
\expandafter\def\csname nv@dt_hosted_t3a_sigbetter_data\endcsname{2}
\expandafter\def\csname nv@dt_hosted_t3a_sigworse_data\endcsname{0}
\expandafter\def\csname nv@dt_hosted_t3araw_vs_knn_data\endcsname{0.40}
\expandafter\def\csname nv@dt_hosted_t3araw_sigbetter_data\endcsname{0}
\expandafter\def\csname nv@dt_hosted_t3araw_sigworse_data\endcsname{0}
\expandafter\def\csname nv@dt_hosted_t3aprior_vs_knn_data\endcsname{0.19}
\expandafter\def\csname nv@dt_hosted_t3aprior_sigbetter_data\endcsname{2}
\expandafter\def\csname nv@dt_hosted_t3aprior_sigworse_data\endcsname{0}
\expandafter\def\csname nv@dt_npred_held_data\endcsname{1}
\expandafter\def\csname nv@dt_npred_data\endcsname{4}
\expandafter\def\csname nv@ext_P1_mtop_verdict_data\endcsname{not supported}
\expandafter\def\csname nv@ext_P2_verdict_data\endcsname{supported}
\expandafter\def\csname nv@ext_P3_verdict_data\endcsname{not supported}
\expandafter\def\csname nv@ext_P1_job_verdict_data\endcsname{not supported}
\expandafter\def\csname nv@ext_mtop_kmax_data\endcsname{113}
\expandafter\def\csname nv@ext_mtop_P1_pass_open5\endcsname{1}
\expandafter\def\csname nv@ext_mtop_best_k8_open5\endcsname{1.21}
\expandafter\def\csname nv@ext_mtop_best_k16_open5\endcsname{1.31}
\expandafter\def\csname nv@ext_mtop_best_k32_open5\endcsname{1.22}
\expandafter\def\csname nv@ext_mtop_best_k64_open5\endcsname{1.06}
\expandafter\def\csname nv@ext_mtop_best_k113_open5\endcsname{1.87}
\expandafter\def\csname nv@ext_mtop_raw_acc_open5\endcsname{53.0}
\expandafter\def\csname nv@ext_mtop_gain_centring_open5\endcsname{1.85}
\expandafter\def\csname nv@ext_mtop_acc_centring_open5\endcsname{54.82}
\expandafter\def\csname nv@ext_mtop_below_centring_open5\endcsname{2}
\expandafter\def\csname nv@ext_mtop_above_centring_open5\endcsname{3}
\expandafter\def\csname nv@ext_mtop_sigworse_centring_open5\endcsname{1}
\expandafter\def\csname nv@ext_mtop_sigbetter_centring_open5\endcsname{3}
\expandafter\def\csname nv@ext_mtop_netmin_centring_open5\endcsname{-128}
\expandafter\def\csname nv@ext_mtop_netmax_centring_open5\endcsname{319}
\expandafter\def\csname nv@ext_mtop_gainmin_centring_open5\endcsname{$-$2.92}
\expandafter\def\csname nv@ext_mtop_gainmax_centring_open5\endcsname{7.27}
\expandafter\def\csname nv@ext_mtop_gain_whitening_open5\endcsname{$-$1.42}
\expandafter\def\csname nv@ext_mtop_acc_whitening_open5\endcsname{51.56}
\expandafter\def\csname nv@ext_mtop_below_whitening_open5\endcsname{4}
\expandafter\def\csname nv@ext_mtop_above_whitening_open5\endcsname{1}
\expandafter\def\csname nv@ext_mtop_sigworse_whitening_open5\endcsname{4}
\expandafter\def\csname nv@ext_mtop_sigbetter_whitening_open5\endcsname{1}
\expandafter\def\csname nv@ext_mtop_netmin_whitening_open5\endcsname{-151}
\expandafter\def\csname nv@ext_mtop_netmax_whitening_open5\endcsname{119}
\expandafter\def\csname nv@ext_mtop_gainmin_whitening_open5\endcsname{$-$3.44}
\expandafter\def\csname nv@ext_mtop_gainmax_whitening_open5\endcsname{2.71}
\expandafter\def\csname nv@ext_mtop_gain_option_prior_open5\endcsname{0.21}
\expandafter\def\csname nv@ext_mtop_acc_option_prior_open5\endcsname{53.18}
\expandafter\def\csname nv@ext_mtop_below_option_prior_open5\endcsname{3}
\expandafter\def\csname nv@ext_mtop_above_option_prior_open5\endcsname{2}
\expandafter\def\csname nv@ext_mtop_sigworse_option_prior_open5\endcsname{2}
\expandafter\def\csname nv@ext_mtop_sigbetter_option_prior_open5\endcsname{1}
\expandafter\def\csname nv@ext_mtop_netmin_option_prior_open5\endcsname{-123}
\expandafter\def\csname nv@ext_mtop_netmax_option_prior_open5\endcsname{229}
\expandafter\def\csname nv@ext_mtop_gainmin_option_prior_open5\endcsname{$-$2.80}
\expandafter\def\csname nv@ext_mtop_gainmax_option_prior_open5\endcsname{5.22}
\expandafter\def\csname nv@ext_mtop_gain_csls_open5\endcsname{$-$10.99}
\expandafter\def\csname nv@ext_mtop_acc_csls_open5\endcsname{41.98}
\expandafter\def\csname nv@ext_mtop_below_csls_open5\endcsname{5}
\expandafter\def\csname nv@ext_mtop_above_csls_open5\endcsname{0}
\expandafter\def\csname nv@ext_mtop_sigworse_csls_open5\endcsname{5}
\expandafter\def\csname nv@ext_mtop_sigbetter_csls_open5\endcsname{0}
\expandafter\def\csname nv@ext_mtop_netmin_csls_open5\endcsname{-578}
\expandafter\def\csname nv@ext_mtop_netmax_csls_open5\endcsname{-364}
\expandafter\def\csname nv@ext_mtop_gainmin_csls_open5\endcsname{$-$13.18}
\expandafter\def\csname nv@ext_mtop_gainmax_csls_open5\endcsname{$-$8.30}
\expandafter\def\csname nv@ext_mtop_gain_inverted_softmax_open5\endcsname{$-$5.80}
\expandafter\def\csname nv@ext_mtop_acc_inverted_softmax_open5\endcsname{47.17}
\expandafter\def\csname nv@ext_mtop_below_inverted_softmax_open5\endcsname{4}
\expandafter\def\csname nv@ext_mtop_above_inverted_softmax_open5\endcsname{1}
\expandafter\def\csname nv@ext_mtop_sigworse_inverted_softmax_open5\endcsname{4}
\expandafter\def\csname nv@ext_mtop_sigbetter_inverted_softmax_open5\endcsname{0}
\expandafter\def\csname nv@ext_mtop_netmin_inverted_softmax_open5\endcsname{-377}
\expandafter\def\csname nv@ext_mtop_netmax_inverted_softmax_open5\endcsname{8}
\expandafter\def\csname nv@ext_mtop_gainmin_inverted_softmax_open5\endcsname{$-$8.60}
\expandafter\def\csname nv@ext_mtop_gainmax_inverted_softmax_open5\endcsname{0.18}
\expandafter\def\csname nv@ext_mtop_gain_centring_inverted_softmax_open5\endcsname{$-$5.21}
\expandafter\def\csname nv@ext_mtop_acc_centring_inverted_softmax_open5\endcsname{47.77}
\expandafter\def\csname nv@ext_mtop_below_centring_inverted_softmax_open5\endcsname{4}
\expandafter\def\csname nv@ext_mtop_above_centring_inverted_softmax_open5\endcsname{1}
\expandafter\def\csname nv@ext_mtop_sigworse_centring_inverted_softmax_open5\endcsname{4}
\expandafter\def\csname nv@ext_mtop_sigbetter_centring_inverted_softmax_open5\endcsname{0}
\expandafter\def\csname nv@ext_mtop_netmin_centring_inverted_softmax_open5\endcsname{-390}
\expandafter\def\csname nv@ext_mtop_netmax_centring_inverted_softmax_open5\endcsname{12}
\expandafter\def\csname nv@ext_mtop_gainmin_centring_inverted_softmax_open5\endcsname{$-$8.89}
\expandafter\def\csname nv@ext_mtop_gainmax_centring_inverted_softmax_open5\endcsname{0.27}
\expandafter\def\csname nv@ext_mtop_gain_sinkhorn_open5\endcsname{$-$9.69}
\expandafter\def\csname nv@ext_mtop_acc_sinkhorn_open5\endcsname{43.28}
\expandafter\def\csname nv@ext_mtop_below_sinkhorn_open5\endcsname{5}
\expandafter\def\csname nv@ext_mtop_above_sinkhorn_open5\endcsname{0}
\expandafter\def\csname nv@ext_mtop_sigworse_sinkhorn_open5\endcsname{5}
\expandafter\def\csname nv@ext_mtop_sigbetter_sinkhorn_open5\endcsname{0}
\expandafter\def\csname nv@ext_mtop_netmin_sinkhorn_open5\endcsname{-575}
\expandafter\def\csname nv@ext_mtop_netmax_sinkhorn_open5\endcsname{-194}
\expandafter\def\csname nv@ext_mtop_gainmin_sinkhorn_open5\endcsname{$-$13.11}
\expandafter\def\csname nv@ext_mtop_gainmax_sinkhorn_open5\endcsname{$-$4.42}
\expandafter\def\csname nv@ext_mtop_best_corr_data\endcsname{centring}
\expandafter\def\csname nv@ext_job_kmax_data\endcsname{1554}
\expandafter\def\csname nv@ext_job_P1_pass_open5\endcsname{0}
\expandafter\def\csname nv@ext_job_best_k8_open5\endcsname{0.38}
\expandafter\def\csname nv@ext_job_best_k32_open5\endcsname{0.67}
\expandafter\def\csname nv@ext_job_best_k128_open5\endcsname{$-$0.09}
\expandafter\def\csname nv@ext_job_best_k512_open5\endcsname{0.62}
\expandafter\def\csname nv@ext_job_best_k1554_open5\endcsname{1.12}
\expandafter\def\csname nv@ext_job_raw_acc_open5\endcsname{25.1}
\expandafter\def\csname nv@ext_job_gain_centring_open5\endcsname{1.12}
\expandafter\def\csname nv@ext_job_acc_centring_open5\endcsname{26.23}
\expandafter\def\csname nv@ext_job_below_centring_open5\endcsname{0}
\expandafter\def\csname nv@ext_job_above_centring_open5\endcsname{5}
\expandafter\def\csname nv@ext_job_sigworse_centring_open5\endcsname{0}
\expandafter\def\csname nv@ext_job_sigbetter_centring_open5\endcsname{5}
\expandafter\def\csname nv@ext_job_netmin_centring_open5\endcsname{103}
\expandafter\def\csname nv@ext_job_netmax_centring_open5\endcsname{340}
\expandafter\def\csname nv@ext_job_gainmin_centring_open5\endcsname{0.67}
\expandafter\def\csname nv@ext_job_gainmax_centring_open5\endcsname{2.20}
\expandafter\def\csname nv@ext_job_gain_whitening_open5\endcsname{0.36}
\expandafter\def\csname nv@ext_job_acc_whitening_open5\endcsname{25.46}
\expandafter\def\csname nv@ext_job_below_whitening_open5\endcsname{1}
\expandafter\def\csname nv@ext_job_above_whitening_open5\endcsname{4}
\expandafter\def\csname nv@ext_job_sigworse_whitening_open5\endcsname{1}
\expandafter\def\csname nv@ext_job_sigbetter_whitening_open5\endcsname{2}
\expandafter\def\csname nv@ext_job_netmin_whitening_open5\endcsname{-68}
\expandafter\def\csname nv@ext_job_netmax_whitening_open5\endcsname{245}
\expandafter\def\csname nv@ext_job_gainmin_whitening_open5\endcsname{$-$0.44}
\expandafter\def\csname nv@ext_job_gainmax_whitening_open5\endcsname{1.58}
\expandafter\def\csname nv@ext_job_gain_option_prior_open5\endcsname{0.09}
\expandafter\def\csname nv@ext_job_acc_option_prior_open5\endcsname{25.19}
\expandafter\def\csname nv@ext_job_below_option_prior_open5\endcsname{4}
\expandafter\def\csname nv@ext_job_above_option_prior_open5\endcsname{1}
\expandafter\def\csname nv@ext_job_sigworse_option_prior_open5\endcsname{1}
\expandafter\def\csname nv@ext_job_sigbetter_option_prior_open5\endcsname{1}
\expandafter\def\csname nv@ext_job_netmin_option_prior_open5\endcsname{-123}
\expandafter\def\csname nv@ext_job_netmax_option_prior_open5\endcsname{259}
\expandafter\def\csname nv@ext_job_gainmin_option_prior_open5\endcsname{$-$0.80}
\expandafter\def\csname nv@ext_job_gainmax_option_prior_open5\endcsname{1.67}
\expandafter\def\csname nv@ext_job_gain_csls_open5\endcsname{$-$3.31}
\expandafter\def\csname nv@ext_job_acc_csls_open5\endcsname{21.79}
\expandafter\def\csname nv@ext_job_below_csls_open5\endcsname{5}
\expandafter\def\csname nv@ext_job_above_csls_open5\endcsname{0}
\expandafter\def\csname nv@ext_job_sigworse_csls_open5\endcsname{5}
\expandafter\def\csname nv@ext_job_sigbetter_csls_open5\endcsname{0}
\expandafter\def\csname nv@ext_job_netmin_csls_open5\endcsname{-555}
\expandafter\def\csname nv@ext_job_netmax_csls_open5\endcsname{-467}
\expandafter\def\csname nv@ext_job_gainmin_csls_open5\endcsname{$-$3.59}
\expandafter\def\csname nv@ext_job_gainmax_csls_open5\endcsname{$-$3.02}
\expandafter\def\csname nv@ext_job_gain_inverted_softmax_open5\endcsname{$-$1.85}
\expandafter\def\csname nv@ext_job_acc_inverted_softmax_open5\endcsname{23.25}
\expandafter\def\csname nv@ext_job_below_inverted_softmax_open5\endcsname{5}
\expandafter\def\csname nv@ext_job_above_inverted_softmax_open5\endcsname{0}
\expandafter\def\csname nv@ext_job_sigworse_inverted_softmax_open5\endcsname{5}
\expandafter\def\csname nv@ext_job_sigbetter_inverted_softmax_open5\endcsname{0}
\expandafter\def\csname nv@ext_job_netmin_inverted_softmax_open5\endcsname{-346}
\expandafter\def\csname nv@ext_job_netmax_inverted_softmax_open5\endcsname{-176}
\expandafter\def\csname nv@ext_job_gainmin_inverted_softmax_open5\endcsname{$-$2.24}
\expandafter\def\csname nv@ext_job_gainmax_inverted_softmax_open5\endcsname{$-$1.14}
\expandafter\def\csname nv@ext_job_gain_centring_inverted_softmax_open5\endcsname{$-$1.05}
\expandafter\def\csname nv@ext_job_acc_centring_inverted_softmax_open5\endcsname{24.05}
\expandafter\def\csname nv@ext_job_below_centring_inverted_softmax_open5\endcsname{5}
\expandafter\def\csname nv@ext_job_above_centring_inverted_softmax_open5\endcsname{0}
\expandafter\def\csname nv@ext_job_sigworse_centring_inverted_softmax_open5\endcsname{5}
\expandafter\def\csname nv@ext_job_sigbetter_centring_inverted_softmax_open5\endcsname{0}
\expandafter\def\csname nv@ext_job_netmin_centring_inverted_softmax_open5\endcsname{-243}
\expandafter\def\csname nv@ext_job_netmax_centring_inverted_softmax_open5\endcsname{-86}
\expandafter\def\csname nv@ext_job_gainmin_centring_inverted_softmax_open5\endcsname{$-$1.57}
\expandafter\def\csname nv@ext_job_gainmax_centring_inverted_softmax_open5\endcsname{$-$0.56}
\expandafter\def\csname nv@ext_job_gain_sinkhorn_open5\endcsname{$-$4.16}
\expandafter\def\csname nv@ext_job_acc_sinkhorn_open5\endcsname{20.94}
\expandafter\def\csname nv@ext_job_below_sinkhorn_open5\endcsname{5}
\expandafter\def\csname nv@ext_job_above_sinkhorn_open5\endcsname{0}
\expandafter\def\csname nv@ext_job_sigworse_sinkhorn_open5\endcsname{5}
\expandafter\def\csname nv@ext_job_sigbetter_sinkhorn_open5\endcsname{0}
\expandafter\def\csname nv@ext_job_netmin_sinkhorn_open5\endcsname{-717}
\expandafter\def\csname nv@ext_job_netmax_sinkhorn_open5\endcsname{-557}
\expandafter\def\csname nv@ext_job_gainmin_sinkhorn_open5\endcsname{$-$4.64}
\expandafter\def\csname nv@ext_job_gainmax_sinkhorn_open5\endcsname{$-$3.60}
\expandafter\def\csname nv@ext_job_best_corr_data\endcsname{centring}
\expandafter\def\csname nv@ext_jobbal_kmax_data\endcsname{1554}
\expandafter\def\csname nv@ext_jobbal_P1_pass_open5\endcsname{0}
\expandafter\def\csname nv@ext_jobbal_best_k8_open5\endcsname{1.72}
\expandafter\def\csname nv@ext_jobbal_best_k32_open5\endcsname{2.05}
\expandafter\def\csname nv@ext_jobbal_best_k128_open5\endcsname{1.81}
\expandafter\def\csname nv@ext_jobbal_best_k512_open5\endcsname{1.33}
\expandafter\def\csname nv@ext_jobbal_best_k1554_open5\endcsname{1.30}
\expandafter\def\csname nv@ext_jobbal_raw_acc_open5\endcsname{26.7}
\expandafter\def\csname nv@ext_jobbal_gain_centring_open5\endcsname{1.10}
\expandafter\def\csname nv@ext_jobbal_acc_centring_open5\endcsname{27.83}
\expandafter\def\csname nv@ext_jobbal_below_centring_open5\endcsname{0}
\expandafter\def\csname nv@ext_jobbal_above_centring_open5\endcsname{5}
\expandafter\def\csname nv@ext_jobbal_sigworse_centring_open5\endcsname{0}
\expandafter\def\csname nv@ext_jobbal_sigbetter_centring_open5\endcsname{2}
\expandafter\def\csname nv@ext_jobbal_netmin_centring_open5\endcsname{18}
\expandafter\def\csname nv@ext_jobbal_netmax_centring_open5\endcsname{49}
\expandafter\def\csname nv@ext_jobbal_gainmin_centring_open5\endcsname{0.60}
\expandafter\def\csname nv@ext_jobbal_gainmax_centring_open5\endcsname{1.64}
\expandafter\def\csname nv@ext_jobbal_gain_whitening_open5\endcsname{1.25}
\expandafter\def\csname nv@ext_jobbal_acc_whitening_open5\endcsname{27.99}
\expandafter\def\csname nv@ext_jobbal_below_whitening_open5\endcsname{0}
\expandafter\def\csname nv@ext_jobbal_above_whitening_open5\endcsname{5}
\expandafter\def\csname nv@ext_jobbal_sigworse_whitening_open5\endcsname{0}
\expandafter\def\csname nv@ext_jobbal_sigbetter_whitening_open5\endcsname{3}
\expandafter\def\csname nv@ext_jobbal_netmin_whitening_open5\endcsname{23}
\expandafter\def\csname nv@ext_jobbal_netmax_whitening_open5\endcsname{62}
\expandafter\def\csname nv@ext_jobbal_gainmin_whitening_open5\endcsname{0.77}
\expandafter\def\csname nv@ext_jobbal_gainmax_whitening_open5\endcsname{2.07}
\expandafter\def\csname nv@ext_jobbal_gain_option_prior_open5\endcsname{0.61}
\expandafter\def\csname nv@ext_jobbal_acc_option_prior_open5\endcsname{27.35}
\expandafter\def\csname nv@ext_jobbal_below_option_prior_open5\endcsname{2}
\expandafter\def\csname nv@ext_jobbal_above_option_prior_open5\endcsname{3}
\expandafter\def\csname nv@ext_jobbal_sigworse_option_prior_open5\endcsname{0}
\expandafter\def\csname nv@ext_jobbal_sigbetter_option_prior_open5\endcsname{1}
\expandafter\def\csname nv@ext_jobbal_netmin_option_prior_open5\endcsname{-3}
\expandafter\def\csname nv@ext_jobbal_netmax_option_prior_open5\endcsname{49}
\expandafter\def\csname nv@ext_jobbal_gainmin_option_prior_open5\endcsname{$-$0.10}
\expandafter\def\csname nv@ext_jobbal_gainmax_option_prior_open5\endcsname{1.64}
\expandafter\def\csname nv@ext_jobbal_gain_csls_open5\endcsname{0.36}
\expandafter\def\csname nv@ext_jobbal_acc_csls_open5\endcsname{27.10}
\expandafter\def\csname nv@ext_jobbal_below_csls_open5\endcsname{2}
\expandafter\def\csname nv@ext_jobbal_above_csls_open5\endcsname{3}
\expandafter\def\csname nv@ext_jobbal_sigworse_csls_open5\endcsname{0}
\expandafter\def\csname nv@ext_jobbal_sigbetter_csls_open5\endcsname{1}
\expandafter\def\csname nv@ext_jobbal_netmin_csls_open5\endcsname{-3}
\expandafter\def\csname nv@ext_jobbal_netmax_csls_open5\endcsname{26}
\expandafter\def\csname nv@ext_jobbal_gainmin_csls_open5\endcsname{$-$0.10}
\expandafter\def\csname nv@ext_jobbal_gainmax_csls_open5\endcsname{0.87}
\expandafter\def\csname nv@ext_jobbal_gain_inverted_softmax_open5\endcsname{0.66}
\expandafter\def\csname nv@ext_jobbal_acc_inverted_softmax_open5\endcsname{27.40}
\expandafter\def\csname nv@ext_jobbal_below_inverted_softmax_open5\endcsname{0}
\expandafter\def\csname nv@ext_jobbal_above_inverted_softmax_open5\endcsname{5}
\expandafter\def\csname nv@ext_jobbal_sigworse_inverted_softmax_open5\endcsname{0}
\expandafter\def\csname nv@ext_jobbal_sigbetter_inverted_softmax_open5\endcsname{1}
\expandafter\def\csname nv@ext_jobbal_netmin_inverted_softmax_open5\endcsname{2}
\expandafter\def\csname nv@ext_jobbal_netmax_inverted_softmax_open5\endcsname{50}
\expandafter\def\csname nv@ext_jobbal_gainmin_inverted_softmax_open5\endcsname{0.07}
\expandafter\def\csname nv@ext_jobbal_gainmax_inverted_softmax_open5\endcsname{1.67}
\expandafter\def\csname nv@ext_jobbal_gain_centring_inverted_softmax_open5\endcsname{1.12}
\expandafter\def\csname nv@ext_jobbal_acc_centring_inverted_softmax_open5\endcsname{27.85}
\expandafter\def\csname nv@ext_jobbal_below_centring_inverted_softmax_open5\endcsname{0}
\expandafter\def\csname nv@ext_jobbal_above_centring_inverted_softmax_open5\endcsname{5}
\expandafter\def\csname nv@ext_jobbal_sigworse_centring_inverted_softmax_open5\endcsname{0}
\expandafter\def\csname nv@ext_jobbal_sigbetter_centring_inverted_softmax_open5\endcsname{2}
\expandafter\def\csname nv@ext_jobbal_netmin_centring_inverted_softmax_open5\endcsname{22}
\expandafter\def\csname nv@ext_jobbal_netmax_centring_inverted_softmax_open5\endcsname{54}
\expandafter\def\csname nv@ext_jobbal_gainmin_centring_inverted_softmax_open5\endcsname{0.74}
\expandafter\def\csname nv@ext_jobbal_gainmax_centring_inverted_softmax_open5\endcsname{1.80}
\expandafter\def\csname nv@ext_jobbal_gain_sinkhorn_open5\endcsname{1.04}
\expandafter\def\csname nv@ext_jobbal_acc_sinkhorn_open5\endcsname{27.78}
\expandafter\def\csname nv@ext_jobbal_below_sinkhorn_open5\endcsname{0}
\expandafter\def\csname nv@ext_jobbal_above_sinkhorn_open5\endcsname{5}
\expandafter\def\csname nv@ext_jobbal_sigworse_sinkhorn_open5\endcsname{0}
\expandafter\def\csname nv@ext_jobbal_sigbetter_sinkhorn_open5\endcsname{2}
\expandafter\def\csname nv@ext_jobbal_netmin_sinkhorn_open5\endcsname{10}
\expandafter\def\csname nv@ext_jobbal_netmax_sinkhorn_open5\endcsname{57}
\expandafter\def\csname nv@ext_jobbal_gainmin_sinkhorn_open5\endcsname{0.33}
\expandafter\def\csname nv@ext_jobbal_gainmax_sinkhorn_open5\endcsname{1.90}
\expandafter\def\csname nv@ext_jobbal_best_corr_data\endcsname{whitening}
\expandafter\def\csname nv@ext_paired_inverted_softmax_min_open5\endcsname{2.01}
\expandafter\def\csname nv@ext_paired_inverted_softmax_max_open5\endcsname{3.01}
\expandafter\def\csname nv@ext_paired_centring_inverted_softmax_min_open5\endcsname{1.57}
\expandafter\def\csname nv@ext_paired_centring_inverted_softmax_max_open5\endcsname{2.91}
\expandafter\def\csname nv@ext_paired_sinkhorn_min_open5\endcsname{4.60}
\expandafter\def\csname nv@ext_paired_sinkhorn_max_open5\endcsname{6.07}
\expandafter\def\csname nv@ext_job_test_cv_data\endcsname{3.35}
\expandafter\def\csname nv@ext_job_test_max_data\endcsname{65}
\expandafter\def\csname nv@ext_mtop_centring_bgesmall_gain_open5\endcsname{$-$2.92}
\expandafter\def\csname nv@ext_mtop_centring_bgesmall_net_open5\endcsname{-128}
\expandafter\def\csname nv@ext_mtop_centring_modernbert_gain_open5\endcsname{$-$0.52}
\expandafter\def\csname nv@ext_mtop_test_cv_data\endcsname{2.19}
\expandafter\def\csname nv@ext_massive_test_cv_design_data\endcsname{0.95}
\expandafter\def\csname nv@ext_mtop_test_max_data\endcsname{12.2}
\expandafter\def\csname nv@imb_clinc150_data\endcsname{1.00}
\expandafter\def\csname nv@imbcv_clinc150_data\endcsname{0.00}
\expandafter\def\csname nv@imbword_clinc150_data\endcsname{even}
\expandafter\def\csname nv@imb_banking77_data\endcsname{1.44}
\expandafter\def\csname nv@imbcv_banking77_data\endcsname{0.00}
\expandafter\def\csname nv@imbword_banking77_data\endcsname{near-even}
\expandafter\def\csname nv@imb_hwu64_data\endcsname{1.14}
\expandafter\def\csname nv@imbcv_hwu64_data\endcsname{0.24}
\expandafter\def\csname nv@imbword_hwu64_data\endcsname{even}
\expandafter\def\csname nv@imb_massive_en_data\endcsname{4.22}
\expandafter\def\csname nv@imbcv_massive_en_data\endcsname{0.93}
\expandafter\def\csname nv@imbword_massive_en_data\endcsname{skewed}
\expandafter\def\csname nv@an9_even_centring_open5\endcsname{1.95}
\expandafter\def\csname nv@an9_natural_centring_open5\endcsname{2.03}
\expandafter\def\csname nv@an9_even_whitening_open5\endcsname{0.75}
\expandafter\def\csname nv@an9_natural_whitening_open5\endcsname{$-$0.30}
\expandafter\def\csname nv@an9_even_option_prior_open5\endcsname{0.77}
\expandafter\def\csname nv@an9_natural_option_prior_open5\endcsname{0.32}
\expandafter\def\csname nv@an9_even_csls_open5\endcsname{$-$1.91}
\expandafter\def\csname nv@an9_natural_csls_open5\endcsname{$-$4.47}
\expandafter\def\csname nv@an9_even_inverted_softmax_open5\endcsname{0.54}
\expandafter\def\csname nv@an9_natural_inverted_softmax_open5\endcsname{$-$2.17}
\expandafter\def\csname nv@an9_even_centring_inverted_softmax_open5\endcsname{1.99}
\expandafter\def\csname nv@an9_natural_centring_inverted_softmax_open5\endcsname{$-$1.02}
\expandafter\def\csname nv@an9_even_sinkhorn_open5\endcsname{1.06}
\expandafter\def\csname nv@an9_natural_sinkhorn_open5\endcsname{$-$2.31}
\expandafter\def\csname nv@dapi_n_routes_clinc_data\endcsname{13}
\expandafter\def\csname nv@dapi_n_models_other_data\endcsname{10}
\expandafter\def\csname nv@dapi_n_dev_data\endcsname{600}
\expandafter\def\csname nv@dapi_n_bank_data\endcsname{300}
\expandafter\def\csname nv@dapi_closed_clinc_raw_min_data\endcsname{91.3}
\expandafter\def\csname nv@dapi_closed_clinc_raw_max_data\endcsname{99.2}
\expandafter\def\csname nv@dapi_closed_other_raw_min_data\endcsname{75.7}
\expandafter\def\csname nv@dapi_closed_other_raw_max_data\endcsname{97.8}
\expandafter\def\csname nv@dapi_small_clinc_raw_min_data\endcsname{65.7}
\expandafter\def\csname nv@dapi_small_clinc_raw_max_data\endcsname{82.3}
\expandafter\def\csname nv@dapi_holm_cells_data\endcsname{9}
\expandafter\def\csname nv@dapi_holm_cells_small_data\endcsname{7}
\expandafter\def\csname nv@dapi_holm_cells_closed_data\endcsname{2}
\expandafter\def\csname nv@dapi_holm_closed_gain_max_data\endcsname{2.7}
\expandafter\def\csname nv@dapi_holm_small_gain_max_data\endcsname{8.5}
\expandafter\def\csname nv@dapi_pairs_data\endcsname{42}
\expandafter\def\csname nv@dapi_sink_hurt_data\endcsname{36}
\expandafter\def\csname nv@dapi_sink_help_data\endcsname{1}
\expandafter\def\csname nv@dapi_sink_rho_acc_data\endcsname{$-$0.07}
\expandafter\def\csname nv@dapi_csls_hurt_data\endcsname{8}
\expandafter\def\csname nv@dapi_csls_help_data\endcsname{6}
\expandafter\def\csname nv@dapi_csls_rho_acc_data\endcsname{$-$0.09}
\expandafter\def\csname nv@dapi_is_hurt_data\endcsname{18}
\expandafter\def\csname nv@dapi_is_help_data\endcsname{3}
\expandafter\def\csname nv@dapi_is_rho_acc_data\endcsname{$-$0.38}
\expandafter\def\csname nv@dapi_rawprior_massive_data\endcsname{$-$0.2}
\expandafter\def\csname nv@dapi_massive_models_data\endcsname{10}
\expandafter\def\csname nv@dapi_massive_raw_data\endcsname{85.3}
\expandafter\def\csname nv@dapi_massive_sink_data\endcsname{72.1}
\expandafter\def\csname nv@dapi_massive_sinkprior_data\endcsname{83.2}
\expandafter\def\csname nv@dapi_massive_is_data\endcsname{81.9}
\expandafter\def\csname nv@dapi_massive_isprior_data\endcsname{85.9}
\expandafter\def\csname nv@dapi_sinkprior_wins_data\endcsname{9}
\expandafter\def\csname nv@dapi_isprior_wins_data\endcsname{10}
\expandafter\def\csname nv@dapi_bal_prior_change_max_data\endcsname{0.7}
\expandafter\def\csname nv@dapi_unsat_n_data\endcsname{6}
\expandafter\def\csname nv@dapi_unsat_raw_min_data\endcsname{51.9}
\expandafter\def\csname nv@dapi_unsat_raw_max_data\endcsname{85.0}
\expandafter\def\csname nv@dapi_unsat_K_ledgar_data\endcsname{100}
\expandafter\def\csname nv@dapi_unsat_K_massive_sw_data\endcsname{60}
\expandafter\def\csname nv@dapi_unsat_K_massive_am_data\endcsname{60}
\expandafter\def\csname nv@dapi_unsat_K_mtop_en_data\endcsname{113}
\expandafter\def\csname nv@dapi_unsat_K_wos_data\endcsname{142}
\expandafter\def\csname nv@dapi_unsat_K_empathetic_data\endcsname{32}
\expandafter\def\csname nv@dapi_unsat_pick_ed_max_data\endcsname{2.1}
\expandafter\def\csname nv@dapi_unsat_pick_wos_min_data\endcsname{7}
\expandafter\def\csname nv@dapi_unsat_pick_wos_max_data\endcsname{10}
\expandafter\def\csname nv@dapi_unsat_pick_ledgar_max_data\endcsname{5}
\expandafter\def\csname nv@dapi_unsat_n_skew_data\endcsname{5}
\expandafter\def\csname nv@dapi_unsat_prior_ed_data\endcsname{2.7}
\expandafter\def\csname nv@dapi_unsat_prior_skew_min_data\endcsname{132}
\expandafter\def\csname nv@dapi_unsat_sink_skew_min_data\endcsname{$-$46.5}
\expandafter\def\csname nv@dapi_unsat_sink_skew_max_data\endcsname{$-$2.0}
\expandafter\def\csname nv@dapi_unsat_sinkprior_skew_min_data\endcsname{$-$12.8}
\expandafter\def\csname nv@dapi_unsat_sinkprior_skew_max_data\endcsname{4.4}
\expandafter\def\csname nv@dapi_unsat_isprior_skew_min_data\endcsname{$-$0.5}
\expandafter\def\csname nv@dapi_unsat_isprior_skew_max_data\endcsname{6.8}
\expandafter\def\csname nv@dapi_jev_csls_min_data\endcsname{$-$19.3}
\expandafter\def\csname nv@dapi_jev_csls_max_data\endcsname{$-$14.5}
\expandafter\def\csname nv@dapi_hard_cells_data\endcsname{168}
\expandafter\def\csname nv@dapi_hard_help_data\endcsname{1}
\expandafter\def\csname nv@dapi_hard_help_gain_data\endcsname{1.5}
\expandafter\def\csname nv@dapi_R1_diff_data\endcsname{2.8}
\expandafter\def\csname nv@dapi_R1_lo_data\endcsname{1.4}
\expandafter\def\csname nv@dapi_R1_hi_data\endcsname{4.1}
\expandafter\def\csname nv@dapi_R1_n_data\endcsname{1798}
\expandafter\def\csname nv@dapi_R1_jev_data\endcsname{4.3}
\expandafter\def\csname nv@dapi_R1_openai_data\endcsname{0.3}
\expandafter\def\csname nv@dapi_R1_gemini_data\endcsname{3.7}
\expandafter\def\csname nv@dapi_R1_pexp_data\endcsname{-4}
\expandafter\def\csname nv@dapi_R1_verdict_data\endcsname{supported}
\expandafter\def\csname nv@dapi_R2_diff_data\endcsname{2.5}
\expandafter\def\csname nv@dapi_R2_lo_data\endcsname{0.8}
\expandafter\def\csname nv@dapi_R2_hi_data\endcsname{4.0}
\expandafter\def\csname nv@dapi_R2_n_data\endcsname{1798}
\expandafter\def\csname nv@dapi_R2_jev_data\endcsname{2.8}
\expandafter\def\csname nv@dapi_R2_openai_data\endcsname{1.2}
\expandafter\def\csname nv@dapi_R2_gemini_data\endcsname{3.5}
\expandafter\def\csname nv@dapi_R2_pexp_data\endcsname{-2}
\expandafter\def\csname nv@dapi_R2_verdict_data\endcsname{supported}
\expandafter\def\csname nv@dapi_R3_diff_data\endcsname{0.6}
\expandafter\def\csname nv@dapi_R3_lo_data\endcsname{$-$0.3}
\expandafter\def\csname nv@dapi_R3_hi_data\endcsname{1.6}
\expandafter\def\csname nv@dapi_R3_n_data\endcsname{1798}
\expandafter\def\csname nv@dapi_R3_jev_data\endcsname{1.2}
\expandafter\def\csname nv@dapi_R3_openai_data\endcsname{0.7}
\expandafter\def\csname nv@dapi_R3_gemini_data\endcsname{0.0}
\expandafter\def\csname nv@dapi_R3_pholm_data\endcsname{0.24}
\expandafter\def\csname nv@dapi_R3_pexp_data\endcsname{0}
\expandafter\def\csname nv@dapi_R3_verdict_data\endcsname{not supported}
\expandafter\def\csname nv@dapi_R4_diff_data\endcsname{4.2}
\expandafter\def\csname nv@dapi_R4_lo_data\endcsname{2.7}
\expandafter\def\csname nv@dapi_R4_hi_data\endcsname{5.7}
\expandafter\def\csname nv@dapi_R4_n_data\endcsname{1792}
\expandafter\def\csname nv@dapi_R4_jev_data\endcsname{5.0}
\expandafter\def\csname nv@dapi_R4_openai_data\endcsname{4.6}
\expandafter\def\csname nv@dapi_R4_gemini_data\endcsname{3.2}
\expandafter\def\csname nv@dapi_R4_pexp_data\endcsname{-6}
\expandafter\def\csname nv@dapi_R4_verdict_data\endcsname{supported}
\expandafter\def\csname nv@dapi_R5_diff_data\endcsname{0.4}
\expandafter\def\csname nv@dapi_R5_lo_data\endcsname{$-$0.6}
\expandafter\def\csname nv@dapi_R5_hi_data\endcsname{1.3}
\expandafter\def\csname nv@dapi_R5_n_data\endcsname{1792}
\expandafter\def\csname nv@dapi_R5_jev_data\endcsname{$-$2.2}
\expandafter\def\csname nv@dapi_R5_openai_data\endcsname{2.2}
\expandafter\def\csname nv@dapi_R5_gemini_data\endcsname{1.2}
\expandafter\def\csname nv@dapi_R5_verdict_data\endcsname{supported}
\expandafter\def\csname nv@dapi_R3_explor_data\endcsname{2.3}
\expandafter\def\csname nv@dapi_wos_test_npairs_data\endcsname{2996}
\expandafter\def\csname nv@dapi_wos_test_nq_data\endcsname{1000}
\expandafter\def\csname nv@dapi_wos_test_refused_data\endcsname{4}
\expandafter\def\csname nv@dapi_wos_test_raw_jev_data\endcsname{58.8}
\expandafter\def\csname nv@dapi_wos_test_raw_openai_data\endcsname{56.7}
\expandafter\def\csname nv@dapi_wos_test_raw_gemini_data\endcsname{63.4}
\expandafter\def\csname nv@dapi_wos_C1_diff_data\endcsname{2.20}
\expandafter\def\csname nv@dapi_wos_C1_lo_data\endcsname{1.20}
\expandafter\def\csname nv@dapi_wos_C1_hi_data\endcsname{3.14}
\expandafter\def\csname nv@dapi_wos_C1_jev_diff_data\endcsname{3.1}
\expandafter\def\csname nv@dapi_wos_C1_jev_lo_data\endcsname{1.0}
\expandafter\def\csname nv@dapi_wos_C1_jev_hi_data\endcsname{5.0}
\expandafter\def\csname nv@dapi_wos_C1_openai_diff_data\endcsname{0.4}
\expandafter\def\csname nv@dapi_wos_C1_openai_lo_data\endcsname{$-$0.6}
\expandafter\def\csname nv@dapi_wos_C1_openai_hi_data\endcsname{1.3}
\expandafter\def\csname nv@dapi_wos_C1_gemini_diff_data\endcsname{3.1}
\expandafter\def\csname nv@dapi_wos_C1_gemini_lo_data\endcsname{1.5}
\expandafter\def\csname nv@dapi_wos_C1_gemini_hi_data\endcsname{4.7}
\expandafter\def\csname nv@dapi_wos_C1_aonly_data\endcsname{70}
\expandafter\def\csname nv@dapi_wos_C1_bonly_data\endcsname{136}
\expandafter\def\csname nv@dapi_wos_C1_pexp_data\endcsname{-5}
\expandafter\def\csname nv@dapi_wos_C1_verdict_data\endcsname{supported}
\expandafter\def\csname nv@dapi_wos_C1_vs_dev_data\endcsname{79}
\expandafter\def\csname nv@dapi_wos_C2_diff_data\endcsname{2.30}
\expandafter\def\csname nv@dapi_wos_C2_lo_data\endcsname{1.10}
\expandafter\def\csname nv@dapi_wos_C2_hi_data\endcsname{3.47}
\expandafter\def\csname nv@dapi_wos_C2_jev_diff_data\endcsname{1.8}
\expandafter\def\csname nv@dapi_wos_C2_jev_lo_data\endcsname{$-$1.2}
\expandafter\def\csname nv@dapi_wos_C2_jev_hi_data\endcsname{4.7}
\expandafter\def\csname nv@dapi_wos_C2_openai_diff_data\endcsname{1.2}
\expandafter\def\csname nv@dapi_wos_C2_openai_lo_data\endcsname{0.2}
\expandafter\def\csname nv@dapi_wos_C2_openai_hi_data\endcsname{2.3}
\expandafter\def\csname nv@dapi_wos_C2_gemini_diff_data\endcsname{3.9}
\expandafter\def\csname nv@dapi_wos_C2_gemini_lo_data\endcsname{2.2}
\expandafter\def\csname nv@dapi_wos_C2_gemini_hi_data\endcsname{5.8}
\expandafter\def\csname nv@dapi_wos_C2_aonly_data\endcsname{147}
\expandafter\def\csname nv@dapi_wos_C2_bonly_data\endcsname{216}
\expandafter\def\csname nv@dapi_wos_C2_pexp_data\endcsname{-3}
\expandafter\def\csname nv@dapi_wos_C2_verdict_data\endcsname{supported}
\expandafter\def\csname nv@dapi_wos_C2_vs_dev_data\endcsname{92}
\expandafter\def\csname nv@dapi_wos_C1_clu_lo_data\endcsname{1.07}
\expandafter\def\csname nv@dapi_wos_C1_clu_hi_data\endcsname{3.27}
\expandafter\def\csname nv@dapi_wos_C2_clu_lo_data\endcsname{0.87}
\expandafter\def\csname nv@dapi_wos_C2_clu_hi_data\endcsname{3.74}
\expandafter\def\csname nv@dapi_wos_G1_clu_lo_data\endcsname{2.60}
\expandafter\def\csname nv@dapi_wos_G1_clu_hi_data\endcsname{4.42}
\expandafter\def\csname nv@dapi_wos_G2_clu_lo_data\endcsname{2.40}
\expandafter\def\csname nv@dapi_wos_G2_clu_hi_data\endcsname{4.25}
\expandafter\def\csname nv@dapi_wos_g_nmodels_data\endcsname{4}
\expandafter\def\csname nv@dapi_wos_g_nq_data\endcsname{1200}
\expandafter\def\csname nv@dapi_wos_g_npairs_data\endcsname{4800}
\expandafter\def\csname nv@dapi_wos_G1_diff_data\endcsname{3.52}
\expandafter\def\csname nv@dapi_wos_G1_lo_data\endcsname{2.79}
\expandafter\def\csname nv@dapi_wos_G1_hi_data\endcsname{4.23}
\expandafter\def\csname nv@dapi_wos_G1_pexp_data\endcsname{-20}
\expandafter\def\csname nv@dapi_wos_G1_verdict_data\endcsname{supported}
\expandafter\def\csname nv@dapi_wos_G1_min_data\endcsname{2.7}
\expandafter\def\csname nv@dapi_wos_G1_max_data\endcsname{4.6}
\expandafter\def\csname nv@dapi_wos_G2_diff_data\endcsname{3.25}
\expandafter\def\csname nv@dapi_wos_G2_lo_data\endcsname{2.58}
\expandafter\def\csname nv@dapi_wos_G2_hi_data\endcsname{3.98}
\expandafter\def\csname nv@dapi_wos_G2_pexp_data\endcsname{-17}
\expandafter\def\csname nv@dapi_wos_G2_verdict_data\endcsname{supported}
\expandafter\def\csname nv@dapi_wos_G2_min_data\endcsname{1.2}
\expandafter\def\csname nv@dapi_wos_G2_max_data\endcsname{4.3}
\expandafter\def\csname nv@dapi_wos_g_raw_min_data\endcsname{55.8}
\expandafter\def\csname nv@dapi_wos_g_raw_max_data\endcsname{64.4}
\expandafter\def\csname nv@dapi_wos_7_nmodels_data\endcsname{7}
\expandafter\def\csname nv@dapi_wos_7_ci_pos_data\endcsname{12}
\expandafter\def\csname nv@dapi_wos_7_cells_data\endcsname{14}
\expandafter\def\csname nv@dapi_wos_7_rho_C1_data\endcsname{$-$0.43}
\expandafter\def\csname nv@dapi_wos_7_rho_C2_data\endcsname{$-$0.16}
\expandafter\def\csname nv@dapi_wos_clef_raw_data\endcsname{55.8}
\expandafter\def\csname nv@dapi_wos_clef_pick_data\endcsname{15.0}
\expandafter\def\csname nv@dapi_wos_7_pick_max_data\endcsname{15.0}
\expandafter\def\csname nv@dapi_led_test_nq_data\endcsname{1000}
\expandafter\def\csname nv@dapi_led_test_npairs_data\endcsname{3000}
\expandafter\def\csname nv@dapi_led_test_raw_jev_data\endcsname{76.4}
\expandafter\def\csname nv@dapi_led_test_raw_openai_data\endcsname{70.1}
\expandafter\def\csname nv@dapi_led_test_raw_gemini_data\endcsname{75.2}
\expandafter\def\csname nv@dapi_led_C1_diff_data\endcsname{0.17}
\expandafter\def\csname nv@dapi_led_C1_lo_data\endcsname{$-$0.70}
\expandafter\def\csname nv@dapi_led_C1_hi_data\endcsname{1.00}
\expandafter\def\csname nv@dapi_led_C1_jev_diff_data\endcsname{0.5}
\expandafter\def\csname nv@dapi_led_C1_jev_lo_data\endcsname{$-$1.0}
\expandafter\def\csname nv@dapi_led_C1_jev_hi_data\endcsname{2.1}
\expandafter\def\csname nv@dapi_led_C1_openai_diff_data\endcsname{0.5}
\expandafter\def\csname nv@dapi_led_C1_openai_lo_data\endcsname{$-$0.5}
\expandafter\def\csname nv@dapi_led_C1_openai_hi_data\endcsname{1.5}
\expandafter\def\csname nv@dapi_led_C1_gemini_diff_data\endcsname{$-$0.5}
\expandafter\def\csname nv@dapi_led_C1_gemini_lo_data\endcsname{$-$2.2}
\expandafter\def\csname nv@dapi_led_C1_gemini_hi_data\endcsname{1.2}
\expandafter\def\csname nv@dapi_led_C1_aonly_data\endcsname{83}
\expandafter\def\csname nv@dapi_led_C1_bonly_data\endcsname{88}
\expandafter\def\csname nv@dapi_led_C1_verdict_data\endcsname{supported}
\expandafter\def\csname nv@dapi_led_C2_diff_data\endcsname{$-$5.87}
\expandafter\def\csname nv@dapi_led_C2_lo_data\endcsname{$-$7.10}
\expandafter\def\csname nv@dapi_led_C2_hi_data\endcsname{$-$4.77}
\expandafter\def\csname nv@dapi_led_C2_jev_diff_data\endcsname{$-$14.1}
\expandafter\def\csname nv@dapi_led_C2_jev_lo_data\endcsname{$-$16.7}
\expandafter\def\csname nv@dapi_led_C2_jev_hi_data\endcsname{$-$11.7}
\expandafter\def\csname nv@dapi_led_C2_openai_diff_data\endcsname{0.2}
\expandafter\def\csname nv@dapi_led_C2_openai_lo_data\endcsname{$-$1.1}
\expandafter\def\csname nv@dapi_led_C2_openai_hi_data\endcsname{1.7}
\expandafter\def\csname nv@dapi_led_C2_gemini_diff_data\endcsname{$-$3.7}
\expandafter\def\csname nv@dapi_led_C2_gemini_lo_data\endcsname{$-$5.4}
\expandafter\def\csname nv@dapi_led_C2_gemini_hi_data\endcsname{$-$2.0}
\expandafter\def\csname nv@dapi_led_C2_aonly_data\endcsname{245}
\expandafter\def\csname nv@dapi_led_C2_bonly_data\endcsname{69}
\expandafter\def\csname nv@dapi_led_C2_verdict_data\endcsname{supported}
\expandafter\def\csname nv@dapi_led_C1_p_data\endcsname{0.76}
\expandafter\def\csname nv@dapi_led_C2_pexp_data\endcsname{-23}
\expandafter\def\csname nv@dapi_led_m1_jev_led_data\endcsname{0.23}
\expandafter\def\csname nv@dapi_led_m1_jev_wos_data\endcsname{0.40}
\expandafter\def\csname nv@dapi_led_m1_openai_led_data\endcsname{0.30}
\expandafter\def\csname nv@dapi_led_m1_openai_wos_data\endcsname{0.38}
\expandafter\def\csname nv@dapi_led_m1_gemini_led_data\endcsname{0.24}
\expandafter\def\csname nv@dapi_led_m1_gemini_wos_data\endcsname{0.34}
\expandafter\def\csname nv@dapi_led_m1_verdict_data\endcsname{supported}
\expandafter\def\csname nv@dapi_led_busiest_min_data\endcsname{1.04}
\expandafter\def\csname nv@dapi_led_busiest_max_data\endcsname{1.07}
\expandafter\def\csname nv@dapi_led_wos_busiest_min_data\endcsname{5.2}
\expandafter\def\csname nv@dapi_led_wos_busiest_max_data\endcsname{6.0}
\expandafter\def\csname nv@dapi_clef_clinc_raw_data\endcsname{99.2}
\expandafter\def\csname nv@dapi_cross_n_data\endcsname{54}
\expandafter\def\csname nv@dapi_cross_n_std_data\endcsname{36}
\expandafter\def\csname nv@dapi_cross_n_pilot_data\endcsname{18}
\expandafter\def\csname nv@dapi_cross_bank_acc_rho_data\endcsname{$-$0.65}
\expandafter\def\csname nv@dapi_cross_bank_acc_pexp_data\endcsname{-6}
\expandafter\def\csname nv@dapi_cross_bank_pick_rho_data\endcsname{0.48}
\expandafter\def\csname nv@dapi_cross_bank_pick_pexp_data\endcsname{-3}
\expandafter\def\csname nv@dapi_cross_csls_acc_rho_data\endcsname{0.08}
\expandafter\def\csname nv@dapi_cross_csls_acc_pexp_data\endcsname{0}
\expandafter\def\csname nv@dapi_cross_csls_pick_rho_data\endcsname{$-$0.36}
\expandafter\def\csname nv@dapi_cross_csls_pick_pexp_data\endcsname{-2}
\expandafter\def\csname nv@dapi_cross_bank_acc_rho_std_data\endcsname{$-$0.65}
\expandafter\def\csname nv@dapi_cross_bank_acc_rho_pilot_data\endcsname{$-$0.53}
\expandafter\def\csname nv@dapi_bin_gt95_n_data\endcsname{7}
\expandafter\def\csname nv@dapi_bin_gt95_bank_data\endcsname{$-$0.9}
\expandafter\def\csname nv@dapi_bin_b85_n_data\endcsname{18}
\expandafter\def\csname nv@dapi_bin_b85_bank_data\endcsname{$-$0.1}
\expandafter\def\csname nv@dapi_bin_b75_n_data\endcsname{16}
\expandafter\def\csname nv@dapi_bin_b75_bank_data\endcsname{0.5}
\expandafter\def\csname nv@dapi_bin_le75_n_data\endcsname{13}
\expandafter\def\csname nv@dapi_bin_le75_bank_data\endcsname{1.6}
\expandafter\def\csname nv@dapi_bin_le75_pilot_share_data\endcsname{13}
\expandafter\def\csname nv@crv_e1_pass_data\endcsname{3}
\expandafter\def\csname nv@crv_e1_cells_data\endcsname{6}
\expandafter\def\csname nv@crv_e1_bank_b_min_data\endcsname{1.16}
\expandafter\def\csname nv@crv_e1_bank_b_max_data\endcsname{1.22}
\expandafter\def\csname nv@crv_e1_bank_pexp_data\endcsname{-15}
\expandafter\def\csname nv@crv_e1_clinc_pmin_data\endcsname{0.23}
\expandafter\def\csname nv@crv_e1_clinc_r_data\endcsname{0.81}
\expandafter\def\csname nv@crv_e1_banking_r_data\endcsname{0.67}
\expandafter\def\csname nv@crv_e1_logk_neg_data\endcsname{6}
\expandafter\def\csname nv@crv_e2_h1_matched_open5\endcsname{4}
\expandafter\def\csname nv@crv_e2_h1_unmatched_open5\endcsname{4}
\expandafter\def\csname nv@crv_e2_k8_up_data\endcsname{3}
\expandafter\def\csname nv@crv_e2_logk_lower_data\endcsname{3}
\expandafter\def\csname nv@crv_e2_k8_m_clinc150_open5\endcsname{1.62}
\expandafter\def\csname nv@crv_e2_k8_u_clinc150_open5\endcsname{1.01}
\expandafter\def\csname nv@crv_e2_logk_m_clinc150_data\endcsname{$-$0.56}
\expandafter\def\csname nv@crv_e2_logk_u_clinc150_data\endcsname{$-$0.15}
\expandafter\def\csname nv@crv_e2_k8_m_banking77_open5\endcsname{1.19}
\expandafter\def\csname nv@crv_e2_k8_u_banking77_open5\endcsname{0.88}
\expandafter\def\csname nv@crv_e2_logk_m_banking77_data\endcsname{$-$0.84}
\expandafter\def\csname nv@crv_e2_logk_u_banking77_data\endcsname{$-$0.45}
\expandafter\def\csname nv@crv_e2_k8_m_hwu64_open5\endcsname{2.18}
\expandafter\def\csname nv@crv_e2_k8_u_hwu64_open5\endcsname{1.71}
\expandafter\def\csname nv@crv_e2_logk_m_hwu64_data\endcsname{$-$1.58}
\expandafter\def\csname nv@crv_e2_logk_u_hwu64_data\endcsname{$-$0.85}
\expandafter\def\csname nv@crv_e2_k8_m_massive_en_open5\endcsname{$-$1.29}
\expandafter\def\csname nv@crv_e2_k8_u_massive_en_open5\endcsname{0.94}
\expandafter\def\csname nv@crv_e2_logk_m_massive_en_data\endcsname{0.41}
\expandafter\def\csname nv@crv_e2_logk_u_massive_en_data\endcsname{$-$0.21}
\expandafter\def\csname nv@crv_e3_clinc150_cent_s0_open5\endcsname{1.8}
\expandafter\def\csname nv@crv_e3_clinc150_cent_s05_open5\endcsname{1.8}
\expandafter\def\csname nv@crv_e3_clinc150_cent_s1_open5\endcsname{$-$0.3}
\expandafter\def\csname nv@crv_e3_clinc150_cent_s15_open5\endcsname{$-$4.9}
\expandafter\def\csname nv@crv_e3_clinc150_is_s0_open5\endcsname{2.0}
\expandafter\def\csname nv@crv_e3_clinc150_is_s05_open5\endcsname{0.9}
\expandafter\def\csname nv@crv_e3_clinc150_is_s1_open5\endcsname{$-$12.9}
\expandafter\def\csname nv@crv_e3_clinc150_is_s15_open5\endcsname{$-$32.6}
\expandafter\def\csname nv@crv_e3_clinc150_cis_s0_open5\endcsname{3.1}
\expandafter\def\csname nv@crv_e3_clinc150_cis_s05_open5\endcsname{2.1}
\expandafter\def\csname nv@crv_e3_clinc150_cis_s1_open5\endcsname{$-$14.2}
\expandafter\def\csname nv@crv_e3_clinc150_cis_s15_open5\endcsname{$-$43.9}
\expandafter\def\csname nv@crv_e3_clinc150_sink_s0_open5\endcsname{4.2}
\expandafter\def\csname nv@crv_e3_clinc150_sink_s05_open5\endcsname{1.0}
\expandafter\def\csname nv@crv_e3_clinc150_sink_s1_open5\endcsname{$-$19.4}
\expandafter\def\csname nv@crv_e3_clinc150_sink_s15_open5\endcsname{$-$49.8}
\expandafter\def\csname nv@crv_e3_clinc150_knn_s0_open5\endcsname{2.5}
\expandafter\def\csname nv@crv_e3_clinc150_knn_s05_open5\endcsname{3.0}
\expandafter\def\csname nv@crv_e3_clinc150_knn_s1_open5\endcsname{$-$5.8}
\expandafter\def\csname nv@crv_e3_clinc150_knn_s15_open5\endcsname{$-$35.7}
\expandafter\def\csname nv@crv_e3_clinc150_sinkor_s0_open5\endcsname{4.2}
\expandafter\def\csname nv@crv_e3_clinc150_sinkor_s05_open5\endcsname{5.3}
\expandafter\def\csname nv@crv_e3_clinc150_sinkor_s1_open5\endcsname{4.6}
\expandafter\def\csname nv@crv_e3_clinc150_sinkor_s15_open5\endcsname{4.2}
\expandafter\def\csname nv@crv_e3_clinc150_sinkest_s0_open5\endcsname{$-$0.8}
\expandafter\def\csname nv@crv_e3_clinc150_sinkest_s05_open5\endcsname{$-$0.3}
\expandafter\def\csname nv@crv_e3_clinc150_sinkest_s1_open5\endcsname{3.4}
\expandafter\def\csname nv@crv_e3_clinc150_sinkest_s15_open5\endcsname{2.3}
\expandafter\def\csname nv@crv_e3_clinc150_isor_s0_open5\endcsname{2.0}
\expandafter\def\csname nv@crv_e3_clinc150_isor_s05_open5\endcsname{$-$0.8}
\expandafter\def\csname nv@crv_e3_clinc150_isor_s1_open5\endcsname{$-$3.4}
\expandafter\def\csname nv@crv_e3_clinc150_isor_s15_open5\endcsname{$-$1.2}
\expandafter\def\csname nv@crv_e3_clinc150_cisor_s0_open5\endcsname{3.1}
\expandafter\def\csname nv@crv_e3_clinc150_cisor_s05_open5\endcsname{1.7}
\expandafter\def\csname nv@crv_e3_clinc150_cisor_s1_open5\endcsname{0.3}
\expandafter\def\csname nv@crv_e3_clinc150_cisor_s15_open5\endcsname{2.3}
\expandafter\def\csname nv@crv_e3_clinc150_isest_s0_open5\endcsname{$-$4.3}
\expandafter\def\csname nv@crv_e3_clinc150_isest_s05_open5\endcsname{$-$4.2}
\expandafter\def\csname nv@crv_e3_clinc150_isest_s1_open5\endcsname{$-$2.5}
\expandafter\def\csname nv@crv_e3_clinc150_isest_s15_open5\endcsname{$-$1.2}
\expandafter\def\csname nv@crv_e3_clinc150_cisest_s0_open5\endcsname{$-$3.0}
\expandafter\def\csname nv@crv_e3_clinc150_cisest_s05_open5\endcsname{$-$2.8}
\expandafter\def\csname nv@crv_e3_clinc150_cisest_s1_open5\endcsname{0.4}
\expandafter\def\csname nv@crv_e3_clinc150_cisest_s15_open5\endcsname{1.4}
\expandafter\def\csname nv@crv_e3_banking77_cent_s0_open5\endcsname{1.4}
\expandafter\def\csname nv@crv_e3_banking77_cent_s05_open5\endcsname{1.6}
\expandafter\def\csname nv@crv_e3_banking77_cent_s1_open5\endcsname{$-$0.5}
\expandafter\def\csname nv@crv_e3_banking77_cent_s15_open5\endcsname{$-$11.9}
\expandafter\def\csname nv@crv_e3_banking77_is_s0_open5\endcsname{2.0}
\expandafter\def\csname nv@crv_e3_banking77_is_s05_open5\endcsname{0.6}
\expandafter\def\csname nv@crv_e3_banking77_is_s1_open5\endcsname{$-$12.1}
\expandafter\def\csname nv@crv_e3_banking77_is_s15_open5\endcsname{$-$27.0}
\expandafter\def\csname nv@crv_e3_banking77_cis_s0_open5\endcsname{2.8}
\expandafter\def\csname nv@crv_e3_banking77_cis_s05_open5\endcsname{1.7}
\expandafter\def\csname nv@crv_e3_banking77_cis_s1_open5\endcsname{$-$11.4}
\expandafter\def\csname nv@crv_e3_banking77_cis_s15_open5\endcsname{$-$27.8}
\expandafter\def\csname nv@crv_e3_banking77_sink_s0_open5\endcsname{3.6}
\expandafter\def\csname nv@crv_e3_banking77_sink_s05_open5\endcsname{0.5}
\expandafter\def\csname nv@crv_e3_banking77_sink_s1_open5\endcsname{$-$18.8}
\expandafter\def\csname nv@crv_e3_banking77_sink_s15_open5\endcsname{$-$32.6}
\expandafter\def\csname nv@crv_e3_banking77_knn_s0_open5\endcsname{4.6}
\expandafter\def\csname nv@crv_e3_banking77_knn_s05_open5\endcsname{4.3}
\expandafter\def\csname nv@crv_e3_banking77_knn_s1_open5\endcsname{$-$6.2}
\expandafter\def\csname nv@crv_e3_banking77_knn_s15_open5\endcsname{$-$23.2}
\expandafter\def\csname nv@crv_e3_banking77_sinkor_s0_open5\endcsname{3.6}
\expandafter\def\csname nv@crv_e3_banking77_sinkor_s05_open5\endcsname{4.3}
\expandafter\def\csname nv@crv_e3_banking77_sinkor_s1_open5\endcsname{5.3}
\expandafter\def\csname nv@crv_e3_banking77_sinkor_s15_open5\endcsname{16.0}
\expandafter\def\csname nv@crv_e3_banking77_sinkest_s0_open5\endcsname{$-$2.4}
\expandafter\def\csname nv@crv_e3_banking77_sinkest_s05_open5\endcsname{$-$1.0}
\expandafter\def\csname nv@crv_e3_banking77_sinkest_s1_open5\endcsname{1.8}
\expandafter\def\csname nv@crv_e3_banking77_sinkest_s15_open5\endcsname{1.6}
\expandafter\def\csname nv@crv_e3_banking77_isor_s0_open5\endcsname{2.0}
\expandafter\def\csname nv@crv_e3_banking77_isor_s05_open5\endcsname{$-$1.4}
\expandafter\def\csname nv@crv_e3_banking77_isor_s1_open5\endcsname{$-$1.5}
\expandafter\def\csname nv@crv_e3_banking77_isor_s15_open5\endcsname{13.2}
\expandafter\def\csname nv@crv_e3_banking77_cisor_s0_open5\endcsname{2.8}
\expandafter\def\csname nv@crv_e3_banking77_cisor_s05_open5\endcsname{$-$1.4}
\expandafter\def\csname nv@crv_e3_banking77_cisor_s1_open5\endcsname{$-$1.9}
\expandafter\def\csname nv@crv_e3_banking77_cisor_s15_open5\endcsname{12.5}
\expandafter\def\csname nv@crv_e3_banking77_isest_s0_open5\endcsname{$-$6.8}
\expandafter\def\csname nv@crv_e3_banking77_isest_s05_open5\endcsname{$-$6.1}
\expandafter\def\csname nv@crv_e3_banking77_isest_s1_open5\endcsname{$-$3.0}
\expandafter\def\csname nv@crv_e3_banking77_isest_s15_open5\endcsname{0.8}
\expandafter\def\csname nv@crv_e3_banking77_cisest_s0_open5\endcsname{$-$7.2}
\expandafter\def\csname nv@crv_e3_banking77_cisest_s05_open5\endcsname{$-$6.1}
\expandafter\def\csname nv@crv_e3_banking77_cisest_s1_open5\endcsname{$-$2.6}
\expandafter\def\csname nv@crv_e3_banking77_cisest_s15_open5\endcsname{$-$1.2}
\expandafter\def\csname nv@crv_e3_clinc150_top_s0_data\endcsname{1.0}
\expandafter\def\csname nv@crv_e3_clinc150_top_s05_data\endcsname{6.5}
\expandafter\def\csname nv@crv_e3_clinc150_top_s1_data\endcsname{26.8}
\expandafter\def\csname nv@crv_e3_clinc150_top_s15_data\endcsname{61.2}
\expandafter\def\csname nv@crv_e3_clinc150_sinkbelow_s1_open5\endcsname{5}
\expandafter\def\csname nv@crv_e3_clinc150_sinkor_min_open5\endcsname{4.2}
\expandafter\def\csname nv@crv_e3_clinc150_sinkor_max_open5\endcsname{5.3}
\expandafter\def\csname nv@crv_e3_banking77_top_s0_data\endcsname{1.0}
\expandafter\def\csname nv@crv_e3_banking77_top_s05_data\endcsname{4.8}
\expandafter\def\csname nv@crv_e3_banking77_top_s1_data\endcsname{15.6}
\expandafter\def\csname nv@crv_e3_banking77_top_s15_data\endcsname{32.3}
\expandafter\def\csname nv@crv_e3_banking77_sinkbelow_s1_open5\endcsname{5}
\expandafter\def\csname nv@crv_e3_banking77_sinkor_min_open5\endcsname{3.6}
\expandafter\def\csname nv@crv_e3_banking77_sinkor_max_open5\endcsname{16.0}
\expandafter\def\csname nv@crv_e3_rec_sink_min_data\endcsname{86}
\expandafter\def\csname nv@crv_e3_rec_sink_max_data\endcsname{95}
\expandafter\def\csname nv@crv_e3_rec_all_min_data\endcsname{86}
\expandafter\def\csname nv@crv_e3_rec_all_max_data\endcsname{110}
\expandafter\def\csname nv@estkeep_clinc150_s1_open5\endcsname{73}
\expandafter\def\csname nv@estkeep_clinc150_s15_open5\endcsname{55}
\expandafter\def\csname nv@estkeep_banking77_s1_open5\endcsname{34}
\expandafter\def\csname nv@estkeep_banking77_s15_open5\endcsname{10}
\expandafter\def\csname nv@estkeep_e3_min_open5\endcsname{10}
\expandafter\def\csname nv@estkeep_e3_max_open5\endcsname{73}
\expandafter\def\csname nv@crv_e3_isest_s0_min_open5\endcsname{$-$7.2}
\expandafter\def\csname nv@crv_e3_isest_s0_max_open5\endcsname{$-$3.0}
\expandafter\def\csname nv@crv_e3_clinc150_rawacc_s0_open5\endcsname{81.0}
\expandafter\def\csname nv@crv_e3_clinc150_rawacc_s05_open5\endcsname{79.5}
\expandafter\def\csname nv@crv_e3_clinc150_rawacc_s1_open5\endcsname{81.1}
\expandafter\def\csname nv@crv_e3_clinc150_rawacc_s15_open5\endcsname{88.0}
\expandafter\def\csname nv@crv_e3_banking77_rawacc_s0_open5\endcsname{73.7}
\expandafter\def\csname nv@crv_e3_banking77_rawacc_s05_open5\endcsname{72.0}
\expandafter\def\csname nv@crv_e3_banking77_rawacc_s1_open5\endcsname{75.9}
\expandafter\def\csname nv@crv_e3_banking77_rawacc_s15_open5\endcsname{70.2}
\expandafter\def\csname nv@crv_ph_mid_min_open5\endcsname{$-$16.4}
\expandafter\def\csname nv@crv_ph_mid_max_open5\endcsname{$-$5.4}
\expandafter\def\csname nv@crv_ph_clinc_s15_open5\endcsname{$-$8.4}
\expandafter\def\csname nv@crv_ph_bank_s15_open5\endcsname{1.25}
\expandafter\def\csname nv@crv_ph_job_open5\endcsname{4.0}
\expandafter\def\csname nv@crv_e4_is_full_open5\endcsname{2.51}
\expandafter\def\csname nv@crv_e4_is_bank_only_open5\endcsname{1.87}
\expandafter\def\csname nv@crv_e4_is_test_only_open5\endcsname{2.60}
\expandafter\def\csname nv@crv_e4_is_prior_open5\endcsname{7.5}
\expandafter\def\csname nv@crv_e4_is_prior_ge_raw_open5\endcsname{5}
\expandafter\def\csname nv@crv_e4_cis_full_open5\endcsname{2.17}
\expandafter\def\csname nv@crv_e4_cis_bank_only_open5\endcsname{2.11}
\expandafter\def\csname nv@crv_e4_cis_test_only_open5\endcsname{2.09}
\expandafter\def\csname nv@crv_e4_cis_prior_open5\endcsname{7.3}
\expandafter\def\csname nv@crv_e4_cis_prior_ge_raw_open5\endcsname{5}
\expandafter\def\csname nv@crv_e4_sink_full_open5\endcsname{5.20}
\expandafter\def\csname nv@crv_e4_sink_bank_only_open5\endcsname{0.58}
\expandafter\def\csname nv@crv_e4_sink_test_only_open5\endcsname{5.17}
\expandafter\def\csname nv@crv_e4_sink_prior_open5\endcsname{11.0}
\expandafter\def\csname nv@crv_e4_sink_prior_ge_raw_open5\endcsname{5}
\expandafter\def\csname nv@crv_e4_sink_bank_beyond_prior_open5\endcsname{7}
\expandafter\def\csname nv@crv_e4_nat_test_n_data\endcsname{15463}
\expandafter\def\csname nv@rv1_held_v1_pass_open5\endcsname{4}
\expandafter\def\csname nv@rv1_held_v1_h8_api3\endcsname{3}
\expandafter\def\csname nv@rv1_held_v2_pass_open5\endcsname{4}
\expandafter\def\csname nv@rv1_held_v2_h8_api3\endcsname{3}
\expandafter\def\csname nv@rv1_held_v3_pass_open5\endcsname{4}
\expandafter\def\csname nv@rv1_held_v3_h8_api3\endcsname{3}
\expandafter\def\csname nv@rv1_held_v1_differs_open5\endcsname{3}
\expandafter\def\csname nv@rv1_held_v3_differs_open5\endcsname{4}
\expandafter\def\csname nv@rv1_held_verdict_data\endcsname{supported}
\expandafter\def\csname nv@rv1_batch_clinc_b16_open5\endcsname{0.35}
\expandafter\def\csname nv@rv1_batch_clinc_b64_open5\endcsname{0.17}
\expandafter\def\csname nv@rv1_batch_clinc_b256_open5\endcsname{0.37}
\expandafter\def\csname nv@rv1_batch_clinc_b1024_open5\endcsname{0.38}
\expandafter\def\csname nv@rv1_batch_clinc_bfull_open5\endcsname{0.96}
\expandafter\def\csname nv@rv1_batch_banking_b16_open5\endcsname{0.70}
\expandafter\def\csname nv@rv1_batch_banking_b64_open5\endcsname{$-$0.06}
\expandafter\def\csname nv@rv1_batch_banking_b256_open5\endcsname{0.55}
\expandafter\def\csname nv@rv1_batch_banking_b1024_open5\endcsname{0.28}
\expandafter\def\csname nv@rv1_batch_banking_bfull_open5\endcsname{0.92}
\expandafter\def\csname nv@rv1_batch_clinc_full_nooos_open5\endcsname{0.96}
\expandafter\def\csname nv@rv1_batch_clinc_full_oos_open5\endcsname{0.70}
\expandafter\def\csname nv@rv1_null_clinc_kmax_min_open5\endcsname{1.35}
\expandafter\def\csname nv@rv1_null_clinc_kmax_max_open5\endcsname{1.52}
\expandafter\def\csname nv@rv1_null_clinc_k8_min_open5\endcsname{1.04}
\expandafter\def\csname nv@rv1_null_clinc_k8_max_open5\endcsname{1.08}
\expandafter\def\csname nv@rv1_null_clinc_nk_pass_open5\endcsname{5}
\expandafter\def\csname nv@rv1_null_banking_kmax_min_open5\endcsname{1.28}
\expandafter\def\csname nv@rv1_null_banking_kmax_max_open5\endcsname{1.69}
\expandafter\def\csname nv@rv1_null_banking_k8_min_open5\endcsname{1.08}
\expandafter\def\csname nv@rv1_null_banking_k8_max_open5\endcsname{1.11}
\expandafter\def\csname nv@rv1_null_banking_nk_pass_open5\endcsname{2}
\expandafter\def\csname nv@rv1_null_1_verdict_data\endcsname{supported}
\expandafter\def\csname nv@rv1_null_2_verdict_data\endcsname{supported}
\expandafter\def\csname nv@rv1_null_3_verdict_data\endcsname{not supported}
\expandafter\def\csname nv@rv1_hubs_bal_acc_raw_open5\endcsname{71.91}
\expandafter\def\csname nv@rv1_hubs_bal_beat_raw_open5\endcsname{0}
\expandafter\def\csname nv@rv1_hubs_bal_acc_cis_open5\endcsname{74.23}
\expandafter\def\csname nv@rv1_hubs_bal_beat_cis_open5\endcsname{15}
\expandafter\def\csname nv@rv1_hubs_bal_acc_knn_open5\endcsname{77.79}
\expandafter\def\csname nv@rv1_hubs_bal_beat_knn_open5\endcsname{20}
\expandafter\def\csname nv@rv1_hubs_bal_acc_mp_open5\endcsname{72.62}
\expandafter\def\csname nv@rv1_hubs_bal_beat_mp_open5\endcsname{15}
\expandafter\def\csname nv@rv1_hubs_bal_acc_nicdm_open5\endcsname{72.72}
\expandafter\def\csname nv@rv1_hubs_bal_beat_nicdm_open5\endcsname{15}
\expandafter\def\csname nv@rv1_hubs_bal_acc_dis_open5\endcsname{72.88}
\expandafter\def\csname nv@rv1_hubs_bal_beat_dis_open5\endcsname{15}
\expandafter\def\csname nv@rv1_skew_clinc_s1_mp_open5\endcsname{$-$14.74}
\expandafter\def\csname nv@rv1_skew_clinc_s1_nicdm_open5\endcsname{$-$9.08}
\expandafter\def\csname nv@rv1_skew_clinc_s1_dis_open5\endcsname{$-$13.31}
\expandafter\def\csname nv@rv1_skew_clinc_s1_sinkor_open5\endcsname{4.65}
\expandafter\def\csname nv@rv1_skew_clinc_s1_sinkest_open5\endcsname{3.40}
\expandafter\def\csname nv@rv1_skew_clinc_s1_tempor_open5\endcsname{$-$15.66}
\expandafter\def\csname nv@rv1_skew_clinc_s15_mp_open5\endcsname{$-$43.21}
\expandafter\def\csname nv@rv1_skew_clinc_s15_nicdm_open5\endcsname{$-$11.80}
\expandafter\def\csname nv@rv1_skew_clinc_s15_dis_open5\endcsname{$-$32.82}
\expandafter\def\csname nv@rv1_skew_clinc_s15_sinkor_open5\endcsname{4.22}
\expandafter\def\csname nv@rv1_skew_clinc_s15_sinkest_open5\endcsname{2.34}
\expandafter\def\csname nv@rv1_skew_clinc_s15_tempor_open5\endcsname{$-$8.40}
\expandafter\def\csname nv@rv1_skew_banking_s1_mp_open5\endcsname{$-$15.08}
\expandafter\def\csname nv@rv1_skew_banking_s1_nicdm_open5\endcsname{$-$8.12}
\expandafter\def\csname nv@rv1_skew_banking_s1_dis_open5\endcsname{$-$12.26}
\expandafter\def\csname nv@rv1_skew_banking_s1_sinkor_open5\endcsname{5.26}
\expandafter\def\csname nv@rv1_skew_banking_s1_sinkest_open5\endcsname{1.79}
\expandafter\def\csname nv@rv1_skew_banking_s1_tempor_open5\endcsname{$-$16.41}
\expandafter\def\csname nv@rv1_skew_banking_s15_mp_open5\endcsname{$-$25.89}
\expandafter\def\csname nv@rv1_skew_banking_s15_nicdm_open5\endcsname{$-$22.11}
\expandafter\def\csname nv@rv1_skew_banking_s15_dis_open5\endcsname{$-$26.70}
\expandafter\def\csname nv@rv1_skew_banking_s15_sinkor_open5\endcsname{15.99}
\expandafter\def\csname nv@rv1_skew_banking_s15_sinkest_open5\endcsname{1.63}
\expandafter\def\csname nv@rv1_skew_banking_s15_tempor_open5\endcsname{1.25}
\expandafter\def\csname nv@rv1_hubs1_verdict_data\endcsname{supported}
\expandafter\def\csname nv@rv1_hubs2_verdict_data\endcsname{not supported}
\expandafter\def\csname nv@rv1_prior1_verdict_data\endcsname{not supported}
\expandafter\def\csname nv@rv1_prior2_verdict_data\endcsname{not supported}
\expandafter\def\csname nv@rv1_prior3_verdict_data\endcsname{supported}
\expandafter\def\csname nv@rv1_prior_job_sinkprior_open5\endcsname{10.95}
\expandafter\def\csname nv@rv1_prior_job_tempered_open5\endcsname{3.96}
\expandafter\def\csname nv@rv1_prior_job_untempered_open5\endcsname{$-$18.91}
\expandafter\def\csname nv@rv1_prior_job_recovery_pct_open5\endcsname{36}
\expandafter\def\csname nv@rv1_h5_pass_open5\endcsname{4}
\expandafter\def\csname nv@rv1_h5_abs_min_open5\endcsname{7.8}
\expandafter\def\csname nv@rv1_h5_abs_max_open5\endcsname{13.5}
\expandafter\def\csname nv@rv1_h5_overlap_min_open5\endcsname{6}
\expandafter\def\csname nv@rv1_h5_overlap_max_open5\endcsname{8}
\expandafter\def\csname nv@rv1_h5_verdict_data\endcsname{supported}
\expandafter\def\csname nv@an3_cells_open5\endcsname{20}
\expandafter\def\csname nv@an3_auroc_med_open5\endcsname{0.57}
\expandafter\def\csname nv@an3_auroc_min_open5\endcsname{0.47}
\expandafter\def\csname nv@an3_auroc_max_open5\endcsname{0.71}
\expandafter\def\csname nv@an3_auroc_below_half_open5\endcsname{2}
\expandafter\def\csname nv@an3_ratio_med_open5\endcsname{1.14}
\expandafter\def\csname nv@an3_ratio_min_open5\endcsname{0.89}
\expandafter\def\csname nv@an3_ratio_max_open5\endcsname{1.43}
\expandafter\def\csname nv@an3_share_all_open5\endcsname{37.6}
\expandafter\def\csname nv@an3_share_cov90_open5\endcsname{40.5}
\expandafter\def\csname nv@an3_share_cov80_open5\endcsname{42.7}
\expandafter\def\csname nv@an3_share_drops_cov80_open5\endcsname{1}
\expandafter\def\csname nv@an3_val_auroc_below_half_open5\endcsname{5}
\expandafter\def\csname nv@an3_val_share_drops_cov80_open5\endcsname{4}
\expandafter\def\csname nv@an3_1_verdict_data\endcsname{not supported}
\expandafter\def\csname nv@an3_2_verdict_data\endcsname{not supported}
\expandafter\def\csname nv@rv2_l1_cells_open5\endcsname{6}
\expandafter\def\csname nv@rv2_l1_verdict_data\endcsname{not supported}
\expandafter\def\csname nv@rv2_l3_gain_cells_open5\endcsname{10}
\expandafter\def\csname nv@rv2_l3_subadd_cells_open5\endcsname{20}
\expandafter\def\csname nv@rv2_l3_verdict_data\endcsname{not supported}
\expandafter\def\csname nv@rv2_mstar_kmax_raw_open5\endcsname{1}
\expandafter\def\csname nv@rv2_mstar_utt_kmax_raw_open5\endcsname{5}
\expandafter\def\csname nv@rv2_mstar_kmax_cis_open5\endcsname{2}
\expandafter\def\csname nv@rv2_mstar_utt_kmax_cis_open5\endcsname{5}
\expandafter\def\csname nv@rv2_mstar_kmax_best7_open5\endcsname{2}
\expandafter\def\csname nv@rv2_mstar_utt_kmax_best7_open5\endcsname{5}
\expandafter\def\csname nv@rv2_mstar_kmax_knn_open5\endcsname{5}
\expandafter\def\csname nv@rv2_mstar_utt_kmax_knn_open5\endcsname{5}
\expandafter\def\csname nv@rv2_mstar_k8_raw_open5\endcsname{1}
\expandafter\def\csname nv@rv2_mstar_utt_k8_raw_open5\endcsname{5}
\expandafter\def\csname nv@rv2_mstar_k8_cis_open5\endcsname{1.5}
\expandafter\def\csname nv@rv2_mstar_utt_k8_cis_open5\endcsname{5}
\expandafter\def\csname nv@rv2_mstar_k8_best7_open5\endcsname{1}
\expandafter\def\csname nv@rv2_mstar_utt_k8_best7_open5\endcsname{5}
\expandafter\def\csname nv@rv2_mstar_k8_knn_open5\endcsname{2}
\expandafter\def\csname nv@rv2_mstar_utt_k8_knn_open5\endcsname{5}
\expandafter\def\csname nv@rv2_lab_k8_none0_acc_open5\endcsname{91.15}
\expandafter\def\csname nv@rv2_lab_k8_none0_cent_open5\endcsname{0.79}
\expandafter\def\csname nv@rv2_lab_k8_none0_cis_open5\endcsname{1.14}
\expandafter\def\csname nv@rv2_lab_k8_none0_knn_open5\endcsname{2.80}
\expandafter\def\csname nv@rv2_lab_k8_ou1_acc_open5\endcsname{92.31}
\expandafter\def\csname nv@rv2_lab_k8_ou1_cent_open5\endcsname{$-$0.10}
\expandafter\def\csname nv@rv2_lab_k8_ou1_cis_open5\endcsname{0.38}
\expandafter\def\csname nv@rv2_lab_k8_ou1_knn_open5\endcsname{1.66}
\expandafter\def\csname nv@rv2_lab_k8_ou2_acc_open5\endcsname{93.86}
\expandafter\def\csname nv@rv2_lab_k8_ou2_cent_open5\endcsname{$-$0.65}
\expandafter\def\csname nv@rv2_lab_k8_ou2_cis_open5\endcsname{$-$0.23}
\expandafter\def\csname nv@rv2_lab_k8_ou2_knn_open5\endcsname{0.82}
\expandafter\def\csname nv@rv2_lab_k8_ou5_acc_open5\endcsname{95.75}
\expandafter\def\csname nv@rv2_lab_k8_ou5_cent_open5\endcsname{$-$1.14}
\expandafter\def\csname nv@rv2_lab_k8_ou5_cis_open5\endcsname{$-$0.80}
\expandafter\def\csname nv@rv2_lab_k8_ou5_knn_open5\endcsname{$-$0.15}
\expandafter\def\csname nv@rv2_lab_k8_ou10_acc_open5\endcsname{96.68}
\expandafter\def\csname nv@rv2_lab_k8_ou10_cent_open5\endcsname{$-$1.21}
\expandafter\def\csname nv@rv2_lab_k8_ou10_cis_open5\endcsname{$-$0.97}
\expandafter\def\csname nv@rv2_lab_k8_ou10_knn_open5\endcsname{$-$0.54}
\expandafter\def\csname nv@rv2_lab_k8_u1_acc_open5\endcsname{82.46}
\expandafter\def\csname nv@rv2_lab_k8_u1_cent_open5\endcsname{2.25}
\expandafter\def\csname nv@rv2_lab_k8_u1_cis_open5\endcsname{3.20}
\expandafter\def\csname nv@rv2_lab_k8_u1_knn_open5\endcsname{5.54}
\expandafter\def\csname nv@rv2_lab_k8_u2_acc_open5\endcsname{90.46}
\expandafter\def\csname nv@rv2_lab_k8_u2_cent_open5\endcsname{0.04}
\expandafter\def\csname nv@rv2_lab_k8_u2_cis_open5\endcsname{0.65}
\expandafter\def\csname nv@rv2_lab_k8_u2_knn_open5\endcsname{2.21}
\expandafter\def\csname nv@rv2_lab_k8_u5_acc_open5\endcsname{95.05}
\expandafter\def\csname nv@rv2_lab_k8_u5_cent_open5\endcsname{$-$1.00}
\expandafter\def\csname nv@rv2_lab_k8_u5_cis_open5\endcsname{$-$0.61}
\expandafter\def\csname nv@rv2_lab_k8_u5_knn_open5\endcsname{0.15}
\expandafter\def\csname nv@rv2_lab_k8_u10_acc_open5\endcsname{96.52}
\expandafter\def\csname nv@rv2_lab_k8_u10_cent_open5\endcsname{$-$1.21}
\expandafter\def\csname nv@rv2_lab_k8_u10_cis_open5\endcsname{$-$0.94}
\expandafter\def\csname nv@rv2_lab_k8_u10_knn_open5\endcsname{$-$0.49}
\expandafter\def\csname nv@rv2_lab_kmax_none0_acc_open5\endcsname{71.91}
\expandafter\def\csname nv@rv2_lab_kmax_none0_cent_open5\endcsname{2.25}
\expandafter\def\csname nv@rv2_lab_kmax_none0_cis_open5\endcsname{2.33}
\expandafter\def\csname nv@rv2_lab_kmax_none0_knn_open5\endcsname{5.89}
\expandafter\def\csname nv@rv2_lab_kmax_ou1_acc_open5\endcsname{72.89}
\expandafter\def\csname nv@rv2_lab_kmax_ou1_cent_open5\endcsname{0.49}
\expandafter\def\csname nv@rv2_lab_kmax_ou1_cis_open5\endcsname{1.37}
\expandafter\def\csname nv@rv2_lab_kmax_ou1_knn_open5\endcsname{4.44}
\expandafter\def\csname nv@rv2_lab_kmax_ou2_acc_open5\endcsname{76.54}
\expandafter\def\csname nv@rv2_lab_kmax_ou2_cent_open5\endcsname{$-$0.11}
\expandafter\def\csname nv@rv2_lab_kmax_ou2_cis_open5\endcsname{0.40}
\expandafter\def\csname nv@rv2_lab_kmax_ou2_knn_open5\endcsname{2.80}
\expandafter\def\csname nv@rv2_lab_kmax_ou5_acc_open5\endcsname{81.95}
\expandafter\def\csname nv@rv2_lab_kmax_ou5_cent_open5\endcsname{$-$0.79}
\expandafter\def\csname nv@rv2_lab_kmax_ou5_cis_open5\endcsname{$-$0.53}
\expandafter\def\csname nv@rv2_lab_kmax_ou5_knn_open5\endcsname{0.63}
\expandafter\def\csname nv@rv2_lab_kmax_ou10_acc_open5\endcsname{84.75}
\expandafter\def\csname nv@rv2_lab_kmax_ou10_cent_open5\endcsname{$-$0.92}
\expandafter\def\csname nv@rv2_lab_kmax_ou10_cis_open5\endcsname{$-$0.98}
\expandafter\def\csname nv@rv2_lab_kmax_ou10_knn_open5\endcsname{$-$0.61}
\expandafter\def\csname nv@rv2_lab_kmax_u1_acc_open5\endcsname{54.53}
\expandafter\def\csname nv@rv2_lab_kmax_u1_cent_open5\endcsname{2.21}
\expandafter\def\csname nv@rv2_lab_kmax_u1_cis_open5\endcsname{3.77}
\expandafter\def\csname nv@rv2_lab_kmax_u1_knn_open5\endcsname{8.62}
\expandafter\def\csname nv@rv2_lab_kmax_u2_acc_open5\endcsname{68.44}
\expandafter\def\csname nv@rv2_lab_kmax_u2_cent_open5\endcsname{0.40}
\expandafter\def\csname nv@rv2_lab_kmax_u2_cis_open5\endcsname{1.76}
\expandafter\def\csname nv@rv2_lab_kmax_u2_knn_open5\endcsname{5.29}
\expandafter\def\csname nv@rv2_lab_kmax_u5_acc_open5\endcsname{79.96}
\expandafter\def\csname nv@rv2_lab_kmax_u5_cent_open5\endcsname{$-$0.79}
\expandafter\def\csname nv@rv2_lab_kmax_u5_cis_open5\endcsname{$-$0.27}
\expandafter\def\csname nv@rv2_lab_kmax_u5_knn_open5\endcsname{1.31}
\expandafter\def\csname nv@rv2_lab_kmax_u10_acc_open5\endcsname{84.27}
\expandafter\def\csname nv@rv2_lab_kmax_u10_cent_open5\endcsname{$-$0.99}
\expandafter\def\csname nv@rv2_lab_kmax_u10_cis_open5\endcsname{$-$0.97}
\expandafter\def\csname nv@rv2_lab_kmax_u10_knn_open5\endcsname{$-$0.52}
\expandafter\def\csname nv@rv2_placebo_pass_open5\endcsname{0}
\expandafter\def\csname nv@rv2_placebo_real_pass_open5\endcsname{4}
\expandafter\def\csname nv@rv2_placebo_dir_pct_open5\endcsname{9.8}
\expandafter\def\csname nv@rv2_placebo_kmax_gain_open5\endcsname{$-$3.90}
\expandafter\def\csname nv@rv2_placebo_cell_min_open5\endcsname{$-$10.25}
\expandafter\def\csname nv@rv2_placebo_cell_max_open5\endcsname{$-$0.57}
\expandafter\def\csname nv@rv2_placebo_dir_min_open5\endcsname{$-$29.94}
\expandafter\def\csname nv@rv2_placebo_dir_max_open5\endcsname{1.12}
\expandafter\def\csname nv@rv2_pa1_verdict_data\endcsname{supported}
\expandafter\def\csname nv@rv2_pa2_verdict_data\endcsname{supported}
\expandafter\def\csname nv@rv2_plant_m1_centring_open5\endcsname{0.99}
\expandafter\def\csname nv@rv2_plant_m1_cis_open5\endcsname{0.99}
\expandafter\def\csname nv@rv2_plant_m1_sinkhorn_open5\endcsname{1.01}
\expandafter\def\csname nv@rv2_plant_m1_csls_open5\endcsname{0.62}
\expandafter\def\csname nv@rv2_plant_m1_loss_open5\endcsname{1.19}
\expandafter\def\csname nv@rv2_plant_m1_cells_open5\endcsname{17}
\expandafter\def\csname nv@rv2_plant_m5_centring_open5\endcsname{0.98}
\expandafter\def\csname nv@rv2_plant_m5_cis_open5\endcsname{0.99}
\expandafter\def\csname nv@rv2_plant_m5_sinkhorn_open5\endcsname{0.96}
\expandafter\def\csname nv@rv2_plant_m5_csls_open5\endcsname{0.62}
\expandafter\def\csname nv@rv2_plant_m5_loss_open5\endcsname{3.76}
\expandafter\def\csname nv@rv2_plant_m5_cells_open5\endcsname{20}
\expandafter\def\csname nv@rv2_plant_rec3_min_open5\endcsname{0.96}
\expandafter\def\csname nv@rv2_plant_rec3_max_open5\endcsname{1.01}
\expandafter\def\csname nv@rv2_plant_csls_min_open5\endcsname{0.62}
\expandafter\def\csname nv@rv2_plant_csls_max_open5\endcsname{0.62}
\expandafter\def\csname nv@rv2_plant_delta_min_data\endcsname{0.04}
\expandafter\def\csname nv@rv2_plant_delta_max_data\endcsname{0.64}
\expandafter\def\csname nv@rv2_pb1_verdict_data\endcsname{supported}
\expandafter\def\csname nv@rv2_bank_disj_centring_open5\endcsname{1.01}
\expandafter\def\csname nv@rv2_bank_disj_cis_open5\endcsname{1.04}
\expandafter\def\csname nv@rv2_bank_disj_sinkhorn_open5\endcsname{1.04}
\expandafter\def\csname nv@rv2_bank_disj_knn_open5\endcsname{1.08}
\expandafter\def\csname nv@rv2_bank_val_centring_open5\endcsname{1.00}
\expandafter\def\csname nv@rv2_bank_val_cis_open5\endcsname{0.97}
\expandafter\def\csname nv@rv2_bank_val_sinkhorn_open5\endcsname{1.02}
\expandafter\def\csname nv@rv2_bank_val_knn_open5\endcsname{0.90}
\expandafter\def\csname nv@rv2_bank_contam_centring_open5\endcsname{1.03}
\expandafter\def\csname nv@rv2_bank_contam_cis_open5\endcsname{0.93}
\expandafter\def\csname nv@rv2_bank_contam_sinkhorn_open5\endcsname{0.89}
\expandafter\def\csname nv@rv2_bank_contam_knn_open5\endcsname{0.97}
\expandafter\def\csname nv@rv2_bank_zipfh_centring_open5\endcsname{1.08}
\expandafter\def\csname nv@rv2_bank_zipfh_cis_open5\endcsname{0.94}
\expandafter\def\csname nv@rv2_bank_zipfh_sinkhorn_open5\endcsname{0.94}
\expandafter\def\csname nv@rv2_bank_zipfh_knn_open5\endcsname{0.95}
\expandafter\def\csname nv@rv2_bank_zipf1_centring_open5\endcsname{1.01}
\expandafter\def\csname nv@rv2_bank_zipf1_cis_open5\endcsname{0.51}
\expandafter\def\csname nv@rv2_bank_zipf1_sinkhorn_open5\endcsname{0.48}
\expandafter\def\csname nv@rv2_bank_zipf1_knn_open5\endcsname{0.42}
\expandafter\def\csname nv@rv2_bank_wrong_centring_open5\endcsname{$-$0.09}
\expandafter\def\csname nv@rv2_bank_wrong_cis_open5\endcsname{$-$0.75}
\expandafter\def\csname nv@rv2_bank_wrong_sinkhorn_open5\endcsname{0.20}
\expandafter\def\csname nv@rv2_bank_wrong_knn_open5\endcsname{$-$0.31}
\expandafter\def\csname nv@rv2_bank_ok_min_open5\endcsname{0.89}
\expandafter\def\csname nv@rv2_bank_ok_max_open5\endcsname{1.08}
\expandafter\def\csname nv@rv2_bank_elig_centring_open5\endcsname{17}
\expandafter\def\csname nv@rv2_bank_elig_cis_open5\endcsname{15}
\expandafter\def\csname nv@rv2_bank_elig_sinkhorn_open5\endcsname{15}
\expandafter\def\csname nv@rv2_bank_elig_knn_open5\endcsname{20}
\expandafter\def\csname nv@rv2_b1_verdict_data\endcsname{supported}
\expandafter\def\csname nv@rv2_b2_verdict_data\endcsname{not supported}
\expandafter\def\csname nv@rv2_b3_verdict_data\endcsname{not supported}
\expandafter\def\csname nv@rv2_bkgain_clinc150_frozen_centring_open5\endcsname{1.83}
\expandafter\def\csname nv@rv2_bkgain_clinc150_frozen_cis_open5\endcsname{3.20}
\expandafter\def\csname nv@rv2_bkgain_clinc150_frozen_sinkhorn_open5\endcsname{3.90}
\expandafter\def\csname nv@rv2_bkgain_clinc150_frozen_knn_open5\endcsname{4.73}
\expandafter\def\csname nv@rv2_bkgain_clinc150_wrong_centring_open5\endcsname{$-$1.46}
\expandafter\def\csname nv@rv2_bkgain_clinc150_wrong_cis_open5\endcsname{$-$3.48}
\expandafter\def\csname nv@rv2_bkgain_clinc150_wrong_sinkhorn_open5\endcsname{0.61}
\expandafter\def\csname nv@rv2_bkgain_clinc150_wrong_knn_open5\endcsname{$-$3.13}
\expandafter\def\csname nv@rv2_bkgain_clinc150_zipf1_centring_open5\endcsname{1.87}
\expandafter\def\csname nv@rv2_bkgain_clinc150_zipf1_cis_open5\endcsname{1.68}
\expandafter\def\csname nv@rv2_bkgain_clinc150_zipf1_sinkhorn_open5\endcsname{2.56}
\expandafter\def\csname nv@rv2_bkgain_clinc150_zipf1_knn_open5\endcsname{1.14}
\expandafter\def\csname nv@rv2_bkgain_banking77_frozen_centring_open5\endcsname{1.16}
\expandafter\def\csname nv@rv2_bkgain_banking77_frozen_cis_open5\endcsname{2.44}
\expandafter\def\csname nv@rv2_bkgain_banking77_frozen_sinkhorn_open5\endcsname{3.36}
\expandafter\def\csname nv@rv2_bkgain_banking77_frozen_knn_open5\endcsname{5.29}
\expandafter\def\csname nv@rv2_bkgain_banking77_wrong_centring_open5\endcsname{$-$0.81}
\expandafter\def\csname nv@rv2_bkgain_banking77_wrong_cis_open5\endcsname{$-$0.92}
\expandafter\def\csname nv@rv2_bkgain_banking77_wrong_sinkhorn_open5\endcsname{1.48}
\expandafter\def\csname nv@rv2_bkgain_banking77_wrong_knn_open5\endcsname{$-$1.54}
\expandafter\def\csname nv@rv2_bkgain_banking77_zipf1_centring_open5\endcsname{0.65}
\expandafter\def\csname nv@rv2_bkgain_banking77_zipf1_cis_open5\endcsname{0.42}
\expandafter\def\csname nv@rv2_bkgain_banking77_zipf1_sinkhorn_open5\endcsname{1.19}
\expandafter\def\csname nv@rv2_bkgain_banking77_zipf1_knn_open5\endcsname{2.24}
\expandafter\def\csname nv@rv2_bkgain_hwu64_frozen_centring_open5\endcsname{4.00}
\expandafter\def\csname nv@rv2_bkgain_hwu64_frozen_cis_open5\endcsname{4.68}
\expandafter\def\csname nv@rv2_bkgain_hwu64_frozen_sinkhorn_open5\endcsname{4.74}
\expandafter\def\csname nv@rv2_bkgain_hwu64_frozen_knn_open5\endcsname{8.77}
\expandafter\def\csname nv@rv2_bkgain_hwu64_wrong_centring_open5\endcsname{0.59}
\expandafter\def\csname nv@rv2_bkgain_hwu64_wrong_cis_open5\endcsname{$-$1.26}
\expandafter\def\csname nv@rv2_bkgain_hwu64_wrong_sinkhorn_open5\endcsname{0.00}
\expandafter\def\csname nv@rv2_bkgain_hwu64_wrong_knn_open5\endcsname{$-$0.06}
\expandafter\def\csname nv@rv2_bkgain_hwu64_zipf1_centring_open5\endcsname{3.47}
\expandafter\def\csname nv@rv2_bkgain_hwu64_zipf1_cis_open5\endcsname{3.15}
\expandafter\def\csname nv@rv2_bkgain_hwu64_zipf1_sinkhorn_open5\endcsname{2.12}
\expandafter\def\csname nv@rv2_bkgain_hwu64_zipf1_knn_open5\endcsname{5.28}
\expandafter\def\csname nv@rv2_bkgain_massive_en_frozen_centring_open5\endcsname{2.03}
\expandafter\def\csname nv@rv2_bkgain_massive_en_frozen_cis_open5\endcsname{$-$1.02}
\expandafter\def\csname nv@rv2_bkgain_massive_en_frozen_sinkhorn_open5\endcsname{$-$2.31}
\expandafter\def\csname nv@rv2_bkgain_massive_en_frozen_knn_open5\endcsname{4.75}
\expandafter\def\csname nv@rv2_bkgain_massive_en_wrong_centring_open5\endcsname{0.75}
\expandafter\def\csname nv@rv2_bkgain_massive_en_wrong_cis_open5\endcsname{0.09}
\expandafter\def\csname nv@rv2_bkgain_massive_en_wrong_sinkhorn_open5\endcsname{$-$0.07}
\expandafter\def\csname nv@rv2_bkgain_massive_en_wrong_knn_open5\endcsname{$-$0.46}
\expandafter\def\csname nv@rv2_bkgain_massive_en_zipf1_centring_open5\endcsname{2.30}
\expandafter\def\csname nv@rv2_bkgain_massive_en_zipf1_cis_open5\endcsname{1.35}
\expandafter\def\csname nv@rv2_bkgain_massive_en_zipf1_sinkhorn_open5\endcsname{$-$0.31}
\expandafter\def\csname nv@rv2_bkgain_massive_en_zipf1_knn_open5\endcsname{2.69}
\expandafter\def\csname nv@rv2_prior_clinc150_s0_calor_open5\endcsname{0.00}
\expandafter\def\csname nv@rv2_prior_clinc150_s0_sinkor_open5\endcsname{4.18}
\expandafter\def\csname nv@rv2_prior_clinc150_s0_calest_open5\endcsname{$-$1.52}
\expandafter\def\csname nv@rv2_prior_clinc150_s0_sinkest_open5\endcsname{$-$0.77}
\expandafter\def\csname nv@rv2_prior_clinc150_s0_calem_open5\endcsname{$-$4.94}
\expandafter\def\csname nv@rv2_prior_clinc150_s0_sinkem_open5\endcsname{$-$7.61}
\expandafter\def\csname nv@rv2_calor1_clinc150_s0_open5\endcsname{0.0}
\expandafter\def\csname nv@rv2_prior_clinc150_s05_calor_open5\endcsname{1.57}
\expandafter\def\csname nv@rv2_prior_clinc150_s05_sinkor_open5\endcsname{5.30}
\expandafter\def\csname nv@rv2_prior_clinc150_s05_calest_open5\endcsname{$-$0.77}
\expandafter\def\csname nv@rv2_prior_clinc150_s05_sinkest_open5\endcsname{$-$0.26}
\expandafter\def\csname nv@rv2_prior_clinc150_s05_calem_open5\endcsname{$-$4.19}
\expandafter\def\csname nv@rv2_prior_clinc150_s05_sinkem_open5\endcsname{$-$6.76}
\expandafter\def\csname nv@rv2_calor1_clinc150_s05_open5\endcsname{1.6}
\expandafter\def\csname nv@rv2_prior_clinc150_s1_calor_open5\endcsname{6.45}
\expandafter\def\csname nv@rv2_prior_clinc150_s1_sinkor_open5\endcsname{4.65}
\expandafter\def\csname nv@rv2_prior_clinc150_s1_calest_open5\endcsname{3.79}
\expandafter\def\csname nv@rv2_prior_clinc150_s1_sinkest_open5\endcsname{3.40}
\expandafter\def\csname nv@rv2_prior_clinc150_s1_calem_open5\endcsname{0.94}
\expandafter\def\csname nv@rv2_prior_clinc150_s1_sinkem_open5\endcsname{$-$2.79}
\expandafter\def\csname nv@rv2_calor1_clinc150_s1_open5\endcsname{6.5}
\expandafter\def\csname nv@rv2_prior_clinc150_s15_calor_open5\endcsname{6.04}
\expandafter\def\csname nv@rv2_prior_clinc150_s15_sinkor_open5\endcsname{4.22}
\expandafter\def\csname nv@rv2_prior_clinc150_s15_calest_open5\endcsname{4.16}
\expandafter\def\csname nv@rv2_prior_clinc150_s15_sinkest_open5\endcsname{2.34}
\expandafter\def\csname nv@rv2_prior_clinc150_s15_calem_open5\endcsname{2.37}
\expandafter\def\csname nv@rv2_prior_clinc150_s15_sinkem_open5\endcsname{0.20}
\expandafter\def\csname nv@rv2_calor1_clinc150_s15_open5\endcsname{6.0}
\expandafter\def\csname nv@rv2_prior_banking77_s0_calor_open5\endcsname{0.00}
\expandafter\def\csname nv@rv2_prior_banking77_s0_sinkor_open5\endcsname{3.58}
\expandafter\def\csname nv@rv2_prior_banking77_s0_calest_open5\endcsname{$-$2.25}
\expandafter\def\csname nv@rv2_prior_banking77_s0_sinkest_open5\endcsname{$-$2.35}
\expandafter\def\csname nv@rv2_prior_banking77_s0_calem_open5\endcsname{$-$10.28}
\expandafter\def\csname nv@rv2_prior_banking77_s0_sinkem_open5\endcsname{$-$15.98}
\expandafter\def\csname nv@rv2_calor1_banking77_s0_open5\endcsname{0.0}
\expandafter\def\csname nv@rv2_prior_banking77_s05_calor_open5\endcsname{2.12}
\expandafter\def\csname nv@rv2_prior_banking77_s05_sinkor_open5\endcsname{4.25}
\expandafter\def\csname nv@rv2_prior_banking77_s05_calest_open5\endcsname{$-$0.96}
\expandafter\def\csname nv@rv2_prior_banking77_s05_sinkest_open5\endcsname{$-$0.96}
\expandafter\def\csname nv@rv2_prior_banking77_s05_calem_open5\endcsname{$-$8.64}
\expandafter\def\csname nv@rv2_prior_banking77_s05_sinkem_open5\endcsname{$-$14.16}
\expandafter\def\csname nv@rv2_calor1_banking77_s05_open5\endcsname{2.1}
\expandafter\def\csname nv@rv2_prior_banking77_s1_calor_open5\endcsname{6.12}
\expandafter\def\csname nv@rv2_prior_banking77_s1_sinkor_open5\endcsname{5.26}
\expandafter\def\csname nv@rv2_prior_banking77_s1_calest_open5\endcsname{0.90}
\expandafter\def\csname nv@rv2_prior_banking77_s1_sinkest_open5\endcsname{1.79}
\expandafter\def\csname nv@rv2_prior_banking77_s1_calem_open5\endcsname{$-$4.40}
\expandafter\def\csname nv@rv2_prior_banking77_s1_sinkem_open5\endcsname{$-$8.84}
\expandafter\def\csname nv@rv2_calor1_banking77_s1_open5\endcsname{6.1}
\expandafter\def\csname nv@rv2_prior_banking77_s15_calor_open5\endcsname{17.45}
\expandafter\def\csname nv@rv2_prior_banking77_s15_sinkor_open5\endcsname{15.99}
\expandafter\def\csname nv@rv2_prior_banking77_s15_calest_open5\endcsname{7.03}
\expandafter\def\csname nv@rv2_prior_banking77_s15_sinkest_open5\endcsname{1.63}
\expandafter\def\csname nv@rv2_prior_banking77_s15_calem_open5\endcsname{8.03}
\expandafter\def\csname nv@rv2_prior_banking77_s15_sinkem_open5\endcsname{7.27}
\expandafter\def\csname nv@rv2_calor1_banking77_s15_open5\endcsname{17.4}
\expandafter\def\csname nv@rv2_f1_calahead_pairs_open5\endcsname{8}
\expandafter\def\csname nv@rv2_f1_calahead_min_open5\endcsname{0.38}
\expandafter\def\csname nv@rv2_f1_calahead_max_open5\endcsname{6.36}
\expandafter\def\csname nv@rv2_f1_mbert_clinc_open5\endcsname{0.66}
\expandafter\def\csname nv@rv2_f1_mbert_banking_open5\endcsname{0.13}
\expandafter\def\csname nv@rv2_job_calor_open5\endcsname{9.19}
\expandafter\def\csname nv@rv2_job_sinkor_open5\endcsname{10.95}
\expandafter\def\csname nv@rv2_job_calem_open5\endcsname{$-$11.66}
\expandafter\def\csname nv@rv2_job_sinkem_open5\endcsname{$-$12.74}
\expandafter\def\csname nv@rv2_job_diff_open5\endcsname{1.76}
\expandafter\def\csname nv@rv2_beta_min_data\endcsname{24}
\expandafter\def\csname nv@rv2_beta_max_data\endcsname{156}
\expandafter\def\csname nv@rv2_f1_verdict_data\endcsname{not supported}
\expandafter\def\csname nv@rv2_f2_verdict_data\endcsname{not supported}
\expandafter\def\csname nv@rv2_f3_verdict_data\endcsname{not supported}
\expandafter\def\csname nv@rv2_em_cells_data\endcsname{8}
\expandafter\def\csname nv@rv2_em_worse_sink_open5\endcsname{7}
\expandafter\def\csname nv@rv2_em_worse_cal_open5\endcsname{7}
\expandafter\def\csname nv@rv2_em_clinc150_s0_top10_open5\endcsname{16.3}
\expandafter\def\csname nv@rv2_em_clinc150_s0_true10_data\endcsname{6.7}
\expandafter\def\csname nv@rv2_em_banking77_s0_top10_open5\endcsname{32.5}
\expandafter\def\csname nv@rv2_em_banking77_s0_true10_data\endcsname{13.0}
\expandafter\def\csname nv@rv2_em_tv_min_open5\endcsname{0.23}
\expandafter\def\csname nv@rv2_em_tv_max_open5\endcsname{0.30}
\expandafter\def\csname nv@rv2_est_tv_min_open5\endcsname{0.13}
\expandafter\def\csname nv@rv2_est_tv_max_open5\endcsname{0.17}
\expandafter\def\csname nv@rv8_d9_cent_clinc150_split_logk_est_open5\endcsname{$-$0.21}
\expandafter\def\csname nv@rv8_d9_cent_clinc150_split_logk_lo_open5\endcsname{$-$0.38}
\expandafter\def\csname nv@rv8_d9_cent_clinc150_split_logk_hi_open5\endcsname{$-$0.04}
\expandafter\def\csname nv@rv8_d9_cent_clinc150_split_rawerr_est_open5\endcsname{0.16}
\expandafter\def\csname nv@rv8_d9_cent_clinc150_split_rawerr_lo_open5\endcsname{0.12}
\expandafter\def\csname nv@rv8_d9_cent_clinc150_split_rawerr_hi_open5\endcsname{0.20}
\expandafter\def\csname nv@rv8_d9_cent_clinc150_same_logk_est_open5\endcsname{$-$0.39}
\expandafter\def\csname nv@rv8_d9_cent_clinc150_same_logk_lo_open5\endcsname{$-$0.57}
\expandafter\def\csname nv@rv8_d9_cent_clinc150_same_logk_hi_open5\endcsname{$-$0.20}
\expandafter\def\csname nv@rv8_d9_cent_clinc150_same_rawerr_est_open5\endcsname{0.21}
\expandafter\def\csname nv@rv8_d9_cent_clinc150_same_rawerr_lo_open5\endcsname{0.17}
\expandafter\def\csname nv@rv8_d9_cent_clinc150_same_rawerr_hi_open5\endcsname{0.25}
\expandafter\def\csname nv@rv8_d9_cent_banking77_split_logk_est_open5\endcsname{$-$0.27}
\expandafter\def\csname nv@rv8_d9_cent_banking77_split_logk_lo_open5\endcsname{$-$0.54}
\expandafter\def\csname nv@rv8_d9_cent_banking77_split_logk_hi_open5\endcsname{0.00}
\expandafter\def\csname nv@rv8_d9_cent_banking77_split_rawerr_est_open5\endcsname{0.09}
\expandafter\def\csname nv@rv8_d9_cent_banking77_split_rawerr_lo_open5\endcsname{0.06}
\expandafter\def\csname nv@rv8_d9_cent_banking77_split_rawerr_hi_open5\endcsname{0.14}
\expandafter\def\csname nv@rv8_d9_cent_banking77_same_logk_est_open5\endcsname{$-$0.54}
\expandafter\def\csname nv@rv8_d9_cent_banking77_same_logk_lo_open5\endcsname{$-$0.84}
\expandafter\def\csname nv@rv8_d9_cent_banking77_same_logk_hi_open5\endcsname{$-$0.26}
\expandafter\def\csname nv@rv8_d9_cent_banking77_same_rawerr_est_open5\endcsname{0.14}
\expandafter\def\csname nv@rv8_d9_cent_banking77_same_rawerr_lo_open5\endcsname{0.10}
\expandafter\def\csname nv@rv8_d9_cent_banking77_same_rawerr_hi_open5\endcsname{0.18}
\expandafter\def\csname nv@rv8_d9_cent_hwu64_split_logk_est_open5\endcsname{0.09}
\expandafter\def\csname nv@rv8_d9_cent_hwu64_split_logk_lo_open5\endcsname{$-$0.31}
\expandafter\def\csname nv@rv8_d9_cent_hwu64_split_logk_hi_open5\endcsname{0.42}
\expandafter\def\csname nv@rv8_d9_cent_hwu64_split_rawerr_est_open5\endcsname{0.16}
\expandafter\def\csname nv@rv8_d9_cent_hwu64_split_rawerr_lo_open5\endcsname{0.12}
\expandafter\def\csname nv@rv8_d9_cent_hwu64_split_rawerr_hi_open5\endcsname{0.20}
\expandafter\def\csname nv@rv8_d9_cent_hwu64_same_logk_est_open5\endcsname{$-$0.43}
\expandafter\def\csname nv@rv8_d9_cent_hwu64_same_logk_lo_open5\endcsname{$-$0.83}
\expandafter\def\csname nv@rv8_d9_cent_hwu64_same_logk_hi_open5\endcsname{$-$0.09}
\expandafter\def\csname nv@rv8_d9_cent_hwu64_same_rawerr_est_open5\endcsname{0.24}
\expandafter\def\csname nv@rv8_d9_cent_hwu64_same_rawerr_lo_open5\endcsname{0.20}
\expandafter\def\csname nv@rv8_d9_cent_hwu64_same_rawerr_hi_open5\endcsname{0.28}
\expandafter\def\csname nv@rv8_d9_cent_massive_en_split_logk_est_open5\endcsname{$-$0.19}
\expandafter\def\csname nv@rv8_d9_cent_massive_en_split_logk_lo_open5\endcsname{$-$0.50}
\expandafter\def\csname nv@rv8_d9_cent_massive_en_split_logk_hi_open5\endcsname{0.10}
\expandafter\def\csname nv@rv8_d9_cent_massive_en_split_rawerr_est_open5\endcsname{0.08}
\expandafter\def\csname nv@rv8_d9_cent_massive_en_split_rawerr_lo_open5\endcsname{0.06}
\expandafter\def\csname nv@rv8_d9_cent_massive_en_split_rawerr_hi_open5\endcsname{0.11}
\expandafter\def\csname nv@rv8_d9_cent_massive_en_same_logk_est_open5\endcsname{$-$0.22}
\expandafter\def\csname nv@rv8_d9_cent_massive_en_same_logk_lo_open5\endcsname{$-$0.53}
\expandafter\def\csname nv@rv8_d9_cent_massive_en_same_logk_hi_open5\endcsname{0.07}
\expandafter\def\csname nv@rv8_d9_cent_massive_en_same_rawerr_est_open5\endcsname{0.09}
\expandafter\def\csname nv@rv8_d9_cent_massive_en_same_rawerr_lo_open5\endcsname{0.06}
\expandafter\def\csname nv@rv8_d9_cent_massive_en_same_rawerr_hi_open5\endcsname{0.11}
\expandafter\def\csname nv@rv8_d9_cis_clinc150_split_logk_est_open5\endcsname{$-$0.22}
\expandafter\def\csname nv@rv8_d9_cis_clinc150_split_logk_lo_open5\endcsname{$-$0.40}
\expandafter\def\csname nv@rv8_d9_cis_clinc150_split_logk_hi_open5\endcsname{$-$0.02}
\expandafter\def\csname nv@rv8_d9_cis_clinc150_split_rawerr_est_open5\endcsname{0.23}
\expandafter\def\csname nv@rv8_d9_cis_clinc150_split_rawerr_lo_open5\endcsname{0.19}
\expandafter\def\csname nv@rv8_d9_cis_clinc150_split_rawerr_hi_open5\endcsname{0.28}
\expandafter\def\csname nv@rv8_d9_cis_clinc150_same_logk_est_open5\endcsname{$-$0.46}
\expandafter\def\csname nv@rv8_d9_cis_clinc150_same_logk_lo_open5\endcsname{$-$0.65}
\expandafter\def\csname nv@rv8_d9_cis_clinc150_same_logk_hi_open5\endcsname{$-$0.27}
\expandafter\def\csname nv@rv8_d9_cis_clinc150_same_rawerr_est_open5\endcsname{0.31}
\expandafter\def\csname nv@rv8_d9_cis_clinc150_same_rawerr_lo_open5\endcsname{0.26}
\expandafter\def\csname nv@rv8_d9_cis_clinc150_same_rawerr_hi_open5\endcsname{0.36}
\expandafter\def\csname nv@rv8_d9_cis_banking77_split_logk_est_open5\endcsname{$-$0.22}
\expandafter\def\csname nv@rv8_d9_cis_banking77_split_logk_lo_open5\endcsname{$-$0.52}
\expandafter\def\csname nv@rv8_d9_cis_banking77_split_logk_hi_open5\endcsname{0.06}
\expandafter\def\csname nv@rv8_d9_cis_banking77_split_rawerr_est_open5\endcsname{0.14}
\expandafter\def\csname nv@rv8_d9_cis_banking77_split_rawerr_lo_open5\endcsname{0.09}
\expandafter\def\csname nv@rv8_d9_cis_banking77_split_rawerr_hi_open5\endcsname{0.18}
\expandafter\def\csname nv@rv8_d9_cis_banking77_same_logk_est_open5\endcsname{$-$0.56}
\expandafter\def\csname nv@rv8_d9_cis_banking77_same_logk_lo_open5\endcsname{$-$0.88}
\expandafter\def\csname nv@rv8_d9_cis_banking77_same_logk_hi_open5\endcsname{$-$0.26}
\expandafter\def\csname nv@rv8_d9_cis_banking77_same_rawerr_est_open5\endcsname{0.20}
\expandafter\def\csname nv@rv8_d9_cis_banking77_same_rawerr_lo_open5\endcsname{0.15}
\expandafter\def\csname nv@rv8_d9_cis_banking77_same_rawerr_hi_open5\endcsname{0.24}
\expandafter\def\csname nv@rv8_d9_cis_hwu64_split_logk_est_open5\endcsname{$-$0.42}
\expandafter\def\csname nv@rv8_d9_cis_hwu64_split_logk_lo_open5\endcsname{$-$0.87}
\expandafter\def\csname nv@rv8_d9_cis_hwu64_split_logk_hi_open5\endcsname{$-$0.02}
\expandafter\def\csname nv@rv8_d9_cis_hwu64_split_rawerr_est_open5\endcsname{0.22}
\expandafter\def\csname nv@rv8_d9_cis_hwu64_split_rawerr_lo_open5\endcsname{0.18}
\expandafter\def\csname nv@rv8_d9_cis_hwu64_split_rawerr_hi_open5\endcsname{0.27}
\expandafter\def\csname nv@rv8_d9_cis_hwu64_same_logk_est_open5\endcsname{$-$0.97}
\expandafter\def\csname nv@rv8_d9_cis_hwu64_same_logk_lo_open5\endcsname{$-$1.42}
\expandafter\def\csname nv@rv8_d9_cis_hwu64_same_logk_hi_open5\endcsname{$-$0.57}
\expandafter\def\csname nv@rv8_d9_cis_hwu64_same_rawerr_est_open5\endcsname{0.31}
\expandafter\def\csname nv@rv8_d9_cis_hwu64_same_rawerr_lo_open5\endcsname{0.26}
\expandafter\def\csname nv@rv8_d9_cis_hwu64_same_rawerr_hi_open5\endcsname{0.35}
\expandafter\def\csname nv@rv8_d9_cis_massive_en_split_logk_est_open5\endcsname{$-$2.21}
\expandafter\def\csname nv@rv8_d9_cis_massive_en_split_logk_lo_open5\endcsname{$-$2.74}
\expandafter\def\csname nv@rv8_d9_cis_massive_en_split_logk_hi_open5\endcsname{$-$1.73}
\expandafter\def\csname nv@rv8_d9_cis_massive_en_split_rawerr_est_open5\endcsname{0.21}
\expandafter\def\csname nv@rv8_d9_cis_massive_en_split_rawerr_lo_open5\endcsname{0.17}
\expandafter\def\csname nv@rv8_d9_cis_massive_en_split_rawerr_hi_open5\endcsname{0.25}
\expandafter\def\csname nv@rv8_d9_cis_massive_en_same_logk_est_open5\endcsname{$-$2.24}
\expandafter\def\csname nv@rv8_d9_cis_massive_en_same_logk_lo_open5\endcsname{$-$2.78}
\expandafter\def\csname nv@rv8_d9_cis_massive_en_same_logk_hi_open5\endcsname{$-$1.76}
\expandafter\def\csname nv@rv8_d9_cis_massive_en_same_rawerr_est_open5\endcsname{0.21}
\expandafter\def\csname nv@rv8_d9_cis_massive_en_same_rawerr_lo_open5\endcsname{0.17}
\expandafter\def\csname nv@rv8_d9_cis_massive_en_same_rawerr_hi_open5\endcsname{0.26}
\expandafter\def\csname nv@rv8_d9_sink_clinc150_split_logk_est_open5\endcsname{0.00}
\expandafter\def\csname nv@rv8_d9_sink_clinc150_split_logk_lo_open5\endcsname{$-$0.17}
\expandafter\def\csname nv@rv8_d9_sink_clinc150_split_logk_hi_open5\endcsname{0.18}
\expandafter\def\csname nv@rv8_d9_sink_clinc150_split_rawerr_est_open5\endcsname{0.21}
\expandafter\def\csname nv@rv8_d9_sink_clinc150_split_rawerr_lo_open5\endcsname{0.17}
\expandafter\def\csname nv@rv8_d9_sink_clinc150_split_rawerr_hi_open5\endcsname{0.25}
\expandafter\def\csname nv@rv8_d9_sink_clinc150_same_logk_est_open5\endcsname{$-$0.20}
\expandafter\def\csname nv@rv8_d9_sink_clinc150_same_logk_lo_open5\endcsname{$-$0.38}
\expandafter\def\csname nv@rv8_d9_sink_clinc150_same_logk_hi_open5\endcsname{$-$0.01}
\expandafter\def\csname nv@rv8_d9_sink_clinc150_same_rawerr_est_open5\endcsname{0.28}
\expandafter\def\csname nv@rv8_d9_sink_clinc150_same_rawerr_lo_open5\endcsname{0.23}
\expandafter\def\csname nv@rv8_d9_sink_clinc150_same_rawerr_hi_open5\endcsname{0.32}
\expandafter\def\csname nv@rv8_d9_sink_banking77_split_logk_est_open5\endcsname{0.03}
\expandafter\def\csname nv@rv8_d9_sink_banking77_split_logk_lo_open5\endcsname{$-$0.26}
\expandafter\def\csname nv@rv8_d9_sink_banking77_split_logk_hi_open5\endcsname{0.32}
\expandafter\def\csname nv@rv8_d9_sink_banking77_split_rawerr_est_open5\endcsname{0.15}
\expandafter\def\csname nv@rv8_d9_sink_banking77_split_rawerr_lo_open5\endcsname{0.11}
\expandafter\def\csname nv@rv8_d9_sink_banking77_split_rawerr_hi_open5\endcsname{0.19}
\expandafter\def\csname nv@rv8_d9_sink_banking77_same_logk_est_open5\endcsname{$-$0.28}
\expandafter\def\csname nv@rv8_d9_sink_banking77_same_logk_lo_open5\endcsname{$-$0.59}
\expandafter\def\csname nv@rv8_d9_sink_banking77_same_logk_hi_open5\endcsname{0.01}
\expandafter\def\csname nv@rv8_d9_sink_banking77_same_rawerr_est_open5\endcsname{0.21}
\expandafter\def\csname nv@rv8_d9_sink_banking77_same_rawerr_lo_open5\endcsname{0.16}
\expandafter\def\csname nv@rv8_d9_sink_banking77_same_rawerr_hi_open5\endcsname{0.25}
\expandafter\def\csname nv@rv8_d9_sink_hwu64_split_logk_est_open5\endcsname{0.10}
\expandafter\def\csname nv@rv8_d9_sink_hwu64_split_logk_lo_open5\endcsname{$-$0.36}
\expandafter\def\csname nv@rv8_d9_sink_hwu64_split_logk_hi_open5\endcsname{0.50}
\expandafter\def\csname nv@rv8_d9_sink_hwu64_split_rawerr_est_open5\endcsname{0.18}
\expandafter\def\csname nv@rv8_d9_sink_hwu64_split_rawerr_lo_open5\endcsname{0.14}
\expandafter\def\csname nv@rv8_d9_sink_hwu64_split_rawerr_hi_open5\endcsname{0.23}
\expandafter\def\csname nv@rv8_d9_sink_hwu64_same_logk_est_open5\endcsname{$-$0.42}
\expandafter\def\csname nv@rv8_d9_sink_hwu64_same_logk_lo_open5\endcsname{$-$0.89}
\expandafter\def\csname nv@rv8_d9_sink_hwu64_same_logk_hi_open5\endcsname{$-$0.03}
\expandafter\def\csname nv@rv8_d9_sink_hwu64_same_rawerr_est_open5\endcsname{0.26}
\expandafter\def\csname nv@rv8_d9_sink_hwu64_same_rawerr_lo_open5\endcsname{0.21}
\expandafter\def\csname nv@rv8_d9_sink_hwu64_same_rawerr_hi_open5\endcsname{0.31}
\expandafter\def\csname nv@rv8_d9_sink_massive_en_split_logk_est_open5\endcsname{$-$1.99}
\expandafter\def\csname nv@rv8_d9_sink_massive_en_split_logk_lo_open5\endcsname{$-$2.43}
\expandafter\def\csname nv@rv8_d9_sink_massive_en_split_logk_hi_open5\endcsname{$-$1.56}
\expandafter\def\csname nv@rv8_d9_sink_massive_en_split_rawerr_est_open5\endcsname{0.15}
\expandafter\def\csname nv@rv8_d9_sink_massive_en_split_rawerr_lo_open5\endcsname{0.12}
\expandafter\def\csname nv@rv8_d9_sink_massive_en_split_rawerr_hi_open5\endcsname{0.19}
\expandafter\def\csname nv@rv8_d9_sink_massive_en_same_logk_est_open5\endcsname{$-$2.01}
\expandafter\def\csname nv@rv8_d9_sink_massive_en_same_logk_lo_open5\endcsname{$-$2.45}
\expandafter\def\csname nv@rv8_d9_sink_massive_en_same_logk_hi_open5\endcsname{$-$1.58}
\expandafter\def\csname nv@rv8_d9_sink_massive_en_same_rawerr_est_open5\endcsname{0.16}
\expandafter\def\csname nv@rv8_d9_sink_massive_en_same_rawerr_lo_open5\endcsname{0.12}
\expandafter\def\csname nv@rv8_d9_sink_massive_en_same_rawerr_hi_open5\endcsname{0.19}
\expandafter\def\csname nv@rv8_d9_split_logk_le0_open5\endcsname{8}
\expandafter\def\csname nv@rv8_d9_split_logk_hi_below_open5\endcsname{9}
\expandafter\def\csname nv@rv8_d9_split_rawerr_pos_open5\endcsname{12}
\expandafter\def\csname nv@rv8_d9_same_logk_le0_open5\endcsname{12}
\expandafter\def\csname nv@rv8_d9_same_logk_hi_below_open5\endcsname{12}
\expandafter\def\csname nv@rv8_d9_same_rawerr_pos_open5\endcsname{12}
\expandafter\def\csname nv@rv8_d9_avg_logk_le0_open5\endcsname{12}
\expandafter\def\csname nv@rv8_d9_avg_logk_hi_below_open5\endcsname{12}
\expandafter\def\csname nv@rv8_d9_avg_rawerr_pos_open5\endcsname{12}
\expandafter\def\csname nv@rv8_d9_cells_data\endcsname{12}
\expandafter\def\csname nv@rv8_d9_split_logk_min_open5\endcsname{$-$2.21}
\expandafter\def\csname nv@rv8_d9_split_logk_max_open5\endcsname{0.10}
\expandafter\def\csname nv@rv8_d9_split_logk_hi_max_open5\endcsname{0.50}
\expandafter\def\csname nv@rv8_d9_split_rawerr_min_open5\endcsname{0.08}
\expandafter\def\csname nv@rv8_d9_split_rawerr_max_open5\endcsname{0.23}
\expandafter\def\csname nv@rv8_d9_shift_min_open5\endcsname{0.02}
\expandafter\def\csname nv@rv8_d9_shift_max_open5\endcsname{0.55}
\expandafter\def\csname nv@rv8_d9_atten_min_open5\endcsname{0.67}
\expandafter\def\csname nv@rv8_d9_atten_max_open5\endcsname{0.98}
\expandafter\def\csname nv@rv8_d9_npos_open5\endcsname{4}
\expandafter\def\csname nv@rv8_d9_1_verdict_data\endcsname{not supported}
\expandafter\def\csname nv@rv8_d9_2_verdict_data\endcsname{supported}
\expandafter\def\csname nv@rv8_d9_3_verdict_data\endcsname{supported}
\expandafter\def\csname nv@rv8_s6_clinc150_sinkmlls_s0_open5\endcsname{0.5}
\expandafter\def\csname nv@rv8_s6_clinc150_calmlls_s0_open5\endcsname{$-$0.6}
\expandafter\def\csname nv@rv8_s6_tv_clinc150_est_s0_open5\endcsname{0.13}
\expandafter\def\csname nv@rv8_s6_tv_clinc150_bbse_s0_open5\endcsname{0.35}
\expandafter\def\csname nv@rv8_s6_tv_clinc150_mlls_s0_open5\endcsname{0.14}
\expandafter\def\csname nv@rv8_s6_clinc150_sinkmlls_s05_open5\endcsname{0.6}
\expandafter\def\csname nv@rv8_s6_clinc150_calmlls_s05_open5\endcsname{0.5}
\expandafter\def\csname nv@rv8_s6_tv_clinc150_est_s05_open5\endcsname{0.16}
\expandafter\def\csname nv@rv8_s6_tv_clinc150_bbse_s05_open5\endcsname{0.36}
\expandafter\def\csname nv@rv8_s6_tv_clinc150_mlls_s05_open5\endcsname{0.15}
\expandafter\def\csname nv@rv8_s6_clinc150_sinkmlls_s1_open5\endcsname{0.8}
\expandafter\def\csname nv@rv8_s6_clinc150_calmlls_s1_open5\endcsname{4.4}
\expandafter\def\csname nv@rv8_s6_tv_clinc150_est_s1_open5\endcsname{0.18}
\expandafter\def\csname nv@rv8_s6_tv_clinc150_bbse_s1_open5\endcsname{0.36}
\expandafter\def\csname nv@rv8_s6_tv_clinc150_mlls_s1_open5\endcsname{0.14}
\expandafter\def\csname nv@rv8_s6_clinc150_sinkmlls_s15_open5\endcsname{2.7}
\expandafter\def\csname nv@rv8_s6_clinc150_calmlls_s15_open5\endcsname{4.2}
\expandafter\def\csname nv@rv8_s6_tv_clinc150_est_s15_open5\endcsname{0.18}
\expandafter\def\csname nv@rv8_s6_tv_clinc150_bbse_s15_open5\endcsname{0.31}
\expandafter\def\csname nv@rv8_s6_tv_clinc150_mlls_s15_open5\endcsname{0.08}
\expandafter\def\csname nv@rv8_s6_banking77_sinkmlls_s0_open5\endcsname{$-$0.8}
\expandafter\def\csname nv@rv8_s6_banking77_calmlls_s0_open5\endcsname{$-$1.0}
\expandafter\def\csname nv@rv8_s6_tv_banking77_est_s0_open5\endcsname{0.14}
\expandafter\def\csname nv@rv8_s6_tv_banking77_bbse_s0_open5\endcsname{0.26}
\expandafter\def\csname nv@rv8_s6_tv_banking77_mlls_s0_open5\endcsname{0.12}
\expandafter\def\csname nv@rv8_s6_banking77_sinkmlls_s05_open5\endcsname{0.0}
\expandafter\def\csname nv@rv8_s6_banking77_calmlls_s05_open5\endcsname{0.8}
\expandafter\def\csname nv@rv8_s6_tv_banking77_est_s05_open5\endcsname{0.17}
\expandafter\def\csname nv@rv8_s6_tv_banking77_bbse_s05_open5\endcsname{0.32}
\expandafter\def\csname nv@rv8_s6_tv_banking77_mlls_s05_open5\endcsname{0.13}
\expandafter\def\csname nv@rv8_s6_banking77_sinkmlls_s1_open5\endcsname{2.2}
\expandafter\def\csname nv@rv8_s6_banking77_calmlls_s1_open5\endcsname{4.7}
\expandafter\def\csname nv@rv8_s6_tv_banking77_est_s1_open5\endcsname{0.19}
\expandafter\def\csname nv@rv8_s6_tv_banking77_bbse_s1_open5\endcsname{0.34}
\expandafter\def\csname nv@rv8_s6_tv_banking77_mlls_s1_open5\endcsname{0.11}
\expandafter\def\csname nv@rv8_s6_banking77_sinkmlls_s15_open5\endcsname{12.1}
\expandafter\def\csname nv@rv8_s6_banking77_calmlls_s15_open5\endcsname{12.9}
\expandafter\def\csname nv@rv8_s6_tv_banking77_est_s15_open5\endcsname{0.37}
\expandafter\def\csname nv@rv8_s6_tv_banking77_bbse_s15_open5\endcsname{0.36}
\expandafter\def\csname nv@rv8_s6_tv_banking77_mlls_s15_open5\endcsname{0.10}
\expandafter\def\csname nv@rv8_s6_tv_est_min_open5\endcsname{0.13}
\expandafter\def\csname nv@rv8_s6_tv_est_max_open5\endcsname{0.37}
\expandafter\def\csname nv@rv8_s6_tv_bbse_min_open5\endcsname{0.26}
\expandafter\def\csname nv@rv8_s6_tv_bbse_max_open5\endcsname{0.36}
\expandafter\def\csname nv@rv8_s6_tv_mlls_min_open5\endcsname{0.08}
\expandafter\def\csname nv@rv8_s6_tv_mlls_max_open5\endcsname{0.15}
\expandafter\def\csname nv@rv8_s6_tv_mlls_s15_min_open5\endcsname{0.08}
\expandafter\def\csname nv@rv8_s6_tv_mlls_s15_max_open5\endcsname{0.10}
\expandafter\def\csname nv@rv8_s6_cells_data\endcsname{8}
\expandafter\def\csname nv@rv8_s6_1_cells_open5\endcsname{7}
\expandafter\def\csname nv@rv8_s6_2_cells_open5\endcsname{1}
\expandafter\def\csname nv@rv8_s6_1_enc_cells_open5\endcsname{35}
\expandafter\def\csname nv@rv8_s6_enc_cells_open5\endcsname{40}
\expandafter\def\csname nv@rv8_s6_sinkbbse_min_open5\endcsname{$-$19.5}
\expandafter\def\csname nv@rv8_s6_sinkbbse_max_open5\endcsname{$-$9.5}
\expandafter\def\csname nv@rv8_s6_keep_sinkmlls_clinc150_s1_open5\endcsname{17}
\expandafter\def\csname nv@rv8_s6_keep_sinkmlls_clinc150_s15_open5\endcsname{64}
\expandafter\def\csname nv@rv8_s6_keep_sinkmlls_banking77_s1_open5\endcsname{42}
\expandafter\def\csname nv@rv8_s6_keep_sinkmlls_banking77_s15_open5\endcsname{76}
\expandafter\def\csname nv@rv8_s6_keep_sinkmlls_min_open5\endcsname{17}
\expandafter\def\csname nv@rv8_s6_keep_sinkmlls_max_open5\endcsname{76}
\expandafter\def\csname nv@rv8_s6_3_cells_open5\endcsname{2}
\expandafter\def\csname nv@rv8_s6_4_diff_clinc150_open5\endcsname{$-$3.7}
\expandafter\def\csname nv@rv8_s6_4_diff_banking77_open5\endcsname{$-$4.3}
\expandafter\def\csname nv@rv8_s6_keep_calmlls_min_open5\endcsname{68}
\expandafter\def\csname nv@rv8_s6_keep_calmlls_max_open5\endcsname{77}
\expandafter\def\csname nv@rv8_s6_keep_calest_min_open5\endcsname{15}
\expandafter\def\csname nv@rv8_s6_keep_calest_max_open5\endcsname{69}
\expandafter\def\csname nv@rv8_s6_calmlls_beats_est_open5\endcsname{4}
\expandafter\def\csname nv@rv8_s6_1_verdict_data\endcsname{supported}
\expandafter\def\csname nv@rv8_s6_2_verdict_data\endcsname{not supported}
\expandafter\def\csname nv@rv8_s6_3_verdict_data\endcsname{not supported}
\expandafter\def\csname nv@rv8_s6_4_verdict_data\endcsname{not supported}
\expandafter\def\csname nv@rv8_s6_valpc_min_data\endcsname{4}
\expandafter\def\csname nv@rv8_s6_valpc_max_data\endcsname{20}
\expandafter\def\csname nv@mf1_open25_nmodels_open5\endcsname{5}
\expandafter\def\csname nv@mf1_open25_ndatasets_open5\endcsname{4}
\expandafter\def\csname nv@mf1_open25_ncells_open5\endcsname{20}
\expandafter\def\csname nv@mf1_open25_optprior_open5\endcsname{1.1}
\expandafter\def\csname nv@mf1_open25_optprior_lo_open5\endcsname{0.6}
\expandafter\def\csname nv@mf1_open25_optprior_hi_open5\endcsname{1.7}
\expandafter\def\csname nv@mf1_open25_optprior_ngain_open5\endcsname{16}
\expandafter\def\csname nv@mf1_open25_optprior_ncells_open5\endcsname{20}
\expandafter\def\csname nv@mf1_open25_csls_open5\endcsname{$-$0.4}
\expandafter\def\csname nv@mf1_open25_csls_lo_open5\endcsname{$-$0.8}
\expandafter\def\csname nv@mf1_open25_csls_hi_open5\endcsname{$-$0.1}
\expandafter\def\csname nv@mf1_open25_csls_ngain_open5\endcsname{12}
\expandafter\def\csname nv@mf1_open25_csls_ncells_open5\endcsname{20}
\expandafter\def\csname nv@mf1_open25_is_open5\endcsname{1.4}
\expandafter\def\csname nv@mf1_open25_is_lo_open5\endcsname{0.9}
\expandafter\def\csname nv@mf1_open25_is_hi_open5\endcsname{1.9}
\expandafter\def\csname nv@mf1_open25_is_ngain_open5\endcsname{15}
\expandafter\def\csname nv@mf1_open25_is_ncells_open5\endcsname{20}
\expandafter\def\csname nv@mf1_open25_sink_open5\endcsname{2.4}
\expandafter\def\csname nv@mf1_open25_sink_lo_open5\endcsname{1.6}
\expandafter\def\csname nv@mf1_open25_sink_hi_open5\endcsname{3.4}
\expandafter\def\csname nv@mf1_open25_sink_ngain_open5\endcsname{15}
\expandafter\def\csname nv@mf1_open25_sink_ncells_open5\endcsname{20}
\expandafter\def\csname nv@mf1_open25_knn_open5\endcsname{5.9}
\expandafter\def\csname nv@mf1_open25_knn_lo_open5\endcsname{4.9}
\expandafter\def\csname nv@mf1_open25_knn_hi_open5\endcsname{7.0}
\expandafter\def\csname nv@mf1_open25_knn_ngain_open5\endcsname{20}
\expandafter\def\csname nv@mf1_open25_knn_ncells_open5\endcsname{20}
\expandafter\def\csname nv@mf1_open25_t3a_open5\endcsname{7.9}
\expandafter\def\csname nv@mf1_open25_t3a_lo_open5\endcsname{6.4}
\expandafter\def\csname nv@mf1_open25_t3a_hi_open5\endcsname{9.6}
\expandafter\def\csname nv@mf1_open25_t3a_ngain_open5\endcsname{20}
\expandafter\def\csname nv@mf1_open25_t3a_ncells_open5\endcsname{20}
\expandafter\def\csname nv@mf1_open25_cent_open5\endcsname{2.3}
\expandafter\def\csname nv@mf1_open25_cent_lo_open5\endcsname{1.5}
\expandafter\def\csname nv@mf1_open25_cent_hi_open5\endcsname{3.1}
\expandafter\def\csname nv@mf1_open25_cent_ngain_open5\endcsname{19}
\expandafter\def\csname nv@mf1_open25_cent_ncells_open5\endcsname{20}
\expandafter\def\csname nv@mf1_open25_white_open5\endcsname{1.0}
\expandafter\def\csname nv@mf1_open25_white_lo_open5\endcsname{0.6}
\expandafter\def\csname nv@mf1_open25_white_hi_open5\endcsname{1.5}
\expandafter\def\csname nv@mf1_open25_white_ngain_open5\endcsname{17}
\expandafter\def\csname nv@mf1_open25_white_ncells_open5\endcsname{20}
\expandafter\def\csname nv@mf1_open25_cis_open5\endcsname{2.3}
\expandafter\def\csname nv@mf1_open25_cis_lo_open5\endcsname{1.7}
\expandafter\def\csname nv@mf1_open25_cis_hi_open5\endcsname{3.2}
\expandafter\def\csname nv@mf1_open25_cis_ngain_open5\endcsname{15}
\expandafter\def\csname nv@mf1_open25_cis_ncells_open5\endcsname{20}
\expandafter\def\csname nv@mf1_open25_proto_open5\endcsname{4.6}
\expandafter\def\csname nv@mf1_open25_proto_lo_open5\endcsname{3.3}
\expandafter\def\csname nv@mf1_open25_proto_hi_open5\endcsname{6.2}
\expandafter\def\csname nv@mf1_open25_proto_ngain_open5\endcsname{18}
\expandafter\def\csname nv@mf1_open25_proto_ncells_open5\endcsname{20}
\expandafter\def\csname nv@mf1_open26_nmodels_data\endcsname{15}
\expandafter\def\csname nv@mf1_open26_ndatasets_data\endcsname{6}
\expandafter\def\csname nv@mf1_open26_ncells_data\endcsname{81}
\expandafter\def\csname nv@mf1_open26_optprior_data\endcsname{1.9}
\expandafter\def\csname nv@mf1_open26_optprior_lo_data\endcsname{1.2}
\expandafter\def\csname nv@mf1_open26_optprior_hi_data\endcsname{2.7}
\expandafter\def\csname nv@mf1_open26_optprior_ngain_data\endcsname{51}
\expandafter\def\csname nv@mf1_open26_optprior_ncells_data\endcsname{81}
\expandafter\def\csname nv@mf1_open26_csls_data\endcsname{1.0}
\expandafter\def\csname nv@mf1_open26_csls_lo_data\endcsname{0.8}
\expandafter\def\csname nv@mf1_open26_csls_hi_data\endcsname{1.2}
\expandafter\def\csname nv@mf1_open26_csls_ngain_data\endcsname{70}
\expandafter\def\csname nv@mf1_open26_csls_ncells_data\endcsname{81}
\expandafter\def\csname nv@mf1_open26_is_data\endcsname{4.4}
\expandafter\def\csname nv@mf1_open26_is_lo_data\endcsname{3.6}
\expandafter\def\csname nv@mf1_open26_is_hi_data\endcsname{5.2}
\expandafter\def\csname nv@mf1_open26_is_ngain_data\endcsname{72}
\expandafter\def\csname nv@mf1_open26_is_ncells_data\endcsname{81}
\expandafter\def\csname nv@mf1_open26_sink_data\endcsname{3.2}
\expandafter\def\csname nv@mf1_open26_sink_lo_data\endcsname{2.1}
\expandafter\def\csname nv@mf1_open26_sink_hi_data\endcsname{4.1}
\expandafter\def\csname nv@mf1_open26_sink_ngain_data\endcsname{60}
\expandafter\def\csname nv@mf1_open26_sink_ncells_data\endcsname{81}
\expandafter\def\csname nv@mf1_open26_knn_data\endcsname{5.1}
\expandafter\def\csname nv@mf1_open26_knn_lo_data\endcsname{4.4}
\expandafter\def\csname nv@mf1_open26_knn_hi_data\endcsname{5.9}
\expandafter\def\csname nv@mf1_open26_knn_ngain_data\endcsname{76}
\expandafter\def\csname nv@mf1_open26_knn_ncells_data\endcsname{81}
\expandafter\def\csname nv@mf1_open26_em_data\endcsname{$-$12.1}
\expandafter\def\csname nv@mf1_open26_em_lo_data\endcsname{$-$13.9}
\expandafter\def\csname nv@mf1_open26_em_hi_data\endcsname{$-$10.1}
\expandafter\def\csname nv@mf1_open26_em_ngain_data\endcsname{1}
\expandafter\def\csname nv@mf1_open26_em_ncells_data\endcsname{81}
\expandafter\def\csname nv@mf1_open26_rawprior_data\endcsname{0.4}
\expandafter\def\csname nv@mf1_open26_rawprior_lo_data\endcsname{0.1}
\expandafter\def\csname nv@mf1_open26_rawprior_hi_data\endcsname{0.8}
\expandafter\def\csname nv@mf1_open26_rawprior_ngain_data\endcsname{43}
\expandafter\def\csname nv@mf1_open26_rawprior_ncells_data\endcsname{81}
\expandafter\def\csname nv@mf1_open26_isprior_data\endcsname{6.4}
\expandafter\def\csname nv@mf1_open26_isprior_lo_data\endcsname{5.6}
\expandafter\def\csname nv@mf1_open26_isprior_hi_data\endcsname{7.1}
\expandafter\def\csname nv@mf1_open26_isprior_ngain_data\endcsname{81}
\expandafter\def\csname nv@mf1_open26_isprior_ncells_data\endcsname{81}
\expandafter\def\csname nv@mf1_open26_sinkprior_data\endcsname{8.2}
\expandafter\def\csname nv@mf1_open26_sinkprior_lo_data\endcsname{7.3}
\expandafter\def\csname nv@mf1_open26_sinkprior_hi_data\endcsname{9.1}
\expandafter\def\csname nv@mf1_open26_sinkprior_ngain_data\endcsname{80}
\expandafter\def\csname nv@mf1_open26_sinkprior_ncells_data\endcsname{81}
\expandafter\def\csname nv@mf1_open26_knnprior_data\endcsname{6.9}
\expandafter\def\csname nv@mf1_open26_knnprior_lo_data\endcsname{6.1}
\expandafter\def\csname nv@mf1_open26_knnprior_hi_data\endcsname{7.7}
\expandafter\def\csname nv@mf1_open26_knnprior_ngain_data\endcsname{81}
\expandafter\def\csname nv@mf1_open26_knnprior_ncells_data\endcsname{81}
\expandafter\def\csname nv@mf1_apiemb_nmodels_api3\endcsname{3}
\expandafter\def\csname nv@mf1_apiemb_ndatasets_api3\endcsname{4}
\expandafter\def\csname nv@mf1_apiemb_ncells_api3\endcsname{12}
\expandafter\def\csname nv@mf1_apiemb_optprior_api3\endcsname{0.0}
\expandafter\def\csname nv@mf1_apiemb_optprior_lo_api3\endcsname{$-$0.6}
\expandafter\def\csname nv@mf1_apiemb_optprior_hi_api3\endcsname{0.5}
\expandafter\def\csname nv@mf1_apiemb_optprior_ngain_api3\endcsname{7}
\expandafter\def\csname nv@mf1_apiemb_optprior_ncells_api3\endcsname{12}
\expandafter\def\csname nv@mf1_apiemb_csls_api3\endcsname{$-$0.9}
\expandafter\def\csname nv@mf1_apiemb_csls_lo_api3\endcsname{$-$1.5}
\expandafter\def\csname nv@mf1_apiemb_csls_hi_api3\endcsname{$-$0.5}
\expandafter\def\csname nv@mf1_apiemb_csls_ngain_api3\endcsname{5}
\expandafter\def\csname nv@mf1_apiemb_csls_ncells_api3\endcsname{12}
\expandafter\def\csname nv@mf1_apiemb_is_api3\endcsname{0.0}
\expandafter\def\csname nv@mf1_apiemb_is_lo_api3\endcsname{$-$0.6}
\expandafter\def\csname nv@mf1_apiemb_is_hi_api3\endcsname{0.6}
\expandafter\def\csname nv@mf1_apiemb_is_ngain_api3\endcsname{7}
\expandafter\def\csname nv@mf1_apiemb_is_ncells_api3\endcsname{12}
\expandafter\def\csname nv@mf1_apiemb_sink_api3\endcsname{0.5}
\expandafter\def\csname nv@mf1_apiemb_sink_lo_api3\endcsname{$-$0.8}
\expandafter\def\csname nv@mf1_apiemb_sink_hi_api3\endcsname{1.3}
\expandafter\def\csname nv@mf1_apiemb_sink_ngain_api3\endcsname{9}
\expandafter\def\csname nv@mf1_apiemb_sink_ncells_api3\endcsname{12}
\expandafter\def\csname nv@mf1_apiemb_knn_api3\endcsname{3.5}
\expandafter\def\csname nv@mf1_apiemb_knn_lo_api3\endcsname{1.4}
\expandafter\def\csname nv@mf1_apiemb_knn_hi_api3\endcsname{4.9}
\expandafter\def\csname nv@mf1_apiemb_knn_ngain_api3\endcsname{11}
\expandafter\def\csname nv@mf1_apiemb_knn_ncells_api3\endcsname{12}
\expandafter\def\csname nv@mf1_apiemb_t3a_api3\endcsname{4.7}
\expandafter\def\csname nv@mf1_apiemb_t3a_lo_api3\endcsname{1.6}
\expandafter\def\csname nv@mf1_apiemb_t3a_hi_api3\endcsname{6.9}
\expandafter\def\csname nv@mf1_apiemb_t3a_ngain_api3\endcsname{11}
\expandafter\def\csname nv@mf1_apiemb_t3a_ncells_api3\endcsname{12}
\expandafter\def\csname nv@mf1_apiemb_cent_api3\endcsname{0.9}
\expandafter\def\csname nv@mf1_apiemb_cent_lo_api3\endcsname{0.1}
\expandafter\def\csname nv@mf1_apiemb_cent_hi_api3\endcsname{1.3}
\expandafter\def\csname nv@mf1_apiemb_cent_ngain_api3\endcsname{11}
\expandafter\def\csname nv@mf1_apiemb_cent_ncells_api3\endcsname{12}
\expandafter\def\csname nv@mf1_apiemb_white_api3\endcsname{$-$0.8}
\expandafter\def\csname nv@mf1_apiemb_white_lo_api3\endcsname{$-$1.3}
\expandafter\def\csname nv@mf1_apiemb_white_hi_api3\endcsname{$-$0.5}
\expandafter\def\csname nv@mf1_apiemb_white_ngain_api3\endcsname{6}
\expandafter\def\csname nv@mf1_apiemb_white_ncells_api3\endcsname{12}
\expandafter\def\csname nv@mf1_apiemb_cis_api3\endcsname{0.8}
\expandafter\def\csname nv@mf1_apiemb_cis_lo_api3\endcsname{$-$0.2}
\expandafter\def\csname nv@mf1_apiemb_cis_hi_api3\endcsname{1.5}
\expandafter\def\csname nv@mf1_apiemb_cis_ngain_api3\endcsname{10}
\expandafter\def\csname nv@mf1_apiemb_cis_ncells_api3\endcsname{12}
\expandafter\def\csname nv@mf1_apiemb_proto_api3\endcsname{2.4}
\expandafter\def\csname nv@mf1_apiemb_proto_lo_api3\endcsname{0.8}
\expandafter\def\csname nv@mf1_apiemb_proto_hi_api3\endcsname{3.3}
\expandafter\def\csname nv@mf1_apiemb_proto_ngain_api3\endcsname{11}
\expandafter\def\csname nv@mf1_apiemb_proto_ncells_api3\endcsname{12}
\expandafter\def\csname nv@mf1_decopen_nmodels_data\endcsname{4}
\expandafter\def\csname nv@mf1_decopen_ndatasets_data\endcsname{6}
\expandafter\def\csname nv@mf1_decopen_ncells_data\endcsname{24}
\expandafter\def\csname nv@mf1_decopen_optprior_data\endcsname{1.8}
\expandafter\def\csname nv@mf1_decopen_optprior_lo_data\endcsname{1.0}
\expandafter\def\csname nv@mf1_decopen_optprior_hi_data\endcsname{2.5}
\expandafter\def\csname nv@mf1_decopen_optprior_ngain_data\endcsname{14}
\expandafter\def\csname nv@mf1_decopen_optprior_ncells_data\endcsname{24}
\expandafter\def\csname nv@mf1_decopen_csls_data\endcsname{1.4}
\expandafter\def\csname nv@mf1_decopen_csls_lo_data\endcsname{0.9}
\expandafter\def\csname nv@mf1_decopen_csls_hi_data\endcsname{1.7}
\expandafter\def\csname nv@mf1_decopen_csls_ngain_data\endcsname{17}
\expandafter\def\csname nv@mf1_decopen_csls_ncells_data\endcsname{24}
\expandafter\def\csname nv@mf1_decopen_is_data\endcsname{3.2}
\expandafter\def\csname nv@mf1_decopen_is_lo_data\endcsname{1.6}
\expandafter\def\csname nv@mf1_decopen_is_hi_data\endcsname{4.1}
\expandafter\def\csname nv@mf1_decopen_is_ngain_data\endcsname{19}
\expandafter\def\csname nv@mf1_decopen_is_ncells_data\endcsname{24}
\expandafter\def\csname nv@mf1_decopen_sink_data\endcsname{0.3}
\expandafter\def\csname nv@mf1_decopen_sink_lo_data\endcsname{$-$2.4}
\expandafter\def\csname nv@mf1_decopen_sink_hi_data\endcsname{3.0}
\expandafter\def\csname nv@mf1_decopen_sink_ngain_data\endcsname{13}
\expandafter\def\csname nv@mf1_decopen_sink_ncells_data\endcsname{24}
\expandafter\def\csname nv@mf1_decopen_knn_data\endcsname{3.9}
\expandafter\def\csname nv@mf1_decopen_knn_lo_data\endcsname{1.9}
\expandafter\def\csname nv@mf1_decopen_knn_hi_data\endcsname{5.0}
\expandafter\def\csname nv@mf1_decopen_knn_ngain_data\endcsname{19}
\expandafter\def\csname nv@mf1_decopen_knn_ncells_data\endcsname{24}
\expandafter\def\csname nv@mf1_decopen_t3a_data\endcsname{2.7}
\expandafter\def\csname nv@mf1_decopen_t3a_lo_data\endcsname{1.4}
\expandafter\def\csname nv@mf1_decopen_t3a_hi_data\endcsname{3.6}
\expandafter\def\csname nv@mf1_decopen_t3a_ngain_data\endcsname{19}
\expandafter\def\csname nv@mf1_decopen_t3a_ncells_data\endcsname{24}
\expandafter\def\csname nv@mf1_decopen_em_data\endcsname{$-$28.1}
\expandafter\def\csname nv@mf1_decopen_em_lo_data\endcsname{$-$48.6}
\expandafter\def\csname nv@mf1_decopen_em_hi_data\endcsname{$-$7.6}
\expandafter\def\csname nv@mf1_decopen_em_ngain_data\endcsname{1}
\expandafter\def\csname nv@mf1_decopen_em_ncells_data\endcsname{24}
\expandafter\def\csname nv@mf1_decopen_rawprior_data\endcsname{$-$0.3}
\expandafter\def\csname nv@mf1_decopen_rawprior_lo_data\endcsname{$-$1.2}
\expandafter\def\csname nv@mf1_decopen_rawprior_hi_data\endcsname{0.5}
\expandafter\def\csname nv@mf1_decopen_rawprior_ngain_data\endcsname{9}
\expandafter\def\csname nv@mf1_decopen_rawprior_ncells_data\endcsname{24}
\expandafter\def\csname nv@mf1_decopen_isprior_data\endcsname{5.3}
\expandafter\def\csname nv@mf1_decopen_isprior_lo_data\endcsname{3.9}
\expandafter\def\csname nv@mf1_decopen_isprior_hi_data\endcsname{6.6}
\expandafter\def\csname nv@mf1_decopen_isprior_ngain_data\endcsname{24}
\expandafter\def\csname nv@mf1_decopen_isprior_ncells_data\endcsname{24}
\expandafter\def\csname nv@mf1_decopen_sinkprior_data\endcsname{4.7}
\expandafter\def\csname nv@mf1_decopen_sinkprior_lo_data\endcsname{2.8}
\expandafter\def\csname nv@mf1_decopen_sinkprior_hi_data\endcsname{6.6}
\expandafter\def\csname nv@mf1_decopen_sinkprior_ngain_data\endcsname{19}
\expandafter\def\csname nv@mf1_decopen_sinkprior_ncells_data\endcsname{24}
\expandafter\def\csname nv@mf1_decopen_knnprior_data\endcsname{5.2}
\expandafter\def\csname nv@mf1_decopen_knnprior_lo_data\endcsname{3.6}
\expandafter\def\csname nv@mf1_decopen_knnprior_hi_data\endcsname{6.6}
\expandafter\def\csname nv@mf1_decopen_knnprior_ngain_data\endcsname{23}
\expandafter\def\csname nv@mf1_decopen_knnprior_ncells_data\endcsname{24}
\expandafter\def\csname nv@mf1_decopen_t3aprior_data\endcsname{3.8}
\expandafter\def\csname nv@mf1_decopen_t3aprior_lo_data\endcsname{2.4}
\expandafter\def\csname nv@mf1_decopen_t3aprior_hi_data\endcsname{4.7}
\expandafter\def\csname nv@mf1_decopen_t3aprior_ngain_data\endcsname{23}
\expandafter\def\csname nv@mf1_decopen_t3aprior_ncells_data\endcsname{24}
\expandafter\def\csname nv@mf1_decapi_nmodels_data\endcsname{10}
\expandafter\def\csname nv@mf1_decapi_ndatasets_data\endcsname{10}
\expandafter\def\csname nv@mf1_decapi_ncells_data\endcsname{58}
\expandafter\def\csname nv@mf1_decapi_optprior_data\endcsname{$-$2.0}
\expandafter\def\csname nv@mf1_decapi_optprior_lo_data\endcsname{$-$3.3}
\expandafter\def\csname nv@mf1_decapi_optprior_hi_data\endcsname{$-$0.7}
\expandafter\def\csname nv@mf1_decapi_optprior_ngain_data\endcsname{17}
\expandafter\def\csname nv@mf1_decapi_optprior_ncells_data\endcsname{58}
\expandafter\def\csname nv@mf1_decapi_csls_data\endcsname{$-$1.2}
\expandafter\def\csname nv@mf1_decapi_csls_lo_data\endcsname{$-$2.8}
\expandafter\def\csname nv@mf1_decapi_csls_hi_data\endcsname{0.0}
\expandafter\def\csname nv@mf1_decapi_csls_ngain_data\endcsname{17}
\expandafter\def\csname nv@mf1_decapi_csls_ncells_data\endcsname{58}
\expandafter\def\csname nv@mf1_decapi_is_data\endcsname{$-$2.3}
\expandafter\def\csname nv@mf1_decapi_is_lo_data\endcsname{$-$3.1}
\expandafter\def\csname nv@mf1_decapi_is_hi_data\endcsname{$-$1.3}
\expandafter\def\csname nv@mf1_decapi_is_ngain_data\endcsname{17}
\expandafter\def\csname nv@mf1_decapi_is_ncells_data\endcsname{58}
\expandafter\def\csname nv@mf1_decapi_sink_data\endcsname{$-$10.2}
\expandafter\def\csname nv@mf1_decapi_sink_lo_data\endcsname{$-$12.9}
\expandafter\def\csname nv@mf1_decapi_sink_hi_data\endcsname{$-$6.1}
\expandafter\def\csname nv@mf1_decapi_sink_ngain_data\endcsname{3}
\expandafter\def\csname nv@mf1_decapi_sink_ncells_data\endcsname{58}
\expandafter\def\csname nv@mf1_decapi_knn_data\endcsname{$-$0.9}
\expandafter\def\csname nv@mf1_decapi_knn_lo_data\endcsname{$-$1.4}
\expandafter\def\csname nv@mf1_decapi_knn_hi_data\endcsname{$-$0.2}
\expandafter\def\csname nv@mf1_decapi_knn_ngain_data\endcsname{19}
\expandafter\def\csname nv@mf1_decapi_knn_ncells_data\endcsname{58}
\expandafter\def\csname nv@mf1_decapi_t3a_data\endcsname{0.1}
\expandafter\def\csname nv@mf1_decapi_t3a_lo_data\endcsname{$-$0.2}
\expandafter\def\csname nv@mf1_decapi_t3a_hi_data\endcsname{0.4}
\expandafter\def\csname nv@mf1_decapi_t3a_ngain_data\endcsname{19}
\expandafter\def\csname nv@mf1_decapi_t3a_ncells_data\endcsname{40}
\expandafter\def\csname nv@mf1_decapi_em_data\endcsname{$-$11.3}
\expandafter\def\csname nv@mf1_decapi_em_lo_data\endcsname{$-$20.4}
\expandafter\def\csname nv@mf1_decapi_em_hi_data\endcsname{$-$7.3}
\expandafter\def\csname nv@mf1_decapi_em_ngain_data\endcsname{0}
\expandafter\def\csname nv@mf1_decapi_em_ncells_data\endcsname{58}
\expandafter\def\csname nv@mf1_decapi_rawprior_data\endcsname{0.2}
\expandafter\def\csname nv@mf1_decapi_rawprior_lo_data\endcsname{$-$0.2}
\expandafter\def\csname nv@mf1_decapi_rawprior_hi_data\endcsname{0.5}
\expandafter\def\csname nv@mf1_decapi_rawprior_ngain_data\endcsname{25}
\expandafter\def\csname nv@mf1_decapi_rawprior_ncells_data\endcsname{58}
\expandafter\def\csname nv@mf1_decapi_isprior_data\endcsname{0.4}
\expandafter\def\csname nv@mf1_decapi_isprior_lo_data\endcsname{$-$0.3}
\expandafter\def\csname nv@mf1_decapi_isprior_hi_data\endcsname{1.0}
\expandafter\def\csname nv@mf1_decapi_isprior_ngain_data\endcsname{30}
\expandafter\def\csname nv@mf1_decapi_isprior_ncells_data\endcsname{58}
\expandafter\def\csname nv@mf1_decapi_sinkprior_data\endcsname{$-$3.1}
\expandafter\def\csname nv@mf1_decapi_sinkprior_lo_data\endcsname{$-$4.3}
\expandafter\def\csname nv@mf1_decapi_sinkprior_hi_data\endcsname{$-$1.7}
\expandafter\def\csname nv@mf1_decapi_sinkprior_ngain_data\endcsname{11}
\expandafter\def\csname nv@mf1_decapi_sinkprior_ncells_data\endcsname{58}
\expandafter\def\csname nv@mf1_decapi_knnprior_data\endcsname{0.8}
\expandafter\def\csname nv@mf1_decapi_knnprior_lo_data\endcsname{0.2}
\expandafter\def\csname nv@mf1_decapi_knnprior_hi_data\endcsname{1.3}
\expandafter\def\csname nv@mf1_decapi_knnprior_ngain_data\endcsname{36}
\expandafter\def\csname nv@mf1_decapi_knnprior_ncells_data\endcsname{58}
\expandafter\def\csname nv@mf1_decapi_t3aprior_data\endcsname{0.4}
\expandafter\def\csname nv@mf1_decapi_t3aprior_lo_data\endcsname{0.2}
\expandafter\def\csname nv@mf1_decapi_t3aprior_hi_data\endcsname{0.7}
\expandafter\def\csname nv@mf1_decapi_t3aprior_ngain_data\endcsname{26}
\expandafter\def\csname nv@mf1_decapi_t3aprior_ncells_data\endcsname{40}
\expandafter\def\csname nv@mf2a_open25_k8_open5\endcsname{1.5}
\expandafter\def\csname nv@mf2a_open25_k16_open5\endcsname{2.0}
\expandafter\def\csname nv@mf2a_open25_k32_open5\endcsname{2.5}
\expandafter\def\csname nv@mf2a_open25_full_open5\endcsname{3.5}
\expandafter\def\csname nv@mf2a_open25_nmodels_open5\endcsname{5}
\expandafter\def\csname nv@mf2a_apiemb_k8_api3\endcsname{0.7}
\expandafter\def\csname nv@mf2a_apiemb_k16_api3\endcsname{0.6}
\expandafter\def\csname nv@mf2a_apiemb_k32_api3\endcsname{0.8}
\expandafter\def\csname nv@mf2a_apiemb_full_api3\endcsname{2.0}
\expandafter\def\csname nv@mf2a_apiemb_nmodels_api3\endcsname{3}
\expandafter\def\csname nv@mf2a_open26_k8_data\endcsname{1.4}
\expandafter\def\csname nv@mf2a_open26_k16_data\endcsname{2.2}
\expandafter\def\csname nv@mf2a_open26_k32_data\endcsname{2.6}
\expandafter\def\csname nv@mf2a_open26_full_data\endcsname{4.3}
\expandafter\def\csname nv@mf2a_open26_nmodels_data\endcsname{15}
\expandafter\def\csname nv@mf2a_decapi_k8_data\endcsname{0.0}
\expandafter\def\csname nv@mf2a_decapi_full_data\endcsname{$-$0.1}
\expandafter\def\csname nv@mf2a_decapi_nmodels_data\endcsname{4}
\expandafter\def\csname nv@mf2a_v1_open25_k8_open5\endcsname{1.0}
\expandafter\def\csname nv@mf2a_v1_open25_full_open5\endcsname{3.5}
\expandafter\def\csname nv@mf2a_v1_apiemb_k8_api3\endcsname{0.2}
\expandafter\def\csname nv@mf2a_v1_apiemb_full_api3\endcsname{1.7}
\expandafter\def\csname nv@mf2b_open25_median_open5\endcsname{31}
\expandafter\def\csname nv@mf2b_open25_npoints_open5\endcsname{20}
\expandafter\def\csname nv@mf2b_open25_ndropped_open5\endcsname{0}
\expandafter\def\csname nv@mf2b_open25_nbelow_open5\endcsname{0}
\expandafter\def\csname nv@mf2b_open25_banking77_open5\endcsname{26}
\expandafter\def\csname nv@mf2b_open25_clinc150_open5\endcsname{41}
\expandafter\def\csname nv@mf2b_open25_hwu64_open5\endcsname{36}
\expandafter\def\csname nv@mf2b_open25_massive_en_open5\endcsname{13}
\expandafter\def\csname nv@mf2b_open26_median_data\endcsname{22}
\expandafter\def\csname nv@mf2b_open26_npoints_data\endcsname{59}
\expandafter\def\csname nv@mf2b_open26_ndropped_data\endcsname{0}
\expandafter\def\csname nv@mf2b_open26_nbelow_data\endcsname{0}
\expandafter\def\csname nv@mf2b_open26_banking77_data\endcsname{16}
\expandafter\def\csname nv@mf2b_open26_clinc150_data\endcsname{33}
\expandafter\def\csname nv@mf2b_open26_hwu64_data\endcsname{26}
\expandafter\def\csname nv@mf2b_open26_massive_en_data\endcsname{18}
\expandafter\def\csname nv@mf2b_apiemb_median_api3\endcsname{24}
\expandafter\def\csname nv@mf2b_apiemb_npoints_api3\endcsname{12}
\expandafter\def\csname nv@mf2b_apiemb_ndropped_api3\endcsname{0}
\expandafter\def\csname nv@mf2b_apiemb_nbelow_api3\endcsname{0}
\expandafter\def\csname nv@mf2b_apiemb_banking77_api3\endcsname{22}
\expandafter\def\csname nv@mf2b_apiemb_clinc150_api3\endcsname{37}
\expandafter\def\csname nv@mf2b_apiemb_hwu64_api3\endcsname{26}
\expandafter\def\csname nv@mf2b_apiemb_massive_en_api3\endcsname{19}
\expandafter\def\csname nv@mf2b_decopen_median_data\endcsname{12}
\expandafter\def\csname nv@mf2b_decopen_npoints_data\endcsname{16}
\expandafter\def\csname nv@mf2b_decopen_ndropped_data\endcsname{0}
\expandafter\def\csname nv@mf2b_decopen_nbelow_data\endcsname{0}
\expandafter\def\csname nv@mf2b_decopen_banking77_data\endcsname{4}
\expandafter\def\csname nv@mf2b_decopen_clinc150_data\endcsname{23}
\expandafter\def\csname nv@mf2b_decopen_hwu64_data\endcsname{14}
\expandafter\def\csname nv@mf2b_decopen_massive_en_data\endcsname{12}
\expandafter\def\csname nv@mf2b_decapi_median_data\endcsname{3}
\expandafter\def\csname nv@mf2b_decapi_npoints_data\endcsname{35}
\expandafter\def\csname nv@mf2b_decapi_ndropped_data\endcsname{5}
\expandafter\def\csname nv@mf2b_decapi_nbelow_data\endcsname{4}
\expandafter\def\csname nv@mf2b_decapi_banking77_data\endcsname{3}
\expandafter\def\csname nv@mf2b_decapi_clinc150_data\endcsname{$-$24}
\expandafter\def\csname nv@mf2b_decapi_hwu64_data\endcsname{3}
\expandafter\def\csname nv@mf2b_decapi_massive_en_data\endcsname{6}
\expandafter\def\csname nv@mf3_dev26_csls_s0_data\endcsname{1.9}
\expandafter\def\csname nv@mf3_dev26_csls_s05_data\endcsname{1.4}
\expandafter\def\csname nv@mf3_dev26_csls_s1_data\endcsname{0.2}
\expandafter\def\csname nv@mf3_dev26_csls_s15_data\endcsname{$-$1.6}
\expandafter\def\csname nv@mf3_dev26_em_s0_data\endcsname{$-$14.8}
\expandafter\def\csname nv@mf3_dev26_em_s05_data\endcsname{$-$13.3}
\expandafter\def\csname nv@mf3_dev26_em_s1_data\endcsname{$-$5.7}
\expandafter\def\csname nv@mf3_dev26_em_s15_data\endcsname{$-$0.5}
\expandafter\def\csname nv@mf3_dev26_is_s0_data\endcsname{5.3}
\expandafter\def\csname nv@mf3_dev26_is_s05_data\endcsname{2.9}
\expandafter\def\csname nv@mf3_dev26_is_s1_data\endcsname{$-$5.4}
\expandafter\def\csname nv@mf3_dev26_is_s15_data\endcsname{$-$21.0}
\expandafter\def\csname nv@mf3_dev26_isprior_est_s0_data\endcsname{$-$0.5}
\expandafter\def\csname nv@mf3_dev26_isprior_est_s05_data\endcsname{0.0}
\expandafter\def\csname nv@mf3_dev26_isprior_est_s1_data\endcsname{0.9}
\expandafter\def\csname nv@mf3_dev26_isprior_est_s15_data\endcsname{1.9}
\expandafter\def\csname nv@mf3_dev26_isprior_or_s0_data\endcsname{5.3}
\expandafter\def\csname nv@mf3_dev26_isprior_or_s05_data\endcsname{6.6}
\expandafter\def\csname nv@mf3_dev26_isprior_or_s1_data\endcsname{12.9}
\expandafter\def\csname nv@mf3_dev26_isprior_or_s15_data\endcsname{18.4}
\expandafter\def\csname nv@mf3_dev26_knn_s0_data\endcsname{5.3}
\expandafter\def\csname nv@mf3_dev26_knn_s05_data\endcsname{3.6}
\expandafter\def\csname nv@mf3_dev26_knn_s1_data\endcsname{$-$3.3}
\expandafter\def\csname nv@mf3_dev26_knn_s15_data\endcsname{$-$17.7}
\expandafter\def\csname nv@mf3_dev26_knnprior_est_s0_data\endcsname{$-$0.5}
\expandafter\def\csname nv@mf3_dev26_knnprior_est_s05_data\endcsname{$-$0.1}
\expandafter\def\csname nv@mf3_dev26_knnprior_est_s1_data\endcsname{0.9}
\expandafter\def\csname nv@mf3_dev26_knnprior_est_s15_data\endcsname{2.0}
\expandafter\def\csname nv@mf3_dev26_knnprior_or_s0_data\endcsname{5.3}
\expandafter\def\csname nv@mf3_dev26_knnprior_or_s05_data\endcsname{6.6}
\expandafter\def\csname nv@mf3_dev26_knnprior_or_s1_data\endcsname{13.0}
\expandafter\def\csname nv@mf3_dev26_knnprior_or_s15_data\endcsname{19.0}
\expandafter\def\csname nv@mf3_dev26_otu_s0_data\endcsname{6.7}
\expandafter\def\csname nv@mf3_dev26_otu_s05_data\endcsname{1.2}
\expandafter\def\csname nv@mf3_dev26_otu_s1_data\endcsname{$-$14.7}
\expandafter\def\csname nv@mf3_dev26_otu_s15_data\endcsname{$-$34.5}
\expandafter\def\csname nv@mf3_dev26_otuprior_est_s0_data\endcsname{$-$0.3}
\expandafter\def\csname nv@mf3_dev26_otuprior_est_s05_data\endcsname{0.1}
\expandafter\def\csname nv@mf3_dev26_otuprior_est_s1_data\endcsname{1.4}
\expandafter\def\csname nv@mf3_dev26_otuprior_est_s15_data\endcsname{2.4}
\expandafter\def\csname nv@mf3_dev26_otuprior_or_s0_data\endcsname{6.7}
\expandafter\def\csname nv@mf3_dev26_otuprior_or_s05_data\endcsname{8.1}
\expandafter\def\csname nv@mf3_dev26_otuprior_or_s1_data\endcsname{15.0}
\expandafter\def\csname nv@mf3_dev26_otuprior_or_s15_data\endcsname{20.3}
\expandafter\def\csname nv@mf3_dev26_rawprior_est_s0_data\endcsname{$-$6.0}
\expandafter\def\csname nv@mf3_dev26_rawprior_est_s05_data\endcsname{$-$5.1}
\expandafter\def\csname nv@mf3_dev26_rawprior_est_s1_data\endcsname{$-$0.6}
\expandafter\def\csname nv@mf3_dev26_rawprior_est_s15_data\endcsname{2.2}
\expandafter\def\csname nv@mf3_dev26_rawprior_or_s0_data\endcsname{0.0}
\expandafter\def\csname nv@mf3_dev26_rawprior_or_s05_data\endcsname{1.4}
\expandafter\def\csname nv@mf3_dev26_rawprior_or_s1_data\endcsname{8.1}
\expandafter\def\csname nv@mf3_dev26_rawprior_or_s15_data\endcsname{16.3}
\expandafter\def\csname nv@mf3_dev26_sink_s0_data\endcsname{6.7}
\expandafter\def\csname nv@mf3_dev26_sink_s05_data\endcsname{$-$0.6}
\expandafter\def\csname nv@mf3_dev26_sink_s1_data\endcsname{$-$20.6}
\expandafter\def\csname nv@mf3_dev26_sink_s15_data\endcsname{$-$41.9}
\expandafter\def\csname nv@mf3_dev26_sinkprior_est_s0_data\endcsname{$-$0.3}
\expandafter\def\csname nv@mf3_dev26_sinkprior_est_s05_data\endcsname{0.1}
\expandafter\def\csname nv@mf3_dev26_sinkprior_est_s1_data\endcsname{1.5}
\expandafter\def\csname nv@mf3_dev26_sinkprior_est_s15_data\endcsname{2.5}
\expandafter\def\csname nv@mf3_dev26_sinkprior_or_s0_data\endcsname{6.7}
\expandafter\def\csname nv@mf3_dev26_sinkprior_or_s05_data\endcsname{8.2}
\expandafter\def\csname nv@mf3_dev26_sinkprior_or_s1_data\endcsname{14.9}
\expandafter\def\csname nv@mf3_dev26_sinkprior_or_s15_data\endcsname{19.9}
\expandafter\def\csname nv@mf3_dev26_nmodels_banking77_data\endcsname{10}
\expandafter\def\csname nv@mf3_dev26_nmodels_clinc150_data\endcsname{11}
\expandafter\def\csname nv@mf3_dec_csls_s0_data\endcsname{0.4}
\expandafter\def\csname nv@mf3_dec_csls_s05_data\endcsname{0.5}
\expandafter\def\csname nv@mf3_dec_csls_s1_data\endcsname{$-$1.3}
\expandafter\def\csname nv@mf3_dec_csls_s15_data\endcsname{$-$4.5}
\expandafter\def\csname nv@mf3_dec_em_s0_data\endcsname{$-$22.9}
\expandafter\def\csname nv@mf3_dec_em_s05_data\endcsname{$-$22.2}
\expandafter\def\csname nv@mf3_dec_em_s1_data\endcsname{$-$17.9}
\expandafter\def\csname nv@mf3_dec_em_s15_data\endcsname{$-$7.2}
\expandafter\def\csname nv@mf3_dec_is_s0_data\endcsname{2.7}
\expandafter\def\csname nv@mf3_dec_is_s05_data\endcsname{1.1}
\expandafter\def\csname nv@mf3_dec_is_s1_data\endcsname{$-$8.6}
\expandafter\def\csname nv@mf3_dec_is_s15_data\endcsname{$-$28.6}
\expandafter\def\csname nv@mf3_dec_isprior_est_s0_data\endcsname{0.0}
\expandafter\def\csname nv@mf3_dec_isprior_est_s05_data\endcsname{0.1}
\expandafter\def\csname nv@mf3_dec_isprior_est_s1_data\endcsname{1.2}
\expandafter\def\csname nv@mf3_dec_isprior_est_s15_data\endcsname{3.4}
\expandafter\def\csname nv@mf3_dec_isprior_or_s0_data\endcsname{2.7}
\expandafter\def\csname nv@mf3_dec_isprior_or_s05_data\endcsname{3.8}
\expandafter\def\csname nv@mf3_dec_isprior_or_s1_data\endcsname{8.0}
\expandafter\def\csname nv@mf3_dec_isprior_or_s15_data\endcsname{9.7}
\expandafter\def\csname nv@mf3_dec_knn_s0_data\endcsname{3.0}
\expandafter\def\csname nv@mf3_dec_knn_s05_data\endcsname{2.3}
\expandafter\def\csname nv@mf3_dec_knn_s1_data\endcsname{$-$5.6}
\expandafter\def\csname nv@mf3_dec_knn_s15_data\endcsname{$-$23.5}
\expandafter\def\csname nv@mf3_dec_knnprior_est_s0_data\endcsname{$-$0.2}
\expandafter\def\csname nv@mf3_dec_knnprior_est_s05_data\endcsname{0.1}
\expandafter\def\csname nv@mf3_dec_knnprior_est_s1_data\endcsname{0.7}
\expandafter\def\csname nv@mf3_dec_knnprior_est_s15_data\endcsname{3.4}
\expandafter\def\csname nv@mf3_dec_knnprior_or_s0_data\endcsname{3.0}
\expandafter\def\csname nv@mf3_dec_knnprior_or_s05_data\endcsname{3.7}
\expandafter\def\csname nv@mf3_dec_knnprior_or_s1_data\endcsname{8.3}
\expandafter\def\csname nv@mf3_dec_knnprior_or_s15_data\endcsname{9.6}
\expandafter\def\csname nv@mf3_dec_otu_s0_data\endcsname{2.5}
\expandafter\def\csname nv@mf3_dec_otu_s05_data\endcsname{$-$2.6}
\expandafter\def\csname nv@mf3_dec_otu_s1_data\endcsname{$-$20.2}
\expandafter\def\csname nv@mf3_dec_otu_s15_data\endcsname{$-$43.2}
\expandafter\def\csname nv@mf3_dec_otuprior_est_s0_data\endcsname{0.1}
\expandafter\def\csname nv@mf3_dec_otuprior_est_s05_data\endcsname{0.3}
\expandafter\def\csname nv@mf3_dec_otuprior_est_s1_data\endcsname{1.4}
\expandafter\def\csname nv@mf3_dec_otuprior_est_s15_data\endcsname{3.6}
\expandafter\def\csname nv@mf3_dec_otuprior_or_s0_data\endcsname{2.5}
\expandafter\def\csname nv@mf3_dec_otuprior_or_s05_data\endcsname{3.6}
\expandafter\def\csname nv@mf3_dec_otuprior_or_s1_data\endcsname{8.9}
\expandafter\def\csname nv@mf3_dec_otuprior_or_s15_data\endcsname{9.9}
\expandafter\def\csname nv@mf3_dec_rawprior_est_s0_data\endcsname{$-$13.2}
\expandafter\def\csname nv@mf3_dec_rawprior_est_s05_data\endcsname{$-$10.7}
\expandafter\def\csname nv@mf3_dec_rawprior_est_s1_data\endcsname{$-$4.8}
\expandafter\def\csname nv@mf3_dec_rawprior_est_s15_data\endcsname{2.5}
\expandafter\def\csname nv@mf3_dec_rawprior_or_s0_data\endcsname{0.0}
\expandafter\def\csname nv@mf3_dec_rawprior_or_s05_data\endcsname{1.3}
\expandafter\def\csname nv@mf3_dec_rawprior_or_s1_data\endcsname{6.5}
\expandafter\def\csname nv@mf3_dec_rawprior_or_s15_data\endcsname{8.2}
\expandafter\def\csname nv@mf3_dec_sink_s0_data\endcsname{1.5}
\expandafter\def\csname nv@mf3_dec_sink_s05_data\endcsname{$-$6.1}
\expandafter\def\csname nv@mf3_dec_sink_s1_data\endcsname{$-$26.7}
\expandafter\def\csname nv@mf3_dec_sink_s15_data\endcsname{$-$52.4}
\expandafter\def\csname nv@mf3_dec_sinkprior_est_s0_data\endcsname{0.1}
\expandafter\def\csname nv@mf3_dec_sinkprior_est_s05_data\endcsname{0.1}
\expandafter\def\csname nv@mf3_dec_sinkprior_est_s1_data\endcsname{1.2}
\expandafter\def\csname nv@mf3_dec_sinkprior_est_s15_data\endcsname{3.2}
\expandafter\def\csname nv@mf3_dec_sinkprior_or_s0_data\endcsname{1.5}
\expandafter\def\csname nv@mf3_dec_sinkprior_or_s05_data\endcsname{2.5}
\expandafter\def\csname nv@mf3_dec_sinkprior_or_s1_data\endcsname{8.3}
\expandafter\def\csname nv@mf3_dec_sinkprior_or_s15_data\endcsname{8.8}
\expandafter\def\csname nv@mf3_dec_nmodels_banking77_data\endcsname{4}
\expandafter\def\csname nv@mf3_dec_nmodels_clinc150_data\endcsname{4}
\expandafter\def\csname nv@mf3_est_s0_worst_data\endcsname{$-$7.2}
\expandafter\def\csname nv@mf3_est_s15_best_data\endcsname{3.6}
\expandafter\def\csname nv@mf3_true_max_data\endcsname{20.3}
\expandafter\def\csname nv@mf3_worst_balancing_data\endcsname{$-$52.4}
\expandafter\def\csname nv@estkeep_dev26_s1_data\endcsname{10}
\expandafter\def\csname nv@estkeep_dev26_s15_data\endcsname{13}
\expandafter\def\csname nv@estkeep_dec_s1_data\endcsname{16}
\expandafter\def\csname nv@estkeep_dec_s15_data\endcsname{35}
\expandafter\def\csname nv@estkeep_dev_min_data\endcsname{10}
\expandafter\def\csname nv@estkeep_dev_max_data\endcsname{35}
\expandafter\def\csname nv@mf4a_clinc150_full_lo_open5\endcsname{1.82}
\expandafter\def\csname nv@mf4a_clinc150_full_hi_open5\endcsname{2.25}
\expandafter\def\csname nv@mf4a_banking77_full_lo_open5\endcsname{1.45}
\expandafter\def\csname nv@mf4a_banking77_full_hi_open5\endcsname{3.13}
\expandafter\def\csname nv@mf4b_cov90_change_open5\endcsname{2.6}
\expandafter\def\csname nv@mf4b_cov90_lo_open5\endcsname{2.0}
\expandafter\def\csname nv@mf4b_cov90_hi_open5\endcsname{3.4}
\expandafter\def\csname nv@mf4b_cov90_nrise_open5\endcsname{17}
\expandafter\def\csname nv@mf4b_cov80_change_open5\endcsname{4.2}
\expandafter\def\csname nv@mf4b_cov80_lo_open5\endcsname{3.0}
\expandafter\def\csname nv@mf4b_cov80_hi_open5\endcsname{6.0}
\expandafter\def\csname nv@mf4b_cov80_nrise_open5\endcsname{16}
\expandafter\def\csname nv@mf4b_base_open5\endcsname{32.9}
\expandafter\def\csname nv@mf4c_oos_min_all8\endcsname{7.8}
\expandafter\def\csname nv@mf4c_oos_max_all8\endcsname{13.5}
\expandafter\def\csname nv@mf4c_ins_min_all8\endcsname{9.1}
\expandafter\def\csname nv@mf4c_ins_max_all8\endcsname{13.1}
\expandafter\def\csname nv@mf4c_uniform_data\endcsname{6.7}
\expandafter\def\csname nv@mf4c_ncontain0_all8\endcsname{7}
\expandafter\def\csname nv@mf4c_nbelow0_all8\endcsname{1}
\expandafter\def\csname nv@mf4c_nabove0_all8\endcsname{0}
\expandafter\def\csname nv@mf4c_nenc_all8\endcsname{8}
\expandafter\def\csname nv@mf4c_bgesmall_diff_open5\endcsname{$-$2.4}
\expandafter\def\csname nv@mf4c_bgesmall_lo_open5\endcsname{$-$4.4}
\expandafter\def\csname nv@mf4c_bgesmall_hi_open5\endcsname{$-$0.1}
\expandafter\def\csname nv@mf4c_meandiff_diff_all8\endcsname{$-$0.5}
\expandafter\def\csname nv@mf4c_meandiff_lo_all8\endcsname{$-$1.3}
\expandafter\def\csname nv@mf4c_meandiff_hi_all8\endcsname{0.3}
\expandafter\def\csname nv@mf5a_knn_data\endcsname{3.9}
\expandafter\def\csname nv@mf5a_knnprior_data\endcsname{5.2}
\expandafter\def\csname nv@mf5a_knnprior_max_data\endcsname{15.7}
\expandafter\def\csname nv@mf5a_sink_data\endcsname{0.3}
\expandafter\def\csname nv@mf5a_sinkprior_data\endcsname{4.7}
\expandafter\def\csname nv@mf5a_nrows_data\endcsname{24}
\expandafter\def\csname nv@mf5a_prioradds_data\endcsname{15}
\expandafter\def\csname nv@mf5a_em_below12_data\endcsname{13}
\expandafter\def\csname nv@mf5a_em_acc5_data\endcsname{8}
\expandafter\def\csname nv@mf5a_em_one_data\endcsname{3}
\expandafter\def\csname nv@mf5a_em_min_data\endcsname{$-$79.9}
\expandafter\def\csname nv@mfb_nmodels_data\endcsname{37}
\expandafter\def\csname nv@mfb_ndatasets_data\endcsname{4}
\expandafter\def\csname nv@mfb_open25_nmodels_open5\endcsname{5}
\expandafter\def\csname nv@mfb_open25_base_open5\endcsname{71.9}
\expandafter\def\csname nv@mfb_open25_gain_open5\endcsname{7.9}
\expandafter\def\csname nv@mfb_open25_gainmin_open5\endcsname{5.4}
\expandafter\def\csname nv@mfb_open25_gainmax_open5\endcsname{11.2}
\expandafter\def\csname nv@mfb_open25_nt3a_open5\endcsname{5}
\expandafter\def\csname nv@mfb_open26_nmodels_data\endcsname{15}
\expandafter\def\csname nv@mfb_open26_base_data\endcsname{72.5}
\expandafter\def\csname nv@mfb_open26_gain_data\endcsname{6.5}
\expandafter\def\csname nv@mfb_open26_gainmin_data\endcsname{2.3}
\expandafter\def\csname nv@mfb_open26_gainmax_data\endcsname{10.0}
\expandafter\def\csname nv@mfb_open26_nsinkprior_data\endcsname{15}
\expandafter\def\csname nv@mfb_apiemb_nmodels_api3\endcsname{3}
\expandafter\def\csname nv@mfb_apiemb_base_api3\endcsname{80.4}
\expandafter\def\csname nv@mfb_apiemb_gain_api3\endcsname{4.7}
\expandafter\def\csname nv@mfb_apiemb_gainmin_api3\endcsname{1.6}
\expandafter\def\csname nv@mfb_apiemb_gainmax_api3\endcsname{6.9}
\expandafter\def\csname nv@mfb_apiemb_nt3a_api3\endcsname{3}
\expandafter\def\csname nv@mfb_decopen_nmodels_data\endcsname{4}
\expandafter\def\csname nv@mfb_decopen_base_data\endcsname{77.0}
\expandafter\def\csname nv@mfb_decopen_gain_data\endcsname{3.0}
\expandafter\def\csname nv@mfb_decopen_gainmin_data\endcsname{0.9}
\expandafter\def\csname nv@mfb_decopen_gainmax_data\endcsname{5.0}
\expandafter\def\csname nv@mfb_decopen_nisprior_data\endcsname{4}
\expandafter\def\csname nv@mfb_decapi_nmodels_data\endcsname{10}
\expandafter\def\csname nv@mfb_decapi_base_data\endcsname{87.8}
\expandafter\def\csname nv@mfb_decapi_gain_data\endcsname{0.2}
\expandafter\def\csname nv@mfb_decapi_gainmin_data\endcsname{$-$0.7}
\expandafter\def\csname nv@mfb_decapi_gainmax_data\endcsname{2.3}
\expandafter\def\csname nv@mfb_decapi_nknnprior_data\endcsname{10}
\expandafter\def\csname nv@mf1_open26_sinkprior_int4_data\endcsname{6.6}
\expandafter\def\csname nv@mf1_open26_sinkprior_int4_ncells_data\endcsname{59}
\expandafter\def\csname nv@mf1_decopen_isprior_int4_data\endcsname{3.0}
\expandafter\def\csname nv@mf1_decopen_isprior_int4_ncells_data\endcsname{16}
\expandafter\def\csname nv@mf1_decopen_knnprior_int4_data\endcsname{3.2}
\expandafter\def\csname nv@mf1_decopen_knnprior_int4_ncells_data\endcsname{16}
\expandafter\def\csname nv@mf1_decopen_sinkprior_int4_data\endcsname{1.9}
\expandafter\def\csname nv@mf1_decopen_sinkprior_int4_ncells_data\endcsname{16}
\expandafter\def\csname nv@mf1_decapi_knnprior_int4_data\endcsname{0.2}
\expandafter\def\csname nv@mf1_decapi_knnprior_int4_ncells_data\endcsname{40}
\expandafter\def\csname nv@ledger_n_total_data\endcsname{145}
\expandafter\def\csname nv@ledger_n_C_data\endcsname{16}
\expandafter\def\csname nv@ledger_n_supported_C_data\endcsname{11}
\expandafter\def\csname nv@ledger_n_notsupported_C_data\endcsname{5}
\expandafter\def\csname nv@ledger_n_tested_C_data\endcsname{16}
\expandafter\def\csname nv@ledger_n_F_data\endcsname{14}
\expandafter\def\csname nv@ledger_n_supported_F_data\endcsname{2}
\expandafter\def\csname nv@ledger_n_notsupported_F_data\endcsname{6}
\expandafter\def\csname nv@ledger_n_tested_F_data\endcsname{8}
\expandafter\def\csname nv@ledger_n_X_data\endcsname{81}
\expandafter\def\csname nv@ledger_n_supported_X_data\endcsname{40}
\expandafter\def\csname nv@ledger_n_notsupported_X_data\endcsname{34}
\expandafter\def\csname nv@ledger_n_tested_X_data\endcsname{74}
\expandafter\def\csname nv@ledger_n_P_data\endcsname{34}
\expandafter\def\csname nv@ledger_n_supported_P_data\endcsname{0}
\expandafter\def\csname nv@ledger_n_notsupported_P_data\endcsname{0}
\expandafter\def\csname nv@ledger_n_tested_P_data\endcsname{0}
\expandafter\def\csname nv@ledger_n_C_main_data\endcsname{11}
\expandafter\def\csname nv@ledger_n_supported_C_main_data\endcsname{6}
\expandafter\def\csname nv@ledger_n_notsupported_C_main_data\endcsname{5}
\expandafter\def\csname nv@ledger_n_C_later_data\endcsname{5}
\expandafter\def\csname nv@ledger_n_supported_C_later_data\endcsname{5}
\expandafter\def\csname nv@ledger_n_deviation_data\endcsname{20}
\expandafter\def\csname nv@ledger_n_withdrawn_data\endcsname{2}
\expandafter\def\csname nv@fig1a_n_cells_open5\endcsname{90}
\expandafter\def\csname nv@fig1a_n_fit_cells_open5\endcsname{70}
\expandafter\def\csname nv@fig1a_slope_open5\endcsname{0.16}
\expandafter\def\csname nv@fig1a_slope_lo_open5\endcsname{0.13}
\expandafter\def\csname nv@fig1a_slope_hi_open5\endcsname{0.20}
\expandafter\def\csname nv@fig1a_intercept_open5\endcsname{$-$0.08}
\expandafter\def\csname nv@fig1a_r_open5\endcsname{0.79}
\expandafter\def\csname nv@fig1a_r2_open5\endcsname{0.63}
\expandafter\def\csname nv@fig1a_logk_given_err_open5\endcsname{0.08}
\expandafter\def\csname nv@fig1a_logk_given_err_lo_open5\endcsname{$-$0.21}
\expandafter\def\csname nv@fig1a_logk_given_err_hi_open5\endcsname{0.36}
\expandafter\def\csname nv@fig1a_logk_alone_open5\endcsname{0.80}
\expandafter\def\csname nv@fig1a_rawerr_min_open5\endcsname{1.90}
\expandafter\def\csname nv@fig1a_rawerr_max_open5\endcsname{36.30}
\expandafter\def\csname nv@fig1a_massive_resid_mean_open5\endcsname{$-$2.64}
\expandafter\def\csname nv@fig1b_calprior_oracle_s0_open5\endcsname{0.00}
\expandafter\def\csname nv@fig1b_calprior_oracle_s05_open5\endcsname{1.85}
\expandafter\def\csname nv@fig1b_calprior_oracle_s1_open5\endcsname{6.29}
\expandafter\def\csname nv@fig1b_calprior_oracle_s15_open5\endcsname{11.75}
\expandafter\def\csname nv@fig1b_sinkhorn_oracle_s0_open5\endcsname{3.88}
\expandafter\def\csname nv@fig1b_sinkhorn_oracle_s05_open5\endcsname{4.78}
\expandafter\def\csname nv@fig1b_sinkhorn_oracle_s1_open5\endcsname{4.95}
\expandafter\def\csname nv@fig1b_sinkhorn_oracle_s15_open5\endcsname{10.11}
\expandafter\def\csname nv@fig1b_centring_s0_open5\endcsname{1.59}
\expandafter\def\csname nv@fig1b_centring_s05_open5\endcsname{1.66}
\expandafter\def\csname nv@fig1b_centring_s1_open5\endcsname{$-$0.41}
\expandafter\def\csname nv@fig1b_centring_s15_open5\endcsname{$-$8.39}
\expandafter\def\csname nv@fig1b_sinkhorn_s0_open5\endcsname{3.88}
\expandafter\def\csname nv@fig1b_sinkhorn_s05_open5\endcsname{0.74}
\expandafter\def\csname nv@fig1b_sinkhorn_s1_open5\endcsname{$-$19.11}
\expandafter\def\csname nv@fig1b_sinkhorn_s15_open5\endcsname{$-$41.22}
\expandafter\def\csname nv@fig1b_sinkhorn_s05_nbelow0_open5\endcsname{2}
\expandafter\def\csname nv@fig1b_sinkhorn_s1_nbelow0_open5\endcsname{5}
\expandafter\def\csname nv@fig1b_centring_s05_nbelow0_open5\endcsname{0}
\expandafter\def\csname nv@fig1b_centring_s1_nbelow0_open5\endcsname{4}
\expandafter\def\csname nv@c2_ratio_clinc150_s0_data\endcsname{1.0}
\expandafter\def\csname nv@c2_ratio_clinc150_s05_data\endcsname{6.5}
\expandafter\def\csname nv@c2_ratio_clinc150_s1_data\endcsname{26.8}
\expandafter\def\csname nv@c2_ratio_clinc150_s15_data\endcsname{61.2}
\expandafter\def\csname nv@c2_ratio_banking77_s0_data\endcsname{1.0}
\expandafter\def\csname nv@c2_ratio_banking77_s05_data\endcsname{4.8}
\expandafter\def\csname nv@c2_ratio_banking77_s1_data\endcsname{15.6}
\expandafter\def\csname nv@c2_ratio_banking77_s15_data\endcsname{32.3}
\expandafter\def\csname nv@c2_realised_clinc150_s0_data\endcsname{1.5}
\expandafter\def\csname nv@c2_realised_clinc150_s05_data\endcsname{6.8}
\expandafter\def\csname nv@c2_realised_clinc150_s1_data\endcsname{27.2}
\expandafter\def\csname nv@c2_realised_clinc150_s15_data\endcsname{61.7}
\expandafter\def\csname nv@c2_realised_banking77_s0_data\endcsname{1.5}
\expandafter\def\csname nv@c2_realised_banking77_s05_data\endcsname{4.7}
\expandafter\def\csname nv@c2_realised_banking77_s1_data\endcsname{16.1}
\expandafter\def\csname nv@c2_realised_banking77_s15_data\endcsname{32.0}
\expandafter\def\csname nv@c2_massive_ratio_data\endcsname{4.2}
\expandafter\def\csname nv@c2_massive_s_equiv_clinc150_data\endcsname{0.38}
\expandafter\def\csname nv@c2_massive_s_equiv_banking77_data\endcsname{0.46}
\expandafter\def\csname nv@c2_massive_s_equiv_mean_data\endcsname{0.42}
\expandafter\def\csname nv@c2_massive_cv_data\endcsname{0.93}
\expandafter\def\csname nv@c2_massive_s_equiv_cv_clinc150_data\endcsname{0.57}
\expandafter\def\csname nv@c2_massive_s_equiv_cv_banking77_data\endcsname{0.62}
\expandafter\def\csname nv@fig1b_massive_centring_open5\endcsname{2.03}
\expandafter\def\csname nv@fig1b_massive_sinkhorn_open5\endcsname{$-$2.31}
\expandafter\def\csname nv@fig1b_curve_at_massive_centring_open5\endcsname{1.65}
\expandafter\def\csname nv@fig1b_curve_at_massive_sinkhorn_open5\endcsname{1.26}
\expandafter\def\csname nv@abs_sink_s1_round_open5\endcsname{19}
\expandafter\def\csname nv@abs_top_s1_lo_data\endcsname{16}
\expandafter\def\csname nv@abs_top_s1_hi_data\endcsname{27}
\expandafter\def\csname nv@abs_knn_round_open5\endcsname{6}
\expandafter\def\csname nv@mfb_ndev_models_data\endcsname{29}

\makeatletter
\newcommand{\nv}[1]{\ifcsname nv@#1\endcsname\csname nv@#1\endcsname\else\FILLIN{number \detokenize{#1}}\fi}
\makeatother

\newcommand{\cis}{centring\,+\,IS}
\newcommand{\sink}{Sinkhorn}
\usepackage{tikz}
\DeclareRobustCommand{\tierC}{\tikz[baseline=-0.55ex]\fill (0,0) circle (0.5ex);}
\DeclareRobustCommand{\tierF}{\tikz[baseline=-0.55ex]{\draw (0,0) circle (0.5ex);\fill (0,-0.5ex) arc (-90:90:0.5ex) -- cycle;}}
\DeclareRobustCommand{\tierX}{\tikz[baseline=-0.55ex]\draw (0,0.62ex)--(0.62ex,0)--(0,-0.62ex)--(-0.62ex,0)--cycle;}
\DeclareRobustCommand{\tierP}{\tikz[baseline=-0.55ex]\draw (0,0) circle (0.5ex);}
\DeclareRobustCommand{\tierD}{\textsuperscript{\ddag}}

\newcommand{\paperfigure}[2][]{\IfFileExists{figs/#2}{\includegraphics[#1]{figs/#2}}{\FILLIN{figure file \detokenize{#2} not found}}}

\makeatletter

\renewenvironment{abstract}{\par\vspace{0.4em}{\centering\large\bfseries Abstract\par}\vspace{0.2em}%
  \leftskip\z@\rightskip\z@\parfillskip\z@ plus 1fil\noindent\ignorespaces}{\par}
\newcommand{\arxivtitleblock}{%
  {\centering
   {\Large\bfseries \@title\par}\vspace{0.6em}
   {\large\begin{tabular}[t]{c}\@author\end{tabular}\par}}}
\makeatother

\title{Label-Free Corrections for Embedding Routers and Decision Models}
\author{\textbf{Benjamin Jacob Bodner}\\Independent Researcher}
\date{}

\begin{document}
\twocolumn[{%
  \arxivtitleblock
  \vspace{0.5em}
  \begingroup
  \renewenvironment{figure*}[1][]{\captionsetup{type=figure}\centering}{\par}%
  \ifdefined\figbarsasteaser \fi
\begin{figure*}[tbp]
  \centering
  \paperfigure[alt={Bar chart, one bar per model (37 models in five groups: open embedders 2025, test; open embedders 2026, dev; API embedders, test; open decision models up to 4B, dev; API decision models, dev). Each solid bar is the model's raw accuracy averaged over CLINC150, BANKING77, HWU64 and MASSIVE; a translucent cap of the same colour adds the gain from its group's recommended correction, and a hatched cut marks a loss. Embedders gain about 5 to 8 points on average; API decision models start highest and gain about 0.2 points.}]{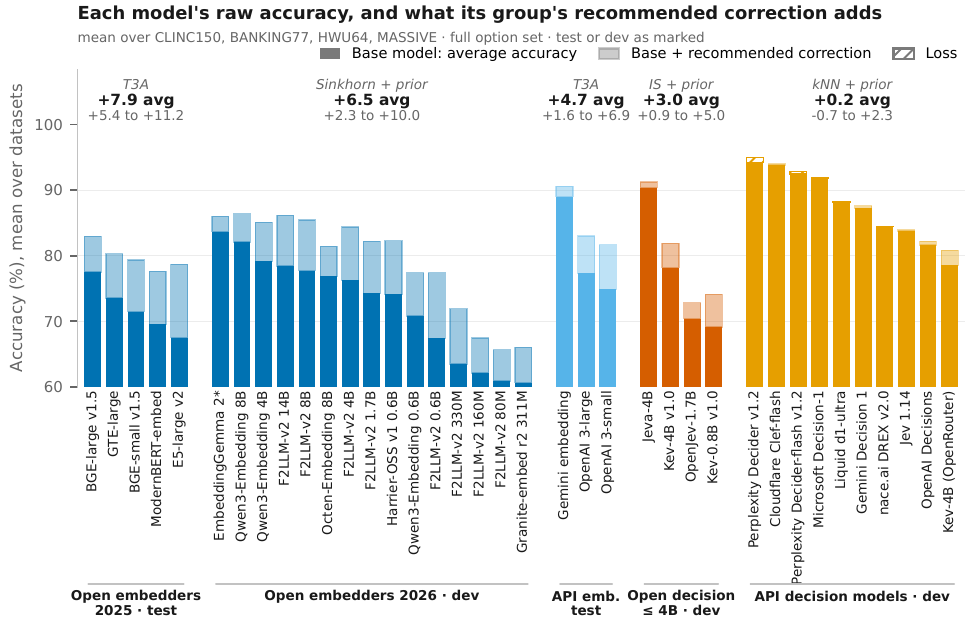}
  \caption[Each model's raw accuracy and its group's recommended correction]{\textbf{Corrections add \nv{mfb_apiemb_gain_api3}--\nv{mfb_open25_gain_open5} points to embedding routers on average; hosted decision models start highest and gain least.} Raw accuracy (solid) and the gain of one correction per model group, named above it (cap; hatched: a loss), averaged over the \nv{mfb_ndatasets_data} intent datasets at the full option set. ``2025'' (the main study's open encoders) and API embedders: test split, T3A, label-free (exploratory, \tierX{}). Other groups (bare intent names): dev split, chosen post hoc (\tierP{}); + prior: training-label frequencies. *~Without BANKING77 (likely contamination). Every correction on every model: Tables~S4--S6 of the supplement.}
  \label{fig:bars}
\end{figure*}
\endgroup%
  \gdef\figbarsasteaser{}
  \begin{abstract}
Embedding routers send each query to the closest option, and a few options win far more often than they should. Label-free corrections re-score the options from a bank of past queries and need no labels at serving time. We test them in a pre-registered study of four intent datasets and eight encoders, extended post hoc, on development splits, to \nv{mfb_ndev_models_data} later models that include LLM decision models. Without a prior, kNN smoothing added about \nv{abs_knn_round_open5} points for open encoders, and test-time template adjustment (T3A) about \nv{abs_t3a_round_open5} (both exploratory). Within a dataset, the gain grew with the number of options, as pre-registered, and roughly in step with the raw router's error (post hoc). Balancing corrections, which even out how often each option is picked, backfire on skewed traffic: in a controlled study, Sinkhorn lost about \nv{abs_sink_s1_round_open5} points once the busiest intent drew \nv{abs_top_s1_lo_data}--\nv{abs_top_s1_hi_data} times the mean share. Given the traffic prior as its target, it kept gaining at every skew level (exploratory). Most pre-registered predictions about hubs themselves failed. When the prior is unknown, subtracting the mean query embedding is the conservative default, though it too loses under strong skew. Code and results: \repolink.
\end{abstract}
  \vspace{0.8em}%
  \vspace{-3\baselineskip}
}]
\ifdefined\figconceptplaced \fi
\begin{figure*}[t]
  \centering
  \paperfigure[alt={Four small maps of a two-dimensional toy router with six options, H and B to F, drawn as diamonds, and the queries of six intents as dots on a ring. (a) With raw cosine, option H, whose text is generic, sits in the middle of the queries; its shaded territory covers the inner edge of every cluster, so it is picked more than twice its fair share. (b) A balancing correction (Sinkhorn) shrinks H's territory until every option is picked about equally often. (c) When intent D is half of the traffic, the same correction still gives D about one sixth of the picks and misroutes most of D's queries, doing worse than no correction. (d) Given the real traffic share as its target, it routes almost every query right.}]{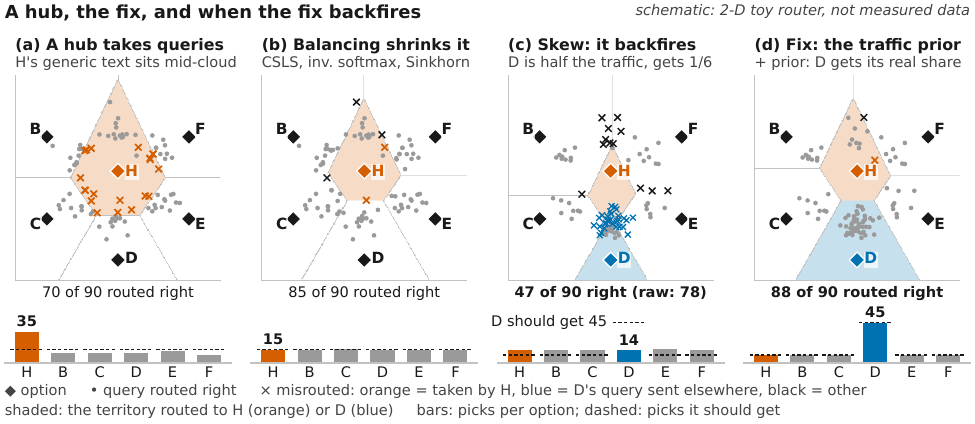}
  \caption[A hub, the fix, and when the fix backfires]{\textbf{A hub is an option that is closest to too many queries; balancing corrections shrink it, but backfire on skewed traffic unless given the traffic prior.} A two-dimensional toy router, not measured data. Shading: the region routed to each option; bars: picks per option; dashed ticks: the picks it should get. (a)~Generic option H wins queries of other intents ($\times$). (b)~A balancing correction (\sink{}) evens out the picks and H shrinks. (c)~When intent D is half the traffic, an even spread misroutes most of D's queries. (d)~Given D's real share (+ prior), it keeps them.}
  \label{fig:concept}
\end{figure*}

\gdef\figconceptplaced{}
\null\newpage\null\newpage

\section{Introduction}
\label{sec:intro}

\ifdefined\figbarsasteaser \fi
\begin{figure*}[tbp]
  \centering
  \paperfigure[alt={Bar chart, one bar per model (37 models in five groups: open embedders 2025, test; open embedders 2026, dev; API embedders, test; open decision models up to 4B, dev; API decision models, dev). Each solid bar is the model's raw accuracy averaged over CLINC150, BANKING77, HWU64 and MASSIVE; a translucent cap of the same colour adds the gain from its group's recommended correction, and a hatched cut marks a loss. Embedders gain about 5 to 8 points on average; API decision models start highest and gain about 0.2 points.}]{main_fig1_bars.pdf}
  \caption[Each model's raw accuracy and its group's recommended correction]{\textbf{Corrections add \nv{mfb_apiemb_gain_api3}--\nv{mfb_open25_gain_open5} points to embedding routers on average; hosted decision models start highest and gain least.} Raw accuracy (solid) and the gain of one correction per model group, named above it (cap; hatched: a loss), averaged over the \nv{mfb_ndatasets_data} intent datasets at the full option set. ``2025'' (the main study's open encoders) and API embedders: test split, T3A, label-free (exploratory, \tierX{}). Other groups (bare intent names): dev split, chosen post hoc (\tierP{}); + prior: training-label frequencies. *~Without BANKING77 (likely contamination). Every correction on every model: Tables~S4--S6 of the supplement.}
  \label{fig:bars}
\end{figure*}

\ifdefined\figconceptplaced \fi
\begin{figure*}[t]
  \centering
  \paperfigure[alt={Four small maps of a two-dimensional toy router with six options, H and B to F, drawn as diamonds, and the queries of six intents as dots on a ring. (a) With raw cosine, option H, whose text is generic, sits in the middle of the queries; its shaded territory covers the inner edge of every cluster, so it is picked more than twice its fair share. (b) A balancing correction (Sinkhorn) shrinks H's territory until every option is picked about equally often. (c) When intent D is half of the traffic, the same correction still gives D about one sixth of the picks and misroutes most of D's queries, doing worse than no correction. (d) Given the real traffic share as its target, it routes almost every query right.}]{main_fig_concept.pdf}
  \caption[A hub, the fix, and when the fix backfires]{\textbf{A hub is an option that is closest to too many queries; balancing corrections shrink it, but backfire on skewed traffic unless given the traffic prior.} A two-dimensional toy router, not measured data. Shading: the region routed to each option; bars: picks per option; dashed ticks: the picks it should get. (a)~Generic option H wins queries of other intents ($\times$). (b)~A balancing correction (\sink{}) evens out the picks and H shrinks. (c)~When intent D is half the traffic, an even spread misroutes most of D's queries. (d)~Given D's real share (+ prior), it keeps them.}
  \label{fig:concept}
\end{figure*}

Many deployed systems pick one of $K$ options by embedding similarity. An intent router embeds a user message and a short text for each intent, then picks the closest intent. Zero-shot classifiers do the same with label descriptions \citep{radford2021clip}, and tool selectors with tool descriptions \citep{shi2025toolret}. Such routers are cheap to extend, since a new option costs one sentence of text, but they make a characteristic mistake. In high-dimensional embedding spaces, a few points are among the nearest neighbours of far more queries than their share \citep{radovanovic2010hubs}. In a router, such a \emph{hub} is an option that wins too often. At $K=150$, the busiest CLINC150 intent is picked \nv{clinc_busiest_picks_min_all8}--\nv{clinc_busiest_picks_max_all8} times, depending on the encoder, while its true count is \nv{clinc_true_count_data}.

Corrections for hubs re-score the options using a \emph{bank} of past queries, with no labels at serving time (\cref{fig:concept}). This paper asks how much they help a router and when they hurt. The answer is useful in both directions. On four intent benchmarks, kNN smoothing (exploratory: found by a validation screen after the pre-registration) raises accuracy by +\nv{b7_knn_vs_raw_open5} points on average for five open encoders, significantly in \nv{b7_knn_sigbetter_raw_open5} of 20 encoder--dataset pairs, and template adjustment (T3A), a baseline we added after review, by +\nv{x5_t3a_vs_raw_open5} (\cref{sec:beyond7}). Simply subtracting the mean query embedding (centring) gains +\nv{mean_gain_centring_open5} and was never significantly worse than the raw router there for an open encoder. But the balancing corrections, which even out how often each option is picked, turn into large losses on strongly skewed traffic (\cref{sec:skew}). Given the traffic prior, how often each option is actually right, as its target, \sink{} keeps gaining at every skew level we tested; adding the log prior to the other balancing corrections is not enough.

Two quantities, identified after the confirmatory tests, account for most of these outcomes, and both reduce to questions a practitioner can ask. \emph{How much can I gain?} Within a dataset the gain tracks headroom, the raw router's error: corrections fix a share of the errors, so they tend to gain more where the router struggles, for example as options are added. \emph{Can it hurt?} That depends on the traffic prior. This failure is label shift \citep{saerens2002adjusting,lipton2018detecting}, and its known repairs work here: the prior as an optimal-transport marginal \citep{shin2024otter} or added to the logits \citep{menon2021longtail}. Balanced transductive and test-time inference is also known to fail on imbalanced test batches \citep{veilleux2021realistic,boudiaf2022lame,niu2023sar,zanella2025stata}. Hub corrections themselves come from retrieval, cross-lingual mapping and nearest-neighbour search \citep{conneau2018word,smith2017offline,bogolin2022querybank,chowdhury2024nnn,jegou2010accurate,feldbauer2019comprehensive}, and per-class calibration of foundation models is close kin \citep{zhao2021calibrate,zhou2024batch}. What has been missing for routers is how large the gains and losses are across encoders, option counts and skew levels, and a recipe that says which correction to use (\cref{app:related} reviews the related work).

Corrections with many knobs make lucky wins easy to report. We therefore froze the hypotheses, hyperparameters and analysis code before scoring any test data (one pair excepted, \cref{sec:design}), and we mark every later result with its evidence tier (\cref{sec:design}). The pre-registered predictions on gain growth, bank size and drift held; most of those about hubs as such did not (\cref{tab:scorecard}).

\paragraph{Contributions.}
(1)~A tested toolbox of label-free corrections for embedding routers, with the size of their gains on four intent datasets and eight encoders and on later open encoders and decision models (\cref{sec:scaling,sec:decisionapis}).
(2)~A quantified failure: balancing corrections lose heavily on skewed traffic, shown in three steps of increasing control, and a known traffic prior repairs it (\cref{sec:choice}).
(3)~Evidence that, within a dataset, the gain tracks headroom rather than the number of options (\cref{sec:scaling}).
(4)~A recipe with costs and an evidence tier for each row: option text first, centring as the default, template adjustment or kNN smoothing for accuracy, the prior where it is known (\cref{sec:beyond}). Every prediction and its outcome is listed in a ledger (\cref{app:ledger}).

\Cref{sec:setting} defines the router and the corrections and \cref{sec:design} the design. \Cref{sec:scaling} reports the gains, \cref{sec:choice} the failure on skewed traffic, \cref{sec:decisionapis} decision models, and \cref{sec:beyond} the recipe.

\section{Routers and a toolbox of label-free corrections}
\label{sec:setting}

\paragraph{Task.}
A query $q$ and $K$ options $o_1,\dots,o_K$ are embedded by the same encoder and L2-normalised, so their cosine is the dot product $s_{qj}=q^\top o_j$. The router picks the closest option (``raw cosine''):
\begin{equation}\label{eq:router}
  \hat y(q) = \arg\max_{j}\, s_{qj}.
\end{equation}
A correction may also use a \emph{bank} $B$: a sample of past queries without labels, embedded the same way. Many deployed routers can log such a bank, subject to their retention policy. A \emph{hub} is an option that the router picks far more often than it is the right answer. We measure this by the \emph{busiest ratio}: the busiest option's picks divided by its fair share $N/K$ of the $N$ scored queries.

\paragraph{Corrections.}
\Cref{tab:corrections} lists the corrections. They are \emph{label-free at serving time}: none reads a label when it routes a query. Labels enter offline, in the option text, the hyperparameters and the prior-aware variants (\cref{sec:limitations}). We call CSLS, inverted softmax, \cis{} and \sink{} \emph{balancing corrections}: they push picks toward an even spread over the options. \emph{Shift} corrections (centring, whitening and the option prior) remove a direction or an offset and do not equalise picks. kNN smoothing inherits \cis{}'s balancing step but averages it over neighbouring queries (\cref{eq:knn}). We drew this grouping after seeing the results (\cref{tab:deviations}). The seven corrections in the upper part of the table were pre-registered; kNN smoothing was found later by a validation screen.

\begin{table*}[t]
  \centering\small
  \caption{\textbf{The corrections re-score the options from an unlabelled bank of past queries} (5,000 in the main study). Even: a balancing correction, which pushes picks toward an even spread. Batch: \sink{} decides the test batch jointly with the bank; the others score each query on its own. The last block needs the traffic prior $\pi$ (\cref{sec:prior}). Formulas of the rows without an equation here: \cref{app:prereg}.}
  \label{tab:corrections}
  \begin{tabularx}{\textwidth}{@{}>{\raggedright\arraybackslash}p{2.9cm} >{\raggedright\arraybackslash}X >{\raggedright\arraybackslash}p{2.0cm} c c >{\raggedright\arraybackslash}p{2.5cm}@{}}
    \toprule
    Correction & What it does & Bank statistic & Even & Batch & Origin \\
    \midrule
    Centring (\cref{eq:centring}) & Subtract the mean query (and the mean option) before cosine & query mean & no & no & \citep{suzuki2013centering,mu2018allbutthetop} \\
    Whitening (ZCA) & Also rescale directions by their bank variance & mean, covariance & no & no & \citep{su2021whitening} \\
    Option prior & Subtract each option's mean bank score & per-option mean & no & no & \citep{zhou2024batch,zhao2021calibrate} \\
    CSLS ($k=10$) & Penalise options that are close to many bank queries & per-option $k$-NN mean & yes & no & \citep{conneau2018word} \\
    Inverted softmax & Normalise each option's scores over the bank & per-option partition & yes & no & \citep{smith2017offline} \\
    \cis & Centring, then inverted softmax (IS) & mean + partition & yes & no & combines \citealp{suzuki2013centering,smith2017offline} \\
    \sink{} (\cref{eq:sinkhorn}) & Balanced optimal transport between queries and options & batch plan & yes & yes & \citep{cuturi2013sinkhorn} \\
    \midrule
    kNN smoothing (\cref{eq:knn}) & Average a query's \cis{} posterior with those of its nearest bank queries & bank embeddings & via \cis & no & after \citep{khandelwal2020knnlm} \\
    \midrule
    + prior (\cref{eq:sinkhorn,eq:isprior}) & Replace the equal share $1/K$ of a balancing correction by $\pi_j$ & as above & -- & -- & \citep{shin2024otter} \\
    Calibrated log prior (\cref{eq:calprior}) & Add $\log\pi_j$ to raw scores at a fitted temperature & none & -- & no & \citep{menon2021longtail} \\
    \bottomrule
  \end{tabularx}
\end{table*}

\paragraph{The recommended corrections.}
Each correction replaces $s_{qj}$ in \cref{eq:router} by a corrected score and keeps the argmax. We write $\mathrm{n}(x)=x/\|x\|$, $\mu_B$ for the bank mean and $\mu_O$ for the mean of the current options. Temperatures are scale-free: $\beta=c/\sigma_B$, with $\sigma_B$ the standard deviation of the bank scores and $c$ frozen per correction (\cref{app:prereg}). \emph{Centring} subtracts the bank mean from the query and the option mean from each option:
\begin{equation}\label{eq:centring}
  s^{\mathrm{c}}_{qj} = \mathrm{n}(q-\mu_B)^\top\, \mathrm{n}(o_j-\mu_O).
\end{equation}
\emph{\sink{}} finds an entropic transport plan $P$ between $n$ rows, the scored test queries stacked with the bank, and the $K$ options. With row scalings $a_r$ and column scalings $b_j$,
\begin{equation}\label{eq:sinkhorn}
  P_{rj} = a_r\, e^{\beta s_{rj}}\, b_j, \quad \sum_j P_{rj} = \frac{1}{n}, \quad \sum_r P_{rj} = \pi_j ,
\end{equation}
found by alternating row and column normalisation (\cref{alg:sinkhorn}); each query takes $\arg\max_j P_{qj}$. Plain \sink{} sets $\pi_j=1/K$, so every option is expected to receive an equal share of the batch. \emph{Inverted softmax} normalises each option's scores over the bank, $s^{\mathrm{is}}_{qj} = \beta s_{qj} - \log \sum_{b\in B} \exp(\beta s_{bj})$, and \cis{} applies it to centred scores. \emph{kNN smoothing} mixes the \cis{} posterior $p(\cdot\mid q)$ with those of the $k$ nearest bank queries $N_k(q)$, at a frozen weight $\alpha$:
\begin{equation}\label{eq:knn}
  p'(\cdot\mid q) = (1-\alpha)\, p(\cdot\mid q) + \frac{\alpha}{k}\sum_{b\in N_k(q)} p(\cdot\mid b).
\end{equation}
Because it averages \cis{} posteriors, kNN smoothing inherits their balancing step.

\begin{algorithm}[t]
  \caption{Sinkhorn routing with an optional traffic prior. Plain \sink{} uses $\pi_j=1/K$; ``\sink{} + prior'' passes the traffic prior or its estimate $\hat\pi$. The code runs the same loop in the log domain when $e^{\beta S}$ underflows.}
  \label{alg:sinkhorn}
  \algrenewcommand\algorithmicrequire{\textbf{Input:}}
  \begin{algorithmic}[1]
    \Require scores $S\in\mathbb{R}^{n\times K}$ of the $n$ rows (test queries stacked with the bank), inverse temperature $\beta$, iterations $t_{\max}$, column marginal $\pi$
    \State $G_{rj} \gets \exp(\beta S_{rj})$ for all $r, j$; \; $b \gets \mathbf{1}_K$
    \For{$t = 1, \dots, t_{\max}$}
      \State $a_r \gets \dfrac{1/n}{\sum_j G_{rj}\, b_j}$ for each row $r$ \Comment{rows sum to $1/n$}
      \State $b_j \gets \dfrac{\pi_j}{\sum_r a_r\, G_{rj}}$ for each option $j$ \Comment{columns sum to $\pi_j$}
    \EndFor
    \For{each test query $q$}
      \State $\hat y(q) \gets \arg\max_j\, a_q G_{qj} b_j = \arg\max_j\, (\beta S_{qj} + \log b_j)$
    \EndFor
    \State \Return $\hat y$
  \end{algorithmic}
\end{algorithm}

\paragraph{Adding the traffic prior.}
The \emph{traffic prior} $\pi_j$ is how often option $j$ is the right answer in live traffic. It is not the \emph{option prior} correction, which subtracts a per-option offset estimated from bank scores. A ``+ prior'' variant replaces the equal share $1/K$ that a balancing correction assumes by $\pi_j$. \sink{} takes $\pi$ as its column marginal in \cref{eq:sinkhorn}; inverted softmax, \cis{} and the posterior inside kNN smoothing add the log ratio of the two shares,
\begin{equation}\label{eq:isprior}
  s^{\mathrm{is}+\pi}_{qj} = s^{\mathrm{is}}_{qj} + \log(K\pi_j).
\end{equation}
The \emph{calibrated log prior} uses no bank. It adds $\log\pi_j$ to the raw scores at an inverse temperature $\beta_{\mathrm{cal}}$ fitted on a labelled validation split:
\begin{equation}\label{eq:calprior}
  s^{\mathrm{cal}}_{qj} = \beta_{\mathrm{cal}}\, s_{qj} + \log \pi_j .
\end{equation}
When $\pi$ is unknown, a label-free estimate counts centring's picks on the bank:
\begin{equation}\label{eq:pihat}
  \hat\pi_j \propto 1 + \bigl|\{b\in B : \arg\max_i s^{\mathrm{c}}_{bi} = j\}\bigr|.
\end{equation}

\section{Experimental setup and how to read the evidence}
\label{sec:design}

\paragraph{Data and option text.}
We use four English intent datasets \citep{larson2019clinc,casanueva2020banking,liu2019hwu,fitzgerald2023massive}: CLINC150 ($K=\nv{kmax_clinc150_data}$; 4,500 in-scope and 1,000 out-of-scope test queries), BANKING77 ($K=\nv{kmax_banking77_data}$; 3,080), HWU64 ($K=\nv{kmax_hwu64_data}$; 1,076) and MASSIVE en-US ($K=\nv{kmax_massive_en_data}$; 2,974). We measure traffic skew by an \emph{imbalance index}, the largest intent's share of the training labels divided by the mean share: \nv{imb_clinc150_data}$\times$, \nv{imb_banking77_data}$\times$, \nv{imb_hwu64_data}$\times$ and \nv{imb_massive_en_data}$\times$, so only MASSIVE is skewed. Each option is written as its name plus a one-line definition, drafted by an LLM (Claude Sonnet 5.5) from the intent's name and three of its training utterances, never test data (protocol in \cref{app:prereg}).

\paragraph{Models.}
The main study uses five open encoders, BGE-small, BGE-large, E5-large, GTE-large and ModernBERT-embed \citep{xiao2023cpack,wang2022e5,li2023gte,warner2024modernbert,nussbaum2024nomic}, and three embedding APIs, OpenAI text-embedding-3-large and -small and Google gemini-embedding-2. In figures, ``2025'' labels these five open encoders of the main study. After the main results we ran later models post hoc, on development (dev) splits, in a separate harness and with no prediction hashed; they score bare intent names, not the main study's names with definitions. They are \nv{mf1_open26_nmodels_data} open encoders released in 2026 (``2026''), \nv{mf1_decopen_nmodels_data} open-weight \emph{decision models} of at most 4B parameters, which score the options themselves, and \nv{mf1_decapi_nmodels_data} hosted decision models. The exceptions are the pre-registered near-ceiling runs of four hosted decision models on the CLINC150 and MASSIVE test splits (H9) and two pre-registered test-split runs of three of them on Web of Science (WoS) and LEDGAR (\cref{sec:apidev}). Model lists and the harness are in \cref{app:prereg,app:apis}. For these models the corrections act in probability space, on $\log p_j(q)$ with $p=\mathrm{softmax}(S/T)$ and $T$ fitted on labelled bank rows; there \sink{} fits its column scalings on the bank alone. ``+ prior'' takes the training-label frequencies as the traffic prior.

\paragraph{Protocol and statistics.}
For each $K \in \{8, 16, 32, 64, K_{\max}\}$ we draw 30 frozen random subsets of options; $K_{\max}$ is the full set. The bank is 5,000 unlabelled training utterances, and test and validation queries never enter it. The constants $c$ and the whitening ridge were chosen once on CLINC150 validation and fixed for every dataset and encoder. Accuracy differences at the full set use exact McNemar tests \citep{mcnemar1947note} with Holm correction \citep{holm1979simple} over the 7 pre-registered corrections of each encoder and dataset; other metrics use paired bootstrap intervals. One pair, BGE-large on CLINC150, was scored before the freeze; every verdict is also computed without it.

\paragraph{Evidence tiers.}
Every result carries a tier: \tierC{}~confirmatory (pre-registered, including the separate WoS and LEDGAR pre-registrations); \tierF{}~pre-specified follow-up; \tierX{}~exploratory, prediction hashed before the run; \tierP{}~post hoc or unplanned, including the dev-split results of later models. The flag \tierD{} marks a deviation from the plan (\cref{tab:deviations}). A ledger lists every prediction and outcome (\cref{app:ledger}). \Cref{tab:scorecard} gives the pre-registered verdicts. H1, H7a, H7b and H8 (gain growth, bank size, drift and the API replication) held. H5 passed, but on a bar we later found circular. H2--H4, H6 and H9 failed, including every other hypothesis about hubs as such.

\begin{table*}[t]
  \centering\small
  \caption{\textbf{Pre-registered scorecard.} ``Open'': 5 open encoders; ``API'': 3 embedding APIs. Gate: the go/no-go check before the hypotheses; concentration: the busiest option's share of picks; H3 pairs: the small and large encoder of one family; OOS: out-of-scope. $^{c}$H5 passed on a bar we later found circular: out-of-scope queries land on the busiest options about as often as in-scope queries (\cref{app:hubs}). Sensitivity checks: \cref{tab:scorecardfull}.}
  \label{tab:scorecard}
  \begin{tabularx}{\textwidth}{@{}l X l l@{}}
    \toprule
    ID & Hypothesis (tested part) & Verdict & Count \\
    \midrule
    Gate & The best correction gains $\ge$1.5 pt at the full set on $\ge$3/4 datasets & GO & \nv{gate_open_pass_open5}/5 open \\
    H1 & The best correction's gain grows with $K$ & supported & \nv{h1_open_pass_open5}/5 open \\
    H2 & Definitions lower concentration but do not remove it & not supported & \nv{h2_pass_open5}/5 open \\
    H3 & The larger encoder of a pair is not less concentrated & not supported & \nv{h3_datasets_data}/4 datasets \\
    H4 & Hub errors are as confident as correct answers & not supported & \nv{h4_pass_open5}/\nv{h4_cells_open5} pairs \\
    H5 & The busiest options take more than their share of OOS queries; a correction raises OOS AUROC & supported$^{c}$ & \nv{h5_pass_open5}/5 open \\
    H6 & No single winner; \cis{} near-best and on the Pareto front & not supported & \nv{h6_pass_open5}/5 open \\
    H7a & $\le$1,000 past queries recover $\ge$80\% of the largest-bank gain & supported & \nv{h7a_pass_open5}/5 open \\
    H7b & An online (EMA) version tracks drift & supported & \nv{h7b_pass_open5}/5 open \\
    H8 & H1's rule for the embedding APIs & supported & 3/3 API \\
    H9 & Hosted decision models over-pick, and a score-only correction reduces it & not supported & \nv{armb_h9_pass_count_data}/4 models \\
    \bottomrule
  \end{tabularx}
\end{table*}

\section{What the corrections gain}
\label{sec:scaling}

This section reports what the corrections gain on the four intent benchmarks (\cref{sec:gains}), where the gain is largest (\cref{sec:h1}) and what in these results is specific to hubs (\cref{sec:hubsmain}).

\subsection{Gains on four intent benchmarks}
\label{sec:gains}
\begin{figure*}[t]
  \centering
  \paperfigure[width=0.7\textwidth,alt={A dot strip: one row per correction, twenty dots per row for the open encoder and dataset pairs, MASSIVE dots filled black. Balancing corrections have their black MASSIVE dots below zero, while centring's dots are all at or above zero. A right-hand column gives the number of significantly worse pairs and the worst pair.}]{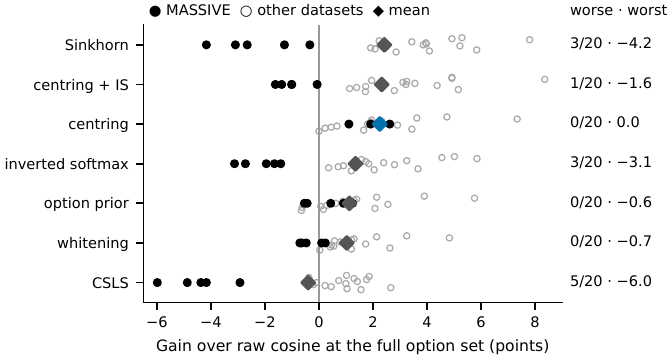}
  \caption[Gains of the seven corrections per encoder and dataset]{\textbf{Centring is never significantly worse than raw on the four intent datasets; the balancing corrections lose on skewed MASSIVE.} Gain over raw cosine at the full option set, one dot per open encoder--dataset pair (filled: MASSIVE; test split, \tierC{}). Right: significantly worse pairs (exact McNemar, Holm within each pair's 7 corrections) and the worst pair.}
  \label{fig:league}
\end{figure*}

Among the seven pre-registered corrections, the three leaders cannot be told apart. For the open encoders at the full option set, \sink{} gains +\nv{mean_gain_sinkhorn_open5} points on average, \cis{} +\nv{mean_gain_centring_inverted_softmax_open5} and centring +\nv{mean_gain_centring_open5}. Over all 8 encoders the order changes (\cis{} +\nv{mean_gain_centring_inverted_softmax_all8}, centring +\nv{mean_gain_centring_all8}, \sink{} +\nv{mean_gain_sinkhorn_all8}). For the open encoders, a bootstrap that resamples both datasets and encoders puts \sink{} minus centring at [\nv{diff_sinkhorn_vs_centring_lo_open5}, \nv{diff_sinkhorn_vs_centring_hi_open5}] points. \Cref{fig:league} shows every open encoder--dataset pair, and \cref{app:pairs} every correction, encoder and dataset. On CLINC150 and BANKING77, whose test sets have equal counts per intent and are scored as one batch, \sink{}'s uniform target equals the true test prior, an advantage a live router's batch would not give it.

\paragraph{Centring is the conservative default.} Centring gains +\nv{centring_full_min_open5} to +\nv{centring_full_max_open5} points on these datasets (dataset means over the open encoders). It is never significantly worse than raw for an open encoder (\nv{n_worse_centring_open5}/20 pairs) and once for an API encoder, Gemini on MASSIVE (\nv{worst_centring_api3}). This is low-power evidence, not a proof of safety: centring loses under strong skew (\cref{sec:skew}) and for one of five encoders on MTOP-en, one of two skewed follow-up datasets (\cref{sec:followup}). It needs only the mean of about 100 past queries (\cref{sec:beyond}).

\paragraph{Corrections that read the query's neighbourhood are the most accurate without a prior (exploratory).}
\label{sec:beyond7}
kNN smoothing (\cref{eq:knn}) gains +\nv{b7_knn_vs_raw_open5} points over raw on average for the open encoders. It is significantly better than raw in \nv{b7_knn_sigbetter_raw_open5} of 20 pairs and below raw in none, and it beats \cis{} by +\nv{b7_knn_vs_cis_open5} points. Unlike the balancing corrections, it also gains on MASSIVE (+\nv{b7_knn_raw_massive_en_open5}), and on the API encoders it gains +\nv{b7_knn_api_vs_raw_api3}. Its gain comes with four costs. It was not pre-registered: it passed a validation screen of \nv{screen_ncorr_data} further label-free corrections (\nv{screen_nsettings_data} settings) and was then run once on the frozen test grid under rules hashed before the run (\cref{app:beyond}). It loses heavily on strongly skewed traffic, by \nv{crv_e3_clinc150_knn_s15_open5} and \nv{crv_e3_banking77_knn_s15_open5} points (\cref{sec:skew}). Its confidence is a weaker score for rejecting out-of-scope queries (AUROC \nv{d5_knn_m0_clinc_open5} on CLINC150, against \nv{d5_cis_m0_clinc_open5} for \cis{}) unless the confidence is taken from \cis{} (\cref{sec:decouple}). And it stores the bank's embeddings and searches them for every query. After review we compared it with three established ways of using unlabelled neighbours, each reading the same bank and starting from the same \cis{} posteriors, with one setting chosen on validation by the frozen rule and the predictions hashed before the test run (\tierX{}; \cref{tab:x5}). Label spreading \citep{zhou2003consistency} (+\nv{x5_ls_vs_raw_open5}) and LAME \citep{boudiaf2022lame} (+\nv{x5_lame_vs_raw_open5}) tie with kNN smoothing. Template adjustment \citep[T3A,][]{iwasawa2021t3a}, which replaces each option embedding by the mean of the option embedding and the bank queries assigned to it, beats it: +\nv{x5_t3a_vs_raw_open5} points over raw, significantly better than kNN smoothing in \nv{x5_t3a_sigbetter_knn_open5} of 20 pairs and worse in none, with a stronger out-of-scope confidence (AUROC \nv{x5_t3a_auroc_open5}, against \nv{x5_knn_auroc_open5}). It held \nv{x5_t3a_dedup_share_open5}\% of its gain without near-copies in the bank. In two further hashed runs, T3A also led on the API encoders (+\nv{xe_t3a_vs_raw_api3} against +\nv{xe_knn_vs_raw_api3}; significantly better than kNN smoothing in \nv{xe_t3a_sigbetter_knn_api3} of 12 pairs, worse in \nv{xe_t3a_sigworse_knn_api3}), but it loses more than kNN smoothing on skewed traffic (\cref{sec:skew}), and carried over to the decision models' probabilities it trails kNN smoothing (\cref{sec:opendecision}). Our predictions held in \nv{x5_npred_held_data} of \nv{x5_npred_data}, then in \nv{xe_npred_held_data} of \nv{xe_npred_data} (API encoders, skew) and \nv{dt_npred_held_data} of \nv{dt_npred_data} (decision models); the failures expected kNN smoothing to beat T3A on the open encoders and T3A to beat it on the decision models. Methods that also adapt to the test batch, such as TDA, ZLaP and TransCLIP \citep{karmanov2024tda,stojnic2024zlap,zanella2024transclip}, were not compared.

\begin{table*}[t]
  \centering
  \small
  \caption[Neighbourhood baselines]{\textbf{Template adjustment beats kNN smoothing on embedders but not on decision models; label spreading and LAME tie with it} (exploratory, predictions hashed, full set; all start from the same posteriors over the same bank: \cis{} for embedders, inverted softmax for decision models, whose T3A uses $\sqrt{p}$ as features). Open encoders: test, 20 pairs; API encoders: test, 12 pairs; decision models: dev, \nv{dt_open_npairs_data} open and \nv{dt_hosted_npairs_data} hosted model--dataset pairs. Gain: points over raw. Sig.\ $+$/$-$: pairs significantly better/worse than kNN smoothing (McNemar, Holm). Dedup: gain without near-copies of test queries in the bank. AUROC: CLINC150 out-of-scope, own confidence (\cis{}: \nv{x5_cis_auroc_open5}).}
  \label{tab:x5}
  \begin{tabular}{@{}lrrcrrr@{}}
    \toprule
    Method (setting) & Gain & vs kNN & Sig.\ $+$/$-$ & MASSIVE & Dedup & AUROC \\
    \midrule
    \multicolumn{7}{@{}l}{\emph{Open encoders}} \\
    kNN smoothing ($\alpha=0.5$, $k=10$) & +\nv{b7_knn_vs_raw_open5} & --- & --- & +\nv{b7_knn_raw_massive_en_open5} & +\nv{x5_knn_dedup_vs_raw_open5} & \nv{x5_knn_auroc_open5} \\
    Label spreading ($\alpha=\nv{x5_ls_alpha_sel_data}$) & +\nv{x5_ls_vs_raw_open5} & +\nv{x5_ls_vs_knn_open5} & \nv{x5_ls_sigbetter_knn_open5}/\nv{x5_ls_sigworse_knn_open5} & +\nv{x5_ls_massive_open5} & +\nv{x5_ls_dedup_vs_raw_open5} & \nv{x5_ls_auroc_open5} \\
    LAME ($k=\nv{x5_lame_k_sel_data}$) & +\nv{x5_lame_vs_raw_open5} & \nv{x5_lame_vs_knn_open5} & \nv{x5_lame_sigbetter_knn_open5}/\nv{x5_lame_sigworse_knn_open5} & +\nv{x5_lame_massive_open5} & +\nv{x5_lame_dedup_vs_raw_open5} & \nv{x5_lame_auroc_open5} \\
    T3A (all supports) & +\nv{x5_t3a_vs_raw_open5} & +\nv{x5_t3a_vs_knn_open5} & \nv{x5_t3a_sigbetter_knn_open5}/\nv{x5_t3a_sigworse_knn_open5} & +\nv{x5_t3a_massive_open5} & +\nv{x5_t3a_dedup_vs_raw_open5} & \nv{x5_t3a_auroc_open5} \\
    \midrule
    \multicolumn{7}{@{}l}{\emph{API encoders}} \\
    kNN smoothing & +\nv{xe_knn_vs_raw_api3} & --- & --- & & & \\
    T3A & +\nv{xe_t3a_vs_raw_api3} & +\nv{xe_t3a_vs_knn_api3} & \nv{xe_t3a_sigbetter_knn_api3}/\nv{xe_t3a_sigworse_knn_api3} & & & \\
    \midrule
    \multicolumn{7}{@{}l}{\emph{Decision models, open ($\le$4B; dev)}} \\
    kNN smoothing & +\nv{dt_open_knn_vs_raw_data} & --- & --- & & & \\
    T3A & +\nv{dt_open_t3a_vs_raw_data} & \nv{dt_open_t3a_vs_knn_data} & \nv{dt_open_t3a_sigbetter_data}/\nv{dt_open_t3a_sigworse_data} & & & \\
    \multicolumn{7}{@{}l}{\emph{Decision models, hosted (dev)}} \\
    kNN smoothing & \nv{dt_hosted_knn_vs_raw_data} & --- & --- & & & \\
    T3A & +\nv{dt_hosted_t3a_vs_raw_data} & +\nv{dt_hosted_t3a_vs_knn_data} & \nv{dt_hosted_t3a_sigbetter_data}/\nv{dt_hosted_t3a_sigworse_data} & & & \\
    \bottomrule
  \end{tabular}
\end{table*}

\paragraph{MASSIVE is the exception.} Every significant loss among the open pairs at the full set falls on MASSIVE (\nv{n_worse_total_open5} pairs), where all four balancing corrections lose and centring still gains (\cref{fig:league}). MASSIVE is the only one of the four datasets with skewed traffic; \cref{sec:choice} shows that the skew causes the loss.

\subsection{Within a dataset, gains grow where the router struggles}
\label{sec:h1}
\begin{figure*}[t]
  \centering
  \paperfigure[alt={Two panels. (a) Line chart, test split: the gain of the best pre-registered correction, re-chosen at each number of options, rises from about 1.5 to 3.5 points for open embedders and from about 0.7 to 2 points for API embedders; dashed lines, where the correction is chosen once on validation, rise from about 1 to 3.5 points; a dash-dot line for 2026 open embedders on the dev split rises from about 1.4 to 4.3 points; API decision models sit near zero at both K values swept. (b) Dot strips of the share of raw errors that each group's recommended pick fixes at the full option set on the four intent datasets, one dot per model and dataset with raw error of at least 3\%, in five groups: open embedders 2025 (test), open embedders 2026 (dev), API embedders (test), open decision models up to 4B (dev) and API decision models (dev). Medians are printed above each group; API decision models fix the smallest share.}]{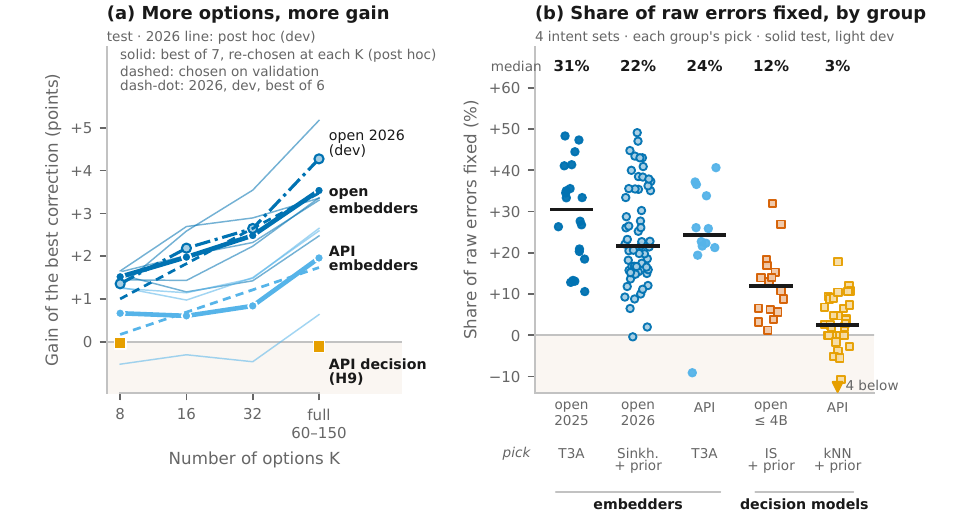}
  \caption[More options, more to recover]{\textbf{More options, more to recover.} (a)~Gain over raw of the best of the 7 pre-registered corrections, re-chosen at each $K$ (solid, post hoc, \tierP{}; 2026: best of 6; the pre-registered tests track the correction chosen at the full set, \cref{fig:h1}). Dashed: chosen once on validation (\tierX{}). Dash-dot: 2026 open encoders, dev split (\tierP{}). Squares: API decision models. Thin lines: models; bold: mean over the 4 intent datasets. (b)~Share of raw errors fixed by each group's recommended correction at the full set; one dot per model and dataset with raw error of at least 3\%; bar: median. Test split for the 2025 open and API embedders, dev split otherwise.}
  \label{fig:headroom}
\end{figure*}

The pre-registered scaling test (H1) asked whether the gain grows with the number of options $K$, tracking the correction chosen at the full set. All \nv{h1_open_pass_open5}/5 open encoders pass it on at least 3 of 4 datasets. Averaged over them, the gain rises from +\nv{h1_best_k8_mean_open5} points at $K=8$ to +\nv{h1_best_full_mean_open5} at the full set, and for the API encoders from \nv{h1_best_k8_mean_api3} to +\nv{h1_best_full_mean_api3} (H8's growth rule passes at its pre-registered 0.3-point tolerance, not at 0.1). \Cref{fig:headroom}a plots the best correction re-chosen at each $K$ instead; it starts higher (+\nv{mf2a_open25_k8_open5} at $K=8$ for the open encoders) and ends at the same value. Choosing the correction once on the labelled validation split gives a similar rise (+\nv{mf2a_v1_open25_k8_open5} to +\nv{mf2a_v1_open25_full_open5}; dashed in \cref{fig:headroom}a), so the result does not depend on choosing on the test queries. The 2026 open encoders rise in the same way on development splits (+\nv{mf2a_open26_k8_data} to +\nv{mf2a_open26_full_data}; \tierP{}), while hosted decision models stay near zero. Eleven robustness checks, from bank variants to batch size and a planted hub, are in \cref{app:robustness}.

\paragraph{The gain tracks headroom, not $K$.} The gain grows roughly in step with what there is to recover (post hoc). Raw accuracy falls by \nv{raw_drop_open5} points on average from $K=8$ to the full set, while the share of raw errors that a correction removes mostly does not. On CLINC150, \sink{} removes \nv{share_sinkhorn_clinc150_k8_open5}\% of them at $K=8$ and \nv{share_sinkhorn_clinc150_full_open5}\% at $K=150$; on BANKING77 its share rises, from \nv{share_sinkhorn_banking77_k8_open5}\% to \nv{share_sinkhorn_banking77_full_open5}\% (\cref{tab:app-share}). The share varies by dataset about as much as by model group (\cref{fig:headroom}b), so it describes these models rather than a law. At matched raw error, a split-half regression finds little growth with $K$: the coefficient on $\log_2 K$ runs from \nv{rv8_d9_split_logk_min_open5} to +\nv{rv8_d9_split_logk_max_open5} points per doubling, and the positive ones have intervals that include zero, but it is at most zero in only \nv{rv8_d9_split_logk_le0_open5} of \nv{rv8_d9_cells_data} cells, one short of the hashed bar (\cref{sec:matched}; \tierX{}). A fix that corrects no hubs passes H1 too: writing a definition into each option passes its rule in \nv{crv_def_rule_pass_open5} of 20 open pairs. For a practitioner, the gain to expect is roughly a share of the current errors.

\paragraph{Across datasets, headroom is not enough.} Headroom bounds the gain; it does not guarantee it. On the two skewed follow-up datasets of \cref{sec:followup}, the gain did not grow with $K$ (pre-specified prediction P1 not supported; \cref{app:followup}). On JobBERT$\to$ESCO, raw accuracy is only \nv{ext_job_raw_acc_open5}\%, yet centring gains +\nv{ext_job_gain_centring_open5} points, and on LEDGAR the bank did not help hosted decision models (\cref{sec:decisionapis}).

\subsection{What is specific to hubs}
\label{sec:hubsmain}
The scaling result is not specific to hubs, and the evidence that the corrections fix hubs \emph{as such} is narrow (full analysis in \cref{sec:concentration}). Raw picks do concentrate: the busiest option's picks are about twice what an accuracy-matched chance model predicts at the full set (\nv{excess_clinc150_full_open5}$\times$ on CLINC150, \nv{excess_banking77_full_open5}$\times$ on BANKING77), a weak null that ignores confusion between similar intents. Out-of-scope queries are not drawn to the hubs: on CLINC150 the 10 busiest options take \nv{mf4c_oos_min_all8}--\nv{mf4c_oos_max_all8}\% of them, about their share of in-scope queries, so H5's pass rests on a circular bar. Hub errors are less confident than correct answers, against H4. The corrections do undo a planted hub, recovering a median \nv{rv2_plant_rec3_min_open5}--\nv{rv2_plant_rec3_max_open5} of the accuracy it costs, but on the validation splits of CLINC150 and BANKING77 (exploratory, \cref{app:exploratory}) about half of the errors left after \cis{} fall between sibling intents rather than on hubs. The corrections remove a shared direction and a share of the errors; about half of what they leave is confusion between similar intents.

Headroom says how much a correction could gain. Whether it gains or loses depends on the traffic prior.

\section{When corrections backfire: skewed traffic}
\label{sec:choice}

The balancing corrections gain most on even traffic and lose on skewed traffic, and giving \sink{} the \emph{traffic prior}, how often each option is the right answer in live traffic, removes the loss. We show the failure in three steps of increasing control (\cref{sec:massive,sec:followup,sec:skew}), then the repair (\cref{sec:prior}) and what to do when the prior is unknown (\cref{sec:unknownprior}).

\subsection{Three steps of evidence}

\paragraph{An unplanned observation on MASSIVE.}
\label{sec:massive}
MASSIVE is the only main dataset with skewed traffic (imbalance index \nv{imb_massive_en_data}), and it holds every significant loss of \cref{fig:league}. From $K=8$ to $K=60$, \sink{} goes from \nv{gap_sinkhorn_massive_en_k8_open5} to \nv{gap_sinkhorn_massive_en_full_open5} points while centring rises to +\nv{gap_centring_massive_en_full_open5}. Reweighting MASSIVE's test queries to an even intent prior turns the losses into gains for \sink{} (+\nv{an9_even_sinkhorn_open5}) and \cis{} (+\nv{an9_even_centring_inverted_softmax_open5}) (post hoc; \cref{app:massive}).

\paragraph{A pre-specified follow-up on two more skewed datasets.}
\label{sec:followup}
Before any run on new data, we hashed predictions for two datasets with skewed traffic (\tierF{}): MTOP-en \citep{li2021mtop}, with $K=\nv{ext_mtop_kmax_data}$ intents, and JobBERT$\to$ESCO \citep{decorte2021jobbert}, which maps vacancy titles to $K=\nv{ext_job_kmax_data}$ occupations. As predicted, inverted softmax, \cis{} and \sink{} fall below raw on average on both, while centring stays above it on average (P2 \nv{ext_P2_verdict_data}; it loses for one of five encoders on MTOP-en). \sink{} changes accuracy by \nv{ext_mtop_gain_sinkhorn_open5} points on MTOP-en and by \nv{ext_job_gain_sinkhorn_open5} on JobBERT$\to$ESCO, where centring gains +\nv{ext_job_gain_centring_open5}. On JobBERT$\to$ESCO, capping the traffic per option (same labels and encoders) lifts all three balancing corrections above raw for every encoder (\sink{} +\nv{ext_jobbal_gain_sinkhorn_open5}). Our further prediction that \sink{} would then lead the corrections failed (P3 \nv{ext_P3_verdict_data}). Details, including a $2\times2$ that separates the bank from the scored queries, are in \cref{app:followup}.

\begin{figure*}[t]
  \centering
  \paperfigure[alt={Four line charts of accuracy gain over raw against traffic skew (Zipf exponent 0, even traffic, to 1.5). Top row, test queries resampled, five 2025 open embedders, CLINC150 and BANKING77: six classic hub reductions, kNN smoothing, template adjustment (T3A) and plain Sinkhorn gain 1 to 7 points on even traffic and fall to losses of up to 50 points at s = 1.5, T3A gaining most at first and losing most at the end; Sinkhorn given the true traffic prior stays above zero and rises; with an estimated prior it and two other corrections start 1 to 7 points below zero on even traffic and end a few points above zero. Bottom row, dev split, post hoc, pooled over CLINC150 and BANKING77: for eleven 2026 open embedders up to 4B and four open decision models up to 4B the same pattern holds; each group's prior-aware pick rises to about 10 to 20 points at strong skew when the prior is known, but with an estimated prior it stays near zero on even traffic and reaches only about 2.5 to 3.5 points, while the corrections without a prior lose up to about 50 points.}]{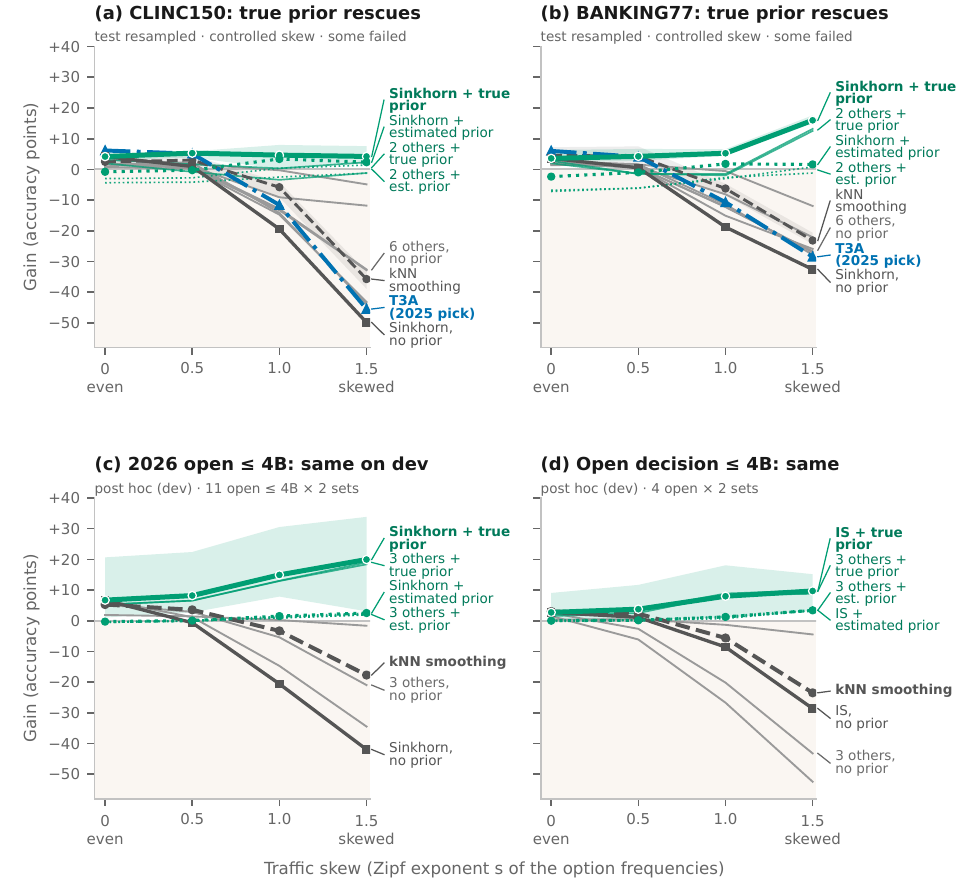}
  \caption[Skewed traffic]{\textbf{On skewed traffic the corrections without a prior lose; a prior keeps the gain only if it is known.} Gain over raw against the Zipf exponent $s$ of the traffic prior ($s=0$: even). Top: test split, the 5 ``2025'' open encoders (\tierX{}). Bottom: dev split, the \nv{mf3_dev26_nmodels_clinc150_data} ``2026'' open encoders of at most 4B parameters and the \nv{mf3_dec_nmodels_clinc150_data} open decision models (\tierP{}). Grey: corrections without a prior, down to \nv{mf3_worst_balancing_data} points; dashed: kNN smoothing; blue dash-dot (top): template adjustment (T3A), the 2025 encoders' pick on even traffic. Green solid: given the true prior (bold: \sink{}, top; each group's recommended correction, bottom). Green dotted: an estimated prior. Band: range over models. Line identities and EmbeddingGemma-2's exclusion: \cref{app:skew,app:skewdev}.}
  \label{fig:skewmain}
\end{figure*}

\paragraph{A controlled study that skews only the traffic (exploratory).}
\label{sec:skew}
At the full option set of CLINC150 and BANKING77, whose test sets are exactly balanced (so at $s=0$ \sink{}'s uniform target is the true prior), we resampled the bank (2,000 training utterances) and the scored test queries from a Zipf prior over a random ranking of the intents,
\begin{equation}\label{eq:zipf}
  \pi_j \propto \mathrm{rank}_j^{-s}, \qquad s \in \{0, 0.5, 1, 1.5\},
\end{equation}
where $s=0$ is even traffic (3 seeds per $s$, the 5 open encoders, frozen corrections, \tierX{}). With options, encoders and query pool fixed, skew alone reverses the balancing corrections (\cref{tab:skew}, \cref{fig:skewmain}). On CLINC150, \sink{} goes from +\nv{crv_e3_clinc150_sink_s0_open5} points on even traffic to \nv{crv_e3_clinc150_sink_s15_open5} at $s=1.5$, when the busiest intent draws \nv{crv_e3_clinc150_top_s15_data} times the mean share. Part of this loss is forced: a uniform target marginal cannot match skewed traffic. Centring, which does not balance picks, also falls below raw at $s\ge1$, down to \nv{crv_e3_banking77_cent_s15_open5} points on BANKING77, against our prediction. kNN smoothing averages \cis{} posteriors and inherits their equal-share assumption: it falls to \nv{crv_e3_clinc150_knn_s15_open5} and \nv{crv_e3_banking77_knn_s15_open5} points. Template adjustment, whose pseudo-labels also come from \cis{}, gains most on even traffic (+\nv{xe_t3a_s0_min_open5} to +\nv{xe_t3a_s0_max_open5}, against +\nv{xe_knn_s0_min_open5} to +\nv{xe_knn_s0_max_open5} for kNN smoothing) and falls hardest: between \nv{xe_t3a_s1_min_open5} and \nv{xe_t3a_s1_max_open5} points at $s=1$, and between \nv{xe_t3a_s15_min_open5} and \nv{xe_t3a_s15_max_open5} at $s=1.5$ (\tierX{}; \cref{app:beyond}). Classical hub reductions, mutual proximity \citep{schnitzer2012local}, NICDM \citep{jegou2010accurate} and QB-Norm's dynamic inverted softmax \citep{bogolin2022querybank}, behave the same way (\cref{app:skew}).

\begin{table*}[t]
  \centering\small\setlength{\tabcolsep}{4.5pt}
  \def\E#1#2#3{\nv{crv_e3_#1_#2_#3_open5}}%
  \def\T#1#2{\nv{xe_t3a_#1_#2_open5}}%
  \def\EX#1#2{\nv{crv_e3_#1_#2_data}}%
  \def\CAL#1{\nv{rv2_calor1_#1_open5}}%
  \def\ML#1#2#3{\nv{rv8_s6_#1_#2_#3_open5}}%
  \caption[Controlled skew study]{\textbf{Skew reverses the corrections without a prior; a known prior keeps the gain.} Gain over raw cosine in points at the full option set when the bank and the scored test queries follow a Zipf traffic prior with exponent $s$ ($s=0$: even traffic). Test split, mean of 3 seeds and the 5 ``2025'' open encoders ($^{x}$T3A: added after review on the same samples, prediction hashed; controlled skew study, its calibrated control and the prior-estimator study, exploratory, \tierX{}). Centring-picks estimate: label-free, from centring's picks on the bank. The first row gives the busiest intent's share $\div$ the mean share. Every row, with raw accuracy and the MLLS estimate: \cref{tab:skewfull}.}
  \label{tab:skew}
  \begin{tabular}{@{}l rrrr c rrrr@{}}
    \toprule
    & \multicolumn{4}{c}{CLINC150} && \multicolumn{4}{c}{BANKING77} \\
    \cmidrule(lr){2-5}\cmidrule(lr){7-10}
    Zipf exponent $s$ & 0 & 0.5 & 1 & 1.5 && 0 & 0.5 & 1 & 1.5 \\
    \midrule
    Busiest share $\div$ mean & \EX{clinc150}{top_s0} & \EX{clinc150}{top_s05} & \EX{clinc150}{top_s1} & \EX{clinc150}{top_s15} &&
      \EX{banking77}{top_s0} & \EX{banking77}{top_s05} & \EX{banking77}{top_s1} & \EX{banking77}{top_s15} \\
    \midrule
    \multicolumn{10}{@{}l}{\emph{Without a prior}} \\
    Centring & \E{clinc150}{cent}{s0} & \E{clinc150}{cent}{s05} & \E{clinc150}{cent}{s1} & \E{clinc150}{cent}{s15} &&
      \E{banking77}{cent}{s0} & \E{banking77}{cent}{s05} & \E{banking77}{cent}{s1} & \E{banking77}{cent}{s15} \\
    kNN smoothing & \E{clinc150}{knn}{s0} & \E{clinc150}{knn}{s05} & \E{clinc150}{knn}{s1} & \E{clinc150}{knn}{s15} &&
      \E{banking77}{knn}{s0} & \E{banking77}{knn}{s05} & \E{banking77}{knn}{s1} & \E{banking77}{knn}{s15} \\
    Template adjustment (T3A)$^{x}$ & \T{clinc150}{s0} & \T{clinc150}{s05} & \T{clinc150}{s1} & \T{clinc150}{s15} &&
      \T{banking77}{s0} & \T{banking77}{s05} & \T{banking77}{s1} & \T{banking77}{s15} \\
    \sink{} & \E{clinc150}{sink}{s0} & \E{clinc150}{sink}{s05} & \E{clinc150}{sink}{s1} & \E{clinc150}{sink}{s15} &&
      \E{banking77}{sink}{s0} & \E{banking77}{sink}{s05} & \E{banking77}{sink}{s1} & \E{banking77}{sink}{s15} \\
    \midrule
    \multicolumn{10}{@{}l}{\emph{With the true traffic prior}} \\
    \sink{} + prior & \E{clinc150}{sinkor}{s0} & \E{clinc150}{sinkor}{s05} & \E{clinc150}{sinkor}{s1} & \E{clinc150}{sinkor}{s15} &&
      \E{banking77}{sinkor}{s0} & \E{banking77}{sinkor}{s05} & \E{banking77}{sinkor}{s1} & \E{banking77}{sinkor}{s15} \\
    Calibrated log prior & \CAL{clinc150_s0} & \CAL{clinc150_s05} & \CAL{clinc150_s1} & \CAL{clinc150_s15} &&
      \CAL{banking77_s0} & \CAL{banking77_s05} & \CAL{banking77_s1} & \CAL{banking77_s15} \\
    \midrule
    \multicolumn{10}{@{}l}{\emph{With an estimate of the prior}} \\
    \sink{} + centring-picks estimate & \E{clinc150}{sinkest}{s0} & \E{clinc150}{sinkest}{s05} & \E{clinc150}{sinkest}{s1} & \E{clinc150}{sinkest}{s15} &&
      \E{banking77}{sinkest}{s0} & \E{banking77}{sinkest}{s05} & \E{banking77}{sinkest}{s1} & \E{banking77}{sinkest}{s15} \\
    \bottomrule
  \end{tabular}
\end{table*}

\subsection{Give the correction the traffic prior}
\label{sec:prior}
Given the true traffic prior as its column marginal (\cref{eq:sinkhorn}, \cref{alg:sinkhorn}), \sink{} gains at every skew level: +\nv{crv_e3_clinc150_sinkor_min_open5} to +\nv{crv_e3_clinc150_sinkor_max_open5} points on CLINC150 and +\nv{crv_e3_banking77_sinkor_min_open5} to +\nv{crv_e3_banking77_sinkor_max_open5} on BANKING77 (\cref{tab:skew}). This is the label-prior optimal transport of \citet{shin2024otter}, solved here by entropic Sinkhorn iterations. Adding $\log(K\pi_j)$ to the inverted-softmax scores (\cref{eq:isprior}) is not enough at moderate skew: inverted softmax still loses at $s=0.5$ and 1 (\cref{tab:skewfull}).

\paragraph{A calibrated log prior does as well under strong skew.} Adding $\log\pi$ to raw scores at a temperature fitted on labelled validation data (\cref{eq:calprior}), the logit adjustment of \citet{menon2021longtail} applied after training, matches or beats \sink{} with the same prior at $s\ge1$. The comparison favours this control, whose temperature is fitted per encoder and dataset while \sink{}'s stays frozen; at $s=0.5$ \sink{} is ahead (\cref{app:calprior}). Under strong skew, then, most of \sink{}'s gain is a prior effect. On even traffic the prior term changes nothing while \sink{} still gains.

\paragraph{The later models gain most with a known prior (post hoc, dev).} On the development splits, the traffic follows the training labels closely, so the training-label frequencies are an approximately known prior. With them, \sink{} gains +\nv{mfb_open26_gain_data} points on average for the \nv{mfb_open26_nmodels_data} open encoders released in 2026 on the four intent datasets (\cref{fig:bars}), and +\nv{mf1_open26_sinkprior_data} [\nv{mf1_open26_sinkprior_lo_data}, \nv{mf1_open26_sinkprior_hi_data}] over \nv{mf1_open26_ndatasets_data} datasets including WoS and LEDGAR, above raw in \nv{mf1_open26_sinkprior_ngain_data} of the \nv{mf1_open26_sinkprior_ncells_data} encoder--dataset cells run (the four largest encoders lack WoS and LEDGAR). The best correction without a prior, kNN smoothing, gains +\nv{mf1_open26_knn_data} there. Under controlled skew of the dev traffic, these models keep gaining only with the true prior (\cref{fig:skewmain}, bottom).

\subsection{When the prior is unknown}
\label{sec:unknownprior}
A label-free estimate $\hat\pi$, the share of centring's picks over the bank (\cref{eq:pihat}), avoids most of the loss under strong skew: at $s=1$ it closes \nv{crv_e3_rec_sink_min_data}--\nv{crv_e3_rec_sink_max_data}\% of the gap between plain \sink{} and \sink{} with the true prior, as predicted. Measured from raw, it keeps only \nv{estkeep_e3_min_open5}--\nv{estkeep_e3_max_open5}\% of the true-prior gain at $s\ge1$, and on even traffic it costs accuracy (\cref{tab:skew}). For the later models, an estimate from the bank's raw picks keeps only \nv{estkeep_dev_min_data}--\nv{estkeep_dev_max_data}\% (\cref{fig:skewmain}, bottom). The estimate is therefore worth using only when skew is evident. With labelled validation data, MLLS with bias-corrected calibration \citep{alexandari2020maximum} estimates the prior more closely and helps the calibrated log prior (\nv{rv8_s6_keep_calmlls_min_open5}--\nv{rv8_s6_keep_calmlls_max_open5}\% kept) more than it helps \sink{}, which keeps \nv{rv8_s6_keep_sinkmlls_min_open5}--\nv{rv8_s6_keep_sinkmlls_max_open5}\% (\cref{app:estimators}). One warning: EM prior estimation \citep{saerens2002adjusting} on uncalibrated posteriors reads hub over-picking as label shift. It does worse than the centring-picks estimate for \sink{} in \nv{rv2_em_worse_sink_open5} of \nv{rv2_em_cells_data} cells, and on the dev splits it changes accuracy by \nv{mf1_open26_em_data} points for the 2026 encoders and by \nv{mf1_decopen_em_data} for the small open decision models, sometimes sending every query to one option.

\section{Decision models}
\label{sec:decisionapis}

Decision models score the options themselves and return one probability (hosted APIs) or one logit (open-weight models) per option, with no vectors. Only the corrections that act on scores apply: the option prior, CSLS, inverted softmax, \sink{} and probability-space versions of kNN smoothing and the prior-aware corrections. Whether decision models have hubs in the embedding sense is not tested; the hubness evidence in this paper is for embedders only.

\paragraph{Near the ceiling there is nothing to correct.}
\label{sec:armb}
On CLINC150, four hosted decision models reach \nv{armb_clinc_raw_acc_min_data}--\nv{armb_clinc_raw_acc_max_data}\% raw accuracy, against \nv{raw_acc_clinc150_full_open5}\% for the open embedding encoders. Their busiest option is picked \nv{armb_busiest_raw_min_data}--\nv{armb_busiest_raw_max_data} times its fair share, about what chance predicts for the same accuracy (\nv{armb_busiest_null_min_data}--\nv{armb_busiest_null_max_data}, post hoc), and no score-only correction lowered it. The pre-registered prediction that a correction would reduce their over-picking (H9) is therefore not supported (\nv{armb_h9_pass_count_data}/4 models; \cref{app:apis}). LLMs answering multiple-choice questions also prefer some option labels whatever the content \citep{zheng2024pride}; we did not run that debiasing.

\begin{figure*}[t]
  \centering
  \paperfigure[alt={Forest plot of four test-split contrasts for three API decision models, each with its pre-registered prediction: on WoS, kNN smoothing with the prior beats raw with the prior and CSLS beats raw by about 2 points; on LEDGAR the first contrast lies inside the plus-or-minus 2 point equivalence band and CSLS loses about 6 points, all as predicted.}]{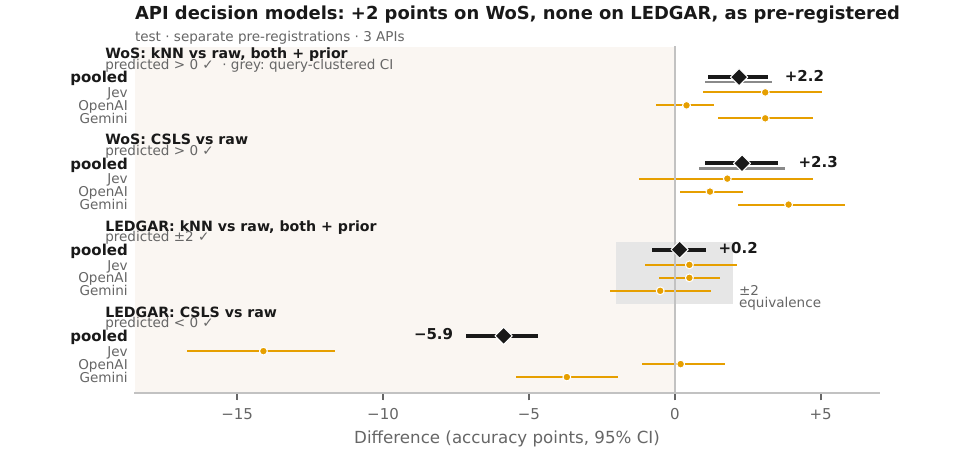}
  \caption[Hosted decision models on WoS and LEDGAR]{\textbf{For hosted decision models, a bank helped on WoS and, as predicted, not on LEDGAR.} Three API decision models, test splits (separate pre-registrations, \tierC{}). Diamonds: pooled contrasts with pre-registered paired bootstrap 95\% CIs (WoS: also the query-clustered CI, grey); dots: one per API; band: the $\pm2$-point equivalence margin pre-registered for LEDGAR. Both datasets were chosen from development screens.}
  \label{fig:decision}
\end{figure*}

\paragraph{Off the ceiling, a bank helped on WoS but not on LEDGAR.}
\label{sec:apidev}
On development splits, no correction gains a point on average for the \nv{mf1_decapi_nmodels_data} hosted decision models; the best, kNN smoothing with the training label prior, gains +\nv{mf1_decapi_knnprior_data} over the \nv{mf1_decapi_knnprior_ncells_data} model--dataset pairs on \nv{mf1_decapi_ndatasets_data} datasets (+\nv{mfb_decapi_gain_data} on the four intent datasets, \cref{fig:bars}; \tierP{}). Development screens pointed to bank-based corrections on Web of Science (WoS; \citealp{kowsari2017hdltex}) and to nothing on LEDGAR \citep{tuggener2020ledgar,chalkidis2022lexglue}. Two separate pre-registrations, each committed with a frozen analysis script before any test call, then tested three of these APIs on held-out test queries and confirmed both screens (\tierC{}; \cref{fig:decision}). On WoS, kNN smoothing with the prior beats raw with the prior by +\nv{dapi_wos_C1_diff_data} points and CSLS beats raw by +\nv{dapi_wos_C2_diff_data}, both still above zero under a post hoc bootstrap over whole queries. On LEDGAR, kNN smoothing with the prior is equivalent to raw within the pre-registered $\pm2$ points (+\nv{dapi_led_C1_diff_data} [\nv{dapi_led_C1_lo_data}, \nv{dapi_led_C1_hi_data}]) and CSLS changes accuracy by \nv{dapi_led_C2_diff_data} points, mostly for one API whose floored probabilities break neighbourhood corrections. On WoS the raw errors pile onto a few options; on LEDGAR they are spread out. Because both datasets were chosen by screens, these runs confirm the screens; they do not establish a general rule for decision models (procedure, deviations and \cref{tab:decision} in \cref{app:apis}).

\paragraph{Small open decision models gain with a known prior.}
\label{sec:opendecision}
Open-weight decision models expose logits, so every probability-space correction applies. For \nv{mf1_decopen_nmodels_data} models of at most 4B parameters, averaged over the development splits of all six datasets (\tierP{}), kNN smoothing gains +\nv{mf5a_knn_data} points and +\nv{mf5a_knnprior_data} with the training label prior, up to +\nv{mf5a_knnprior_max_data} on LEDGAR; inverted softmax with the prior is tied with it (+\nv{mf1_decopen_isprior_data}; +\nv{mfb_decopen_gain_data} on the four intent datasets alone, \cref{fig:bars}). As for the embedders, the gain survives skewed traffic only when the prior is known (\cref{sec:prior}), and EM prior estimation collapses these models (\cref{sec:unknownprior}; details in \cref{app:opendecision}). Template adjustment, carried over to the probabilities as for kNN smoothing, trails it on these models (+\nv{dt_open_t3a_vs_raw_data} against +\nv{dt_open_knn_vs_raw_data}; significantly worse in \nv{dt_open_t3a_sigworse_data} of \nv{dt_open_npairs_data} model--dataset pairs, better in \nv{dt_open_t3a_sigbetter_data}; with the prior +\nv{dt_open_t3aprior_vs_raw_data} against +\nv{dt_open_knnprior_vs_raw_data}), and on the hosted models it stays within half a point of raw (+\nv{dt_hosted_t3aprior_vs_raw_data} with the prior; prediction hashed before the run).

\section{A recipe for practitioners}
\label{sec:beyond}

\Cref{tab:recipe} turns the results into choices for an embedding router or a decision model. It combines separate tests and was not evaluated end to end as a policy; the full guide and a flowchart are in \cref{app:guide}.

\begin{table*}[t]
  \centering\small
  \caption[A recipe for practitioners]{\textbf{A recipe.} Each row combines results from separate tests (evidence tiers of \cref{sec:design}); the recipe as a whole was not validated end to end. Skew is the busiest option's share of the traffic divided by the mean share. Full guide: \cref{tab:guide}.}
  \label{tab:recipe}
  \begin{tabularx}{\textwidth}{@{}>{\raggedright\arraybackslash}p{0.27\textwidth} >{\raggedright\arraybackslash}X >{\raggedright\arraybackslash}p{0.2\textwidth}@{}}
    \toprule
    Situation & Use & Evidence \\
    \midrule
    Any router & A one-line definition in each option's text (ours were LLM-drafted; review them); then a correction on top & \tierP{} (uses labelled utterances) \\
    Skew even or moderate (up to about \nv{crv_e3_clinc150_top_s05_data}$\times$), prior unknown & Centring: one mean vector from about 100 past queries, updated online under drift & \tierC{} (H7a, H7b for some correction); centring's own bank size and drift \tierP{} \\
    As above, accuracy matters most and the bank may be stored & Embedding router: template adjustment (T3A over the bank), whose confidence also rejects out-of-scope queries best. Decision model: kNN smoothing. Both lose under strong skew, T3A most & \tierX{} (open and API encoders; decision models, dev) \\
    Traffic prior known (label counts or logged traffic) & \sink{} + prior for batches; per query and under strong skew, $\log\pi$ added to raw scores at a temperature fitted on a labelled sample & \tierX{}; later models \tierP{} (dev) \\
    Strong skew (about \nv{crv_e3_banking77_top_s1_data}$\times$ or more), prior unknown & \sink{} + the centring-picks estimate; with a labelled validation split, the MLLS estimate with the calibrated log prior. Never EM on uncalibrated posteriors & \tierX{} \\
    Hosted decision model & Nothing near the ceiling. Below it, kNN smoothing + prior over a bank, checked against raw on a labelled sample & \tierC{}: helped on WoS, no gain on LEDGAR (3 APIs); \tierP{} (dev) \\
    \bottomrule
  \end{tabularx}
\end{table*}

\paragraph{Start with the option text.} Writing a one-line definition into each option raised raw accuracy by \nv{deftext_gain_min_open5}--\nv{deftext_gain_max_open5} points at the full set for the open encoders, more than any correction, and the corrections add on top (\cref{app:optiontext}). This step is not label-free: an LLM drafted each definition from the intent's name and three labelled training utterances, and the comparison with bare names is post hoc.

\paragraph{Read the skew before choosing a correction.} We use three rough bands for the imbalance index. Traffic is \emph{even} up to about \nv{imb_banking77_data}, as on the three balanced benchmarks; \emph{moderate} up to the \nv{crv_e3_banking77_top_s05_data}--\nv{crv_e3_clinc150_top_s05_data} of the controlled study at $s=0.5$; and \emph{strong} from the \nv{crv_e3_banking77_top_s1_data}--\nv{crv_e3_clinc150_top_s1_data} of $s=1$. The bands are rough. MASSIVE, at \nv{imb_massive_en_data}, falls in the moderate band, yet the balancing corrections lose there, and no level between the moderate and strong bands was tested. Measuring skew needs some labels or routing analytics, because hubs skew the router's own picks. On a few hundred labelled queries, even a paired check against raw can miss small losses.

\paragraph{Bank size, drift and serving cost.}
\label{sec:pool}\label{sec:drift}
Centring reaches nearly its full gain with 100 unlabelled in-distribution queries: on CLINC150, +\nv{pool_centring_clinc150_100_open5} points with 100 against +\nv{pool_centring_clinc150_max_open5} with the largest bank. \cis{} needs about 1,000 (+\nv{pool_centring_inverted_softmax_clinc150_1000_open5}). The pre-registered bank-size prediction (H7a) holds for \nv{h7a_pass_open5}/5 open and \nv{h7a_pass_api3}/3 API encoders. Disjoint, noisy and moderately skewed banks from the same dataset kept the gain; a bank from another dataset did not. Under drift, centring updated by an exponential moving average differs from a static bank by \nv{ema_minus_static_centring_open5} points on average, and the pre-registered drift prediction (H7b) holds for \nv{h7b_pass_open5}/5 open encoders. One scoring pass over a dataset's cached test embeddings at the full set took \nv{secs_kmax_raw_open5}\,s for raw cosine, \nv{secs_kmax_centring_open5}\,s for centring, \nv{secs_kmax_centring_inverted_softmax_open5}\,s for \cis{} and \nv{secs_kmax_sinkhorn_open5}\,s for \sink{}. Centring keeps one vector, which a running mean can update without storing queries. kNN smoothing stores the bank's embeddings and searches them for every query, which a retention policy may forbid. \sink{} decides a batch jointly, so one query's answer depends on the others in its batch, which makes single decisions hard to audit.

\paragraph{Out-of-scope queries: decouple the decision from the confidence.}
\label{sec:decouple}
kNN smoothing gives a weak confidence score for rejecting out-of-scope queries (exploratory). On CLINC150 it reaches an out-of-scope AUROC of only \nv{d5_knn_m0_clinc_open5}. Keeping its decision but taking the confidence from \cis{} leaves accuracy unchanged and raises the AUROC to \nv{d5_m4_clinc_open5}; at a threshold that keeps 95\% of in-scope validation queries, it then catches \nv{d5_op_m4_clinc_open5}\% of out-of-scope queries instead of \nv{d5_op_knn_m0_clinc_open5}\%. CLINC150 is the only dataset here with out-of-scope queries (\cref{sec:reject}).

\paragraph{What a correction is worth in labels.}
\label{sec:labels}
Averaged into the option embeddings, about \nv{rv2_mstar_kmax_cis_open5} labelled utterances per intent match \cis{}, and \nv{rv2_mstar_kmax_knn_open5} match kNN smoothing (median at the full set, \tierX{}; \cref{app:practicefull}). Only this cheapest use of labels was tested; a trained classifier would likely need fewer, so the exchange rate probably overstates what a correction is worth.

\section{Limitations}
\label{sec:limitations}

\begin{itemize}
  \item \textbf{Scope.} The study covers English intent classification with 60--150 options (113 and 1,554 in the follow-up), plus two non-intent datasets, WoS and LEDGAR, for the later models. It has no tool-selection data.
  \item \textbf{What ``label-free'' covers.} The corrections use no labels at serving time, but labels enter elsewhere: in the option definitions, drafted from three training utterances per intent; in the hyperparameters, chosen on labelled validation data; in the later models' temperatures; and in the ``+ prior'' variants and the calibrated log prior. Every bank is the benchmark's own training utterances with the labels removed, so it matches the test traffic more closely than a production query log would; no such log was tested.
  \item \textbf{Labelled baseline.} Labelled utterances were only averaged into the option embeddings; no classifier was trained and no encoder fine-tuned.
  \item \textbf{Template adjustment} (T3A), the most accurate label-free correction for the embedders here, entered after review as a baseline (\cref{tab:x5}). Its setting was chosen on CLINC150 validation, and it was not run on the 2026 encoders or with a known prior.
  \item \textbf{Later models.} The 2026 open encoders and all decision models except the near-ceiling runs (H9) and the WoS and LEDGAR test runs were evaluated on development splits only, with no prediction hashed, in a separate probability-space harness. They score bare intent names; with bare names the open encoders' raw accuracy is \nv{deftext_gain_min_open5}--\nv{deftext_gain_max_open5} points lower than with definitions, so the later models' accuracies and gains are not directly comparable with the main study's. Their ``+ prior'' variants use the training label prior, which matches development traffic closely. EM was run without bias-corrected calibration, so its collapse does not rule out a better estimator.
  \item \textbf{The recipe} combines separate tests and was not checked end to end, for example by choosing a row from a small labelled sample and measuring the loss against the best correction. Its skew bands rest on two balanced datasets resampled under a Zipf prior and on MASSIVE, and no level between the moderate and strong bands was tested.
\end{itemize}
Further limitations, on the encoders, hyperparameters, analysis choices and the follow-up, are in \cref{app:deviations}.

\section{Conclusion}
\label{sec:conclusion}

\paragraph{What the corrections deliver.}\label{sec:discussion}
The corrections improve embedding routers: label-free template adjustment (T3A) by +\nv{mfb_apiemb_gain_api3} (API encoders) to +\nv{mfb_open25_gain_open5} points (open encoders) on average on the test splits, and \sink{} with the training-label prior by +\nv{mfb_open26_gain_data} for the 2026 encoders (dev, post hoc). Two quantities, identified after the confirmatory tests, decide most of what they deliver. \emph{Headroom}, the error the raw router leaves, bounds the gain within a dataset: within a dataset the gain rose roughly in step with the errors (post hoc), so a correction gains more where the router struggles. Headroom is an upper bound, not a forecast; across datasets it does not order the gains. The \emph{traffic prior} decides whether a correction helps at all. The balancing corrections gain most on even traffic and lose heavily on skewed traffic; given a known prior as its target marginal, \sink{} keeps gaining (exploratory).

\paragraph{Takeaways.}
\begin{itemize}
  \item Write a definition into each option first; it was worth more than any correction (post hoc).
  \item Use centring as the conservative default (about 100 past queries, one vector), but check it against raw if traffic may be strongly skewed.
  \item For the most accuracy without a prior on even or moderately skewed traffic, use template adjustment (T3A) with an embedding router and kNN smoothing with a decision model (both exploratory, T3A added after review). Both lose heavily on strongly skewed traffic, T3A most.
  \item Where the traffic prior is known, give it to \sink{} as its target; an estimated prior keeps only part of the gain.
\end{itemize}

\paragraph{Open questions.}
Telling hubs from genuinely popular options without labels remains open: a better estimate of the prior helps the calibrated log prior but does not rescue \sink{}. Why a bank helped hosted decision models on WoS but not on LEDGAR is also open, as is whether the results hold on a production query log.

\paragraph{Reproducibility.}
The frozen pre-registration, code, configurations, the fine-grained metrics (per dataset, encoder, option set and correction) and every per-query output are released at \repolink{}. Paths named in the appendices are relative to its \texttt{main\_study} folder; the later models' harness and results are in \texttt{later\_models}.

\section*{Broader Impact Statement}
The corrections change which option an automated router picks. A correction that assumes even traffic can lower accuracy sharply when traffic is skewed (\cref{sec:skew}), so deployments should check a correction against raw scores on labelled traffic before relying on it. All datasets are public benchmarks; no personal data were collected.

\section*{Acknowledgments}
The authors used AI assistants (Claude models) to draft experiment designs and pre-registrations, to write, debug, review and run the experiment and analysis code (including the API calls), to draft the option definitions (\cref{sec:design}) and the pools of out-of-scope example queries (\cref{sec:reject}), to draft the outline and text of this paper, and for internal mock reviews and citation checks; all text, numbers, figures and references were checked by the authors, who take full responsibility for them.

{\small
\IfFileExists{references.bib}{\IfFileExists{tmlr.bst}{\bibliographystyle{tmlr}}{\bibliographystyle{plainnat}}\bibliography{references}}{}}

\onecolumn
\appendix
\makeatletter\@ifpackageloaded{cleveref}{\crefalias{section}{appendix}\crefalias{subsection}{appendix}\crefalias{subsubsection}{appendix}}{}\makeatother
\FloatBarrier
\section{Extended related work}
\label{app:related}
Hubness was characterised for high-dimensional nearest-neighbour search \citep{radovanovic2010hubs}, and reduction methods (mutual proximity and local scaling, \citealp{schnitzer2012local}; NICDM, \citealp{jegou2010accurate}) were compared at scale \citep{feldbauer2019comprehensive}; centring the similarity reduces hubs \citep{suzuki2013centering}; subtracting the mean of a batch of test embeddings, a close relative, improves zero-shot vision--language models without retraining \citep{zhou2023distribution}; and hubness reduction also improves sentence-encoder spaces \citep{nielsen2024hubness}. In cross-lingual mapping, CSLS and inverted softmax correct hub words \citep{conneau2018word,smith2017offline}; QB-Norm uses a bank of past queries for cross-modal retrieval \citep{bogolin2022querybank}, dual inverted softmax extends it \citep{wang2023balance}, dual-bank Sinkhorn normalisation balances both query and target probabilities with a query bank and a target bank \citep{pan2025dbnorm}, and nearest-neighbour normalisation subtracts a per-candidate bias estimated from a bank of reference queries \citep{chowdhury2024nnn}. Hubness in zero-shot learning was addressed by changing the mapping direction or the similarity \citep{dinu2015improving,shigeto2015ridge}. Anisotropy of contextual and sentence embeddings motivates centring and whitening \citep{ethayarajh2019contextual,mu2018allbutthetop,li2020sentence,su2021whitening}.

The balancing corrections impose a uniform prior over options, which places this work next to label shift and prior correction. When the target prior is known, posteriors can be re-weighted by Bayes' rule \citep{saerens2002adjusting}, and logit adjustment applies the same kind of correction as a shift of the logits by a log prior \citep{menon2021longtail}. When it is not known, it can be estimated from unlabelled target data, by EM on the model's posteriors \citep{saerens2002adjusting} or by confusion-matrix methods that also use labelled source data \citep{lipton2018detecting}, which \citet{garg2020unified} analyse in one framework; EM depends on calibrated posteriors and can fail when they are miscalibrated \citep{alexandari2020maximum,garg2020unified,esuli2021critical}. The label-free prior estimate of \cref{sec:prior}, the distribution of centring's picks over the bank, is the classify-and-count estimator of the quantification literature \citep{forman2008quantifying}.

\paragraph{Balanced inference on skewed batches.} The balancing corrections assume that every option is about equally frequent among the scored queries. Balanced transductive inference makes the same assumption: in transductive few-shot learning, PT-MAP runs Sinkhorn with equal class marginals \citep{hu2021leveraging,veilleux2021realistic}. According to \citet{park2023labelshift}, most test-time adaptation methods assume balanced labels too; they add an adapter driven by an estimate of the target label distribution. Transductive few-shot methods lose accuracy when the query classes are imbalanced \citep{veilleux2021realistic}. Test-time adaptation can degrade a model, sometimes badly, on non-i.i.d.\ or class-imbalanced test streams \citep{boudiaf2022lame,niu2023sar}. LAME and SAR attribute this to causes other than a balanced prior, such as over-adapted parameters or batch normalisation. For vision--language models, transductive and test-time methods often end up below the zero-shot model they start from when a batch holds only some classes or arrives non-i.i.d.\ \citep{zanella2025stata}. This paper measures the same failure for text routers across option-set sizes, encoders and controlled skew levels (\cref{sec:skew}). In that study the bank and the scored queries share one skewed prior. So the loss does not come from a shift between bank and traffic. For the balancing corrections, it comes from the even spread they assume. kNN smoothing averages \cis{} posteriors, so it inherits that assumption, and under strong skew centring, which assumes no even spread, loses too (\cref{sec:skew}).

\paragraph{Neighbourhood smoothing and caches.} kNN smoothing (\cref{sec:beyond7}) belongs to a family of methods that smooth predictions over a neighbourhood graph of unlabelled data. Label spreading propagates labels over such a graph \citep{zhou2003consistency}. LAME adjusts a frozen model's output probabilities with a Laplacian term over a kNN graph of the test batch \citep{boudiaf2022lame}. For vision--language models, ZLaP runs label propagation over unlabelled images and class-name text features \citep{stojnic2024zlap}. TDA keeps a cache of test features with pseudo-labels \citep{karmanov2024tda}. TransCLIP adds a Laplacian term over the test batch and a KL term that keeps predictions close to the text encoder's \citep{zanella2024transclip}. kNN-LM mixes a model's prediction with that of its nearest neighbours in a datastore \citep{khandelwal2020knnlm}. We did not compare kNN smoothing with these methods. LAME also behaved differently under skew: it helped most under prior shift and non-i.i.d.\ streams and did not help on i.i.d.\ class-balanced data \citep{boudiaf2022lame}. kNN smoothing here gained on even traffic and lost under strong skew.

\paragraph{Hubs, class imbalance and antihubs.} Hubness and class imbalance interact. In high-dimensional k-nearest-neighbour classification, hubs from minority classes may cause most misclassifications in many datasets \citep{tomasev2013class}. This is related to the open problem of telling hubs from genuinely popular options without labels. At the other end, antihubs are points that rarely appear in other points' neighbour lists, and they are candidate outliers \citep{radovanovic2015reverse}. We did not run an antihub score as an out-of-scope baseline (\cref{app:oos}).

\paragraph{Option bias in LLM decision models.} For decision models, the option-prior correction has a counterpart in LLM debiasing. On multiple-choice questions, LLMs prefer some option IDs whatever the content, mainly because of a prior on the ID tokens \citep{zheng2024pride}. PriDe estimates this prior without labels by permuting the option contents on a few test samples, then removes it from later predictions \citep{zheng2024pride}. Contextual and batch calibration also remove a per-class bias without labels \citep{zhao2021calibrate,zhou2024batch}, in the same spirit as our option-prior correction (\cref{sec:setting}). Our hosted-API calls on CLINC150 and MASSIVE drew fresh random option IDs per query (\cref{app:apis}). We did not run PriDe, whose prior estimate needs extra calls with permuted options.

\FloatBarrier
\section{Pre-registration documents, hashes and operational rules}
\label{app:prereg}

\paragraph{Pre-registration.} The hypotheses, metrics, statistics, configurations and analysis code were frozen at git tag \texttt{prereg-v1} (commit \texttt{97d11dd}) before any test data were scored, apart from the one pair noted in \cref{sec:design}. Later designs were hashed before their runs: the follow-up (\texttt{prereg/EXTENSION.sha256}), the decision models (\texttt{prereg/ARMB.sha256}), the credibility analyses E1--E4 (\texttt{research\_notes/credibility/FROZEN.sha256}) and, in the separate decision-API harness, the replication predictions R1--R5 (commit \texttt{9008422}), the WoS test-split confirmation C1--C2 (\texttt{5249170}) and the four-vendor check G1--G2 (\texttt{1cd4ef1}), each committed before the calls it governs. The SHA-256 digests of the hash lists, the execution log and a glossary of the internal study names are in the supplementary material (Section~S4). All frozen files are in the repository (\repolink); the commits named are those of the working repositories.

\paragraph{Hypotheses.} Operational rules as frozen (``majority'' = at least 3 of the 5 open encoders; all at $K_{\max}$ with name + definition options unless stated).
\begin{itemize}
  \item \textbf{H1.} Per dataset and open encoder, gap$(K)$ = accuracy of the correction that is best at $K_{\max}$ minus raw, mean over the 30 subsets, for $K \in \{8,16,32,64,K_{\max}\}$. Passes if gap is non-decreasing in $K$ within a 0.3-point tolerance between adjacent $K$ and gap$(K_{\max})$ > gap$(8)$, on at least 3 of 4 datasets; supported for a majority.
  \item \textbf{H2.} Per encoder, concentration with definitions is below that with bare names on at least 3 of 4 datasets, and still at least 1.5 on at least 3 of 4; supported for a majority.
  \item \textbf{H3.} The busiest ratio of BGE-large is at least that of BGE-small minus 0.1 on at least 3 of 4 datasets.
  \item \textbf{H4.} In an encoder--dataset cell with at least 20 hub errors (predicted option among the 10 busiest), the median temperature-scaled confidence of hub errors is at least 0.9 of that of correct answers and the AUROC separating the two is at most 0.65; supported if a majority of the 20 cells pass.
  \item \textbf{H5.} CLINC150: the 95\% CI lower bound of the share of OOS queries picked onto the 10 busiest options exceeds 10/150, and at least one correction raises OOS AUROC (Holm-adjusted bootstrap $p<0.05$; \citealp{holm1979simple}); supported for a majority.
  \item \textbf{H6.} CLINC150: no correction is best on accuracy, busiest ratio and OOS AUROC together, and \cis{} is within 0.5 points of the best accuracy and on the Pareto front; supported for a majority.
  \item \textbf{H7a.} The same correction's best gain with at most 1,000 bank queries is at least 0.8 of its gain with the largest bank, on at least 3 of 4 datasets, with a positive largest-bank gain (banks of 100 to 10,000, 5 draws each); \sink{}, which also uses the test batch, is not eligible; supported for a majority.
  \item \textbf{H7b.} On a drifting stream of 8,000 queries (EMA window 1,000, 5 seeds), the same online correction is within 0.5 points of its static-bank accuracy and above raw on at least 3 of 4 datasets; supported for a majority.
  \item \textbf{H8.} The H1 per-encoder rule holds for each of the 3 API encoders.
  \item \textbf{H9.} Per decision model, CLINC150 at $K=150$: the raw busiest ratio is at least 1.5 and at least one score-only correction lowers it (paired bootstrap CI below 0); supported if at least 3 of 4 models pass (this aggregation rule was fixed in \texttt{prereg/ARMB.sha256}, after the main results).
\end{itemize}

\paragraph{Encoders.} Open encoders from Hugging Face at pinned revisions, with the prefixes recommended on each model card (query / option): BGE-small \texttt{BAAI/bge-small-en-v1.5} (\texttt{5c38ec7}) and BGE-large \texttt{BAAI/bge-large-en-v1.5} (\texttt{d4aa690}), both with the query instruction ``Represent this sentence for searching relevant passages: '' and no option prefix; E5-large \texttt{intfloat/e5-large-v2} (\texttt{f169b11}; ``query: '' / ``passage: ''); GTE-large \texttt{thenlper/gte-large} (\texttt{4bef63f}; none); ModernBERT-embed \texttt{nomic-ai/modernbert-embed-base} (\texttt{d556a88}; ``search\_query: '' / ``search\_document: ''). APIs at their default output dimension: OpenAI \texttt{text-embedding-3-large} and \texttt{text-embedding-3-small} (no prefixes) and Google \texttt{gemini-embedding-2} (``task: search result | query: '' / ``title: none | text: ''). All embeddings are L2-normalised.

\paragraph{Datasets.} Hugging Face sources at pinned revisions: \texttt{clinc/clinc\_oos}, configuration \texttt{plus} (\texttt{155b9c7}), \texttt{PolyAI/banking77} (\texttt{1846984}), \texttt{DeepPavlov/hwu64} (\texttt{0dd289c}) and \texttt{SetFit/amazon\_massive\_intent\_en-US} (\texttt{f7672a0}).

\paragraph{Frozen hyperparameters.} Temperatures are scale-free, $\beta = c/\sigma_{\text{bank}}$, with $\sigma_{\text{bank}}$ the standard deviation of the bank $\times$ option score matrix for the current option set. Chosen once on CLINC150 validation and frozen: inverted softmax $c_{\text{IS}}=1.0$; \cis{} $c_{\text{cIS}}=0.75$; \sink{} $c_{\text{OT}}=1.5$ (grid edge), 100 iterations; whitening ridge $\varepsilon = 100\times$ the mean eigenvalue of the bank covariance (grid edge). CSLS uses $k=10$ neighbours. The bank holds 5,000 training utterances (seed 0).

\paragraph{Correction formulas.} Queries $q$, options $o_j$ and bank queries $b \in B$ are L2-normalised embeddings; $s_{qj}=q^\top o_j$; $\mathrm{n}(x)=x/\|x\|$; $\mu_B$ is the bank mean and $\mu_O$ the mean of the current option set; $\beta = c/\sigma_B$ with $\sigma_B$ the standard deviation of the bank $\times$ option scores. The decision is $\arg\max_j$ of the corrected score.
\begin{itemize}
  \item Centring: $\mathrm{n}(q-\mu_B)^\top \mathrm{n}(o_j-\mu_O)$.
  \item Whitening: $\mathrm{n}(W(q-\mu_B))^\top \mathrm{n}(W(o_j-\mu_B))$, with $W = V(\Lambda + \varepsilon\bar\lambda I)^{-1/2}V^\top$ from the bank covariance $V\Lambda V^\top$ ($\bar\lambda$ its mean eigenvalue).
  \item Option prior: $s_{qj} - \frac{1}{|B|}\sum_{b\in B} s_{bj}$.
  \item CSLS: $2s_{qj} - r_q - r_j$, where $r_j$ is the mean of option $j$'s 10 highest bank scores and $r_q$ the mean of $q$'s 10 highest option scores.
  \item Inverted softmax: $\beta s_{qj} - \log\sum_{b\in B}\exp(\beta s_{bj})$.
  \item \cis{}: inverted softmax on the centred scores (queries and bank centred on $\mu_B$, options on $\mu_O$), with $\sigma$ from the centred bank scores.
  \item \sink{}: stack the test queries and the bank into one batch of $n$ rows with logits $\beta s$; 100 Sinkhorn iterations find row and column scalings so that the transport plan has row sums $1/n$ and column sums $1/K$; each test query takes the option with the largest plan entry in its row. The decision for one query therefore depends on all other test queries.
  \item kNN smoothing (exploratory): $p'(\cdot\mid q) = 0.5\,p(\cdot\mid q) + 0.5\,\frac{1}{10}\sum_{b\in N_{10}(q)} p(\cdot\mid b)$, with $p$ the \cis{} posterior and $N_{10}(q)$ the 10 nearest bank queries by cosine. For decision models, which return no vectors, neighbours are found by Hellinger affinity between the returned probability vectors ($\sqrt{p_q}^\top\sqrt{p_b}$), and $p$ is the inverted-softmax posterior of the model's log-probabilities ($\beta=1$; with the label prior added where stated).
\end{itemize}
For decision models every correction acts on the returned log-probabilities in place of $s$.
\paragraph{Decision models.} All were reached through each vendor's decision endpoint, which takes the query, an instruction and the options (bare intent names, as for every later model), and returns one probability per option. The instruction of the near-ceiling runs (Arm B) was ``Which intent does the user's message express? Choose the option whose description best matches the message.''; the harder-dataset harness fixes its instruction in its code. Arm B (\cref{sec:armb}, called on 2026-12-02): \texttt{gemini-decision-1} (Google), \texttt{gpt-6-luna} through the OpenAI Decisions API (the ``OpenAI Decisions'' model in later sections), Jev 1.14 (\texttt{typesafe/jev-1.14-20261014}) and Microsoft-Decision-1 (\texttt{microsoft/microsoft-decision-1-20261009}), the last two through OpenRouter. The harder-dataset harness (\cref{sec:apidev}) used Jev 1.14 directly from its vendor (\texttt{jev-1.14.0}), the same OpenAI and Google models, and on the standard datasets three small open-weight models served the same way (\texttt{kev-0.8b}, \texttt{openjev-1.7b}, \texttt{jaredpalmer/kev-4b-20260924}); the four further WoS models were Microsoft-Decision-1, Liquid D1-Ultra (\texttt{liquid/d1-ultra-20261015}), Nace Drex v2 (\texttt{nace-ai/drex-v2.0-20261009}) and Cloudflare Clef-flash (\texttt{cloudflare/clef-flash}), through OpenRouter.

The corrections are summarised in \cref{tab:corrections}; the 30 frozen option subsets per $K$ are stored with the pre-registration (\texttt{prereg/ksubsets/}).

\paragraph{Scorecard and claims at a glance.} \Cref{tab:scorecardfull} repeats the scorecard of \cref{sec:design} with its sensitivity checks, and \cref{tab:glance} lists every claim of the paper with its evidence tier, one key number and the ledger rows behind it.
\begin{table*}[t]
  \centering\small
  \caption{\textbf{Pre-registered scorecard with sensitivity checks: the scaling (H1, H8), out-of-scope (H5), bank-size (H7a) and drift (H7b) hypotheses are supported; the hub-specific H2, H3, H4, H6 and H9 are not.} $^{c}$H5 passed on a bar we later found circular; out-of-scope queries land on the busiest options about as often as in-scope queries (\cref{sec:concentration}). Verdicts as computed by the frozen analysis scripts. ``Open'' = 5 open encoders; the API encoders are counted separately. Sensitivity: \textsc{p0} = without the encoder--dataset pair scored before the freeze; \textsc{tol} = H1/H8 rule with a 0.1-point tolerance instead of 0.3 (post hoc). Gate: the pre-registered go/no-go (positive-control) check. The confirmatory tests of the separate WoS and LEDGAR pre-registrations are in \cref{sec:apidev}.}
  \label{tab:scorecardfull}
  \begin{tabularx}{\textwidth}{@{}l >{\raggedright\arraybackslash}X l l >{\raggedright\arraybackslash}p{0.2\textwidth}@{}}
    \toprule
    ID & Hypothesis (tested part) & Verdict & Count & Sensitivity \\
    \midrule
    Gate & The best correction gains $\ge$1.5 pt at the full set on $\ge$3/4 datasets & GO & \nv{gate_open_pass_open5}/5 open & \textsc{p0} \checkmark \\
    H1 & The best correction's gain grows with $K$ & supported & \nv{h1_open_pass_open5}/5 open & \textsc{p0} \checkmark; \textsc{tol} \nv{h1_open_pass_tol0p1_open5}/5 \\
    H2 & Definitions lower concentration but do not remove it & not supported & \nv{h2_pass_open5}/5 open & \textsc{p0} \checkmark \\
    H3 & The larger encoder of a pair is not less concentrated & not supported & \nv{h3_datasets_data}/4 datasets & one size pair \\
    H4 & Hub errors are as confident as correct answers & not supported & \nv{h4_pass_open5}/\nv{h4_cells_open5} pairs & \textsc{p0} \checkmark \\
    H5 & The busiest options take more than their share of OOS queries; a correction raises OOS AUROC & supported$^{c}$ & \nv{h5_pass_open5}/5 open & \textsc{p0} \checkmark \\
    H6 & No single winner; \cis{} near-best and on the Pareto front & not supported & \nv{h6_pass_open5}/5 open & \textsc{p0} \checkmark \\
    H7a & $\le$1,000 past queries recover $\ge$80\% of the largest-bank gain & supported & \nv{h7a_pass_open5}/5 open & \textsc{p0} \checkmark \\
    H7b & An EMA version tracks drift & supported & \nv{h7b_pass_open5}/5 open & \textsc{p0} \nv{h7b_pass_sens_open5}/5 \\
    H8 & H1's rule for the closed embedding APIs & supported & 3/3 API & \textsc{tol} \nv{h8_api_pass_tol0p1_api3}/3 (fails) \\
    H9 & Closed decision models show output-level concentration, and a score-only correction reduces it & not supported & \nv{armb_h9_pass_count_data}/4 models & concentration clause met; no correction lowers it \\
    \bottomrule
  \end{tabularx}
\end{table*}
\IfFileExists{tables/tab_glance.tex}{\begin{table*}[tbp]
  \centering\footnotesize\setlength{\tabcolsep}{3pt}
  \caption[Evidence at a glance]{\textbf{Evidence at a glance.} Each claim with its evidence tier, one key number and where it is reported. \tierC{} confirmatory, pre-registered (including the separate Web of Science and LEDGAR pre-registrations); \tierF{} pre-specified follow-up or descriptive analysis; \tierX{} exploratory, prediction hashed before the run; \tierP{} post hoc or unplanned, including dev-split results without a hashed prediction (post hoc (dev)); \tierD{} deviated from the plan (\cref{tab:deviations}). Of the \nv{ledger_n_C_data} confirmatory predictions, \nv{ledger_n_supported_C_data} are supported (\nv{ledger_n_supported_C_main_data} of \nv{ledger_n_C_main_data} in the main pre-registration, including the gate and H5, whose bar is circular; \nv{ledger_n_supported_C_later_data} of \nv{ledger_n_C_later_data} in the later WoS and LEDGAR ones). Of the \nv{ledger_n_tested_X_data} exploratory predictions that received a verdict, \nv{ledger_n_supported_X_data} are supported. Ledger: rows of the prediction ledger (\cref{app:ledger}; full table in the supplementary material).}
  \label{tab:glance}
  \begin{tabularx}{\textwidth}{@{}l >{\raggedright\arraybackslash}X l >{\raggedright\arraybackslash}p{0.21\textwidth} >{\raggedright\arraybackslash}p{0.095\textwidth} l@{}}
    \toprule
    \# & Claim & Evidence & Key number & Where & Ledger \\
    \midrule
    1 & Open embedders' busiest option draws more picks than a same-accuracy chance model with uniform errors, more so at larger $K$; the null is weak \tierP{}. By the classical $N_5$ skewness, BANKING77 is not clearly hubbed \tierX{}. & \tierP{}\,\tierX{} & \nv{excess_clinc150_full_open5}$\times$ chance on CLINC150 at the full set & \cref{sec:concentration} & 1.1--1.4 \\
    2 & As pre-registered, the best correction's gain grows with $K$ for every open encoder \tierC{}\tierD{}; the API encoders pass only at the 0.3-point tolerance. The growth did not carry over to two skewed follow-up datasets \tierF{}. & \tierC{}\tierD{}\,\tierF{} & +\nv{h1_best_k8_mean_open5} $\to$ +\nv{h1_best_full_mean_open5} pts from $K=8$ to the full set & \cref{sec:scaling,sec:followup} & 2.1--2.13 \\
    3 & Within a dataset the growth tracks headroom: at matched raw error the gain grows little with $K$ \tierP{}\,\tierX{}\tierD{}, and definitions, which correct no hubs, pass the same rule \tierP{}. & \tierP{}\,\tierX{}\tierD{} & split-half $\log K$ slope $\le0$ in \nv{rv8_d9_split_logk_le0_open5}/\nv{rv8_d9_cells_data} cells & \cref{sec:scaling} & 3.1--3.13 \\
    4 & Balancing corrections lose on skewed traffic: seen on MASSIVE \tierP{}, replicated on two follow-up datasets \tierF{} and reproduced by skewing only the traffic \tierX{}. Under strong skew centring, kNN smoothing and template adjustment (T3A) lose too. & \tierP{}\,$\to$\,\tierF{}\,$\to$\,\tierX{} & \sink{} +\nv{crv_e3_clinc150_sink_s0_open5} $\to$ \nv{crv_e3_clinc150_sink_s15_open5} pts, even to strongest skew (CLINC150) & \cref{sec:choice,sec:followup,sec:skew} & 4.1--4.16 \\
    5 & Given the traffic prior as its target marginal, \sink{} keeps gaining; under strong skew a calibrated log prior matches it. An estimated prior keeps only part of the gain \tierX{}\,\tierP{}. & \tierX{}\,\tierP{} & \sink{}\,+\,prior +\nv{crv_e3_clinc150_sinkor_min_open5} to +\nv{crv_e3_clinc150_sinkor_max_open5} pts (CLINC150) & \cref{sec:prior} & 5.1--5.19 \\
    6 & Centring is never significantly worse than raw for an open encoder on the four main datasets, though not safe everywhere \tierF{}. Template adjustment (T3A), added after review, is the most accurate label-free correction for embedders, not for decision models \tierX{}. A few labelled utterances per intent match a correction, likely an overstatement \tierX{}. At most 1,000 unlabelled queries suffice, and an online update tracks drift \tierC{}. & \tierF{}\,\tierX{}\,\tierC{} & median \nv{rv2_mstar_kmax_cis_open5} labelled utterances per intent & \cref{sec:massive,sec:labels,sec:pool,sec:drift} & 6.1--6.41 \\
    7 & Hosted decision APIs: a bank with the training label prior helped on the Web of Science test split and, as predicted, not on LEDGAR \tierC{}\tierD{}. Near the ceiling no correction lowers their concentration (H9) \tierC{}. & \tierC{}\tierD{}\,\tierX{} & WoS +\nv{dapi_wos_C1_diff_data} [\nv{dapi_wos_C1_lo_data}, \nv{dapi_wos_C1_hi_data}] pts & \cref{sec:armb,sec:apidev} & 7.1--7.19 \\
    8 & Not supported: definitions lower concentration (H2); the larger encoder is not less concentrated (H3); hub errors are as confident as correct answers (H4); \cis{} is near-best and on the Pareto front (H6). & \tierC{}\tierD{} & H4 holds in \nv{h4_pass_open5} of \nv{h4_cells_open5} pairs & \cref{sec:concentration,app:encoders} & 8.1--8.4 \\
    9 & Later models, dev splits only: with a known traffic prior, prior-aware corrections are best for 2026 open encoders and small open decision models; hosted decision models gain under 1 point. & \tierP{} (dev) & 2026 encoders: \sink{}\,+\,prior +\nv{mf1_open26_sinkprior_data} [\nv{mf1_open26_sinkprior_lo_data}, \nv{mf1_open26_sinkprior_hi_data}] pts & \cref{sec:prior,sec:opendecision,sec:apidev} & 9.1--9.7 \\
    \bottomrule
  \end{tabularx}
\end{table*}
}{}

\FloatBarrier
\section{Deviations from the pre-registration}
\label{app:deviations}
\Cref{tab:deviations} lists the amendments and deviations as they were logged, one row each.
\IfFileExists{tables/app_deviations_compact.tex}{{\scriptsize\setlength{\tabcolsep}{3pt}
\begin{longtable}{@{}r >{\raggedright\arraybackslash}p{0.11\textwidth} >{\raggedright\arraybackslash}p{0.16\textwidth} >{\raggedright\arraybackslash}p{0.32\textwidth} >{\raggedright\arraybackslash}p{0.33\textwidth}@{}}
\caption[Deviations and amendments]{\textbf{Deviations and amendments}: every change to the main pre-registration made after results of any kind had been seen or after the freeze, every analysis choice made after results were seen, and every deviation from a later pre-registration, one row each. The reason for each change and the original plan are in the full table of the supplementary material (Table~S3); ``ledger'' points to the affected rows of the prediction ledger (\cref{app:ledger}).}
\label{tab:deviations}\\
\toprule
No. & Type & Timing & What changed & Reader impact \\
\midrule
\endfirsthead
\multicolumn{5}{@{}l}{\textit{\tablename~\thetable{} (continued)}} \\
\toprule
No. & Type & Timing & What changed & Reader impact \\
\midrule
\endhead
\bottomrule
\endlastfoot
1 & Method setting & After reproducing the pilot, before the freeze and any test run & Scale-free temperatures, $\beta = c/\sigma_{\text{bank}}$, with $c$ chosen once on CLINC150 validation. & Applies to every temperature-based correction; set before any test data were scored. \\
2 & Bug fix & Code review before the freeze & \sink{} returns $\log p(j\mid q)$; in-scope and out-of-scope queries are decided in one batch. & Argmax and accuracy on in-scope batches unchanged, so the temperature choice stands; \sink{}'s out-of-scope scores change. \\
3 & Hypothesis rule (H4) & Before the freeze, after the validation rehearsal had been seen & AUROC point estimate, with at least 20 hub errors per cell. & Makes H4 harder to support (the rehearsal had shown it failing); H4 fails under both rules (ledger 8.3). \\
4 & Procedure & At the freeze & Check waived; definitions used as drafted. & Definitions may echo training phrasing; reported as a limitation. \\
5 & Execution & During the main test run & Run restarted per encoder. & None: the code is deterministic and the outputs were verified bit for bit. \\
6 & Analysis (H3) & Analysis & Dataset-specific concentration statistic. & The count of datasets differs, the verdict (not supported) does not (ledger 8.2). \\
7 & Hypothesis rule (H9) & After the main results, before any decision-model call & Rule across models (at least 3 of 4), random per-call option IDs, an EM baseline and a MASSIVE arm, fixed in a hashed design. & H9 not supported (\nv{armb_h9_pass_count_data} models pass); the rule was fixed before any call (ledger 7.1). \\
8 & Scope & After results & Open encoders as the primary scope for descriptive aggregates. & Aggregates over all encoders are reported alongside. \\
9 & Analysis & After results & Corrections grouped into balancing corrections, which even out picks, and shift corrections. & Descriptive grouping, read as post hoc. \\
10 & Analysis & After the MASSIVE result, before computing & Largest intent's share of the training labels divided by the mean share, with word thresholds. & By share only MASSIVE is skewed (\nv{imb_massive_en_data}$\times$ the mean share). \\
11 & Analysis & After the freeze, before computing & A uniform-error chance model and a ``rises beyond chance'' criterion. & Concentration beyond chance is post hoc (ledger 1.1); a stricter null was then tested with hashed predictions (ledger 1.2--1.4), two of which were later withdrawn (last rows). \\
12 & Added study (follow-up) & After the main results, before any run on the new data & Two more datasets with skewed traffic; predictions and scoring rules hashed before any run on them. & Reported as a pre-specified follow-up, not confirmatory (ledger 2.12, 2.13, 4.5--4.7). \\
13 & Data handling & During the decision-model run & Refusals treated as missing, as the frozen rule says, and reported as abstentions. & Refusals: \nv{armb_openai_refuse_oos_k150_data}\% of out-of-scope and \nv{armb_openai_refuse_in_k150_data}\% of in-scope queries at the full set; small-$K$ results for this model carry a caveat. \\
14 & Analysis & Analysis & Exact ties resolved alphabetically by correction name. & One open pair (GTE-large, HWU64) is affected (ledger 2.1). \\
15 & Added study (exploratory) & After a draft review, before any run & Credibility analyses: design, predictions and scripts hashed before any run; each run once. & Reported as exploratory (ledger 2.7, 2.8, 3.5, 3.6, 4.8--4.13, 5.1--5.3). \\
16 & Bug fix & During two of the credibility analyses & Both bugs fixed; design unchanged. & Model and data unchanged; their hashes now differ from the hash list (ledger 2.7, 2.8, 3.5, 3.6). \\
17 & Added control & After those results were seen & Raw cosine plus the log prior, untempered. & Read as post hoc (ledger 5.4); later replaced by hashed tempered and calibrated controls (ledger 5.5--5.11). \\
18 & Added study (exploratory) & After a draft review, before any run & Held-out choice, batch size, stricter null, classical hub reductions, held-out hubs, tempered prior and hub-error confidence: design, predictions and script hashed before any run; each run once. & Reported as exploratory, without multiplicity correction. \\
19 & Added study (exploratory) & After a second draft review, before any run & Labelled baseline, placebo and planted hubs, other banks, calibrated prior control: hashed before any run; each run once. & Exploratory. A scoring bug in one descriptive table (label stacking at the full set) was fixed by recomputing it from per-cell outputs; no prediction uses it. \\
20 & Execution (LEDGAR) & During the LEDGAR test run & The same command rerun with a new cap; it reused the cached responses and scored the remaining queries. & Queries, sample, model and analysis unchanged; verdicts unaffected (ledger 7.15--7.17). \\
21 & Withdrawn analysis (E-null) & After the run, found in a figure review & Both predictions withdrawn; their frozen verdict (supported) is not counted. The accuracy-matched uniform-error null (weak) and the $N_5$ skewness (E-null-3) are reported instead. & No claim rests on them (ledger 1.2, 1.3). \\
22 & Reporting (E-H5) & After the run, in a figure review & The in-scope share on the same options is reported beside it (post hoc reference). & E-H5-1 stays supported, but OOS queries land on these options about as often as in-scope queries (ledger 10.4, 10.8). \\
23 & Added study (exploratory) & After the main results, before any run & Split-half headroom regression (D9) and BBSE and EM with bias-corrected calibration under controlled skew (S6): design, predictions and script hashed before any run in a hash list, not a commit; each run once. & Exploratory. An over-strict reproduction assert on a fitted temperature stopped the first scoring before any verdict; it was fixed in a dated note and nothing was re-run (ledger 3.11--3.13, 5.16--5.19). \\
24 & Analysis (D9 estimator) & Before the run, in the hashed design (from algebra only) & Mean of the two direction-specific coefficients (cross-fitting); the averaged version reported beside it. & D9-1 not supported under cross-fitting (\nv{rv8_d9_split_logk_le0_open5} of \nv{rv8_d9_cells_data} cells); under the averaged version all three D9 predictions are supported (ledger 3.11--3.13). \\
\end{longtable}}
}{}

\paragraph{Further limitations.} These complete \cref{sec:limitations}.
\begin{itemize}
  \item \textbf{Definitions} were drafted by an LLM that saw three training utterances per intent, so they may echo training phrasing. The planned 10\% manual check was waived.
  \item \textbf{Encoders.} Encoder size was compared for one pair only (H3). GTE-large ran in half precision. The API models can change behind a fixed model id, so the embeddings are dated. Gemini's raw accuracy is far above the others', and contamination with these public datasets cannot be ruled out.
  \item \textbf{Corrections.} \sink{} is transductive. On CLINC150 and BANKING77, whose test sets have equal counts per intent, its uniform column marginal equals the true test prior, an advantage a live router's batch would not give it. Hyperparameters were chosen on CLINC150 validation with two of the test encoders. Two sit at a grid edge (whitening's ridge and \sink{}'s temperature), so whitening in particular may be under-tuned; CSLS's neighbourhood size was not tuned. Memory and per-query serving latency were not measured. kNN smoothing and prototype refinement were chosen on validation among further candidates and tested once.
  \item \textbf{Analysis.} The scaling test selects the best correction on the test queries (robustness checks in \cref{app:robustness}). Every $K$ subset shares the full-option bank; with a bank matched to each subset, H1 still passes for \nv{crv_e2_h1_matched_open5}/5 open encoders. The open-encoder scope for descriptive aggregates, the grouping of corrections and the imbalance index were chosen after results were seen. Online streams were sampled with replacement.
  \item \textbf{Decision APIs.} H9 was tested on CLINC150 near the ceiling with \nv{armb_n_models_data} models, one run per model; a 200-query re-score at the end of each run agreed fully. The WoS and LEDGAR tests used the same three APIs, and the LEDGAR equivalence margin of $\pm2$ points is about the size of the WoS effect. Both datasets were selected from development screens with these APIs, so their tests confirm the screens on held-out queries, not a general rule for decision models.
  \item \textbf{Follow-up.} Its predictions post-date the main results. Capping traffic changes both the bank prior and the scored test queries, and for \sink{} the scored queries carry the contrast. The MTOP-en definitions saw training utterances; the JobBERT$\to$ESCO options use the official ESCO descriptions.
  \item \textbf{Additional exploratory analyses.} Each was run once, without multiplicity correction. Two code bugs in E1 and E2 were fixed after hashing without changing the design, and the raw-plus-prior control is post hoc. The controlled skew covers two balanced datasets, one Zipf family over a random intent ranking and 3 seeds, and resamples with replacement, so strong skew repeats bank utterances and test queries. Two E-null predictions were withdrawn after the run, and the in-scope reference beside E-H5 was added post hoc. The classical hub reductions were not re-tuned. The calibrated temperature is fitted on validation labels. The planted hub lies along the bank mean, the direction centring removes, so it shows that the corrections undo such a hub, not that real hubs form this way. Limitations of the rejection study and the decision-API programme are in \cref{app:oos,app:apis}.
\end{itemize}

\FloatBarrier
\section{Robustness of the scaling test}
\label{app:robustness}
\paragraph{What the scaling test measures.}
For each encoder and dataset, the pre-registered scaling test (H1) tracks the gain of \emph{the best of the 7 corrections, chosen at the full set on the test queries}, across $K$. The gain must not fall by more than 0.3 points between adjacent $K$, and must end above its value at $K=8$, on at least 3 of 4 datasets. Because the correction is chosen on the queries that are scored, the rule favours the hypothesis. \Cref{tab:robustness} summarises eleven robustness checks; this appendix adds the detail the table leaves out. \Cref{fig:headroom}a plots a different summary, the best correction re-chosen at each $K$. H1's text also names concentration, which the rule does not test; \cref{app:hubs} reports it against a chance level.
\IfFileExists{tables/app_robustness.tex}{\begin{table*}[t]
  \centering\scriptsize\setlength{\tabcolsep}{3pt}
  \caption[Robustness of the pre-registered scaling test]{\textbf{Robustness of the pre-registered scaling test.} Checks (i)--(v) are post hoc (\tierP{}); checks (vi)--(xi) are exploratory, with design, predictions and scripts hashed before the run and each run once (\tierX{}; \tierD{}: code bug fixed after hashing, design unchanged). Counts of open encoders are out of five, of pairs out of twenty. Bracketed: rows of the prediction ledger (\cref{app:ledger}; full table in the supplementary material).}
  \label{tab:robustness}
  \begin{tabularx}{\textwidth}{@{}>{\raggedright\arraybackslash}p{0.15\textwidth} c >{\raggedright\arraybackslash}p{0.2\textwidth} >{\raggedright\arraybackslash}X >{\raggedright\arraybackslash}p{0.12\textwidth}@{}}
    \toprule
    Check & Tier & What was varied & Result & Verdict \\
    \midrule
    (i) Fixed corrections {\tiny[2.3]} & \tierP{} & The H1 rule applied to each correction on its own. & Open encoders passing: centring \nv{fixed_rule_centring_open5}, \cis{} \nv{fixed_rule_centring_inverted_softmax_open5}, \sink{} \nv{fixed_rule_sinkhorn_open5}, inverted softmax \nv{fixed_rule_inverted_softmax_open5}, whitening \nv{fixed_rule_whitening_open5}, CSLS \nv{fixed_rule_csls_open5}, option prior \nv{fixed_rule_option_prior_open5} & descriptive \\
    (ii) Without the transductive correction {\tiny[2.4]} & \tierP{} & \sink{} left out of the candidates. & Best of the other six gains +\nv{best6_full_min_open5} to +\nv{best6_full_max_open5} pts at the full set & descriptive \\
    (iii) Selection on held-out queries {\tiny[2.5]} & \tierP{} & Correction chosen on a random half of the test queries, scored on the other half. & Halves agree in \nv{splithalf_agree_open5} open pairs; held-out shortfall \nv{splithalf_heldout_loss_open5} pts & descriptive \\
    (iv) Tolerance {\tiny[2.6]} & \tierP{} & Tolerance of the growth rule tightened to 0.1 points and to zero. & H1: \nv{h1_open_pass_tol0p1_open5} and \nv{h1_open_pass_tol0p0_open5} open encoders; H8 at 0.1: \nv{h8_api_pass_tol0p1_api3} API encoders & H1 holds at 0.1; H8 fails \\
    (v) Specificity {\tiny[3.4]} & \tierP{} & The rule applied to writing definitions into the option text, which corrects nothing. & Passes in \nv{crv_def_rule_pass_open5} open pairs; CLINC150 +\nv{crv_def_clinc_k8_open5} $\to$ +\nv{crv_def_clinc_full_open5} pts & descriptive (not hub-specific) \\
    (vi) Bank {\tiny[2.7, 2.8, 3.6]} & \tierX{}\tierD{} & A bank drawn only from the subset's intents against a same-size bank from all intents. & Small-$K$ gain higher with the matched bank on \nv{crv_e2_k8_up_data} datasets; H1 passes for \nv{crv_e2_h1_matched_open5} (matched) and \nv{crv_e2_h1_unmatched_open5} (unmatched) open encoders & E2.1, E2.3 supported; E2.2 not supported \\
    (vii) Over-picking beyond chance {\tiny[3.5]} & \tierX{}\tierD{} & Excess over chance added to the headroom regression (balanced datasets). & Positive on BANKING77 (+\nv{crv_e1_bank_b_min_data} to +\nv{crv_e1_bank_b_max_data} pts per unit), not on CLINC150 ($p\ge\nv{crv_e1_clinc_pmin_data}$); \nv{crv_e1_pass_data} of \nv{crv_e1_cells_data} cells & not supported \\
    (viii) Held-out choice, without \sink{} {\tiny[2.9]} & \tierX{} & Correction chosen on validation, without \sink{}, or both. & H1 passes for \nv{rv1_held_v1_pass_open5}, \nv{rv1_held_v2_pass_open5} and \nv{rv1_held_v3_pass_open5} open encoders; H8 for \nv{rv1_held_v1_h8_api3} API encoders & \nv{rv1_held_verdict_data} \\
    (ix) Batch size {\tiny[2.10, 2.11]} & \tierX{} & \sink{} scored on random batches of in-scope test queries. & Edge over \cis{} on CLINC150 +\nv{rv1_batch_clinc_b16_open5} (smallest batch) against +\nv{rv1_batch_clinc_bfull_open5} (one batch) & both predictions not supported \\
    (x) Placebo centring {\tiny[3.7, 3.8]} & \tierX{} & A random direction of the bank mean's length subtracted instead of the mean. & H1 passes for \nv{rv2_placebo_pass_open5} open encoders (real centring \nv{rv2_placebo_real_pass_open5}); full-set change \nv{rv2_placebo_kmax_gain_open5} pts (\nv{rv2_placebo_cell_min_open5} to \nv{rv2_placebo_cell_max_open5}) & \nv{rv2_pa1_verdict_data} \\
    (xi) Planted hub {\tiny[3.9]} & \tierX{} & One or five options pushed toward the bank mean. & Raw loses \nv{rv2_plant_m1_loss_open5} and \nv{rv2_plant_m5_loss_open5} pts; centring, \cis{} and \sink{} recover \nv{rv2_plant_rec3_min_open5}--\nv{rv2_plant_rec3_max_open5}, CSLS \nv{rv2_plant_csls_min_open5} & \nv{rv2_pb1_verdict_data} \\
    \bottomrule
  \end{tabularx}
\end{table*}
}{}

\paragraph{Post hoc checks (i)--(v).} (ii) \sink{} is the selected correction for every open encoder on CLINC150 and BANKING77, where its uniform column marginal matches the balanced in-scope test labels; the table gives what the best of the other six still gains at the full set (dataset means). (iii) Choosing the correction on one random half of the test queries and scoring it on the other, the two halves agree in \nv{splithalf_agree_open5} of 20 open pairs. (iv) The scaling result is robust for open encoders and fragile for the API encoders. (v) The rule is not specific to hub corrections: definitions minus bare names in raw accuracy passes it, and any fix that recovers a fixed fraction of the errors passes a growth rule in points.

\paragraph{Bank (vi; E2).} A re-run with a 500-row bank drawn only from the subset's own intents, out-of-scope queries left out of the batch, is compared with a 500-row bank drawn from all intents. At $K=8$ the matched bank gives CLINC150 +\nv{crv_e2_k8_m_clinc150_open5} against +\nv{crv_e2_k8_u_clinc150_open5} points, BANKING77 +\nv{crv_e2_k8_m_banking77_open5} against +\nv{crv_e2_k8_u_banking77_open5} and HWU64 +\nv{crv_e2_k8_m_hwu64_open5} against +\nv{crv_e2_k8_u_hwu64_open5}; on MASSIVE it falls (\nv{crv_e2_k8_m_massive_en_open5} against +\nv{crv_e2_k8_u_massive_en_open5}). The frozen 5,000-row bank passes H1 for \nv{h1_open_pass_open5}/5. The full-option bank understated small-$K$ gains, but it did not create the H1 pass. Net of raw error, the gain falls with $K$ under both banks on three datasets, more steeply with the matched one (CLINC150: \nv{crv_e2_logk_m_clinc150_data} against \nv{crv_e2_logk_u_clinc150_data} points per doubling of $K$); on MASSIVE the matched coefficient is +\nv{crv_e2_logk_m_massive_en_data}.

\paragraph{Over-picking beyond chance (vii; E1).} Adding raw over-picking beyond chance to the headroom regression of \cref{sec:matched}, on the two balanced datasets, its coefficient is positive on BANKING77 for all three corrections ($p<10^{\nv{crv_e1_bank_pexp_data}}$) and not significant on CLINC150, where it correlates with raw error at $r=\nv{crv_e1_clinc_r_data}$. The $\log_2 K$ coefficient stays negative in all \nv{crv_e1_logk_neg_data} cells. Over-picking explains part of the gain beyond raw error on one of the two balanced datasets.

\paragraph{Held-out choice and batch size (viii, ix; hashed in commit 86380a9).} Choosing on validation, leaving \sink{} out, or both, ModernBERT-embed is the encoder that fails each time. The validation choice differs from the test choice in \nv{rv1_held_v1_differs_open5} of 20 open pairs (\nv{rv1_held_v3_differs_open5} without \sink{}); without \sink{} and choosing on validation, H8 passes for \nv{rv1_held_v3_h8_api3}/3. The pass does not rest on choosing on the test queries or on the transductive correction. For batch size, the in-scope test queries were scored in random batches drawn with replacement, so their label counts are uneven. \sink{}'s edge over \cis{} on CLINC150 is +\nv{rv1_batch_clinc_b16_open5}, +\nv{rv1_batch_clinc_b64_open5}, +\nv{rv1_batch_clinc_b256_open5} and +\nv{rv1_batch_clinc_b1024_open5} points at 16, 64, 256 and 1,024 queries per batch, against +\nv{rv1_batch_clinc_bfull_open5} in one batch (BANKING77: +\nv{rv1_batch_banking_b16_open5}, \nv{rv1_batch_banking_b64_open5}, +\nv{rv1_batch_banking_b256_open5}, +\nv{rv1_batch_banking_b1024_open5} against +\nv{rv1_batch_banking_bfull_open5}). With the bank in the transport the edge stays positive except at 64 queries on BANKING77. Neither prediction holds: the edge at 16 queries is not below 0.5 points on both datasets, and it is not monotone in batch size. With the out-of-scope queries in the batch, as in the frozen runs, the full-batch edge on CLINC150 is +\nv{rv1_batch_clinc_full_oos_open5}.

\paragraph{Placebo and planted hub (x, xi; hashed in commit 4d26c9f).} The placebo subtracts a random direction of the bank mean's length (20 directions per encoder, full grid). Centring's gain therefore comes from removing the shared direction, not from any shift of that size. The planted hub pushes 1 or 5 random options toward the bank mean by the smallest step that raises raw's busiest ratio on validation by at least 1. The plant moves options along the direction centring removes, so it shows that the corrections undo such a hub, not that real hubs form this way.

\FloatBarrier
\section{Headroom details}
\label{app:headroom}

\begin{figure*}[t]
  \centering
  \paperfigure[width=\textwidth,alt={A grid of dumbbells: rows are eight encoders, five open above three API; columns are four datasets. Each dumbbell joins the best correction's gain at 8 options (grey dot) to its gain at the full option set (black dot). Filled black dots mark pairs that pass the pre-registered growth rule. Almost every dumbbell moves right.}]{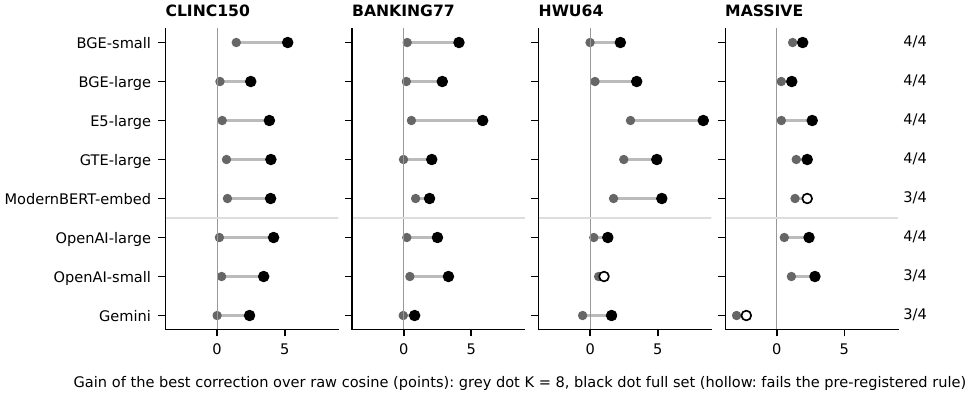}
  \caption{\textbf{The pre-registered scaling test passes for every open encoder, and for the API encoders only at the 0.3-point tolerance} (they fail at 0.1; \cref{sec:scaling}, robustness (iv)). Gain over raw cosine of the best of 7 corrections (chosen per pair at the full set) at $K=8$ (grey) and at the full set (black). Filled: the pair passes the H1/H8 rule; hollow: it does not. Right: datasets passed per encoder (the rule needs $\ge$3/4).}
  \label{fig:h1}
\end{figure*}

\paragraph{The tested quantity.}
\Cref{fig:headroom}a in the main text plots encoder means of the best correction re-chosen at each $K$. The pre-registered scaling test tracks the correction chosen at the full set instead. For the open encoders it averages +\nv{h1_best_k8_mean_open5} points at $K=8$ and +\nv{h1_best_full_mean_open5} at the full set; \cref{fig:h1} shows it per encoder and dataset. The share of raw errors removed mostly does not grow with $K$ (\cref{app:relative}).

\subsection{Matched raw error: regression and split-half check}
\label{sec:matched}
A post hoc regression (\tierP{}) regresses per-subset gain on raw error and $\log_2 K$, with encoder fixed effects, for centring, \cis{} and \sink{}, using every $K$ below the full set. Each point of raw error yields \nv{crv_hk_perpt_min_data}--\nv{crv_hk_perpt_max_data} points of gain, and the coefficient on $\log_2 K$ is negative in \nv{crv_hk_neg_cells_data}/\nv{crv_hk_cells_data} correction $\times$ dataset cells (CLINC150: \nv{crv_hk_clinc_slope_min_data} to \nv{crv_hk_clinc_slope_max_data} points per doubling of $K$). Raw accuracy enters both the outcome and the regressor, however, so their shared noise can push the $\log_2 K$ coefficient down.

A split-half check removes the shared noise (\cref{tab:headroomsplit}; \tierX{}\tierD{}, predictions hashed before the run). Each subset's test queries are split into two halves by a fixed hash of the query id; raw error comes from one half and the gain from the other, and the two directions are averaged (cross-fitting). \sink{}, which decides a batch jointly, was run once on the full batch and only scored on the halves. The $\log_2 K$ coefficient is at most zero in \nv{rv8_d9_split_logk_le0_open5} of \nv{rv8_d9_cells_data} cells, where we had predicted at least 9 (\nv{rv8_d9_1_verdict_data}), and its 95\% upper bound is below +0.25 points per doubling in \nv{rv8_d9_split_logk_hi_below_open5} cells (\nv{rv8_d9_2_verdict_data}). The \nv{rv8_d9_npos_open5} positive cells all have intervals that contain zero. Raw error stays a positive predictor, at \nv{rv8_d9_split_rawerr_min_open5}--\nv{rv8_d9_split_rawerr_max_open5} points of gain per point (\nv{rv8_d9_3_verdict_data}). The split-half coefficient is biased the other way: raw error measured on half the queries is noisier, which shrinks its coefficient to \nv{rv8_d9_atten_min_open5}--\nv{rv8_d9_atten_max_open5} times the same-half value and lets $\log_2 K$ absorb part of the headroom effect. The truth probably lies between the two estimates. The estimator was fixed before the run (\cref{tab:deviations}).
\begin{table*}[t]
  \centering\small\setlength{\tabcolsep}{4pt}
  \caption[Split-half headroom regression]{\textbf{At matched raw error the gain grows little with $K$ once the shared noise is removed.} Coefficients of per-subset gain (points) on raw error (points) and $\log_2 K$, with encoder fixed effects, for each correction and dataset; 5 open encoders, every $K$ below the full set, test split. Same-half: raw error and gain on the same queries, as in the post hoc regression (\tierP{}). Split-half: raw error on one hash half of the queries and gain on the other, averaged over the two directions (cross-fitting; exploratory, prediction hashed before the run, \tierX{}\tierD{}). Half-sample raw error is noisier, so the two estimates bracket the truth (\cref{sec:scaling}). Brackets: 95\% cluster-bootstrap intervals (2,000 resamples of subsets within encoder).}
  \label{tab:headroomsplit}
  \begin{tabular}{@{}ll cc cc@{}}
    \toprule
    & & \multicolumn{2}{c}{$\log_2 K$ (points per doubling)} & \multicolumn{2}{c}{Raw error (points per point)} \\
    \cmidrule(lr){3-4}\cmidrule(lr){5-6}
    Correction & Dataset & Same-half & Split-half & Same-half & Split-half \\
    \midrule
    Centring & CLINC150 & \nv{rv8_d9_cent_clinc150_same_logk_est_open5} {\scriptsize[\nv{rv8_d9_cent_clinc150_same_logk_lo_open5}, \nv{rv8_d9_cent_clinc150_same_logk_hi_open5}]} & \nv{rv8_d9_cent_clinc150_split_logk_est_open5} {\scriptsize[\nv{rv8_d9_cent_clinc150_split_logk_lo_open5}, \nv{rv8_d9_cent_clinc150_split_logk_hi_open5}]} & \nv{rv8_d9_cent_clinc150_same_rawerr_est_open5} {\scriptsize[\nv{rv8_d9_cent_clinc150_same_rawerr_lo_open5}, \nv{rv8_d9_cent_clinc150_same_rawerr_hi_open5}]} & \nv{rv8_d9_cent_clinc150_split_rawerr_est_open5} {\scriptsize[\nv{rv8_d9_cent_clinc150_split_rawerr_lo_open5}, \nv{rv8_d9_cent_clinc150_split_rawerr_hi_open5}]} \\
     & BANKING77 & \nv{rv8_d9_cent_banking77_same_logk_est_open5} {\scriptsize[\nv{rv8_d9_cent_banking77_same_logk_lo_open5}, \nv{rv8_d9_cent_banking77_same_logk_hi_open5}]} & \nv{rv8_d9_cent_banking77_split_logk_est_open5} {\scriptsize[\nv{rv8_d9_cent_banking77_split_logk_lo_open5}, \nv{rv8_d9_cent_banking77_split_logk_hi_open5}]} & \nv{rv8_d9_cent_banking77_same_rawerr_est_open5} {\scriptsize[\nv{rv8_d9_cent_banking77_same_rawerr_lo_open5}, \nv{rv8_d9_cent_banking77_same_rawerr_hi_open5}]} & \nv{rv8_d9_cent_banking77_split_rawerr_est_open5} {\scriptsize[\nv{rv8_d9_cent_banking77_split_rawerr_lo_open5}, \nv{rv8_d9_cent_banking77_split_rawerr_hi_open5}]} \\
     & HWU64 & \nv{rv8_d9_cent_hwu64_same_logk_est_open5} {\scriptsize[\nv{rv8_d9_cent_hwu64_same_logk_lo_open5}, \nv{rv8_d9_cent_hwu64_same_logk_hi_open5}]} & \nv{rv8_d9_cent_hwu64_split_logk_est_open5} {\scriptsize[\nv{rv8_d9_cent_hwu64_split_logk_lo_open5}, \nv{rv8_d9_cent_hwu64_split_logk_hi_open5}]} & \nv{rv8_d9_cent_hwu64_same_rawerr_est_open5} {\scriptsize[\nv{rv8_d9_cent_hwu64_same_rawerr_lo_open5}, \nv{rv8_d9_cent_hwu64_same_rawerr_hi_open5}]} & \nv{rv8_d9_cent_hwu64_split_rawerr_est_open5} {\scriptsize[\nv{rv8_d9_cent_hwu64_split_rawerr_lo_open5}, \nv{rv8_d9_cent_hwu64_split_rawerr_hi_open5}]} \\
     & MASSIVE & \nv{rv8_d9_cent_massive_en_same_logk_est_open5} {\scriptsize[\nv{rv8_d9_cent_massive_en_same_logk_lo_open5}, \nv{rv8_d9_cent_massive_en_same_logk_hi_open5}]} & \nv{rv8_d9_cent_massive_en_split_logk_est_open5} {\scriptsize[\nv{rv8_d9_cent_massive_en_split_logk_lo_open5}, \nv{rv8_d9_cent_massive_en_split_logk_hi_open5}]} & \nv{rv8_d9_cent_massive_en_same_rawerr_est_open5} {\scriptsize[\nv{rv8_d9_cent_massive_en_same_rawerr_lo_open5}, \nv{rv8_d9_cent_massive_en_same_rawerr_hi_open5}]} & \nv{rv8_d9_cent_massive_en_split_rawerr_est_open5} {\scriptsize[\nv{rv8_d9_cent_massive_en_split_rawerr_lo_open5}, \nv{rv8_d9_cent_massive_en_split_rawerr_hi_open5}]} \\
    \midrule
    \cis{} & CLINC150 & \nv{rv8_d9_cis_clinc150_same_logk_est_open5} {\scriptsize[\nv{rv8_d9_cis_clinc150_same_logk_lo_open5}, \nv{rv8_d9_cis_clinc150_same_logk_hi_open5}]} & \nv{rv8_d9_cis_clinc150_split_logk_est_open5} {\scriptsize[\nv{rv8_d9_cis_clinc150_split_logk_lo_open5}, \nv{rv8_d9_cis_clinc150_split_logk_hi_open5}]} & \nv{rv8_d9_cis_clinc150_same_rawerr_est_open5} {\scriptsize[\nv{rv8_d9_cis_clinc150_same_rawerr_lo_open5}, \nv{rv8_d9_cis_clinc150_same_rawerr_hi_open5}]} & \nv{rv8_d9_cis_clinc150_split_rawerr_est_open5} {\scriptsize[\nv{rv8_d9_cis_clinc150_split_rawerr_lo_open5}, \nv{rv8_d9_cis_clinc150_split_rawerr_hi_open5}]} \\
     & BANKING77 & \nv{rv8_d9_cis_banking77_same_logk_est_open5} {\scriptsize[\nv{rv8_d9_cis_banking77_same_logk_lo_open5}, \nv{rv8_d9_cis_banking77_same_logk_hi_open5}]} & \nv{rv8_d9_cis_banking77_split_logk_est_open5} {\scriptsize[\nv{rv8_d9_cis_banking77_split_logk_lo_open5}, \nv{rv8_d9_cis_banking77_split_logk_hi_open5}]} & \nv{rv8_d9_cis_banking77_same_rawerr_est_open5} {\scriptsize[\nv{rv8_d9_cis_banking77_same_rawerr_lo_open5}, \nv{rv8_d9_cis_banking77_same_rawerr_hi_open5}]} & \nv{rv8_d9_cis_banking77_split_rawerr_est_open5} {\scriptsize[\nv{rv8_d9_cis_banking77_split_rawerr_lo_open5}, \nv{rv8_d9_cis_banking77_split_rawerr_hi_open5}]} \\
     & HWU64 & \nv{rv8_d9_cis_hwu64_same_logk_est_open5} {\scriptsize[\nv{rv8_d9_cis_hwu64_same_logk_lo_open5}, \nv{rv8_d9_cis_hwu64_same_logk_hi_open5}]} & \nv{rv8_d9_cis_hwu64_split_logk_est_open5} {\scriptsize[\nv{rv8_d9_cis_hwu64_split_logk_lo_open5}, \nv{rv8_d9_cis_hwu64_split_logk_hi_open5}]} & \nv{rv8_d9_cis_hwu64_same_rawerr_est_open5} {\scriptsize[\nv{rv8_d9_cis_hwu64_same_rawerr_lo_open5}, \nv{rv8_d9_cis_hwu64_same_rawerr_hi_open5}]} & \nv{rv8_d9_cis_hwu64_split_rawerr_est_open5} {\scriptsize[\nv{rv8_d9_cis_hwu64_split_rawerr_lo_open5}, \nv{rv8_d9_cis_hwu64_split_rawerr_hi_open5}]} \\
     & MASSIVE & \nv{rv8_d9_cis_massive_en_same_logk_est_open5} {\scriptsize[\nv{rv8_d9_cis_massive_en_same_logk_lo_open5}, \nv{rv8_d9_cis_massive_en_same_logk_hi_open5}]} & \nv{rv8_d9_cis_massive_en_split_logk_est_open5} {\scriptsize[\nv{rv8_d9_cis_massive_en_split_logk_lo_open5}, \nv{rv8_d9_cis_massive_en_split_logk_hi_open5}]} & \nv{rv8_d9_cis_massive_en_same_rawerr_est_open5} {\scriptsize[\nv{rv8_d9_cis_massive_en_same_rawerr_lo_open5}, \nv{rv8_d9_cis_massive_en_same_rawerr_hi_open5}]} & \nv{rv8_d9_cis_massive_en_split_rawerr_est_open5} {\scriptsize[\nv{rv8_d9_cis_massive_en_split_rawerr_lo_open5}, \nv{rv8_d9_cis_massive_en_split_rawerr_hi_open5}]} \\
    \midrule
    \sink{} & CLINC150 & \nv{rv8_d9_sink_clinc150_same_logk_est_open5} {\scriptsize[\nv{rv8_d9_sink_clinc150_same_logk_lo_open5}, \nv{rv8_d9_sink_clinc150_same_logk_hi_open5}]} & \nv{rv8_d9_sink_clinc150_split_logk_est_open5} {\scriptsize[\nv{rv8_d9_sink_clinc150_split_logk_lo_open5}, \nv{rv8_d9_sink_clinc150_split_logk_hi_open5}]} & \nv{rv8_d9_sink_clinc150_same_rawerr_est_open5} {\scriptsize[\nv{rv8_d9_sink_clinc150_same_rawerr_lo_open5}, \nv{rv8_d9_sink_clinc150_same_rawerr_hi_open5}]} & \nv{rv8_d9_sink_clinc150_split_rawerr_est_open5} {\scriptsize[\nv{rv8_d9_sink_clinc150_split_rawerr_lo_open5}, \nv{rv8_d9_sink_clinc150_split_rawerr_hi_open5}]} \\
     & BANKING77 & \nv{rv8_d9_sink_banking77_same_logk_est_open5} {\scriptsize[\nv{rv8_d9_sink_banking77_same_logk_lo_open5}, \nv{rv8_d9_sink_banking77_same_logk_hi_open5}]} & \nv{rv8_d9_sink_banking77_split_logk_est_open5} {\scriptsize[\nv{rv8_d9_sink_banking77_split_logk_lo_open5}, \nv{rv8_d9_sink_banking77_split_logk_hi_open5}]} & \nv{rv8_d9_sink_banking77_same_rawerr_est_open5} {\scriptsize[\nv{rv8_d9_sink_banking77_same_rawerr_lo_open5}, \nv{rv8_d9_sink_banking77_same_rawerr_hi_open5}]} & \nv{rv8_d9_sink_banking77_split_rawerr_est_open5} {\scriptsize[\nv{rv8_d9_sink_banking77_split_rawerr_lo_open5}, \nv{rv8_d9_sink_banking77_split_rawerr_hi_open5}]} \\
     & HWU64 & \nv{rv8_d9_sink_hwu64_same_logk_est_open5} {\scriptsize[\nv{rv8_d9_sink_hwu64_same_logk_lo_open5}, \nv{rv8_d9_sink_hwu64_same_logk_hi_open5}]} & \nv{rv8_d9_sink_hwu64_split_logk_est_open5} {\scriptsize[\nv{rv8_d9_sink_hwu64_split_logk_lo_open5}, \nv{rv8_d9_sink_hwu64_split_logk_hi_open5}]} & \nv{rv8_d9_sink_hwu64_same_rawerr_est_open5} {\scriptsize[\nv{rv8_d9_sink_hwu64_same_rawerr_lo_open5}, \nv{rv8_d9_sink_hwu64_same_rawerr_hi_open5}]} & \nv{rv8_d9_sink_hwu64_split_rawerr_est_open5} {\scriptsize[\nv{rv8_d9_sink_hwu64_split_rawerr_lo_open5}, \nv{rv8_d9_sink_hwu64_split_rawerr_hi_open5}]} \\
     & MASSIVE & \nv{rv8_d9_sink_massive_en_same_logk_est_open5} {\scriptsize[\nv{rv8_d9_sink_massive_en_same_logk_lo_open5}, \nv{rv8_d9_sink_massive_en_same_logk_hi_open5}]} & \nv{rv8_d9_sink_massive_en_split_logk_est_open5} {\scriptsize[\nv{rv8_d9_sink_massive_en_split_logk_lo_open5}, \nv{rv8_d9_sink_massive_en_split_logk_hi_open5}]} & \nv{rv8_d9_sink_massive_en_same_rawerr_est_open5} {\scriptsize[\nv{rv8_d9_sink_massive_en_same_rawerr_lo_open5}, \nv{rv8_d9_sink_massive_en_same_rawerr_hi_open5}]} & \nv{rv8_d9_sink_massive_en_split_rawerr_est_open5} {\scriptsize[\nv{rv8_d9_sink_massive_en_split_rawerr_lo_open5}, \nv{rv8_d9_sink_massive_en_split_rawerr_hi_open5}]} \\
    \bottomrule
  \end{tabular}
\end{table*}

\subsection{The share of errors removed}
\label{app:relative}
The share of raw errors that a correction removes mostly stays flat or falls as options are added; \sink{} on BANKING77 is the exception (\cref{tab:app-share}). The gain in points grows with $K$ as raw error grows (\cref{sec:scaling}).
\begin{table*}[h]
  \centering\small
  \caption{\textbf{Share of raw errors removed} (\%; gap $\div$ raw error rate, mean of the 5 open encoders' ratios, name + definition options). The gain in points grows with $K$ (\cref{sec:scaling}); this share mostly stays flat or falls, except for \sink{} on BANKING77. $K_{\max}$ = 150, 77, 64 and 60.}
  \label{tab:app-share}
  \begin{tabular}{@{}llrrrrr@{}}
    \toprule
    Dataset & Correction & $K{=}8$ & 16 & 32 & 64 & $K_{\max}$ \\
    \midrule
    CLINC150 & Centring & 23.0 & 19.6 & 14.4 & 12.1 & 9.3 \\
     & \cis{} & 34.8 & 27.8 & 24.0 & 20.3 & 16.5 \\
     & \sink{} & 22.1 & 21.9 & 20.7 & 21.9 & 20.3 \\
    \addlinespace
    BANKING77 & Centring & 3.9 & 5.2 & 5.5 & 3.9 & 4.0 \\
     & \cis{} & 8.6 & 10.6 & 11.1 & 8.9 & 9.0 \\
     & \sink{} & 5.4 & 10.1 & 12.7 & 12.4 & 12.6 \\
    \addlinespace
    HWU64 & Centring & 14.0 & 15.1 & 15.1 & -- & 12.6 \\
     & \cis{} & 23.9 & 19.3 & 18.5 & -- & 15.0 \\
     & \sink{} & 14.0 & 13.8 & 16.6 & -- & 15.3 \\
    \addlinespace
    MASSIVE & Centring & 5.3 & 8.7 & 5.3 & -- & 5.5 \\
     & \cis{} & 5.3 & 1.1 & $-$3.1 & -- & $-$2.8 \\
     & \sink{} & $-$1.6 & $-$4.5 & $-$8.1 & -- & $-$6.6 \\
    \bottomrule
  \end{tabular}
\end{table*}

\subsection{Main grid per encoder and the pre-registered primary metric}
\Cref{tab:app-main} gives raw accuracy and the best correction's gain per encoder and dataset at $K=8$ and the full set; \cref{tab:app-slopes} gives the pre-registered slope of accuracy against $\log K$.

\begin{table*}[h]
  \centering\scriptsize\setlength{\tabcolsep}{3pt}
  \caption{\textbf{Main grid per encoder} (name + definition options). Raw cosine accuracy (\%) at $K=8$ (mean of 30 subsets) and at the full set, and the gain of the best of the 7 corrections (chosen at the full set; points) at the same two sizes. Above the line: open encoders; below: API encoders.}
  \label{tab:app-main}
  \resizebox{\textwidth}{!}{%
  \begin{tabular}{@{}l rrrr rrrr rrrr rrrr@{}}
    \toprule
    & \multicolumn{4}{c}{CLINC150} & \multicolumn{4}{c}{BANKING77} & \multicolumn{4}{c}{HWU64} & \multicolumn{4}{c}{MASSIVE} \\
    \cmidrule(lr){2-5}\cmidrule(lr){6-9}\cmidrule(lr){10-13}\cmidrule(l){14-17}
    Encoder & raw$_8$ & raw$_{\max}$ & gain$_8$ & gain$_{\max}$ & raw$_8$ & raw$_{\max}$ & gain$_8$ & gain$_{\max}$ & raw$_8$ & raw$_{\max}$ & gain$_8$ & gain$_{\max}$ & raw$_8$ & raw$_{\max}$ & gain$_8$ & gain$_{\max}$ \\
    \midrule
    BGE-small & 95.6 & 77.4 & +1.4 & +5.2 & 93.3 & 74.1 & +0.3 & +4.1 & 91.5 & 70.4 & $-$0.0 & +2.2 & 82.4 & 63.9 & +1.2 & +1.9 \\
    BGE-large & 98.1 & 85.6 & +0.2 & +2.5 & 95.0 & 78.7 & +0.2 & +2.9 & 93.8 & 76.6 & +0.4 & +3.4 & 84.7 & 69.2 & +0.3 & +1.1 \\
    E5-large & 97.5 & 78.6 & +0.4 & +3.9 & 92.1 & 68.1 & +0.6 & +5.8 & 90.8 & 63.7 & +3.0 & +8.4 & 83.1 & 59.7 & +0.3 & +2.6 \\
    GTE-large & 97.5 & 82.5 & +0.7 & +4.0 & 93.6 & 75.0 & $-$0.0 & +2.1 & 92.3 & 72.3 & +2.5 & +4.9 & 83.8 & 64.4 & +1.4 & +2.3 \\
    ModernBERT-embed & 96.9 & 80.5 & +0.8 & +4.0 & 92.7 & 73.7 & +0.9 & +1.9 & 88.8 & 64.5 & +1.7 & +5.3 & 79.6 & 59.4 & +1.4 & +2.3 \\
    \midrule
    OpenAI-large & 98.8 & 87.1 & +0.2 & +4.2 & 95.2 & 77.5 & +0.2 & +2.5 & 94.3 & 78.8 & +0.3 & +1.3 & 85.5 & 66.0 & +0.6 & +2.4 \\
    OpenAI-small & 98.3 & 85.4 & +0.3 & +3.4 & 93.0 & 73.5 & +0.5 & +3.3 & 93.3 & 75.0 & +0.6 & +1.0 & 85.2 & 65.6 & +1.1 & +2.8 \\
    Gemini & 99.3 & 92.5 & +0.0 & +2.4 & 98.2 & 91.3 & $-$0.0 & +0.8 & 98.0 & 87.7 & $-$0.6 & +1.6 & 95.5 & 84.4 & $-$3.0 & $-$2.3 \\
    \bottomrule
  \end{tabular}}
\end{table*}

\begin{table*}[h]
  \centering\scriptsize\setlength{\tabcolsep}{4pt}
  \caption{\textbf{Pre-registered primary metric: slope of accuracy against $\log K$} (name + definition options), fitted by least squares over $K \in \{8,16,32,64,K_{\max}\}$ (64 only where $K_{\max}>64$) on the means over the 30 subsets, per encoder, then averaged. Shown in accuracy points per doubling of $K$. A correction whose slope is less negative than raw's loses less accuracy as options grow.}
  \label{tab:app-slopes}
  \begin{tabular}{@{}l rrrr rrrr@{}}
    \toprule
    & \multicolumn{4}{c}{Open encoders (mean of 5)} & \multicolumn{4}{c}{API encoders (mean of 3)} \\
    \cmidrule(lr){2-5}\cmidrule(l){6-9}
    Correction & CLINC & BANK & HWU & MASS & CLINC & BANK & HWU & MASS \\
    \midrule
    Raw cosine & $-$3.87 & $-$5.93 & $-$7.09 & $-$6.88 & $-$2.49 & $-$4.57 & $-$4.69 & $-$5.97 \\
    Centring & $-$3.59 & $-$5.67 & $-$6.18 & $-$6.57 & $-$2.30 & $-$4.49 & $-$4.37 & $-$5.51 \\
    Whitening & $-$3.79 & $-$5.70 & $-$6.42 & $-$7.01 & $-$2.39 & $-$4.48 & $-$4.69 & $-$6.38 \\
    Option prior & $-$3.75 & $-$5.89 & $-$6.44 & $-$7.09 & $-$2.38 & $-$4.59 & $-$4.61 & $-$6.11 \\
    CSLS & $-$3.80 & $-$5.73 & $-$7.32 & $-$8.94 & $-$2.35 & $-$4.38 & $-$5.63 & $-$7.32 \\
    Inverted softmax & $-$3.59 & $-$5.61 & $-$6.43 & $-$7.94 & $-$2.11 & $-$4.24 & $-$5.03 & $-$6.90 \\
    \cis{} & $-$3.33 & $-$5.38 & $-$6.22 & $-$7.58 & $-$2.01 & $-$4.18 & $-$4.68 & $-$6.59 \\
    \sink{} & $-$3.09 & $-$5.02 & $-$5.91 & $-$7.66 & $-$1.75 & $-$3.93 & $-$4.38 & $-$7.09 \\
    \bottomrule
  \end{tabular}
\end{table*}

\FloatBarrier
\section{Skew study: grid and controls}
\label{app:skew}

This appendix gives the details behind \cref{sec:choice}: the MASSIVE checks, the capped follow-up, every row of the controlled skew study, the classical hub reductions, the log-prior controls and the prior estimators. In \cref{fig:skewmain} of the main text, the grey lines are plain \sink{}, centring, inverted softmax, \cis{}, mutual proximity, NICDM and QB-Norm's dynamic inverted softmax (top row), and each group's recommended correction without its prior, the other balancing corrections and unbalanced optimal transport (bottom row); EmbeddingGemma-2 on BANKING77 is excluded (likely train contamination).

\subsection{MASSIVE: mechanism checks}
\label{app:massive}
Two post hoc checks are consistent with the MASSIVE reversal tracking its skewed traffic. First, \sink{} spreads picks more evenly but over-picks rare intents. From raw cosine to \sink{}, the busiest ratio falls from \nv{massive_br_raw_open5} to \nv{massive_br_sinkhorn_open5}, while the largest ratio of an option's picks to its true count rises from \nv{massive_mvt_raw_open5} to \nv{massive_mvt_sinkhorn_open5}. Centring\,+\,IS loses without this signature (its ratio is \nv{massive_mvt_centring_inverted_softmax_open5}), so this account covers \sink{} and inverted softmax only. Second, reweighting MASSIVE's test queries to an even intent prior turns the losses into gains for inverted softmax (+\nv{an9_even_inverted_softmax_open5}), as for \sink{} and \cis{} (\cref{sec:massive}); CSLS still loses (\nv{an9_even_csls_open5}), and the bank in this check still comes from skewed traffic. The balancing corrections lose more as options are added: from $K=8$ to $K=60$, CSLS goes from +\nv{gap_csls_massive_en_k8_open5} to \nv{gap_csls_massive_en_full_open5} points and \cis{} from +\nv{gap_centring_inverted_softmax_massive_en_k8_open5} to \nv{gap_centring_inverted_softmax_massive_en_full_open5} (mean of the 5 open encoders). \Cref{tab:app-massive} gives accuracy, gain and concentration for each correction at the full set.
\begin{table*}[h]
  \centering\small
  \caption{\textbf{MASSIVE at the full set} (name + definition options, mean of the 5 open encoders). Busiest ratio: picks of the most-picked option $\div$ the mean picks per option; max vs true: the largest ratio of picks to true count over options with at least 5 test queries (the concentration statistic used for MASSIVE). Reweighting the test queries to an even intent prior is reported in \cref{sec:choice}.}
  \label{tab:app-massive}
  \begin{tabular}{@{}lrrrr@{}}
    \toprule
    Correction & Accuracy (\%) & Gain (pt) & Busiest ratio & Max vs true \\
    \midrule
    Raw cosine & 63.3 & -- & 3.78 & 5.12 \\
    Centring & 65.3 & +2.03 & 3.37 & 4.06 \\
    Whitening & 63.0 & $-$0.30 & 3.13 & 5.05 \\
    Option prior & 63.6 & +0.32 & 3.16 & 5.15 \\
    CSLS & 58.9 & $-$4.47 & 3.48 & 5.22 \\
    Inverted softmax & 61.1 & $-$2.17 & 2.95 & 5.55 \\
    \cis{} & 62.3 & $-$1.02 & 2.80 & 4.49 \\
    \sink{} & 61.0 & $-$2.31 & 2.56 & 5.65 \\
    \bottomrule
  \end{tabular}
\end{table*}

\subsection{The follow-up: gain per $K$, and bank against scored queries}
\label{app:followup}
\paragraph{The reversal reproduces on skewed traffic (P2 \nv{ext_P2_verdict_data}).} On MTOP-en, \sink{} is significantly worse than raw for \nv{ext_mtop_sigworse_sinkhorn_open5}/5 open encoders; inverted softmax changes accuracy by \nv{ext_mtop_gain_inverted_softmax_open5} points and \cis{} by \nv{ext_mtop_gain_centring_inverted_softmax_open5}. On JobBERT$\to$ESCO, where raw accuracy is \nv{ext_job_raw_acc_open5}\%, \sink{} is below raw for \nv{ext_job_below_sinkhorn_open5}/5 encoders, all significantly (net \nv{ext_job_netmax_sinkhorn_open5} to \nv{ext_job_netmin_sinkhorn_open5} queries). Inverted softmax changes accuracy by \nv{ext_job_gain_inverted_softmax_open5} and \cis{} by \nv{ext_job_gain_centring_inverted_softmax_open5}, each below raw for 5/5. Centring is significantly better than raw for \nv{ext_job_sigbetter_centring_open5}/5.

\paragraph{Capping traffic flips the sign (P3 \nv{ext_P3_verdict_data}).} On the same labels and encoders, capping traffic per option lifts inverted softmax, \cis{} and \sink{} above raw for every encoder: \sink{} to +\nv{ext_jobbal_gain_sinkhorn_open5} points, \cis{} to +\nv{ext_jobbal_gain_centring_inverted_softmax_open5} and inverted softmax to +\nv{ext_jobbal_gain_inverted_softmax_open5}. Paired by encoder, the capped-minus-natural gain is +\nv{ext_paired_sinkhorn_min_open5} to +\nv{ext_paired_sinkhorn_max_open5} points for \sink{}, +\nv{ext_paired_inverted_softmax_min_open5} to +\nv{ext_paired_inverted_softmax_max_open5} for inverted softmax and +\nv{ext_paired_centring_inverted_softmax_min_open5} to +\nv{ext_paired_centring_inverted_softmax_max_open5} for \cis{}. Centring helps under both priors (capped: +\nv{ext_jobbal_gain_centring_open5}). The prediction's last clause, that \sink{} would then be the most accurate correction, failed: capped, the corrections bunch together, with \nv{ext_jobbal_best_corr_data} highest (\nv{ext_jobbal_acc_whitening_open5}\%), followed by \cis{} (\nv{ext_jobbal_acc_centring_inverted_softmax_open5}\%), centring (\nv{ext_jobbal_acc_centring_open5}\%) and \sink{} (\nv{ext_jobbal_acc_sinkhorn_open5}\%), against \nv{ext_jobbal_raw_acc_open5}\% raw (mean of the 5 open encoders).

\paragraph{The scaling result does not carry over (P1 not supported on any dataset).} The rule passes for \nv{ext_mtop_P1_pass_open5}/5 encoders on MTOP-en, \nv{ext_job_P1_pass_open5}/5 on natural JobBERT$\to$ESCO and \nv{ext_jobbal_P1_pass_open5}/5 on the capped version. The best correction's gain stays small at every $K$: on MTOP-en it is +\nv{ext_mtop_best_k8_open5} points at $K=8$ and +\nv{ext_mtop_best_k113_open5} at $K=\nv{ext_mtop_kmax_data}$; on natural JobBERT$\to$ESCO +\nv{ext_job_best_k8_open5} at $K=8$ and +\nv{ext_job_best_k1554_open5} at $K=\nv{ext_job_kmax_data}$, not monotone; on the capped version it goes from +\nv{ext_jobbal_best_k8_open5} to +\nv{ext_jobbal_best_k1554_open5}. The $K$-scaling claim of \cref{sec:scaling} is therefore limited to the four intent datasets.

\paragraph{Bank against scored queries (E4, exploratory).} Capping changes both the bank prior and which test queries are scored (the bank holds 3,000 rows in both versions). An exploratory $2\times2$ crosses the two (predictions hashed before the run); its natural and capped cells reproduce the frozen ones exactly. For \sink{}, capping only the test set moves the gain by \nv{crv_e4_sink_test_only_open5} of the \nv{crv_e4_sink_full_open5} points, and capping only the bank by \nv{crv_e4_sink_bank_only_open5}: \sink{} decides the scored batch jointly, and the \nv{crv_e4_nat_test_n_data} natural test queries outweigh the bank. For inverted softmax and \cis{}, capping only the bank moves the gain by \nv{crv_e4_is_bank_only_open5} of \nv{crv_e4_is_full_open5} and \nv{crv_e4_cis_bank_only_open5} of \nv{crv_e4_cis_full_open5} points, and capping only the test set by \nv{crv_e4_is_test_only_open5} and \nv{crv_e4_cis_test_only_open5}. Their loss therefore needs both the equal-traffic assumption and skewed traffic in what is scored. The predictions that the bank prior carries the contrast are not supported (E4a, E4b).

Given the label counts of the natural bank pool as their expected option shares, the three corrections beat raw on natural traffic (E4c supported), for \nv{crv_e4_is_prior_ge_raw_open5}/5, \nv{crv_e4_cis_prior_ge_raw_open5}/5 and \nv{crv_e4_sink_prior_ge_raw_open5}/5 encoders. Inverted softmax gains +\nv{crv_e4_is_prior_open5}, \cis{} +\nv{crv_e4_cis_prior_open5} and \sink{} +\nv{crv_e4_sink_prior_open5} points. The prior alone, added to raw cosine scores at the inverted-softmax temperature, gains +\nv{crv_ph_job_open5} (post hoc), so for \sink{} the bank adds about \nv{crv_e4_sink_bank_beyond_prior_open5} points beyond the prior.

\subsection{Controlled skew: every row}
\Cref{tab:skewfull} gives every row of the controlled skew study, including the corrections and estimators that \cref{tab:skew} leaves out. On BANKING77, \sink{} changes accuracy by +\nv{crv_e3_banking77_sink_s0_open5}, +\nv{crv_e3_banking77_sink_s05_open5}, \nv{crv_e3_banking77_sink_s1_open5} and \nv{crv_e3_banking77_sink_s15_open5} points at $s=0$, 0.5, 1 and 1.5; the CLINC150 values are in \cref{sec:skew}.
\begin{table*}[t]
  \centering\small\setlength{\tabcolsep}{4.5pt}
  \def\E#1#2#3{\nv{crv_e3_#1_#2_#3_open5}}%
  \def\T#1#2{\nv{xe_t3a_#1_#2_open5}}%
  \def\EX#1#2{\nv{crv_e3_#1_#2_data}}%
  \def\CAL#1{\nv{rv2_calor1_#1_open5}}%
  \def\ML#1#2#3{\nv{rv8_s6_#1_#2_#3_open5}}%
  \caption[Controlled skew study, all rows]{\textbf{Skew reverses the corrections without a prior; a known prior keeps the gain.} Gain over raw cosine in points at the full option set when the bank and the scored test queries follow a Zipf traffic prior with exponent $s$ ($s=0$: even traffic). Test split, mean of 3 seeds and the 5 ``2025'' open encoders ($^{x}$added after review, hashed; controlled skew study, its calibrated control and the prior-estimator study, exploratory, \tierX{}). Centring-picks estimate: label-free, from centring's picks on the bank. MLLS estimate: EM on bias-corrected calibrated posteriors, using validation labels. The first two rows give the busiest intent's share $\div$ the mean share and raw accuracy in \%.}
  \label{tab:skewfull}
  \begin{tabular}{@{}l rrrr c rrrr@{}}
    \toprule
    & \multicolumn{4}{c}{CLINC150} && \multicolumn{4}{c}{BANKING77} \\
    \cmidrule(lr){2-5}\cmidrule(lr){7-10}
    Zipf exponent $s$ & 0 & 0.5 & 1 & 1.5 && 0 & 0.5 & 1 & 1.5 \\
    \midrule
    Busiest share $\div$ mean & \EX{clinc150}{top_s0} & \EX{clinc150}{top_s05} & \EX{clinc150}{top_s1} & \EX{clinc150}{top_s15} &&
      \EX{banking77}{top_s0} & \EX{banking77}{top_s05} & \EX{banking77}{top_s1} & \EX{banking77}{top_s15} \\
    Raw cosine accuracy (\%) & \E{clinc150}{rawacc}{s0} & \E{clinc150}{rawacc}{s05} & \E{clinc150}{rawacc}{s1} & \E{clinc150}{rawacc}{s15} &&
      \E{banking77}{rawacc}{s0} & \E{banking77}{rawacc}{s05} & \E{banking77}{rawacc}{s1} & \E{banking77}{rawacc}{s15} \\
    \midrule
    \multicolumn{10}{@{}l}{\emph{Without a prior}} \\
    Centring & \E{clinc150}{cent}{s0} & \E{clinc150}{cent}{s05} & \E{clinc150}{cent}{s1} & \E{clinc150}{cent}{s15} &&
      \E{banking77}{cent}{s0} & \E{banking77}{cent}{s05} & \E{banking77}{cent}{s1} & \E{banking77}{cent}{s15} \\
    kNN smoothing & \E{clinc150}{knn}{s0} & \E{clinc150}{knn}{s05} & \E{clinc150}{knn}{s1} & \E{clinc150}{knn}{s15} &&
      \E{banking77}{knn}{s0} & \E{banking77}{knn}{s05} & \E{banking77}{knn}{s1} & \E{banking77}{knn}{s15} \\
    Template adjustment (T3A)$^{x}$ & \T{clinc150}{s0} & \T{clinc150}{s05} & \T{clinc150}{s1} & \T{clinc150}{s15} &&
      \T{banking77}{s0} & \T{banking77}{s05} & \T{banking77}{s1} & \T{banking77}{s15} \\
    Inverted softmax & \E{clinc150}{is}{s0} & \E{clinc150}{is}{s05} & \E{clinc150}{is}{s1} & \E{clinc150}{is}{s15} &&
      \E{banking77}{is}{s0} & \E{banking77}{is}{s05} & \E{banking77}{is}{s1} & \E{banking77}{is}{s15} \\
    \cis{} & \E{clinc150}{cis}{s0} & \E{clinc150}{cis}{s05} & \E{clinc150}{cis}{s1} & \E{clinc150}{cis}{s15} &&
      \E{banking77}{cis}{s0} & \E{banking77}{cis}{s05} & \E{banking77}{cis}{s1} & \E{banking77}{cis}{s15} \\
    \sink{} & \E{clinc150}{sink}{s0} & \E{clinc150}{sink}{s05} & \E{clinc150}{sink}{s1} & \E{clinc150}{sink}{s15} &&
      \E{banking77}{sink}{s0} & \E{banking77}{sink}{s05} & \E{banking77}{sink}{s1} & \E{banking77}{sink}{s15} \\
    \midrule
    \multicolumn{10}{@{}l}{\emph{With the true traffic prior}} \\
    Inverted softmax + prior & \E{clinc150}{isor}{s0} & \E{clinc150}{isor}{s05} & \E{clinc150}{isor}{s1} & \E{clinc150}{isor}{s15} &&
      \E{banking77}{isor}{s0} & \E{banking77}{isor}{s05} & \E{banking77}{isor}{s1} & \E{banking77}{isor}{s15} \\
    \cis{} + prior & \E{clinc150}{cisor}{s0} & \E{clinc150}{cisor}{s05} & \E{clinc150}{cisor}{s1} & \E{clinc150}{cisor}{s15} &&
      \E{banking77}{cisor}{s0} & \E{banking77}{cisor}{s05} & \E{banking77}{cisor}{s1} & \E{banking77}{cisor}{s15} \\
    \sink{} + prior & \E{clinc150}{sinkor}{s0} & \E{clinc150}{sinkor}{s05} & \E{clinc150}{sinkor}{s1} & \E{clinc150}{sinkor}{s15} &&
      \E{banking77}{sinkor}{s0} & \E{banking77}{sinkor}{s05} & \E{banking77}{sinkor}{s1} & \E{banking77}{sinkor}{s15} \\
    Calibrated log prior & \CAL{clinc150_s0} & \CAL{clinc150_s05} & \CAL{clinc150_s1} & \CAL{clinc150_s15} &&
      \CAL{banking77_s0} & \CAL{banking77_s05} & \CAL{banking77_s1} & \CAL{banking77_s15} \\
    \midrule
    \multicolumn{10}{@{}l}{\emph{With an estimate of the prior}} \\
    \sink{} + centring-picks estimate & \E{clinc150}{sinkest}{s0} & \E{clinc150}{sinkest}{s05} & \E{clinc150}{sinkest}{s1} & \E{clinc150}{sinkest}{s15} &&
      \E{banking77}{sinkest}{s0} & \E{banking77}{sinkest}{s05} & \E{banking77}{sinkest}{s1} & \E{banking77}{sinkest}{s15} \\
    \sink{} + MLLS estimate & \ML{clinc150}{sinkmlls}{s0} & \ML{clinc150}{sinkmlls}{s05} & \ML{clinc150}{sinkmlls}{s1} & \ML{clinc150}{sinkmlls}{s15} &&
      \ML{banking77}{sinkmlls}{s0} & \ML{banking77}{sinkmlls}{s05} & \ML{banking77}{sinkmlls}{s1} & \ML{banking77}{sinkmlls}{s15} \\
    Calibrated log prior + MLLS estimate & \ML{clinc150}{calmlls}{s0} & \ML{clinc150}{calmlls}{s05} & \ML{clinc150}{calmlls}{s1} & \ML{clinc150}{calmlls}{s15} &&
      \ML{banking77}{calmlls}{s0} & \ML{banking77}{calmlls}{s05} & \ML{banking77}{calmlls}{s1} & \ML{banking77}{calmlls}{s15} \\
    \bottomrule
  \end{tabular}
\end{table*}

\subsection{Classical hub reductions under skew}
Classical hub reductions gain on even traffic and lose under strong skew. We ran mutual proximity \citep{schnitzer2012local}, NICDM \citep{jegou2010accurate,schnitzer2012local} and the dynamic inverted softmax of QB-Norm \citep[DIS;][]{bogolin2022querybank}, which applies inverted softmax only to queries whose top option is over-picked on the bank. Their settings were chosen once on CLINC150 validation (E-hubs, exploratory; hashed in commit 86380a9 before any run, each run once). On the frozen grid (full option sets, 20 open pairs) they beat raw cosine in \nv{rv1_hubs_bal_beat_mp_open5}, \nv{rv1_hubs_bal_beat_nicdm_open5} and \nv{rv1_hubs_bal_beat_dis_open5} of 20 pairs. Their mean accuracy is \nv{rv1_hubs_bal_acc_mp_open5}, \nv{rv1_hubs_bal_acc_nicdm_open5} and \nv{rv1_hubs_bal_acc_dis_open5}\%, against \nv{rv1_hubs_bal_acc_raw_open5}\% raw (prediction \nv{rv1_hubs1_verdict_data}), and below \cis{} (\nv{rv1_hubs_bal_acc_cis_open5}\%) and kNN smoothing (\nv{rv1_hubs_bal_acc_knn_open5}\%). Under the controlled skew all three lose at $s=1$ and 1.5 on both datasets. On CLINC150 at $s=1$ and 1.5, mutual proximity changes accuracy by \nv{rv1_skew_clinc_s1_mp_open5} and \nv{rv1_skew_clinc_s15_mp_open5} points, NICDM by \nv{rv1_skew_clinc_s1_nicdm_open5} and \nv{rv1_skew_clinc_s15_nicdm_open5}, and DIS by \nv{rv1_skew_clinc_s1_dis_open5} and \nv{rv1_skew_clinc_s15_dis_open5}; on BANKING77 at $s=1.5$, by \nv{rv1_skew_banking_s15_mp_open5}, \nv{rv1_skew_banking_s15_nicdm_open5} and \nv{rv1_skew_banking_s15_dis_open5}. We had predicted that mutual proximity and NICDM, which rescale distances rather than even out picks, would not lose (\nv{rv1_hubs2_verdict_data}). Of these hub corrections, at $s=1$ and 1.5 only \sink{} given the traffic prior, true or estimated from the bank, gains on both datasets; with the estimate it gains +\nv{rv1_skew_clinc_s1_sinkest_open5} and +\nv{rv1_skew_clinc_s15_sinkest_open5} on CLINC150 and +\nv{rv1_skew_banking_s1_sinkest_open5} and +\nv{rv1_skew_banking_s15_sinkest_open5} on BANKING77.

\subsection{Log-prior controls}
\label{app:calprior}
\paragraph{At the frozen temperature (post hoc, then E-prior).} Adding the log prior to raw cosine scores at the frozen inverted-softmax temperature does worse than \sink{} with the prior. This control was added after the skew results were seen. With the true prior it loses at $s=0.5$ and 1 on both datasets (\nv{crv_ph_mid_min_open5} to \nv{crv_ph_mid_max_open5} points) and at $s=1.5$ on CLINC150 (\nv{crv_ph_clinc_s15_open5}); it gains only on BANKING77 at $s=1.5$ (+\nv{crv_ph_bank_s15_open5}, where \sink{} with the prior gains +\nv{crv_e3_banking77_sinkor_s15_open5}). An exploratory re-run (E-prior; hashed in commit 86380a9, each run once) reproduced these values exactly and added an untempered variant, which adds $\log\pi$ to raw cosine scores directly; the tempered control beats it at every skew level above zero on both datasets (\nv{rv1_prior3_verdict_data}). (The E-prior design described the post hoc control as untempered; it was not, so its tempered arm repeats the post hoc control.) At $s=1$ with the true prior the tempered control still loses \nv{rv1_skew_clinc_s1_tempor_open5} points on CLINC150 and \nv{rv1_skew_banking_s1_tempor_open5} on BANKING77, where \sink{} with the prior gains +\nv{rv1_skew_clinc_s1_sinkor_open5} and +\nv{rv1_skew_banking_s1_sinkor_open5}; it recovers less than half of \sink{}'s gain in every strong-skew cell (\nv{rv1_prior1_verdict_data}). On natural JobBERT$\to$ESCO it gains +\nv{rv1_prior_job_tempered_open5} points, against +\nv{rv1_prior_job_sinkprior_open5} for \sink{} with the same prior (\nv{rv1_prior_job_recovery_pct_open5}\%; untempered: \nv{rv1_prior_job_untempered_open5}; \nv{rv1_prior2_verdict_data}). The frozen temperature is several times smaller than one calibrated on validation labels, so this control gives the scores little weight against $\log\pi$.

\paragraph{At a calibrated temperature (\tierX).} The calibrated control fits the inverse temperature on the labelled validation split of each encoder--dataset pair (\cref{eq:calprior}; $\beta_{\mathrm{cal}}$ = \nv{rv2_beta_min_data}--\nv{rv2_beta_max_data}; \citealp{guo2017calibration}); it is the Bayes prior correction of \citet{saerens2002adjusting}. At $s=0.5$ \sink{} with the true prior is ahead on both datasets (BANKING77: +\nv{rv2_prior_banking77_s05_sinkor_open5} against +\nv{rv2_prior_banking77_s05_calor_open5}). At $s=1$ the control is ahead in \nv{rv2_f1_calahead_pairs_open5} of 10 encoder--dataset pairs, by \nv{rv2_f1_calahead_min_open5} to \nv{rv2_f1_calahead_max_open5} points where it leads (BANKING77: +\nv{rv2_prior_banking77_s1_calor_open5} against +\nv{rv2_prior_banking77_s1_sinkor_open5}); ModernBERT-embed is the exception on both datasets, where \sink{} leads by \nv{rv2_f1_mbert_clinc_open5} and \nv{rv2_f1_mbert_banking_open5}. At $s=1.5$ the control is ahead on both datasets: +\nv{rv2_prior_clinc150_s15_calor_open5} against +\nv{rv2_prior_clinc150_s15_sinkor_open5} on CLINC150 and +\nv{rv2_prior_banking77_s15_calor_open5} against +\nv{rv2_prior_banking77_s15_sinkor_open5} on BANKING77. With the label-free estimate of $\pi$, the control is ahead at $s=1$ and 1.5 on CLINC150 (+\nv{rv2_prior_clinc150_s1_calest_open5} and +\nv{rv2_prior_clinc150_s15_calest_open5}, against +\nv{rv2_prior_clinc150_s1_sinkest_open5} and +\nv{rv2_prior_clinc150_s15_sinkest_open5} for \sink{}), and on BANKING77 at $s=1.5$ (+\nv{rv2_prior_banking77_s15_calest_open5} against +\nv{rv2_prior_banking77_s15_sinkest_open5}) but not at $s=1$ (+\nv{rv2_prior_banking77_s1_calest_open5} against +\nv{rv2_prior_banking77_s1_sinkest_open5}). On JobBERT$\to$ESCO traffic \sink{} with the prior leads the control by \nv{rv2_job_diff_open5} points (+\nv{rv2_job_sinkor_open5} against +\nv{rv2_job_calor_open5}). We had predicted \sink{} to beat the control by at least 2 points at $s=1$ for at least 4 of 5 encoders on both datasets (\nv{rv2_f1_verdict_data}) and on JobBERT$\to$ESCO (\nv{rv2_f3_verdict_data}). On the balanced sets \sink{}'s uniform marginal is itself the true prior, so its even-traffic gain may also be prior matching rather than a separate hub effect.

\subsection{Estimating the prior: EM, MLLS + BCTS and BBSE}
\label{app:em}
\label{app:estimators}
\paragraph{EM without bias-corrected calibration.} Estimating $\pi$ from the bank by EM \citep{saerens2002adjusting}, on temperature-scaled raw posteriors without bias-corrected calibration \citep{alexandari2020maximum}, does worse than the centring-picks estimate: for \sink{} in \nv{rv2_em_worse_sink_open5} of \nv{rv2_em_cells_data} dataset--skew cells, against our prediction (\nv{rv2_f2_verdict_data}). EM reads hub over-picking as label shift, consistent with its known sensitivity to miscalibrated posteriors \citep{garg2020unified,esuli2021critical} (post hoc diagnostic). On even traffic it puts \nv{rv2_em_banking77_s0_top10_open5}\% of its mass on raw's 10 busiest BANKING77 options, where the truth is \nv{rv2_em_banking77_s0_true10_data}\%; on CLINC150 the two shares are \nv{rv2_em_clinc150_s0_top10_open5}\% and \nv{rv2_em_clinc150_s0_true10_data}\%. At $s\le0.5$ its prior is further from the truth than the centring-picks estimate (total variation \nv{rv2_em_tv_min_open5}--\nv{rv2_em_tv_max_open5}, against \nv{rv2_est_tv_min_open5}--\nv{rv2_est_tv_max_open5}).

\paragraph{Standard label-shift estimators (S6, \tierX{}).} We re-ran the controlled skew study with two standard estimators (predictions hashed before the run). Both use the labelled validation split, as the calibrated control does. \emph{MLLS + BCTS} fits bias-corrected temperature scaling, one temperature and a bias per class, on validation scores, then runs EM on the bank's calibrated posteriors \citep{alexandari2020maximum,saerens2002adjusting}. \emph{BBSE} inverts the validation confusion matrix of raw picks \citep{lipton2018detecting}. MLLS + BCTS is closer to the true prior than centring's picks in \nv{rv8_s6_1_cells_open5} of \nv{rv8_s6_cells_data} dataset--skew cells (\nv{rv8_s6_1_verdict_data}) and in \nv{rv8_s6_1_enc_cells_open5} of \nv{rv8_s6_enc_cells_open5} encoder cells. Its total variation from the truth is \nv{rv8_s6_tv_mlls_min_open5}--\nv{rv8_s6_tv_mlls_max_open5}, against \nv{rv8_s6_tv_est_min_open5}--\nv{rv8_s6_tv_est_max_open5} for centring's picks, and it shrinks as skew grows (\nv{rv8_s6_tv_mlls_s15_min_open5}--\nv{rv8_s6_tv_mlls_s15_max_open5} at $s=1.5$). Unregularised BBSE is the worst estimator (total variation \nv{rv8_s6_tv_bbse_min_open5}--\nv{rv8_s6_tv_bbse_max_open5}; \nv{rv8_s6_2_verdict_data}), the known instability of inverting a sparse, noisy confusion matrix; a regularised version \citep{azizzadenesheli2019regularized} was not tested.

The better estimate does not carry over to \sink{}. At $s=1$ and 1.5, \sink{} with the MLLS + BCTS estimate keeps \nv{rv8_s6_keep_sinkmlls_clinc150_s1_open5}\% and \nv{rv8_s6_keep_sinkmlls_clinc150_s15_open5}\% of the true-prior gain on CLINC150, and \nv{rv8_s6_keep_sinkmlls_banking77_s1_open5}\% and \nv{rv8_s6_keep_sinkmlls_banking77_s15_open5}\% on BANKING77. We had predicted at least half in 3 of these 4 cells; it is reached in \nv{rv8_s6_3_cells_open5} (\nv{rv8_s6_3_verdict_data}). On CLINC150 at $s=1$ the centring-picks estimate keeps more (\nv{estkeep_clinc150_s1_open5}\%). On even traffic, \sink{} with the MLLS + BCTS estimate changes accuracy by \nv{rv8_s6_4_diff_clinc150_open5} and \nv{rv8_s6_4_diff_banking77_open5} points against uniform \sink{}, where we had predicted a gap of at most 1.0 (\nv{rv8_s6_4_verdict_data}). With the calibrated log prior, the same estimate keeps \nv{rv8_s6_keep_calmlls_min_open5}--\nv{rv8_s6_keep_calmlls_max_open5}\% of the true-prior gain at $s\ge1$, more than centring's picks in all \nv{rv8_s6_calmlls_beats_est_open5} cells (descriptive; \cref{tab:skew}). A better estimator thus helps the calibrated log prior but does not rescue \sink{} with an estimated prior.

\subsection{The 2026 encoders and small decision models under skew (dev split)}
\label{app:skewdev}
We skewed the dev traffic of CLINC150 and BANKING77 as in the controlled study, for \nv{mf3_dev26_nmodels_clinc150_data} 2026 open encoders of at most 4B parameters and \nv{mf3_dec_nmodels_clinc150_data} open decision models (\cref{fig:skewmain}, bottom row; post hoc (dev), no prediction hashed, \tierP{}; run in the later models' separate harness). The prior-aware corrections get the true prior or a label-free estimate that counts the raw picks on the resampled bank (plus one per option); the controlled study counts centring's picks instead. With the true prior, \sink{} gains +\nv{mf3_dev26_sinkprior_or_s0_data} on even traffic and +\nv{mf3_dev26_sinkprior_or_s15_data} at $s=1.5$ for the encoders, and inverted softmax +\nv{mf3_dec_isprior_or_s0_data} and +\nv{mf3_dec_isprior_or_s15_data} for the decision models. Without a prior, the same corrections fall to \nv{mf3_dev26_sink_s15_data} and \nv{mf3_dec_is_s15_data} at $s=1.5$. With the estimated prior, they change accuracy by only \nv{mf3_dev26_sinkprior_est_s0_data} and \nv{mf3_dec_isprior_est_s0_data} points on even traffic and gain +\nv{mf3_dev26_sinkprior_est_s15_data} and +\nv{mf3_dec_isprior_est_s15_data} at $s=1.5$. The estimate thus keeps \nv{estkeep_dev26_s1_data}\% and \nv{estkeep_dev26_s15_data}\% of the encoders' true-prior gain at $s=1$ and 1.5, and \nv{estkeep_dec_s1_data}\% and \nv{estkeep_dec_s15_data}\% of the decision models'.

\FloatBarrier
\section{Beyond the frozen seven, and labelled prototypes}
\label{app:beyond}

\paragraph{Prototype refinement.} Prototype refinement passed the same validation screen as kNN smoothing and was tested once on the frozen grid. It gains +\nv{b7_proto_vs_raw_open5} over raw and +\nv{b7_proto_vs_cis_open5} over \cis{} (at least as accurate in \nv{b7_proto_ge_cis_open5}/20 pairs), and keeps the best OOS AUROC of any correction (\nv{b7_proto_auroc_open5}). On MASSIVE its gain is thin (+\nv{b7_proto_raw_massive_en_open5}; above raw for \nv{b7_proto_massive_above_open5}/5 encoders, where validation had predicted a loss) and shrinks as options are added (+\nv{b7_proto_k8_massive_en_open5} at $K=8$ to +\nv{b7_proto_kmax_massive_en_open5} at $K=60$), the signature of skewed traffic of \cref{sec:choice}.

\paragraph{Neighbourhood baselines (X5).} Design and hashed predictions of \cref{tab:x5}: \texttt{research\_notes/x5\_baselines/}. Raw, \cis{} and kNN smoothing reproduce the frozen runs exactly. From the raw-cosine softmax, as published, the baselines gain less (+\nv{x5_lsraw_vs_raw_open5} to +\nv{x5_t3araw_vs_raw_open5}), but T3A from that base loses least at $s=1.5$ (\nv{xe_t3araw_s15_min_open5} to \nv{xe_t3araw_s15_max_open5}). On decision models T3A uses $\sqrt{p}$ as features and one-hot templates.

\paragraph{Near-copies in the bank.} kNN smoothing reads its neighbours from the bank, so near-copies of test queries there could inflate it. We removed every bank row that is an exact copy of a test query (\nv{b7_exact_rows_clinc150_data}, \nv{b7_exact_rows_banking77_data}, \nv{b7_exact_rows_hwu64_data} and \nv{b7_exact_rows_massive_en_data} of 5,000 on the four datasets) or has cosine $\ge 0.95$ to one, a deliberately aggressive cut (\nv{b7_dropped_rows_banking77_data} rows on average on BANKING77). kNN smoothing keeps \nv{b7_knn_dedup_share_open5}\% of its gain (+\nv{b7_knn_dedup_vs_raw_open5} over raw, +\nv{b7_knn_dedup_vs_cis_open5} over \cis{}, at least as accurate in \nv{b7_knn_dedup_ge_cis_open5}/20 pairs); dropping the same number of random rows gives +\nv{b7_knn_random_drop_vs_raw_open5}. The gain does not come from test copies in the bank.

\paragraph{Corrections on top of labelled prototypes.} The corrections help less as labels are added. With one label per intent \cis{} still adds +\nv{rv2_lab_kmax_ou1_cis_open5} points and kNN smoothing +\nv{rv2_lab_kmax_ou1_knn_open5}; with five, centring and \cis{} cost \nv{rv2_lab_kmax_ou5_cent_open5} and \nv{rv2_lab_kmax_ou5_cis_open5}; with ten, all three cost accuracy (centring \nv{rv2_lab_kmax_ou10_cent_open5}, \cis{} \nv{rv2_lab_kmax_ou10_cis_open5}, kNN smoothing \nv{rv2_lab_kmax_ou10_knn_open5}). With ten labels per intent \cis{} gains in only \nv{rv2_l3_gain_cells_open5} of 20 pairs, and its gain is smaller than on raw scores in all \nv{rv2_l3_subadd_cells_open5} (we had predicted a gain in at least 15; \nv{rv2_l3_verdict_data}). The corrections fix what labels also fix: they are worth using with no labels or one per intent, not with five or more. The labelled routers here only average embeddings; a fine-tuned encoder was not compared.

\subsection{Labelled prototypes and other banks}
\label{app:rv2}
Exploratory (hashed in commit 4d26c9f before any run, in \texttt{research\_notes/review\_v2/DESIGN.md}; each run once). \Cref{tab:app-labels} gives the labelled-prototype routers of \cref{sec:labels} with the corrections on top, and \cref{tab:app-banks} the banks of \cref{sec:pool}. The frozen scoring code kept only CLINC150 in its full-set summary of the label runs, so the full-set rows of \cref{tab:app-labels} were recomputed over all four datasets from the per-cell outputs; no prediction uses that summary.

\begin{table*}[h]
  \centering\scriptsize\setlength{\tabcolsep}{4pt}
  \caption{\textbf{Labelled prototypes, and the corrections on top of them} (exploratory, added after an internal mock review; test split, mean of 4 datasets $\times$ 5 open encoders, 5 label draws; at $K=8$ also over the 30 frozen subsets). Prototype: the normalised mean of the option embedding and $m$ labelled training utterances per intent (drawn outside the bank), or of the utterances alone. Accuracy is the prototype router's; the correction columns give each correction's gain over it, in points, with the prototypes as options.}
  \label{tab:app-labels}
  \begin{tabular}{@{}ll r r rrr@{}}
    \toprule
    & Prototype & $m$ & Accuracy (\%) & + centring & + \cis{} & + kNN sm. \\
    \midrule
    Full set & Options only (no labels) & 0 & 71.91 & +2.25 & +2.33 & +5.89 \\
     & Option + $m$ utterances & 1 & 72.89 & +0.49 & +1.37 & +4.44 \\
     & Option + $m$ utterances & 2 & 76.54 & $-$0.11 & +0.40 & +2.80 \\
     & Option + $m$ utterances & 5 & 81.95 & $-$0.79 & $-$0.53 & +0.63 \\
     & Option + $m$ utterances & 10 & 84.75 & $-$0.92 & $-$0.98 & $-$0.61 \\
     & $m$ utterances only & 1 & 54.53 & +2.21 & +3.77 & +8.62 \\
     & $m$ utterances only & 2 & 68.44 & +0.40 & +1.76 & +5.29 \\
     & $m$ utterances only & 5 & 79.96 & $-$0.79 & $-$0.27 & +1.31 \\
     & $m$ utterances only & 10 & 84.27 & $-$0.99 & $-$0.97 & $-$0.52 \\
    \addlinespace
    $K=8$ & Options only (no labels) & 0 & 91.15 & +0.79 & +1.14 & +2.80 \\
     & Option + $m$ utterances & 1 & 92.31 & $-$0.10 & +0.38 & +1.66 \\
     & Option + $m$ utterances & 2 & 93.86 & $-$0.65 & $-$0.23 & +0.82 \\
     & Option + $m$ utterances & 5 & 95.75 & $-$1.14 & $-$0.80 & $-$0.15 \\
     & Option + $m$ utterances & 10 & 96.68 & $-$1.21 & $-$0.97 & $-$0.54 \\
     & $m$ utterances only & 1 & 82.46 & +2.25 & +3.20 & +5.54 \\
     & $m$ utterances only & 2 & 90.46 & +0.04 & +0.65 & +2.21 \\
     & $m$ utterances only & 5 & 95.05 & $-$1.00 & $-$0.61 & +0.15 \\
     & $m$ utterances only & 10 & 96.52 & $-$1.21 & $-$0.94 & $-$0.49 \\
    \bottomrule
  \end{tabular}
\end{table*}

\FloatBarrier
\section{What is specific to hubs}
\label{sec:concentration}\label{app:hubs}
This appendix gives the full analysis behind \cref{sec:hubsmain}: concentration against chance, out-of-scope queries, the confidence of hub errors, option text and encoders, and what the corrections fix.

\begin{figure*}[t]
  \centering
  \paperfigure[alt={Three panels on embedders, test split. (a) Line chart on a log axis of the number of options: the busiest option's picks divided by its value under a chance model with errors spread uniformly rises from about 1.1 times at 8 options to about 2 times at the full option set on CLINC150 and BANKING77. (b) Dot strips: abstaining on the least confident 10 or 20 percent of queries raises the share of errors that land on hub options by about 3 to 4 points on average, in most of the 20 encoder and dataset cells. (c) Dot plot with 95 percent intervals for eight encoders: the 10 busiest options take about 8 to 14 percent of CLINC150 out-of-scope queries, about the same as their share of in-scope picks (about 9 to 13 percent, black ticks), and above a uniform share of 6.7 percent.}]{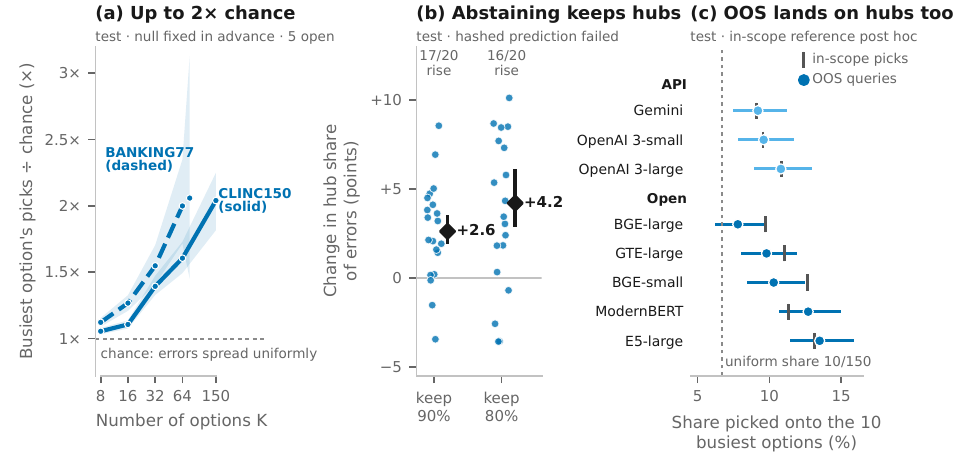}
  \caption[Hubs in embedders]{\textbf{Picks concentrate on a few options beyond chance, more so at larger $K$, and abstaining leaves more of the errors on them.} Test split, raw cosine. (a)~The busiest option's picks divided by their value under an accuracy-matched chance model with uniform errors, against $K$ (5 open encoders; solid CLINC150, dashed BANKING77). Band: bootstrap over encoder $\times$ subset rows, not clustered by encoder, so too narrow. The chance model is a weak null (\tierP{}). (b)~Abstaining on the least confident 10\% or 20\% of queries raises the share of the remaining errors that land on the hubs, chosen on validation picks. One dot per open encoder--dataset pair; diamond: mean with encoder-clustered 95\% CI (post hoc). (c)~Share of CLINC150's out-of-scope queries picked onto the 10 busiest options, chosen on validation picks (dot: Wilson 95\% CI; \tierX{}). Tick: the in-scope share on the same options (added post hoc, \tierP{}); dotted: the pre-registered bar, 10/150.}
  \label{fig:hubs}
\end{figure*}

\paragraph{Picks concentrate beyond a weak chance null.} Raw picks pile onto the busiest option beyond what chance predicts, and more so as options are added. The null is a classifier with the same accuracy whose errors fall uniformly on the other options; it already picks its busiest option more often than its fair share. Against this chance level (\cref{fig:hubs}a), raw concentration on the two balanced datasets is near chance at $K=8$ (\nv{excess_clinc150_k8_open5}$\times$ on CLINC150 and \nv{excess_banking77_k8_open5}$\times$ on BANKING77) and about twice chance at the full set (\nv{excess_clinc150_full_open5}$\times$ and \nv{excess_banking77_full_open5}$\times$). We fixed the chance model and the criterion before computing them, but after the main results, so the comparison is post hoc (\tierP{}; \cref{tab:deviations}).

Uniform errors are a weak null, though: similar intents confuse each other, so part of this excess can be ordinary confusion between neighbouring intents. We also tried a stricter null that keeps which intents are confused with which. It turned out to be a function of the observed ratio itself, so it could not serve as an independent baseline, and we withdrew its predictions (\cref{tab:deviations}). By the standard hubness statistic, the skewness of the 5-occurrence $N_5$ \citep{radovanovic2010hubs}, CLINC150 is hubbed at the full set for \nv{rv1_null_clinc_nk_pass_open5}/5 encoders but BANKING77 for only \nv{rv1_null_banking_nk_pass_open5}/5 (exploratory, \tierX{}).

\paragraph{Out-of-scope queries are not drawn to the hubs.} On CLINC150, the 10 busiest options, chosen on validation picks, absorb \nv{mf4c_oos_min_all8}--\nv{mf4c_oos_max_all8}\% of the out-of-scope queries over the 8 encoders, about as much as the \nv{mf4c_ins_min_all8}--\nv{mf4c_ins_max_all8}\% of in-scope queries they receive (\cref{fig:hubs}c). The 95\% Newcombe interval of the difference contains zero for \nv{mf4c_ncontain0_all8} of \nv{mf4c_nenc_all8} encoders and lies below zero for the other. The pre-registered out-of-scope prediction (H5) is supported for \nv{h5_pass_open5}/5 open encoders, but on a circular bar. It chose the busiest options on the same test picks that it counted, and it compared them with their share of the option list rather than of the traffic (\cref{app:oos}). Hubs thus collect out-of-scope traffic in proportion to their size; they do not attract it.

\paragraph{A confidence threshold does not screen out hub errors.} Hub errors are \emph{less} confident than correct answers, in all 20 open pairs, so the pre-registered prediction about their confidence (H4) is not supported; their median temperature-scaled confidence is \nv{h4_ratio_min_open5}--\nv{h4_ratio_max_open5} of a correct answer's. Against other errors, however, they are slightly more confident (median AUROC \nv{an3_auroc_med_open5} over \nv{an3_cells_open5} pairs; \cref{app:h4}), so abstention keeps them. Take 10 hubs chosen on validation picks; they carry \nv{mf4b_base_open5}\% of the raw errors. Abstaining on the least confident 10\% or 20\% of queries raises their share of the remaining errors by +\nv{mf4b_cov90_change_open5} [\nv{mf4b_cov90_lo_open5}, \nv{mf4b_cov90_hi_open5}] and +\nv{mf4b_cov80_change_open5} [\nv{mf4b_cov80_lo_open5}, \nv{mf4b_cov80_hi_open5}] points (\cref{fig:hubs}b; post hoc). An exploratory prediction had expected the opposite. Calibration barely changes under the corrections (median expected calibration error \nv{ece_raw_data}\% raw, \nv{ece_min_data}--\nv{ece_max_data}\% corrected).

\paragraph{Option text and encoders.} The two remaining hub predictions, on option text and encoder size (H2, H3), were not supported (\cref{app:encoders}); option text matters for accuracy instead. Writing a one-line definition into each option raises raw accuracy more than any correction: by \nv{deftext_gain_min_open5}--\nv{deftext_gain_max_open5} points at the full set (open encoders; all 8: \nv{deftext_gain_min_all8}--\nv{deftext_gain_max_all8}), and corrections add on top (\cref{app:optiontext}). Gains are larger for encoders with lower raw accuracy (Spearman $\rho = \nv{rho_rawacc_gain_all8}$ over 8 encoders), which is confounded with open versus API: the best correction gains +\nv{best_gain_mean_open5} points at the full set for open encoders and +\nv{best_gain_mean_api3} for API encoders.

\paragraph{What the corrections fix.} The corrections undo a planted hub (check (xi) in \cref{app:robustness}), and centring's gain comes from removing the shared mean direction itself, since subtracting a random direction of the same length hurts (check (x)). In the real data, over-picking beyond chance helps predict the gain beyond raw error on BANKING77 but not on CLINC150 (check (vii)). On these two datasets about half of the errors left after \cis{} fall between sibling intents of the same cluster rather than on hubs (\cref{app:exploratory}).

\section{Out-of-scope queries: H5 and rejection mechanisms}
\label{app:oos}

\subsection{Out-of-scope queries on the busiest options (H5)}
On CLINC150 the 10 busiest options receive \nv{crv_h5_ratio_min_open5}--\nv{crv_h5_ratio_max_open5}$\times$ their option share of the out-of-scope queries for the open encoders (\nv{oos_absorbed_min_open5}--\nv{oos_absorbed_max_open5}\% against \nv{oos_even_share_data}\%). The API encoders absorb less (\nv{oos_absorbed_min_api3}--\nv{oos_absorbed_max_api3}\%), and \nv{n_api_fail_absorb_api3} of the 3 would not clear the bar. \cis{} gives the highest OOS AUROC for \nv{h6_cis_best_auroc_open5}/5 open encoders (mean \nv{clinc_auroc_centring_inverted_softmax_open5} against \nv{clinc_auroc_raw_open5} for raw), at an accuracy cost against \sink{} (\nv{clinc_acc_centring_inverted_softmax_open5}\% against \nv{clinc_acc_sinkhorn_open5}\%). The pre-registered bar ignores that the 10 options are chosen on the same test picks that are then counted. E-H5 (exploratory; hashed in commit 86380a9 before any run, each run once) chose them instead from the raw picks on the in-scope validation queries. They then absorb \nv{rv1_h5_abs_min_open5}--\nv{rv1_h5_abs_max_open5}\% of the out-of-scope test queries, with the interval above the bar for \nv{rv1_h5_pass_open5}/5 open encoders (BGE-large's lower bound falls just below it), and \nv{rv1_h5_overlap_min_open5}--\nv{rv1_h5_overlap_max_open5} of the 10 validation hubs are also test hubs (prediction \nv{rv1_h5_verdict_data}). In-scope queries put a similar share of their picks on the same options (\cref{fig:hubs}c, \cref{app:hubs}), so E-H5 shows that hubs collect out-of-scope traffic, not that they attract it.

\subsection{Rejecting out-of-scope queries (exploratory)}
\label{sec:reject}
In an exploratory study, designed on validation data and then run once on test under five predictions hashed in advance (all five \nv{d5_T1_data}), we tried three ways to win detection back without giving up accuracy (Figure~S1 of the supplementary material). The first adds a text option, ``none of these''. The second uses a pool of 100 example out-of-scope requests written by an LLM that saw only the option names, and scores a query by its similarity to the pool minus its similarity to the unlabelled bank, alone (M3) or added to the \cis{} confidence (M5). The third, decoupling (M4), keeps the accurate correction's decision and takes the confidence from \cis{}. Two kinds of out-of-scope query were tested: CLINC150's real ones, which are diffuse, and held-out intents (20\% of each dataset's intents removed from the option set while their traffic stays in the bank), which recur.

The example pools do not work as proposed. On its own, the pool term ranks queries the wrong way (AUROC \nv{d5_m3p_clinc_open5}, and \nv{d5_m3p_real_clinc_open5} even with CLINC150's real out-of-scope training queries as the pool). The gain of M3 and M5 on CLINC150 comes from the other term, the density of the unlabelled traffic, because diffuse out-of-scope queries have few close neighbours there. Density alone added to the \cis{} confidence (M6, added after the validation results) gives \nv{d5_m6_clinc_open5}; the pool adds \nv{d5_m5_minus_m6_clinc_open5} on top (M5, \nv{d5_m5_clinc_open5}). The real pool gives \nv{d5_m5_real_clinc_open5}, and 50 or 200 generated examples give \nv{d5_m5_pool50_clinc_open5} and \nv{d5_m5_pool200_clinc_open5}.

Density is the wrong signal when an unserved intent recurs in traffic. On held-out intents, \cis{} confidence alone gives \nv{d5_m4_held_min_open5}--\nv{d5_m4_held_max_open5} across the four datasets; adding density lowers this by \nv{d5_density_drop_held_min_open5}--\nv{d5_density_drop_held_max_open5} (M6, \nv{d5_m6_held_min_open5}--\nv{d5_m6_held_max_open5}), and the pool score is near chance (M3, \nv{d5_m3_held_min_open5}--\nv{d5_m3_held_max_open5}). Here \sink{} and kNN smoothing match or beat the \cis{} confidence (kNN smoothing \nv{d5_knn_m0_held_massive_en_open5}--\nv{d5_knn_m0_held_banking77_open5}), so their out-of-scope loss is specific to diffuse out-of-scope queries. The text option lowers AUROC in \nv{d5_m1_below_m0_total_data} of 30 correction-by-variant cells and receives at most \nv{d5_m1_disc_recall_max_open5}\% of the out-of-scope queries.

\paragraph{Limitations of the rejection study (exploratory).} Designed on validation and tested once, without multiplicity correction; the density-only mechanism (M6) was added after validation; CLINC150 is the only dataset with real out-of-scope queries, and held-out intents are one construction of near-domain ones; one generated pool per dataset; open encoders only; for \sink{} the ``none of these'' column gets the same marginal as every option.

\subsection{Hub errors against other errors}
\label{app:h4}
Exploratory (An3; design, predictions and script hashed in commit 86380a9 before the run, in \texttt{research\_notes/review\_v1/DESIGN.md}; run once). For raw cosine at the full option set we compare the confidence of errors onto the 10 busiest options (hub errors, as in H4) with that of the other errors, in the \nv{an3_cells_open5} open encoder--dataset pairs. Confidence is the temperature-scaled top probability, with the temperature fitted on the labelled validation split as in H4; every pair has at least 20 errors of each kind, so none is excluded. AUROC is the probability that a hub error is more confident than a non-hub error. We then answer only the most confident 90\% or 80\% of queries and compare the hub errors' share of the remaining errors with their share of all errors.

An3-1 predicted AUROC below 0.5 in most pairs and An3-2 a falling share at 80\% coverage in most pairs; both are \nv{an3_2_verdict_data} (\cref{tab:app-an3}). Hub errors are more confident than other errors on CLINC150 and BANKING77 and about as confident on HWU64 and MASSIVE, and abstention raises their share of the remaining errors. With the hubs taken from validation picks, so that the hubs are not chosen on the scored picks, AUROC is below 0.5 in \nv{an3_val_auroc_below_half_open5} of 20 pairs and the share falls in \nv{an3_val_share_drops_cov80_open5}, all on HWU64 and MASSIVE; on CLINC150 and BANKING77 the direction holds for every encoder.
\begin{table*}[h]
  \centering\scriptsize\setlength{\tabcolsep}{4pt}
  \caption{\textbf{Hub errors against other errors} (exploratory An3; raw cosine, full option set, test split, 5 open encoders per row). Hubs: the 10 busiest options by test picks (as in H4) or by validation picks. Hub err.: errors onto any of the 10 hubs (mean over encoders). AUROC: probability that a hub error is more confident than a non-hub error (temperature-scaled; median [min, max] over encoders). Ratio: median confidence of hub errors $\div$ that of other errors (median over encoders). Share: hub errors as \% of all errors, and of the errors left when only the most confident 90\% or 80\% of queries are answered (means). Drop: encoders whose share at 80\% coverage is below the share of all errors.}
  \label{tab:app-an3}
  \begin{tabular}{@{}ll r c r rrr r@{}}
    \toprule
    & & & & & \multicolumn{3}{c}{Hub share of errors (\%)} & \\
    \cmidrule(lr){6-8}
    Hubs from & Dataset & Hub err. & AUROC & Ratio & all & 90\% & 80\% & Drop \\
    \midrule
    test picks & CLINC150 & 279 & 0.63 [0.56, 0.71] & 1.22 & 32.3 & 38.4 & 41.6 & 0/5 \\
     & BANKING77 & 313 & 0.59 [0.56, 0.67] & 1.15 & 38.2 & 41.9 & 45.0 & 0/5 \\
     & HWU64 & 141 & 0.54 [0.48, 0.62] & 1.10 & 42.4 & 43.0 & 44.8 & 0/5 \\
     & MASSIVE & 405 & 0.54 [0.47, 0.57] & 1.08 & 37.3 & 38.7 & 39.3 & 1/5 \\
    \addlinespace
    validation picks & CLINC150 & 246 & 0.63 [0.61, 0.72] & 1.26 & 28.3 & 34.0 & 38.3 & 0/5 \\
     & BANKING77 & 250 & 0.58 [0.55, 0.63] & 1.17 & 30.3 & 33.1 & 35.2 & 0/5 \\
     & HWU64 & 126 & 0.48 [0.46, 0.65] & 0.99 & 37.6 & 38.1 & 38.1 & 3/5 \\
     & MASSIVE & 385 & 0.53 [0.48, 0.56] & 1.08 & 35.5 & 36.9 & 36.9 & 1/5 \\
    \bottomrule
  \end{tabular}
\end{table*}

\FloatBarrier
\section{Deployment details}
\label{app:deploy}
This appendix adds detail to \cref{sec:beyond}: kNN smoothing and the label exchange rate, bank size, drift, the choice of bank, cold start, H6, the full practical guide and the sibling-confusion study.

\subsection{Further practical results}
\label{app:practicefull}
\paragraph{kNN smoothing (exploratory).} kNN smoothing mixes a query's \cis{} posterior with the mean posterior of its 10 nearest bank queries (weight 0.5), in the spirit of nearest-neighbour language models \citep{khandelwal2020knnlm}. Against \cis{} it is at least as accurate in \nv{b7_knn_ge_cis_open5}/20 open pairs, significantly better in \nv{b7_knn_sigbetter_cis_open5} and significantly worse in \nv{b7_knn_sigworse_cis_open5}. On MASSIVE it is above raw for \nv{b7_knn_massive_above_open5}/5 encoders. Under the rule of the pre-registered scaling test (H1), its gain grows with $K$ on CLINC150 and HWU64 for every encoder; on CLINC150 it rises from +\nv{b7_knn_k8_clinc150_open5} at $K=8$ to +\nv{b7_knn_kmax_clinc150_open5} at the full set. \emph{Prototype refinement}, which passed the same validation screen, and a check that removes near-copies of test queries from the bank are in \cref{app:beyond}.

\paragraph{Labelled utterances (\tierX{}).} We drew $m \in \{1, 2, 5, 10\}$ labelled utterances per intent from training rows outside the bank and averaged them into the option embeddings (5 draws, open encoders, all four datasets; \cref{tab:app-labels}). One per intent raises raw accuracy at the full set from \nv{rv2_lab_kmax_none0_acc_open5}\% to \nv{rv2_lab_kmax_ou1_acc_open5}\%, less than \cis{} adds (+\nv{rv2_lab_kmax_none0_cis_open5} points). It matches \cis{} in \nv{rv2_l1_cells_open5} of 20 pairs, where we had predicted at least 15 (\nv{rv2_l1_verdict_data}). At $K=8$, \cis{}, the best of the seven and kNN smoothing need \nv{rv2_mstar_k8_cis_open5}, \nv{rv2_mstar_k8_best7_open5} and \nv{rv2_mstar_k8_knn_open5} utterances per intent. Without the option text, utterance prototypes need \nv{rv2_mstar_utt_kmax_cis_open5} per intent to match any of them. These counts add to the three training utterances per intent from which the option text was drafted. On top of labelled prototypes, the corrections help less as labels are added (\cref{app:beyond}).

\begin{figure*}[t]
  \centering
  \paperfigure[width=\textwidth,alt={Four line charts, one per dataset, of accuracy gain over raw cosine against the number of unlabelled past queries in the bank on a log scale from 100 to 10,000. Centring is flat from 100 queries. Centring plus inverted softmax rises until about 1,000 queries on CLINC150, BANKING77 and HWU64 and stays below zero on MASSIVE. Sinkhorn is nearly flat.}]{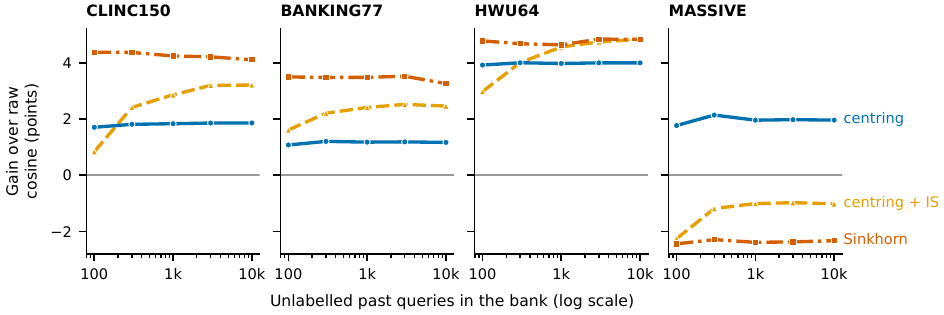}
  \caption{\textbf{About 100 past queries are enough for centring; centring\,+\,IS needs about 1,000.} Gain over raw cosine at the full option set against bank size (mean of 5 open encoders and 5 draws; the largest bank is capped by each training pool). \sink{}, which is transductive, was not eligible for the bank-size test (H7a); its curve is nearly flat.}
  \label{fig:pool}
\end{figure*}

\paragraph{Bank size.} We drew banks of 100, 300, 1,000, 3,000 and 10,000 training utterances (capped by each training pool; 5 seeded draws below the cap; \cref{fig:pool}). Centring gains +\nv{pool_centring_hwu64_100_open5} points with 100 queries and +\nv{pool_centring_hwu64_max_open5} with the largest bank on HWU64. \cis{} gains +\nv{pool_centring_inverted_softmax_clinc150_100_open5} with 100 queries and +\nv{pool_centring_inverted_softmax_clinc150_max_open5} with the largest bank on CLINC150, and on MASSIVE it stays below raw at every size. H7a also holds without the pre-freeze pair, and centring alone passes on all 4 datasets for \nv{h7a_centring_all4_open5}/5 open encoders.

\begin{figure*}[t]
  \centering
  \paperfigure[width=0.55\textwidth,alt={Dot plot: four correction rows. Each dot is one dataset's difference between online and static-bank accuracy on the drift stream, with a bar at the mean. Centring and the option prior sit near zero; inverted softmax and centring plus inverted softmax sit inside a shaded region below minus 0.5 points.}]{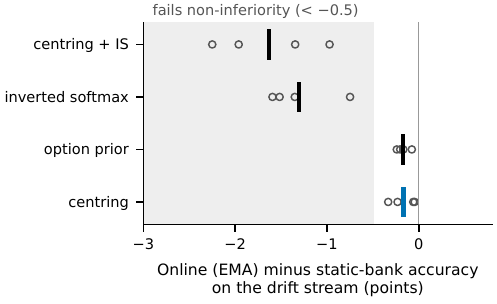}
  \caption{\textbf{Online centring keeps its gain under drift; online inverted-softmax corrections do not.} Online (EMA) minus static-bank accuracy on the drift stream, one dot per dataset (mean of 5 open encoders and 5 seeds); bar: mean. Shaded: below the pre-registered non-inferiority margin of $-0.5$ points.}
  \label{fig:ema}
\end{figure*}

\paragraph{Drift.} The stream's intent mix shifts every 2,000 queries, and the bank statistics are updated by an exponential moving average (window 1,000). H7b holds for \nv{h7b_pass_api3}/3 API encoders as well (\nv{h7b_pass_sens_open5}/5 open encoders without the pre-freeze pair). Online centring passes alone for \nv{h7b_centring_alone_open5}/5 (post hoc). Online inverted softmax and \cis{} fall behind their static banks (\nv{ema_minus_static_inverted_softmax_open5} and \nv{ema_minus_static_centring_inverted_softmax_open5} points) and pass on no dataset (\cref{fig:ema}). One candidate cause, a temperature frozen at its warm-start value, came from a validation-split study (supplementary material, Section~S3) and was not tested on the drift stream.

\paragraph{Out-of-scope rejection.} The most accurate corrections give the weakest confidence scores. On CLINC150, \sink{} reaches an out-of-scope AUROC of \nv{d5_sink_m0_clinc_open5}, against \nv{d5_cis_m0_clinc_open5} for \cis{} (mean of the open encoders), and kNN smoothing, more accurate still (\nv{d5_acc_knn_clinc_open5}\% against \nv{d5_acc_sink_clinc_open5}\%), reaches \nv{d5_knn_m0_clinc_open5}. With decoupling, both reach \nv{d5_m4_clinc_open5}. When out-of-scope traffic is expected to be diffuse, a density score over the bank can be added; an LLM-generated pool of example out-of-scope requests did not help, and neither did a ``none of these'' option (\cref{sec:reject}).

\subsection{Which past queries}
The frozen bank is training utterances with their labels removed. Other banks (additional exploratory analyses; design, predictions and script hashed in commit 4d26c9f before any run, each run once; full set, open encoders, \cref{tab:app-banks}) show that any unlabelled sample of the dataset's own traffic works. Training rows disjoint from the frozen bank, the validation split, a bank with 20\% out-of-scope rows and 10\% near-duplicates, and a moderately skewed bank (Zipf $s=0.5$) keep \nv{rv2_bank_ok_min_open5}--\nv{rv2_bank_ok_max_open5} of each correction's frozen-bank gain (median over the pairs where that gain is at least 0.5 points; the prediction for centring and \cis{} is \nv{rv2_b1_verdict_data}). A strongly skewed bank (Zipf $s=1$) halves the gain of \cis{}, \sink{} and kNN smoothing (retention \nv{rv2_bank_zipf1_cis_open5}, \nv{rv2_bank_zipf1_sinkhorn_open5} and \nv{rv2_bank_zipf1_knn_open5}), while centring keeps all of it (\nv{rv2_bank_zipf1_centring_open5}), since a mean barely depends on which intents dominate (\nv{rv2_b2_verdict_data}: we had predicted that kNN smoothing would keep half). A bank of another dataset's queries removes the gain or reverses it (retention: centring \nv{rv2_bank_wrong_centring_open5}, \cis{} \nv{rv2_bank_wrong_cis_open5}, \sink{} \nv{rv2_bank_wrong_sinkhorn_open5}, kNN smoothing \nv{rv2_bank_wrong_knn_open5}), even for CLINC150 scored with a BANKING77 bank, whose banking domain covers only part of CLINC150's intents (\cis{}: \nv{rv2_bkgain_clinc150_wrong_cis_open5} points, against +\nv{rv2_bkgain_clinc150_frozen_cis_open5} with its own bank). We had predicted that centring would transfer (\nv{rv2_b3_verdict_data}), because inside \cis{} a foreign query mean had cost almost nothing on validation (supplementary material, Section~S3); on the test split, the bank has to come from the deployment's own traffic.

\begin{table*}[h]
  \centering\scriptsize\setlength{\tabcolsep}{4pt}
  \caption{\textbf{Banks other than the frozen one} (exploratory, added after an internal mock review; full option set, test split, 4 datasets $\times$ 5 open encoders; Zipf banks: mean of 3 draws). Gain: mean over the 20 pairs, in points over raw cosine. Retention: gain with this bank $\div$ gain with the frozen bank, median over the pairs where the frozen gain is at least 0.5 points (centring 17, \cis{} 15, \sink{} 15, kNN smoothing 20). Another dataset: CLINC150, HWU64 and MASSIVE scored with a BANKING77 bank, BANKING77 with a MASSIVE bank.}
  \label{tab:app-banks}
  \begin{tabular}{@{}l rrrr rrrr@{}}
    \toprule
    & \multicolumn{4}{c}{Gain (points)} & \multicolumn{4}{c}{Retention} \\
    \cmidrule(lr){2-5}\cmidrule(lr){6-9}
    Bank & Cent. & cIS & Sink. & kNN & Cent. & cIS & Sink. & kNN \\
    \midrule
    Frozen (5,000 training rows) & +2.25 & +2.33 & +2.42 & +5.89 & 1.00 & 1.00 & 1.00 & 1.00 \\
    Disjoint training rows & +2.29 & +2.46 & +2.54 & +6.26 & 1.01 & 1.04 & 1.04 & 1.08 \\
    Validation split & +2.28 & +2.28 & +2.42 & +4.91 & 1.00 & 0.97 & 1.02 & 0.90 \\
    20\% out-of-scope, 10\% near-duplicates & +2.34 & +2.37 & +2.19 & +5.60 & 1.03 & 0.93 & 0.89 & 0.97 \\
    Zipf $s=0.5$ & +2.69 & +3.45 & +3.37 & +5.83 & 1.08 & 0.94 & 0.94 & 0.95 \\
    Zipf $s=1$ & +2.07 & +1.65 & +1.39 & +2.83 & 1.01 & 0.51 & 0.48 & 0.42 \\
    Another dataset & $-$0.23 & $-$1.39 & +0.50 & $-$1.30 & $-$0.09 & $-$0.75 & 0.20 & $-$0.31 \\
    \bottomrule
  \end{tabular}
\end{table*}

\subsection{Cold start (pre-specified descriptive analysis)}
When 10 options receive no bank traffic, the balancing corrections pick them \nv{cold_ratio_sinkhorn_open5}--\nv{cold_ratio_csls_open5}$\times$ their true share (\nv{warm_ratio_open5}$\times$ with the full bank), and their precision on those options falls (\cis{} \nv{warm_prec_centring_inverted_softmax_open5}\% $\to$ \nv{cold_prec_centring_inverted_softmax_open5}\%). Centring and the option prior rise only to \nv{cold_ratio_centring_open5}$\times$ and \nv{cold_ratio_option_prior_open5}$\times$. The effect is largest on MASSIVE (\cref{tab:app-coldstart}, which also gives recall on the new options and accuracy on the old ones). Cold start varies bank coverage, not the traffic prior, so it is consistent with a traffic explanation of the MASSIVE reversal but does not test it. A validation-split study of banks drawn from a different traffic mix points the same way, and shows that centring is also affected, more weakly (exploratory; supplementary material, Section~S3).

\begin{table*}[h]
  \centering\scriptsize\setlength{\tabcolsep}{3.5pt}
  \caption{\textbf{Cold start} (open encoders, mean over encoders and seeds). New options are added whose traffic is absent from the bank. Ratio: pick share of the new options $\div$ their true share (1 = fair); recall: \% of the new options' test queries routed to them; last column: change in accuracy on the old options against the full bank (points, mean of the 4 datasets). Raw cosine does not use the bank.}
  \label{tab:app-coldstart}
  \begin{tabular}{@{}l rr rr rr rr r@{}}
    \toprule
    & \multicolumn{2}{c}{CLINC150} & \multicolumn{2}{c}{BANKING77} & \multicolumn{2}{c}{HWU64} & \multicolumn{2}{c}{MASSIVE} & Old \\
    \cmidrule(lr){2-3}\cmidrule(lr){4-5}\cmidrule(lr){6-7}\cmidrule(lr){8-9}
    Correction & ratio & recall & ratio & recall & ratio & recall & ratio & recall & $\Delta$acc \\
    \midrule
    Raw cosine & 1.01 & 80.1 & 1.00 & 75.3 & 1.03 & 72.4 & 1.14 & 72.0 & -- \\
    Centring & 1.02 & 82.5 & 1.04 & 77.2 & 1.10 & 77.8 & 1.18 & 73.4 & $-$0.13 \\
    Whitening & 1.03 & 82.0 & 1.06 & 77.7 & 1.10 & 76.2 & 1.24 & 72.6 & $-$0.27 \\
    Option prior & 1.03 & 82.5 & 1.04 & 76.0 & 1.08 & 75.8 & 1.21 & 72.2 & $-$0.15 \\
    CSLS & 1.37 & 88.2 & 1.46 & 85.1 & 1.47 & 82.2 & 1.75 & 76.9 & $-$2.20 \\
    Inverted softmax & 1.13 & 85.3 & 1.17 & 80.7 & 1.23 & 79.4 & 1.44 & 74.5 & $-$0.83 \\
    \cis{} & 1.13 & 86.4 & 1.15 & 81.1 & 1.28 & 81.4 & 1.49 & 76.5 & $-$0.97 \\
    \sink{} & 1.10 & 87.5 & 1.16 & 82.1 & 1.26 & 80.2 & 1.36 & 74.3 & $-$0.80 \\
    \bottomrule
  \end{tabular}
\end{table*}

\subsection{No single winner (H6)}
\label{app:pareto}
H6 is not supported (\nv{h6_pass_open5}/5 open encoders): \sink{} is the most accurate for \nv{h6_sink_best_acc_open5}/5 and \cis{} the best OOS detector for \nv{h6_cis_best_auroc_open5}/5 (\cref{tab:app-pareto}).

\begin{table*}[h]
  \centering\small
  \caption{\textbf{CLINC150 at the full set: accuracy, concentration and out-of-scope detection} (name + definition options, mean of the 5 open encoders). Front: not dominated on all three criteria by another row of this table (means; H6 is judged per encoder, \cref{sec:beyond}).}
  \label{tab:app-pareto}
  \begin{tabular}{@{}lrrrc@{}}
    \toprule
    Correction & Accuracy (\%) & Busiest ratio & OOS AUROC & Front \\
    \midrule
    Raw cosine & 80.9 & 2.65 & 0.919 &  \\
    Centring & 82.7 & 2.01 & 0.936 &  \\
    Whitening & 81.8 & 2.23 & 0.917 &  \\
    Option prior & 82.0 & 2.26 & 0.923 &  \\
    CSLS & 81.5 & 2.17 & 0.932 &  \\
    Inverted softmax & 82.8 & 2.05 & 0.928 &  \\
    \cis{} & 84.1 & 1.81 & 0.942 & \checkmark \\
    \sink{} & 84.8 & 1.69 & 0.931 & \checkmark \\
    \bottomrule
  \end{tabular}
\end{table*}

\subsection{Practical guide}
\label{app:guide}
\begin{figure*}[tbp]
  \centering
  \paperfigure[width=0.86\textwidth,alt={Bubble matrix with the advice on top: five columns (open embedders 2025, test split; open embedders 2026, dev split; API embedders, test split; open decision models up to 4B, dev split; API decision models, dev split) and sixteen corrections in three groups. Bubble area is the mean accuracy gain over raw; coloured bubbles are gains, grey outlines are losses; solid bubbles are test-split results and light ones dev-split results. The top row gives the verdict with its mean gain: template adjustment (T3A) for 2025 open and API embedders if traffic is even, Sinkhorn with the train label prior for 2026 open embedders and any prior-aware correction for open decision models if traffic matches the train prior, and no gain of at least 1 point for API decision models on the dev split. EM prior estimation loses heavily wherever it was run.}]{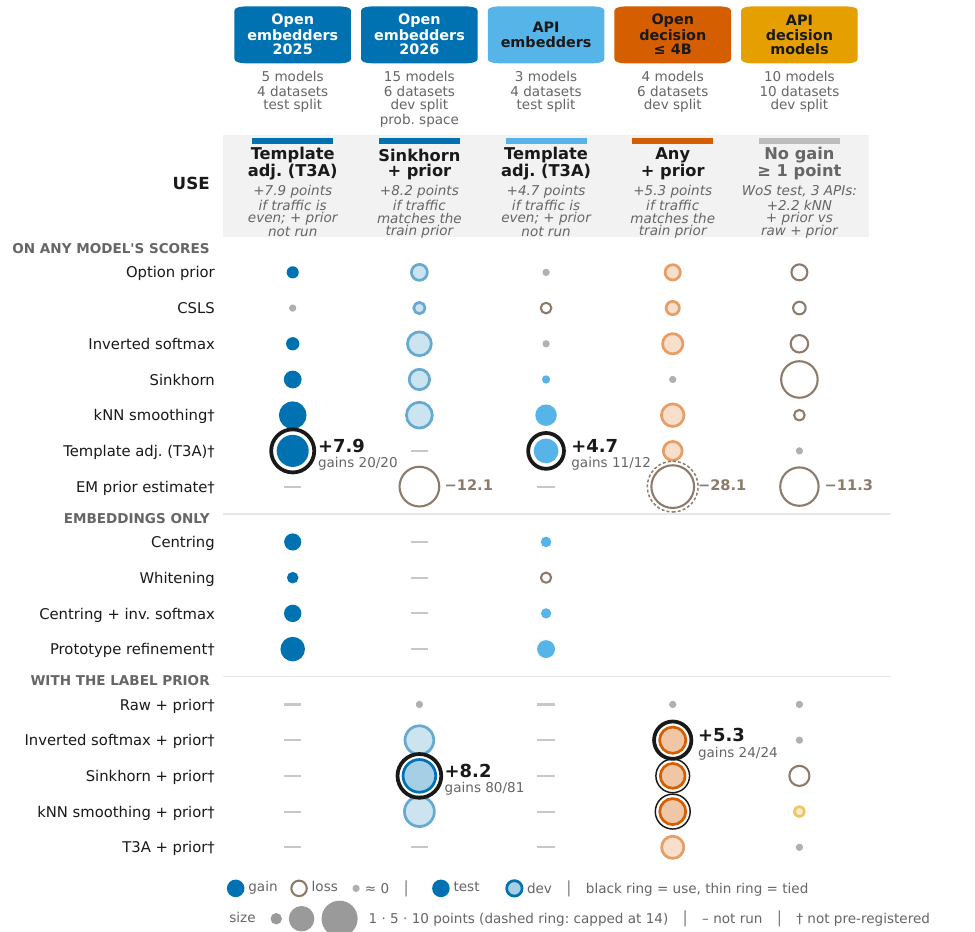}
  \caption[What to use, per model category]{\textbf{Which correction to use depends on the kind of model and on whether the traffic prior is known.} On near-even traffic, template adjustment (T3A) was the most accurate correction for the ``2025'' open encoders and the API embedders (+\nv{mf1_open25_t3a_open5} [\nv{mf1_open25_t3a_lo_open5}, \nv{mf1_open25_t3a_hi_open5}] and +\nv{mf1_apiemb_t3a_api3} points, against +\nv{mf1_open25_knn_open5} and +\nv{mf1_apiemb_knn_api3} for kNN smoothing; test split; added after review; prior-aware variants not run; T3A not run on the 2026 encoders). With a \emph{known} traffic prior, \sink{} with that prior was best for the ``2026'' open encoders (+\nv{mf1_open26_sinkprior_data} [\nv{mf1_open26_sinkprior_lo_data}, \nv{mf1_open26_sinkprior_hi_data}]; post hoc (dev), \tierP{}). For open decision models of at most 4B parameters, any of three prior-aware corrections was best (+\nv{mf1_decopen_sinkprior_data} to +\nv{mf1_decopen_isprior_data}; post hoc (dev), \tierP{}). Both use probability-space corrections (\cref{sec:design}) and average \nv{mf1_open26_ndatasets_data} datasets, including WoS and LEDGAR, where gains are larger; on the \nv{mfb_ndatasets_data} intent datasets of \cref{fig:bars} these picks gain +\nv{mf1_open26_sinkprior_int4_data} and +\nv{mf1_decopen_sinkprior_int4_data} to +\nv{mf1_decopen_knnprior_int4_data}, and kNN smoothing with the prior +\nv{mf1_decapi_knnprior_int4_data} for API decision models. API decision models gained under 1 point on average over their dev pairs (best +\nv{mf1_decapi_knnprior_data}). On the separately pre-registered Web of Science (WoS) test split, chosen from a dev screen, a bank with the prior gained +\nv{dapi_wos_C1_diff_data} for them (\cref{fig:decision}). Bubble area: mean gain over raw at the full option set (cell-weighted; dashed ring: capped). Thick ring: the verdict, the highest mean of at least 1 point whose model-cluster 95\% CI is above 0 (under 5 models: every model gains); thin ring: tied. Solid: test split; tint: dev split. In this figure \dag{} marks corrections outside the pre-registration. Labels used: hyperparameters chosen on validation labels; the 2026 column also fits a temperature on labelled bank rows; ``+ prior'' takes training-label frequencies. The 2026 column has \nv{mf1_open26_ncells_data} cells (the 4 largest encoders lack WoS and LEDGAR; EmbeddingGemma-2 on BANKING77 excluded, likely train contamination).}
  \label{fig:advice}
\end{figure*}

\Cref{fig:advice} gives one recommended correction per model category, chosen per group of models rather than per model. \Cref{fig:flowchart} and \cref{tab:guide} turn the results for embedding routers into choices, and \cref{sec:beyond} defines the skew bands they share.

\begin{figure*}[t]
  \centering
  \IfFileExists{figs/flowchart.tex}{\begin{tikzpicture}[font=\scriptsize,
    q/.style={draw=black!70, fill=black!7, rounded corners=4pt, align=center, text width=1.75in,
              inner sep=3pt, minimum height=0.42in},
    a/.style={draw=black!70, fill=white, rounded corners=1pt, align=left, text width=3.55in, inner sep=3pt,
              minimum height=0.36in},
    ar/.style={-stealth, line width=0.6pt, black!75},
    lab/.style={font=\tiny\itshape, inner sep=1.5pt, fill=white}]
  \node[q] (q1) at (0.95in, 0)       {\textbf{Is there headroom?}\\raw accuracy, on a labelled sample, well below the ceiling};
  \node[q] (q2) at (0.95in, -0.62in) {\textbf{Labelled utterances}\\\textbf{per intent?}};
  \node[q] (q3) at (0.95in, -1.80in) {\textbf{Do you know the traffic prior $\pi$?}\\label counts per option};
  \node[q] (q4) at (0.95in, -2.98in) {\textbf{How skewed is traffic?}\\busiest option's share $\div$ mean share, from routing analytics or a labelled sample};
  \node[a] (a1) at (4.42in, 0)       {\textbf{Skip the correction.} Little to recover: decision APIs at
                                      \nv{armb_clinc_raw_acc_min_data}--\nv{armb_clinc_raw_acc_max_data}\% raw accuracy
                                      on CLINC150 gained at most +\nv{armb_clinc_gain_sinkhorn_max_data} points.\hfill\tierC\tierD\,\tierF};
  \node[a] (a2) at (4.42in, -0.62in) {\textbf{5 or more: use the labels.} Average them into each option's embedding; on top
                                      of that, centring and \cis{} lose accuracy and kNN smoothing adds at most +\nv{rv2_lab_kmax_ou5_knn_open5}.\hfill\tierX};
  \node[a] (a2b) at (4.42in, -1.18in) {\textbf{1--4: average them in, then still correct.} Two per intent raise raw accuracy from
                                      \nv{rv2_lab_kmax_none0_acc_open5}\% to \nv{rv2_lab_kmax_ou2_acc_open5}\%; kNN smoothing on top still adds
                                      +\nv{rv2_lab_kmax_ou1_knn_open5} (one per intent) and +\nv{rv2_lab_kmax_ou2_knn_open5} (two; three and four untested). Then choose the correction below.\hfill\tierX};
  \node[a] (a3) at (4.42in, -1.80in) {\textbf{Supply $\pi$.} Give it to \sink{} as its column marginal (if $\pi$ is even, use the
                                      Even leaf); under strong skew, $\log\pi$ added to raw scores at a temperature calibrated
                                      on labels does as well.\hfill\tierX};
  \node[a] (a4) at (4.42in, -2.42in) {\textbf{Even} (up to about \nv{imb_banking77_data}$\times$, as on CLINC150, BANKING77, HWU64):
                                      kNN smoothing for accuracy; \cis{} if out-of-scope detection matters;
                                      \sink{} for offline batches.\hfill\tierF\,\tierX};
  \node[a] (a5) at (4.42in, -2.98in) {\textbf{Moderate} (up to about \nv{crv_e3_banking77_top_s05_data}--\nv{crv_e3_clinc150_top_s05_data}$\times$;
                                      MASSIVE \nv{imb_massive_en_data}$\times$): centring or kNN smoothing
                                      (+\nv{mean_gain_centring_massive_en_open5} and +\nv{b7_knn_raw_massive_en_open5} on MASSIVE). The balancing corrections
                                      lost on MASSIVE (\sink{} \nv{gap_sinkhorn_massive_en_full_open5}) but still gained at $s=0.5$.\hfill\tierP\,\tierX};
  \node[a] (a6) at (4.42in, -3.72in) {\textbf{Strong} (\nv{crv_e3_banking77_top_s1_data}$\times$ or more): every correction we skewed loses without
                                      a prior, centring too (CSLS, whitening, option prior not skewed). Estimate $\pi$ from centring's
                                      picks and supply it: this avoids most of the loss (\nv{crv_e3_rec_sink_min_data}--\nv{crv_e3_rec_sink_max_data}\% of the gap for \sink{})
                                      but keeps only \nv{estkeep_e3_min_open5}--\nv{estkeep_e3_max_open5}\% of the true-prior gain. With a labelled
                                      validation split, estimate $\pi$ by EM with bias-corrected calibration instead and add $\log\hat\pi$ at a calibrated
                                      temperature (keeps \nv{rv8_s6_keep_calmlls_min_open5}--\nv{rv8_s6_keep_calmlls_max_open5}\%), not as \sink{}'s marginal.\hfill\tierX\,\tierP};
  \node[a, line width=1.0pt] (a7) at (4.42in, -4.48in)
                                     {\textbf{Unknown: centring}, the conservative default. One vector subtraction; about 100
                                      unlabelled in-distribution queries. Check it against raw on a labelled sample.\hfill\tierF\,\tierP};
  \draw[ar] (q1.east) -- node[lab, above] {no} (a1.west);
  \draw[ar] (q1.south) -- node[lab, right] {yes} (q2.north);
  \draw[ar] (q2.east) -- node[lab, above] {5+} (a2.west);
  \draw[ar] (q2.east) -- ++(0.12in,0) |- node[lab, pos=0.75, above] {1--4} (a2b.west);
  \draw[ar] (q2.south) -- node[lab, right] {none, or 1--4 averaged in} (q3.north);
  \draw[ar] (q3.east) -- node[lab, above] {yes} (a3.west);
  \draw[ar] (q3.south) -- node[lab, right] {no} (q4.north);
  \draw[ar] (q4.east) -- ++(0.12in,0) |- (a4.west);
  \draw[ar] (q4.east) -- (a5.west);
  \draw[ar] (q4.east) -- ++(0.12in,0) |- (a6.west);
  \draw[ar] (q4.south) |- (a7.west);
\end{tikzpicture}}{}
  \caption{\textbf{Which correction to use (embedding routers).} Headroom decides whether to correct at all, labels whether to use them first and whether a correction still adds, and the traffic prior which correction. Label branches: labelled prototypes of \cref{sec:labels} (\cref{tab:app-labels}), test split, even traffic. The skew bands are those of \cref{sec:beyond}; the glyph on each leaf is its evidence tier (\cref{sec:design}). Every bank behind these leaves was drawn from the benchmark's own training split.}
  \label{fig:flowchart}
\end{figure*}
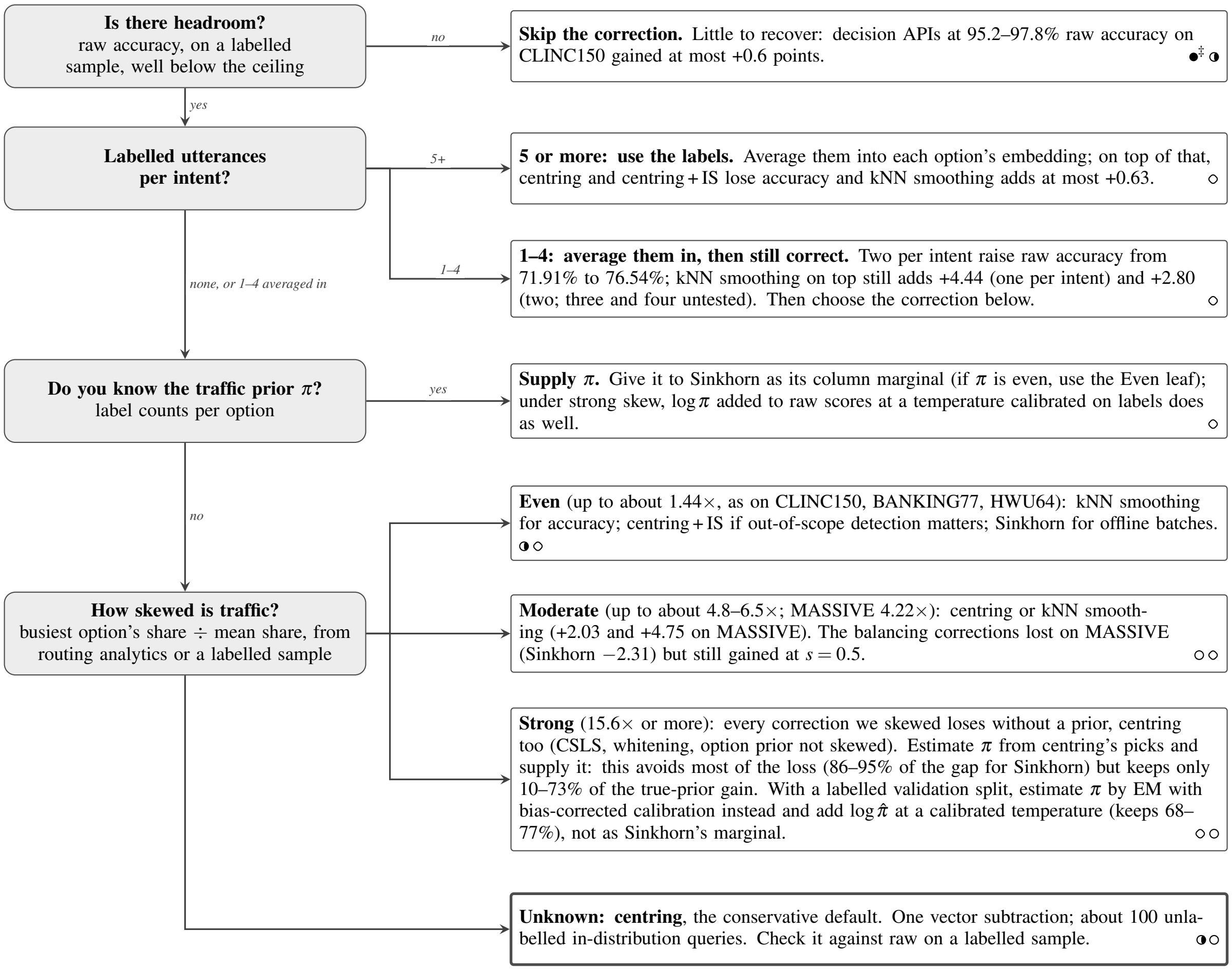
\begin{table*}[t]
  \centering\scriptsize
  \caption{\textbf{Practical guide.} Evidence, in the tiers of \cref{sec:design}: \emph{confirmatory} (\tierC{}) = pre-registered test; \emph{pre-specified} (\tierF{}) = follow-up or descriptive analysis named before the run; \emph{exploratory} (\tierX{}) = prediction hashed before the run, outside the pre-registration; \emph{post hoc} (\tierP{}) = no prediction on record, including test-split comparisons no hypothesis covered and dev-split results (``post hoc (dev)'').}
  \label{tab:guide}
  \begin{tabularx}{\textwidth}{@{}>{\raggedright\arraybackslash}p{0.2\textwidth} >{\raggedright\arraybackslash}X >{\raggedright\arraybackslash}p{0.2\textwidth}@{}}
    \toprule
    Situation & Use & Evidence \\
    \midrule
    Any deployment & Write a one-line definition into each option first (ours were LLM-drafted; review them) & post hoc \\
    Traffic even or moderately skewed (busiest option up to about \nv{crv_e3_banking77_top_s05_data}--\nv{crv_e3_clinc150_top_s05_data}$\times$ the mean share, as at $s=0.5$ in \cref{sec:skew}; if unknown, estimate it from a labelled sample, since the router's own picks are skewed by hubs) & Centring (one vector subtraction per query). If skew may be strong, check it against raw on a labelled sample (a paired test on a few hundred queries detects only losses of several points): it hurt 1 of 5 encoders on MTOP-en (\nv{ext_mtop_centring_bgesmall_gain_open5} points) and lost under controlled skew with the busiest intent at \nv{crv_e3_banking77_top_s1_data}$\times$ the mean share or more. Never being significantly worse on the main datasets is low-power evidence of safety & pre-specified (McNemar); controlled skew exploratory (\cref{sec:skew}) \\
    Near-even traffic, out-of-scope detection matters, one query at a time & \cis{} & OOS: confirmatory (CLINC150 only); accuracy: post hoc \\
    Near-even traffic, offline batches of queries (its edge over \cis{} shrinks in small batches, \cref{app:robustness}) & \sink{} & post hoc; loses on skewed traffic (post hoc on MASSIVE; exploratory controlled test in \cref{sec:skew}) \\
    Traffic drifts & Centring updated online & confirmatory (any online correction); centring alone post hoc \\
    How many past queries & About 100 for centring; about 1,000 for \cis{} & confirmatory (H7a); per-correction sizes post hoc \\
    Which past queries & An unlabelled sample of in-distribution queries, even noisy or moderately skewed (tested with banks drawn from each benchmark, not with a production log); not another dataset's queries; from strongly skewed traffic only centring keeps its full gain & exploratory (\cref{sec:pool}) \\
    A few labelled utterances per intent & Average them into each option's embedding. With one to four per intent (one and two tested), still apply a correction on top (kNN smoothing adds most: +\nv{rv2_lab_kmax_ou1_knn_open5} with one, +\nv{rv2_lab_kmax_ou2_knn_open5} with two); with five or more, centring and \cis{} lose accuracy and kNN smoothing adds little & exploratory (\cref{sec:labels}) \\
    New options added & Refresh the bank with their traffic before trusting a balancing correction; centring and the option prior over-pick new options least & pre-specified (\cref{tab:app-coldstart}) \\
    Accuracy matters most, a bank of past queries is available, traffic even or moderately skewed & Embedding router: T3A; decision model: kNN smoothing. Neither under strong skew (\cref{sec:skew}) & exploratory (\cref{sec:beyond7,sec:opendecision}) \\
    Closed decision API well below the ceiling, with errors piling onto a few options (as on WoS) & kNN smoothing over a bank of past queries, with the training label prior; check against raw on a labelled sample, since it gained nothing on LEDGAR or on EmpatheticDialogues, a harder dataset from the development screens; tested on one dataset (WoS) only & WoS gain and LEDGAR null: confirmatory (separate pre-registrations, test splits, 3 APIs), 4 more models on development queries exploratory; other datasets post hoc (dev) (\cref{sec:apidev}) \\
    Strongly skewed traffic & The traffic prior $\pi$, as $\log\pi$ added to raw scores at a temperature calibrated on a labelled sample (as good or better) or as \sink{}'s column marginal. Take $\pi$ from label counts; else from the bank's centring picks, which avoid most of the loss but keep only part of the true-prior gain and cost accuracy on even traffic. With a labelled validation split, MLLS + BCTS estimates $\pi$ more closely; use it with the calibrated $\log\pi$, not with \sink{}. Not EM without bias-corrected calibration; not $\log\pi$ with inverted softmax or \cis{} at moderate skew; not mutual proximity, NICDM or DIS & exploratory (\cref{sec:prior}); label counts also in \cref{sec:followup} and, on development splits, \cref{sec:apidev} \\
    Out-of-scope detection with an accurate correction & Decide with it, score confidence with \cis{}; add traffic density only if out-of-scope traffic is diffuse; no example pools & exploratory (\cref{sec:reject}) \\
    \bottomrule
  \end{tabularx}
\end{table*}

\subsection{Sibling confusion (validation split only)}
\label{app:exploratory}
This exploratory study was run on the rehearsal half of each dataset's validation split before the follow-up was designed; it is not part of the pre-registration, and its bar was set after its numbers were seen. Two further validation-split studies, on banks from another traffic mix and on global statistics and online temperatures, are in the supplementary material (Section~S3). Code and outputs: \texttt{research\_notes/hierarchical}.

\paragraph{Hierarchical corrections.} No hierarchical or per-option variant of \cis{} cleared the pre-declared bar: the best (soft routing to about 24 option clusters, then local centring and inverted softmax) gains +0.29 points on CLINC150 and +0.48 on BANKING77 (the two datasets studied) over \cis{}, with every 95\% interval including 0, and hard two-stage routing costs 3--4 points. About half of \cis{}'s remaining errors fall inside the gold option's own cluster, against roughly 10\% by chance, while concentration after \cis{} is close to the floor that the gold labels alone produce. The remaining errors are therefore mostly confusions between sibling intents rather than hubs.

\section{The decision-API programme in full}
\label{app:apis}
This appendix gives the procedures and full results behind \cref{sec:decisionapis}: the pre-registered runs near the ceiling, the WoS and LEDGAR test runs, the small open decision models and the development screens that chose WoS and LEDGAR. Models, endpoints and the instruction are listed in \cref{app:prereg}.

\subsection{Near the ceiling: the main runs}
We ran \nv{armb_n_models_data} hosted decision models (gemini-decision-1, gpt-6-luna, Jev and Microsoft-Decision-1) on CLINC150 and MASSIVE. Each call saw the query and the 150 (CLINC150) or 60 (MASSIVE) options under fresh random option IDs, so option order was shuffled per query. For these models the four score-only corrections apply (option prior, CSLS, inverted softmax and \sink{}), and so does EM prior estimation \citep{saerens2002adjusting}. The rules, including H9 and four further predictions (B1--B4), were hashed before the first call (\cref{tab:deviations}). The whole experiment cost \$\nv{armb_spend_total_data}.

On CLINC150 the score-only corrections change accuracy by \nv{armb_clinc_gain_sinkhorn_min_data} to +\nv{armb_clinc_gain_sinkhorn_max_data} points at most (\sink{}, the widest range), so the predicted gain from inverted softmax or \sink{} did not appear (B1 \nv{armb_B1_verdict_data}: \nv{armb_B1_inverted_softmax_k_data}/4 and \nv{armb_B1_sinkhorn_k_data}/4 models). On MASSIVE the balancing corrections hurt, as with the encoders (B2 \nv{armb_B2_verdict_data}, 4/4 models for both): \sink{} changes accuracy by \nv{armb_massive_gain_sinkhorn_max_data} to \nv{armb_massive_gain_sinkhorn_min_data} points and inverted softmax by \nv{armb_massive_gain_inverted_softmax_max_data} to \nv{armb_massive_gain_inverted_softmax_min_data}. EM prior estimation also loses (\nv{armb_massive_gain_em_prior_max_data} to \nv{armb_massive_gain_em_prior_min_data}), and the option prior stays within \nv{armb_massive_gain_option_prior_min_data} to +\nv{armb_massive_gain_option_prior_max_data}. B3 (option prior within 0.5 points of raw) holds for \nv{armb_B3_k_data}/4 models and B4 (the best correction's gain grows with $K$ on CLINC150) for \nv{armb_B4_k_data}/4; both rules need 3 of 4 (B3 \nv{armb_B3_rule_verdict_data}, B4 \nv{armb_B4_rule_verdict_data}; the frozen script labels these counts ``\nv{armb_B3_verdict_data}'').

The OpenAI Decisions API declines to answer when no option fits: it refused \nv{armb_openai_refuse_oos_k150_data}\% of out-of-scope queries on the full CLINC150 set but only \nv{armb_openai_refuse_in_k150_data}\% of in-scope ones; the other three models never refused. Refused queries were dropped for every correction alike, as pre-specified; at 8 and 32 options this removes many bank queries, so the small-$K$ results for this model carry that caveat. A 200-query probe re-scored at the end of each run agreed with the start on \nv{armb_gemini_drift_agree_data}\% of decisions for every model.

\subsection{Off the ceiling: the WoS and LEDGAR test runs}
\paragraph{Procedure.} Each test run had its own pre-registration, separate from the main one, committed with a frozen analysis script before any test call (\cref{app:prereg}); the scripts were rehearsed on development queries. The runs used the three APIs of the screens (Jev 1.14, OpenAI Decisions and gemini-decision-1) with the bank, label prior and settings of the replication below. Each API scored the first \nv{dapi_wos_test_nq_data} (WoS) or \nv{dapi_led_test_nq_data} (LEDGAR) test queries of a seeded permutation (\nv{dapi_wos_test_npairs_data} and \nv{dapi_led_test_npairs_data} query--API pairs). Contrasts are paired differences in accuracy, pooled over query--API pairs as pre-registered, with paired bootstrap 95\% CIs and McNemar tests (Holm within the WoS block). Pairs that share a query are not independent, so we also report a post hoc bootstrap over whole queries. \Cref{tab:decision} gives every contrast, pooled and per API.

\begin{table*}[t]
  \centering\small\setlength{\tabcolsep}{4pt}
  \def\D#1#2{\nv{dapi_#1_#2_diff_data}}
  \def\DCI#1#2{{\footnotesize[\nv{dapi_#1_#2_lo_data}, \nv{dapi_#1_#2_hi_data}]}}%
  \def\A#1#2#3{\nv{dapi_#1_#2_#3_diff_data}}
  \def\ACI#1#2#3{{\footnotesize[\nv{dapi_#1_#2_#3_lo_data}, \nv{dapi_#1_#2_#3_hi_data}]}}%
  \def\M#1#2{\nv{mf1_#1_#2_data}}%
  \def\MCI#1#2{{\footnotesize[\nv{mf1_#1_#2_lo_data}, \nv{mf1_#1_#2_hi_data}]}}%
  \caption[Decision models]{\textbf{Decision models: a bank helped APIs on WoS, not on LEDGAR; small open models gain with a known prior.} Top: the pre-registered test-split contrasts for three API decision models (separate pre-registrations, \tierC{}), as accuracy differences in points with paired bootstrap 95\% CIs, pooled over the APIs (the pre-registered interval) and per API. Bottom: mean gain over raw in points on the dev splits, with model-cluster bootstrap 95\% CIs (post hoc (dev), no prediction hashed, \tierP{}); EM is EM prior estimation without bias-corrected calibration. $^{t}$Template adjustment with the prior, in probability space (without it: \cref{tab:x5}), added after review with its predictions hashed (\tierX{}); for the API models on the 4 intent datasets only (\nv{mf1_decapi_t3a_ncells_data} pairs).}
  \label{tab:decision}
  \begin{tabular}{@{}ll cccc@{}}
    \toprule
    Test split & Contrast (prediction) & Pooled & Jev & OpenAI & Gemini \\
    \midrule
    WoS & kNN smoothing + prior vs raw + prior (C1) & \D{wos}{C1} & \A{wos}{C1}{jev} & \A{wos}{C1}{openai} & \A{wos}{C1}{gemini} \\
        & & \DCI{wos}{C1} & \ACI{wos}{C1}{jev} & \ACI{wos}{C1}{openai} & \ACI{wos}{C1}{gemini} \\
        & CSLS vs raw (C2) & \D{wos}{C2} & \A{wos}{C2}{jev} & \A{wos}{C2}{openai} & \A{wos}{C2}{gemini} \\
        & & \DCI{wos}{C2} & \ACI{wos}{C2}{jev} & \ACI{wos}{C2}{openai} & \ACI{wos}{C2}{gemini} \\
    \midrule
    LEDGAR & kNN smoothing + prior vs raw + prior (L1) & \D{led}{C1} & \A{led}{C1}{jev} & \A{led}{C1}{openai} & \A{led}{C1}{gemini} \\
        & & \DCI{led}{C1} & \ACI{led}{C1}{jev} & \ACI{led}{C1}{openai} & \ACI{led}{C1}{gemini} \\
        & CSLS vs raw (L2) & \D{led}{C2} & \A{led}{C2}{jev} & \A{led}{C2}{openai} & \A{led}{C2}{gemini} \\
        & & \DCI{led}{C2} & \ACI{led}{C2}{jev} & \ACI{led}{C2}{openai} & \ACI{led}{C2}{gemini} \\
    \bottomrule
  \end{tabular}

  \vspace{0.8em}
  \setlength{\tabcolsep}{2pt}
  \begin{tabular}{@{}l ccccccc@{}}
    \toprule
    Dev split & kNN & kNN + prior & T3A + prior$^{t}$ & IS + prior & \sink{} & \sink{} + prior & EM \\
    \midrule
    Open, at most 4B
      & \M{decopen}{knn} & \M{decopen}{knnprior} & \M{decopen}{t3aprior} & \M{decopen}{isprior} & \M{decopen}{sink} & \M{decopen}{sinkprior} & \M{decopen}{em} \\
    \quad{\footnotesize\M{decopen}{nmodels} models, \M{decopen}{ncells} rows}
      & \MCI{decopen}{knn} & \MCI{decopen}{knnprior} & \MCI{decopen}{t3aprior} & \MCI{decopen}{isprior} & \MCI{decopen}{sink} & \MCI{decopen}{sinkprior} & \MCI{decopen}{em} \\
    API
      & \M{decapi}{knn} & \M{decapi}{knnprior} & \M{decapi}{t3aprior} & \M{decapi}{isprior} & \M{decapi}{sink} & \M{decapi}{sinkprior} & \M{decapi}{em} \\
    \quad{\footnotesize\M{decapi}{nmodels} models, \M{decapi}{ncells} pairs}
      & \MCI{decapi}{knn} & \MCI{decapi}{knnprior} & \MCI{decapi}{t3aprior} & \MCI{decapi}{isprior} & \MCI{decapi}{sink} & \MCI{decapi}{sinkprior} & \MCI{decapi}{em} \\
    \bottomrule
  \end{tabular}
\end{table*}

\paragraph{WoS.} \nv{dapi_wos_test_refused_data} OpenAI refusals were dropped; raw accuracy is \nv{dapi_wos_test_raw_jev_data}\% for Jev, \nv{dapi_wos_test_raw_openai_data}\% for OpenAI and \nv{dapi_wos_test_raw_gemini_data}\% for Gemini. kNN smoothing with the prior beats raw with the prior (C1; Holm $p<10^{\nv{dapi_wos_C1_pexp_data}}$; \nv{dapi_wos_C1_bonly_data} queries fixed, \nv{dapi_wos_C1_aonly_data} broken), and CSLS beats raw (C2; Holm $p<10^{\nv{dapi_wos_C2_pexp_data}}$; \nv{dapi_wos_C2_bonly_data} fixed, \nv{dapi_wos_C2_aonly_data} broken). The effects are \nv{dapi_wos_C1_vs_dev_data}\% and \nv{dapi_wos_C2_vs_dev_data}\% of their sizes in the development replication. The query-clustered intervals are [\nv{dapi_wos_C1_clu_lo_data}, \nv{dapi_wos_C1_clu_hi_data}] and [\nv{dapi_wos_C2_clu_lo_data}, \nv{dapi_wos_C2_clu_hi_data}], both above zero. Both predictions are \nv{dapi_wos_C1_verdict_data}. As on development queries, OpenAI gains little from the bank. The run had no deviations.

\paragraph{LEDGAR.} The third pre-registration predicted that kNN smoothing with the prior would be equivalent to raw with the prior, with a 95\% CI inside $\pm2$ points (L1); that CSLS would lose to raw (L2, exact McNemar test); and that each API's raw errors would land less often on its 10 most-picked options than on WoS (L3). The $\pm2$-point margin is about the size of the WoS effect, so L1 alone could not tell a null from a WoS-sized gain. There were no refusals; raw accuracy is \nv{dapi_led_test_raw_jev_data}\% for Jev, \nv{dapi_led_test_raw_openai_data}\% for OpenAI and \nv{dapi_led_test_raw_gemini_data}\% for Gemini. All three predictions are supported. L1: +\nv{dapi_led_C1_diff_data} points [\nv{dapi_led_C1_lo_data}, \nv{dapi_led_C1_hi_data}] (\nv{dapi_led_C1_bonly_data} queries fixed against \nv{dapi_led_C1_aonly_data} broken; McNemar $p=\nv{dapi_led_C1_p_data}$); its upper end lies below the WoS gain. L2: \nv{dapi_led_C2_diff_data} [\nv{dapi_led_C2_lo_data}, \nv{dapi_led_C2_hi_data}] (\nv{dapi_led_C2_bonly_data} against \nv{dapi_led_C2_aonly_data}; $p<10^{\nv{dapi_led_C2_pexp_data}}$), mostly from Jev (\nv{dapi_led_C2_jev_diff_data} points), whose floored probabilities break neighbourhood methods. L3: the share of raw errors on the 10 most-picked options is \nv{dapi_led_m1_jev_led_data}, \nv{dapi_led_m1_openai_led_data} and \nv{dapi_led_m1_gemini_led_data} on LEDGAR, against \nv{dapi_led_m1_jev_wos_data}, \nv{dapi_led_m1_openai_wos_data} and \nv{dapi_led_m1_gemini_wos_data} on WoS (Jev, OpenAI, Gemini). The most-picked option gets \nv{dapi_led_busiest_min_data}--\nv{dapi_led_busiest_max_data}$\times$ its true count on LEDGAR, against \nv{dapi_led_wos_busiest_min_data}--\nv{dapi_led_wos_busiest_max_data}$\times$ on WoS. This describes two screened datasets; it does not show that error concentration decides whether a bank helps.

\paragraph{Deviation in the LEDGAR run.} The pre-registered spend cap on the Jev runs stopped them before the last test queries. The same command, rerun with a new cap, reused the cached responses and scored the remaining queries; queries, model and analysis were unchanged (\cref{tab:deviations}).

\paragraph{Four more decision models on WoS (development queries; predictions fixed before any call).} Microsoft-Decision-1, Liquid D1-Ultra, Nace Drex v2 and Cloudflare Clef-flash each scored \nv{dapi_wos_g_nq_data} WoS development queries not used to choose the contrasts. Pooled (\nv{dapi_wos_g_npairs_data} pairs), kNN smoothing with the prior beats raw with the prior by +\nv{dapi_wos_G1_diff_data} [\nv{dapi_wos_G1_lo_data}, \nv{dapi_wos_G1_hi_data}] (G1) and CSLS beats raw by +\nv{dapi_wos_G2_diff_data} [\nv{dapi_wos_G2_lo_data}, \nv{dapi_wos_G2_hi_data}] (G2), both \nv{dapi_wos_G2_verdict_data}; per model the gains are +\nv{dapi_wos_G1_min_data} to +\nv{dapi_wos_G1_max_data} and +\nv{dapi_wos_G2_min_data} to +\nv{dapi_wos_G2_max_data} points. Over all \nv{dapi_wos_7_nmodels_data} models, \nv{dapi_wos_7_ci_pos_data} of \nv{dapi_wos_7_cells_data} model--contrast CIs exclude zero. Over-picking does not predict which model gains more (Spearman $\rho$\,=\,\nv{dapi_wos_7_rho_C1_data} for C1 and \nv{dapi_wos_7_rho_C2_data} for C2, $n=\nv{dapi_wos_7_nmodels_data}$).

\subsection{Small open decision models (development splits)}
\label{app:opendecision}
We ran \nv{mf1_decopen_nmodels_data} models of at most 4B parameters (Kev-0.8B, OpenJev-1.7B, Kev-4B and Jeva-4B) on the full development splits of \nv{mf1_decopen_ndatasets_data} datasets (the four intent datasets, WoS and LEDGAR), with a bank of training rows (post hoc (dev), \tierP{}). The prior adds to kNN smoothing in \nv{mf5a_prioradds_data} of \nv{mf5a_nrows_data} model--dataset rows. Inverted softmax with the prior is above raw in \nv{mf1_decopen_isprior_ngain_data} of \nv{mf1_decopen_isprior_ncells_data} rows; kNN smoothing and \sink{} with the prior are tied with it, with wide intervals over only \nv{mf1_decopen_nmodels_data} models. \sink{} gains little without the prior. EM prior estimation without bias-corrected calibration \citep{alexandari2020maximum} collapses these models (mean \nv{mf1_decopen_em_data} points): it loses more than 12 points in \nv{mf5a_em_below12_data} of the \nv{mf5a_nrows_data} rows, drops accuracy below 5\% in \nv{mf5a_em_acc5_data}, and sends every query to one option in \nv{mf5a_em_one_data}. It also loses for the 2026 open encoders (\nv{mf1_open26_em_data}) and the API decision models (\nv{mf1_decapi_em_data}).

\subsection{Development screens and replication}
Everything here is on development splits and post hoc (\tierP{}), except the five-prediction replication, committed before its queries were scored (\tierX{}).

\paragraph{Standard datasets.} We ran \nv{dapi_n_routes_clinc_data} decision-model routes on CLINC150 and \nv{dapi_n_models_other_data} on BANKING77, HWU64 and MASSIVE (\nv{dapi_n_dev_data} development queries, a bank of \nv{dapi_n_bank_data} per pair), including three small open-weight models served the same way. The closed APIs score \nv{dapi_closed_clinc_raw_min_data}--\nv{dapi_closed_clinc_raw_max_data}\% on CLINC150 and \nv{dapi_closed_other_raw_min_data}--\nv{dapi_closed_other_raw_max_data}\% on the other three. Of \nv{dapi_holm_cells_data} Holm-significant gains, \nv{dapi_holm_cells_small_data} belong to the small models (up to +\nv{dapi_holm_small_gain_max_data} points) and \nv{dapi_holm_cells_closed_data} to a closed API (+\nv{dapi_holm_closed_gain_max_data}, on HWU64). On MASSIVE (\nv{dapi_massive_models_data} models), the label prior lifts \sink{} from \nv{dapi_massive_sink_data}\% to \nv{dapi_massive_sinkprior_data}\% and inverted softmax from \nv{dapi_massive_is_data}\% to \nv{dapi_massive_isprior_data}\%, against \nv{dapi_massive_raw_data}\% raw, while the prior alone, without a bank, changes accuracy by \nv{dapi_rawprior_massive_data} points. This is consistent with the loss coming from the equal-traffic assumption, as for the embedders.

\paragraph{Harder datasets.} Six datasets were screened with the three APIs: LEDGAR in its single-label LexGLUE version ($K=\nv{dapi_unsat_K_ledgar_data}$), MASSIVE Swahili and Amharic (\nv{dapi_unsat_K_massive_sw_data}), MTOP-en (\nv{dapi_unsat_K_mtop_en_data}), WoS (\nv{dapi_unsat_K_wos_data} research-area labels in the Hugging Face version \texttt{river-martin/web-of-science-with-label-texts}) and EmpatheticDialogues \citep{rashkin2019empathetic} (\nv{dapi_unsat_K_empathetic_data}). Raw accuracy ranges from \nv{dapi_unsat_raw_min_data}\% to \nv{dapi_unsat_raw_max_data}\%. Patterns seen on the first 600 development queries were frozen as five predictions and committed before the next 600 queries were scored (\cref{tab:apirep}). On WoS, a bank-based correction helps on unseen queries (R1, R2), although OpenAI's share of R1 is small. On MTOP the useful step is the label prior; the bank adds nothing beyond it (R4, R5). The Swahili gain did not replicate, consistent with regression to the mean (R3; +\nv{dapi_R3_explor_data} in the first pass). LEDGAR and EmpatheticDialogues are hard, yet only \nv{dapi_hard_help_data} of \nv{dapi_hard_cells_data} correction--API cells there has a 95\% CI above zero.

\paragraph{Limitations of the programme.} Correction settings were chosen on CLINC150 validation for an embedding encoder and not re-tuned. Jev 1.14 floors most option probabilities at $10^{-12}$, which breaks neighbourhood methods (CSLS changes its accuracy by \nv{dapi_jev_csls_max_data} to \nv{dapi_jev_csls_min_data} points on LEDGAR and MTOP). Each API was run once.

\begin{table*}[t]
  \centering\small
  \caption{\textbf{Closed decision APIs on harder datasets: pre-registered replication on unseen development queries.} Each row pools Jev 1.14, OpenAI Decisions and gemini-decision-1 (exploratory programme, $n\approx$\,\nv{dapi_R1_n_data} query--API pairs). Differences are in accuracy points with a paired-bootstrap 95\% CI; R1--R4 use McNemar tests with Holm correction \citep{holm1979simple}, pooling query--API pairs (pairs that share a query are not independent), and R5 is an equivalence check against $\pm2$ points. The WoS and LEDGAR test-split contrasts are in \cref{tab:decision}.}
  \label{tab:apirep}
  \begin{tabularx}{\textwidth}{@{}l X r r l@{}}
    \toprule
    ID & Prediction & Pooled diff. [95\% CI] & Jev / OpenAI / Gemini & Verdict \\
    \midrule
    R1 & WoS: kNN smoothing + prior beats raw + prior & +\nv{dapi_R1_diff_data} [\nv{dapi_R1_lo_data}, \nv{dapi_R1_hi_data}] & \nv{dapi_R1_jev_data} / \nv{dapi_R1_openai_data} / \nv{dapi_R1_gemini_data} & \nv{dapi_R1_verdict_data} \\
    R2 & WoS: CSLS beats raw & +\nv{dapi_R2_diff_data} [\nv{dapi_R2_lo_data}, \nv{dapi_R2_hi_data}] & \nv{dapi_R2_jev_data} / \nv{dapi_R2_openai_data} / \nv{dapi_R2_gemini_data} & \nv{dapi_R2_verdict_data} \\
    R3 & MASSIVE-sw: kNN smoothing + prior beats raw + prior & +\nv{dapi_R3_diff_data} [\nv{dapi_R3_lo_data}, \nv{dapi_R3_hi_data}] & \nv{dapi_R3_jev_data} / \nv{dapi_R3_openai_data} / \nv{dapi_R3_gemini_data} & \nv{dapi_R3_verdict_data} \\
    R4 & MTOP: raw + prior beats raw & +\nv{dapi_R4_diff_data} [\nv{dapi_R4_lo_data}, \nv{dapi_R4_hi_data}] & \nv{dapi_R4_jev_data} / \nv{dapi_R4_openai_data} / \nv{dapi_R4_gemini_data} & \nv{dapi_R4_verdict_data} \\
    R5 & MTOP: the bank adds less than 2 points beyond the prior & +\nv{dapi_R5_diff_data} [\nv{dapi_R5_lo_data}, \nv{dapi_R5_hi_data}] & \nv{dapi_R5_jev_data} / \nv{dapi_R5_openai_data} / \nv{dapi_R5_gemini_data} & \nv{dapi_R5_verdict_data} \\
    \bottomrule
  \end{tabularx}
\end{table*}

\FloatBarrier
\section{Option text and encoders}
\label{app:encoders}
This is descriptive, and the definitions were drafted by an LLM and not audited. Definitions did not reliably lower concentration per encoder (H2 not supported: \nv{h2_pass_open5}/5 open encoders), although mean concentration fell. In our single size pair, BGE-large was less concentrated than BGE-small on 3 of 4 datasets by the statistic of \cref{sec:design}, and on 2 of 4 by the pre-registered busiest ratio (H3 not supported).

\subsection{Option text}
\label{app:optiontext}
\begin{table*}[h]
  \centering\small
  \caption{\textbf{Option text at the full set} (accuracy, \%, mean of the 5 open encoders). ``Best'' is the correction with the highest mean for that dataset and text. Definitions raise raw accuracy more than any correction, and corrections add on top.}
  \label{tab:app-optiontext}
  \begin{tabular}{@{}llrrrrr@{}}
    \toprule
    Dataset & Option text & Raw & Centring & \cis{} & \sink{} & Best \\
    \midrule
    CLINC150 & Name & 68.5 & 71.5 & 74.0 & 75.4 & 75.4 \\
     & + definition & 80.9 & 82.7 & 84.1 & 84.8 & 84.8 \\
     & + long description & 83.2 & 84.2 & 85.6 & 85.9 & 85.9 \\
    \addlinespace
    BANKING77 & Name & 65.2 & 66.7 & 67.8 & 68.6 & 68.6 \\
     & + definition & 73.9 & 75.1 & 76.4 & 77.3 & 77.3 \\
     & + long description & 77.5 & 78.6 & 79.6 & 80.2 & 80.2 \\
    \addlinespace
    HWU64 & Name & 57.8 & 61.8 & 63.0 & 63.0 & 63.0 \\
     & + definition & 69.5 & 73.5 & 74.2 & 74.2 & 74.2 \\
     & + long description & 72.2 & 75.5 & 76.4 & 76.1 & 76.4 \\
    \addlinespace
    MASSIVE & Name & 53.1 & 56.1 & 53.9 & 52.5 & 56.1 \\
     & + definition & 63.3 & 65.3 & 62.3 & 61.0 & 65.3 \\
     & + long description & 64.2 & 65.4 & 63.8 & 61.8 & 65.4 \\
    \bottomrule
  \end{tabular}
\end{table*}

\FloatBarrier
\section{Every-pair table}
\label{app:pairs}
\label{app:tables}
The gain over raw cosine of every correction for every encoder and dataset at the full set, with significance against raw (exact McNemar, Holm-adjusted), is Table~S2 of the supplementary material. The repository (\repolink) adds 95\% bootstrap intervals (\texttt{kmax\_tests.csv}), every $K$ and per-query results.

\FloatBarrier
\section{Prediction ledger}
\label{app:ledger}
The ledger has one row per prediction or reported analysis, numbered claim.row (claims as in \cref{tab:glance}), with identifier, tier, hash, timing, result and verdict: Table~S1 of the supplement, and with full hashes \texttt{paper/ledger/predictions.csv} in the repository. \Cref{tab:ledgersummary} counts its \nv{ledger_n_total_data} rows by tier and verdict; \nv{ledger_n_deviation_data} rows deviated from their plan (\cref{tab:deviations}).

\begin{table*}[h]
  \centering\small
  \caption{\textbf{The prediction ledger by evidence tier and verdict.} Tiers as in \cref{sec:design}.}
  \label{tab:ledgersummary}
  \begin{tabular}{@{}l r r r l@{}}
    \toprule
    Tier & Rows & Supported & Not supported & Other rows \\
    \midrule
    \tierC{} Confirmatory, pre-registered & \nv{ledger_n_C_data} & \nv{ledger_n_supported_C_data} & \nv{ledger_n_notsupported_C_data} & -- \\
    \tierF{} Pre-specified follow-up or descriptive & \nv{ledger_n_F_data} & \nv{ledger_n_supported_F_data} & \nv{ledger_n_notsupported_F_data} & descriptive \\
    \tierX{} Exploratory, prediction hashed & \nv{ledger_n_X_data} & \nv{ledger_n_supported_X_data} & \nv{ledger_n_notsupported_X_data} & \nv{ledger_n_withdrawn_data} withdrawn; the rest descriptive \\
    \tierP{} Post hoc or unplanned & \nv{ledger_n_P_data} & -- & -- & all descriptive \\
    \bottomrule
  \end{tabular}
\end{table*}

\paragraph{Confirmatory and pre-specified predictions not supported} (row, identifier, result). Confirmatory: 8.1 H2, definitions lower concentration but do not remove it (\nv{h2_pass_open5}/5 open encoders pass); 8.2\tierD{} H3, BGE-large is not less concentrated than BGE-small (\nv{h3_datasets_data}/4 datasets); 8.3\tierD{} H4, hub errors are as confident as correct answers (\nv{h4_pass_open5}/\nv{h4_cells_open5} pairs); 8.4 H6, no single winner, and \cis{} near-best and on the Pareto front (\nv{h6_pass_open5}/5 open encoders); 7.1\tierD{} H9, a score-only correction lowers closed decision models' over-picking (\nv{armb_h9_pass_count_data}/4 models). Pre-specified: 2.12--2.13 P1, the gain grows with $K$ on MTOP-en (\nv{ext_mtop_P1_pass_open5}/5 encoders) and JobBERT$\to$ESCO (\nv{ext_job_P1_pass_open5}/5); 4.6 P3, with capped traffic the balancing corrections beat raw and \sink{} is the most accurate (the last clause failed); 4.16 B3, on MASSIVE the option prior stays within 0.5 points of raw (decision models \nv{armb_B3_k_data}/4); 7.3 B1, inverted softmax and \sink{} gain on CLINC150 at $K=150$ (\sink{}: \nv{armb_B1_sinkhorn_k_data}/4); 7.4 B4, the gain grows with $K$ (\nv{armb_B4_k_data}/4).

\FloatBarrier

\end{document}